\pdfoutput=1
\documentclass[9pt,letterpaper]{extarticle}

\usepackage[left=0.72in,right=0.72in,top=0.66in,bottom=0.68in,headsep=12pt,footskip=18pt]{geometry}
\usepackage{times}
\usepackage{microtype}
\usepackage{titlesec}
\usepackage{multicol}
\usepackage[numbers,sort&compress]{natbib}
\usepackage{amsmath,amssymb,amsthm,mathtools}
\usepackage{bm}
\usepackage{booktabs}
\usepackage{array}
\usepackage{multirow}
\usepackage{graphicx}
\usepackage[table]{xcolor}
\usepackage{enumitem}
\usepackage{algorithm}
\usepackage{algorithmic}
\usepackage[T1,OT1]{fontenc}
\usepackage{textcomp}
\usepackage{listings}
\usepackage{fancyhdr}
\usepackage[most]{tcolorbox}
\usepackage{tikz}
\lstdefinestyle{mycode}{
  backgroundcolor=\color{gray!10},
  basicstyle=\fontencoding{T1}\ttfamily\footnotesize,
  keywordstyle=\color{blue}\bfseries,
  commentstyle=\color{green!50!black}\itshape,
  stringstyle=\color{red!65!black},
  numberstyle=\tiny\color{gray},
  numbers=left,
  stepnumber=1,
  numbersep=8pt,
  showstringspaces=false,
  breaklines=true,
  frame=single,
  rulecolor=\color{gray!50},
  tabsize=4,
  captionpos=b,
  columns=fullflexible, keepspaces=true, upquote=true,
  xleftmargin=18pt, xrightmargin=4pt
}
\definecolor{artiorange}{HTML}{E57E46}   % logo orange
\definecolor{articharcoal}{HTML}{25282A} % logo charcoal
\newcommand{\artihl}[1]{{\setlength{\fboxsep}{1pt}\smash{\colorbox{artiorange!38}{\textcolor{articharcoal}{\bfseries#1}}}}}
\lstdefinestyle{mypython}{style=mycode, language=Python, alsoletter={.},
  emph={arti.load_urdf,arti.parse_urdf,arti.ContactSet,arti.ContactKind.POINT,arti.rnea,arti.aba,arti.rnea_jvp,arti.rnea_vjp,arti.aba_jvp,arti.aba_vjp,
    arti.constrained_aba,arti.constrained_aba_jvp,arti.constrained_aba_vjp},
  emphstyle=\artihl}
\lstdefinestyle{inbox}{style=mypython, backgroundcolor=\color{white},
  rulecolor=\color{teal!35!black!25}, framerule=0.45pt, numbersep=6pt,
  xleftmargin=20pt, framexleftmargin=17pt, xrightmargin=4pt, aboveskip=12pt, belowskip=2pt}
\newcommand{\byhand}[3]{\lstinputlisting[style=inbox,
  rangebeginprefix=\#<, rangebeginsuffix=>, rangeendprefix=\#</, rangeendsuffix=>,
  includerangemarker=false, linerange={#1-#1}, caption={#2}, label={#3}]{quickstart/by_hand.py}}
\lstdefinestyle{myxml}{style=mycode, language=XML,
  basicstyle=\fontencoding{T1}\ttfamily\scriptsize,
  morekeywords={robot,link,inertial,origin,mass,inertia,joint,parent,child,axis}}
\usetikzlibrary{arrows.meta,positioning,patterns,calc}
\usepackage[bookmarks=true]{hyperref}

\hypersetup{
  colorlinks=true,
  linkcolor=blue!60!black,
  citecolor=blue!60!black,
  urlcolor=blue!60!black,
  pdfauthor={Konstantinos Chatzilygeroudis},
  pdftitle={Analytical Differentiation of Rigid-Body Dynamics: A Tutorial with Articulus}
}

\titlespacing*{\section}{0pt}{1.35ex plus 0.35ex minus 0.2ex}{0.65ex plus 0.15ex}
\titlespacing*{\subsection}{0pt}{1.05ex plus 0.25ex minus 0.15ex}{0.4ex plus 0.1ex}
\titlespacing*{\paragraph}{0pt}{0.6ex plus 0.15ex minus 0.1ex}{0.6em}
\AtBeginDocument{%
  \setlength{\abovedisplayskip}{5pt plus 2pt minus 1.5pt}%
  \setlength{\belowdisplayskip}{5pt plus 2pt minus 1.5pt}%
  \setlength{\abovedisplayshortskip}{3pt plus 1pt}%
  \setlength{\belowdisplayshortskip}{3pt plus 1pt}%
}
\newcommand{\R}{\mathbb{R}}
\newcommand{\SO}{\mathrm{SO}}
\newcommand{\SE}{\mathrm{SE}}
\newcommand{\Exp}{\operatorname{Exp}}
\newcommand{\Log}{\operatorname{Log}}
\newcommand{\Ad}[1]{\operatorname{Ad}_{#1}}
\newcommand{\T}{^{\mathsf{T}}}
\newcommand{\vb}[1]{\boldsymbol{#1}}
\newcommand{\sv}[1]{\boldsymbol{\mathcal{#1}}}
\newcommand{\cmark}{\checkmark}
\newcommand{\xmark}{--}

\newcommand{\MachAConstrSpeedup}{24.8$\times$}
\newcommand{\MachAConstrTalosSpeedup}{50.3$\times$}

\newcommand{\MFAllRange}{1.9$\times$--27.1$\times$}
\newcommand{\MFCpuRange}{1.94$\times$--5.31$\times$}
\newcommand{\MFSimdRange}{3.14$\times$--27.06$\times$}

\newcommand{\MachAGOneABAVJPVsFrax}{4.3$\times$}
\newcommand{\MachAGOneABAVJPVsGRiD}{8.0$\times$}

\newcommand{\MachABPTTVsGRiDRange}{3.5$\times$--5.5$\times$}
\newcommand{\MachABPTTVsFraxRange}{3.1$\times$--3.4$\times$}

\newcommand{\VRAMTableExtendedRows}{%
  \multirow{4}{*}{Panda (9)} & 16 & \textbf{0.6} & 9.0 & 1.1 & 192 \\
   & 128 & \textbf{4.4} & 6.5 (1.5$\times$) & 7.9 (1.8$\times$) & 192 (44.1$\times$) \\
   & 1024 & \textbf{35} & 52 (1.5$\times$) & 63 (1.8$\times$) & 364 (10.4$\times$) \\
   & 4096 & \textbf{140} & 209 (1.5$\times$) & 252 (1.8$\times$) & 1{,}454 (10.4$\times$) \\
  \midrule
  \multirow{4}{*}{Go2 (12)} & 16 & \textbf{0.8} & 1.4 & 1.9 & 192 \\
   & 128 & \textbf{5.8} & 11.3 (1.9$\times$) & 14.4 (2.5$\times$) & 192 (33.1$\times$) \\
   & 1024 & \textbf{46} & 90 (1.9$\times$) & 116 (2.5$\times$) & 521 (11.2$\times$) \\
   & 4096 & \textbf{186} & 360 (1.9$\times$) & 461 (2.5$\times$) & 1{,}934 (10.4$\times$) \\
  \midrule
  \multirow{4}{*}{G1 (23)} & 16 & \textbf{1.4} & 5.1 & 8.9 & 192 \\
   & 128 & \textbf{11.1} & 40 (3.6$\times$) & 71 (6.4$\times$) & 258 (23.2$\times$) \\
   & 1024 & \textbf{89} & 320 (3.6$\times$) & 568 (6.4$\times$) & 1{,}055 (11.9$\times$) \\
   & 4096 & \textbf{356} & 1{,}279 (3.6$\times$) & 2{,}270 (6.4$\times$) & 4{,}234 (11.9$\times$) \\
  \midrule
  \multirow{4}{*}{TALOS (44)} & 16 & \textbf{2.7} & 18.0 & 58 & 192 \\
   & 128 & \textbf{21} & 145 (6.8$\times$) & 462 (21.8$\times$) & 300 (14.1$\times$) \\
   & 1024 & \textbf{174} & 1{,}153 (6.6$\times$) & 3{,}694 (21.2$\times$) & 2{,}398 (13.8$\times$) \\
   & 4096 & \textbf{697} & 4{,}613 (6.6$\times$) & 9{,}002$^*$ (12.9$\times$) & \textbf{OOM} \\
}

\newtheorem{lemma}{Lemma}
\newtheorem{proposition}{Proposition}
\newtheorem{remark}{Remark}

\newtcolorbox{intuitionbox}[1][]{
  colback=blue!4!white,
  colframe=blue!55!black,
  fonttitle=\bfseries\small,
  title={#1},
  breakable,
  boxrule=0.6pt,
  arc=2pt,
  left=5pt, right=5pt, top=3pt, bottom=3pt,
  before skip=6pt, after skip=6pt
}

\newtcolorbox{examplebox}[1][]{
  colback=teal!4!white,
  colframe=teal!55!black,
  fonttitle=\bfseries\small,
  title={Worked Example: #1},
  breakable,
  boxrule=0.6pt,
  arc=2pt,
  left=5pt, right=5pt, top=3pt, bottom=3pt,
  before skip=6pt, after skip=6pt
}

\newcommand{\exfig}[1]{%
  \begin{center}\vspace{-2pt}%
  \begingroup\setlength{\fboxsep}{4.5pt}\setlength{\fboxrule}{0.45pt}%
  \fcolorbox{teal!35!black!25}{white}{#1}%
  \endgroup%
  \vspace{-2pt}\end{center}%
}

\newcommand{\ghostarm}[5]{%
  \begin{scope}[transparency group, opacity=0.34]
    \foreach \ga/\gb in {#2/#3, #3/#4, #4/#5} {
      \draw[#1!75!black, line width=5.8pt, line cap=round] (\ga) -- (\gb);
      \draw[#1!22!white, line width=4.4pt, line cap=round] (\ga) -- (\gb);
    }
    \foreach \gp in {#3, #4} {
      \fill[white, draw=#1!75!black, line width=0.55pt] (\gp) circle (2.6pt);
      \fill[#1!75!black] (\gp) circle (0.8pt);
    }
    \fill[#1!75!black] (#5) circle (1.5pt);
  \end{scope}%
}

\newcommand{\comdot}[1]{%
  \fill[white, draw=black!85, line width=0.55pt] (#1) circle (2.4pt);
  \fill[black!85] (#1) -- ++(0,2.4pt) arc (90:180:2.4pt) -- cycle;
  \fill[black!85] (#1) -- ++(0,-2.4pt) arc (270:360:2.4pt) -- cycle;
}

\newtcolorbox{cautionbox}[1][]{
  colback=orange!5!white,
  colframe=orange!70!black,
  fonttitle=\bfseries\small,
  title={Implementation Note: #1},
  breakable,
  boxrule=0.6pt,
  arc=2pt,
  left=5pt, right=5pt, top=3pt, bottom=3pt,
  before skip=6pt, after skip=6pt
}

\title{\vspace{-2.8em}\includegraphics[width=0.45\textwidth]{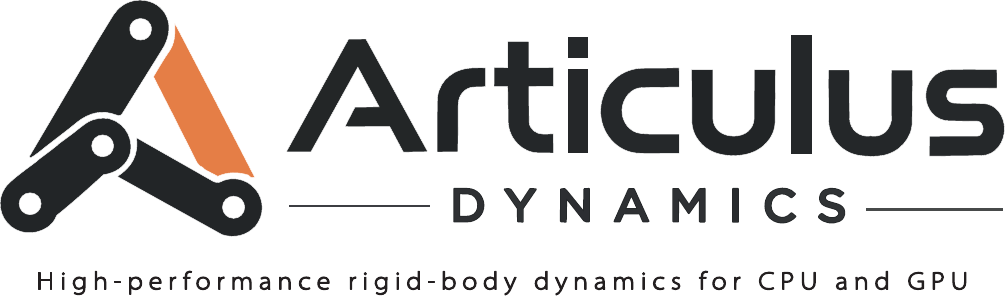}\\[8pt]
\textbf{Analytical Differentiation of Rigid-Body Dynamics:\\
A Tutorial with Articulus}}

\author{%
  \textbf{Konstantinos Chatzilygeroudis}\\[4pt]
  \small Laboratory of Automation and Robotics (LAR)\\[-1pt]
  \small Department of Electrical and Computer Engineering, University of Patras, Greece\\[3pt]
  \small\href{mailto:costashatz@upatras.gr}{\texttt{costashatz@upatras.gr}}
  \quad\textbullet\quad
  \href{https://github.com/upatras-lar/articulus}{\texttt{github.com/upatras-lar/articulus}}
  \quad\textbullet\quad
  \href{https://lar.upatras.gr/articulus/}{\texttt{lar.upatras.gr/articulus}}
  \quad\textbullet\quad
  \href{https://www.youtube.com/watch?v=jFX26gHlG_Y}{\texttt{video}}%
}
\date{}

\begin{document}

\maketitle
\thispagestyle{plain}
\vspace{-8pt}

\begin{abstract}
Differentiating articulated rigid-body dynamics is essential in trajectory optimization, robot learning, and system identification. These applications need different derivative representations: explicit Jacobians, directional sensitivities (Jacobian-vector products, JVPs), or gradients of scalar objectives (vector-Jacobian products, VJPs). This tutorial explains how to compute all three analytically while preserving the recursive structure of rigid-body dynamics. Two ideas carry most of the development: differentiating recursive inverse dynamics once, in body-local frames, and differentiating forward dynamics implicitly while reusing the factors of the articulated-body algorithm. Together they give JVPs and VJPs whose cost grows linearly with the number of bodies, without forming a Jacobian. The same ideas extend to bilateral contacts (including gradients with respect to contact wrenches and redundant constraints), impacts, mimic joints, discrete simulation steps on Lie groups, and inertial and geometric model parameters. Each main algorithm is given as pseudocode, and a planar three-joint arm serves as the running example, with short NumPy implementations checked against the library.

The algorithms are implemented in the open-source \href{https://github.com/upatras-lar/articulus}{\textbf{Articulus Dynamics Library}}, a C++17 core that runs on scalar CPU, SIMD, and CUDA, with Python, PyTorch, and JAX interfaces. This document accompanies its first public release (version~0.1.0). We demonstrate the methods in humanoid trajectory optimization, payload identification, and batched policy learning, and compare against Pinocchio, GRiD, frax, and Bard. In our CPU benchmarks on robots with 8--50 degrees of freedom, matrix-free products are \MFAllRange{} faster than forming and contracting dense Jacobians. On the GPU, the memory needed to differentiate long batched rollouts grows linearly with robot size in reverse mode, and is independent of the horizon in forward mode when results are streamed. We close with practical guidance on choosing a derivative representation, backend, and interface.
\end{abstract}

\begin{figure}[H]
\centering
\includegraphics[width=0.82\textwidth]{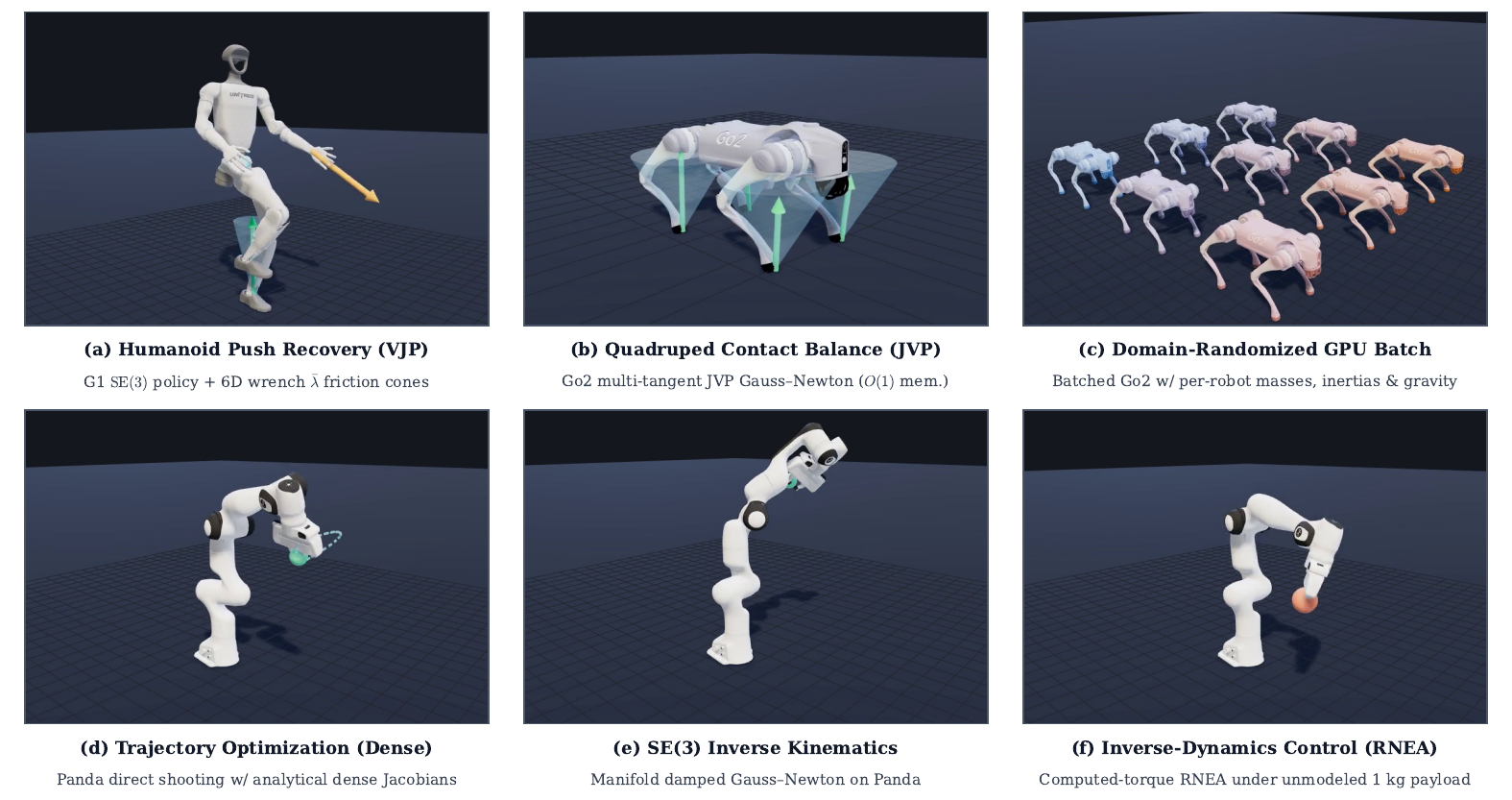}
\caption{Six runnable Articulus examples (\href{https://lar.upatras.gr/articulus/examples/}{\texttt{lar.upatras.gr/articulus/examples}}) recorded from the built-in browser viewer: contact-wrench VJP optimization, horizon-independent forward-mode sensitivity, domain-randomized GPU policy learning, dense-Jacobian trajectory optimization, manifold $\SE(3)$ inverse kinematics, and computed-torque control.}
\label{fig:examples-collage}
\end{figure}

% =========================================================================
\section{Introduction}
\label{sec:intro}
% =========================================================================

A robot's generalized acceleration is determined by its configuration $\vb{q}$, generalized velocity $\vb{v}$, applied generalized forces $\vb{\tau}$, and physical parameters $\vb{\theta}$:
\begin{equation}
  \vb{a} = f(\vb{q}, \vb{v}, \vb{\tau};\, \vb{\theta}).
  \label{eq:intro-fd}
\end{equation}
Differentiating $f$ (and its inverse, constrained, and discrete-time counterparts) is central to modern robotics, yet different downstream algorithms need fundamentally different derivative outputs:
\begin{itemize}[leftmargin=1.8em,itemsep=2pt,topsep=2pt]
  \item A \textbf{trajectory optimizer}---such as differential dynamic programming (DDP), iterative LQR (iLQR), or dense sequential quadratic programming (SQP)---typically requires explicit $n_v \times n_v$ linearizations (for $n_v$ velocity degrees of freedom) at every knot to run a backward Riccati or Karush-Kuhn-Tucker (KKT) factorization.
  \item A \textbf{robot-learning or adjoint-shooting pipeline}~\citep{xu2022shac} minimizes a single scalar objective over a $T$-step rollout across $B$ parallel robots and needs only the scalar-loss pullback (a \emph{vector-Jacobian product}, VJP), typically through backpropagation through time (BPTT).
  \item A \textbf{sensitivity, system-identification, or matrix-free Gauss-Newton solver} perturbs a compact set of $k \ll n_v$ parameters and needs directional sensitivities (a \emph{Jacobian-vector product}, JVP) without storing a reverse rollout tape.
\end{itemize}
Table~\ref{tab:intro-operators} summarizes this decision. Assembling three dense $n_v \times n_v$ matrices per robot and step is ideal when all columns are consumed by an optimal-control solver, but wastes a factor of $\Theta(n_v\bar{d})$ in arithmetic (where $\bar{d}$ is the mean ancestor depth) and requires $O(B T n_v^2)$ memory at humanoid scale ($n_v \ge 29$) and large batches ($B \ge 1{,}024$) when only a single directional product or scalar pullback is needed. Conversely, differentiating recursive dynamics via generic traced automatic differentiation (AD) avoids dense Jacobians in principle, but unrolling $O(N_b)$ spatial tree sweeps (for $N_b$ moving bodies) over a $T$-step rollout inflates computation graphs, compilation or eager-dispatch latency, and GPU memory.

\begin{table}[H]
\centering
\caption{Choosing the right derivative representation for an operator with Jacobian $\vb{J}$ in consistent tangent coordinates (see Table~\ref{tab:selection-guide} for backend and interface choices).}
\label{tab:intro-operators}
\small
\begin{tabular}{@{}llll@{}}
\toprule
\textbf{What the algorithm needs} & \textbf{Output} & \textbf{Typical workloads} & \textbf{Where derived} \\
\midrule
Explicit linearization & $\vb{J}$ & DDP, iLQR, dense SQP & Sec.~\ref{sec:dense-diff} \\
Directional sensitivity ($k$ dirs.) & $\vb{J}\vb{u}$ & Few-parameter sensitivity, streaming Gauss-Newton & Secs.~\ref{sec:rnea-diff}--\ref{sec:aba-diff}, \ref{sec:steps} \\
Scalar-loss gradient pullback & $\vb{J}\T\vb{w}$ & Policy BPTT, adjoint shooting, system identification & Secs.~\ref{sec:rnea-diff}--\ref{sec:aba-diff}, \ref{sec:steps}, \ref{sec:param-diff} \\
\bottomrule
\end{tabular}
\end{table}

\paragraph{The central idea in three lines.}
Why can forward-dynamics derivatives be computed in $O(N_b)$ without differentiating through the articulated-body elimination sweeps line by line? Start from the rigid-body equation of motion
\begin{equation}
  \vb{M}(\vb{q})\vb{a} + \vb{h}(\vb{q},\vb{v}) = \vb{\tau}.
  \label{eq:intro-eom-hook}
\end{equation}
Differentiating Eq.~\eqref{eq:intro-eom-hook} at the nominal forward-dynamics solution $\vb{a}^* = f(\vb{q},\vb{v},\vb{\tau})$ gives
\begin{equation}
  \vb{M}(\vb{q})\,\delta\vb{a} = \delta\vb{\tau} - (\delta\vb{M})\vb{a}^* - \delta\vb{h}.
  \label{eq:intro-implicit-hook}
\end{equation}
The right-hand-side drift $(\delta\vb{M})\vb{a}^* + \delta\vb{h}$ is simply the directional derivative of \emph{inverse} dynamics (computed by the recursive Newton-Euler algorithm, RNEA) evaluated at the frozen nominal acceleration $\vb{a}^*$ (with $\delta\vb{a}=\vb{0}$). Thus a forward-dynamics JVP requires one $O(N_b)$ inverse-dynamics JVP and one linear solve with $\vb{M}(\vb{q})$---which directly reuses the articulated-body factors already computed by the articulated-body algorithm (ABA). Taking the transpose immediately yields the reverse-mode VJP in the opposite order: one factor-reusing solve $\vb{z} = \vb{M}(\vb{q})^{-1}\bar{\vb{a}}$, followed by one negated inverse-dynamics pullback at $\vb{a}^*$. The same implicit-equilibrium and factor-reuse principle extends to bilateral contacts (via saddle-point sign-flipping), impact impulses, affine mimic couplings, and physical parameter differentiation.

\paragraph{Intended audience and scope.}
This tutorial is written for robotics graduate students, researchers, and practitioners familiar with linear algebra and elementary multibody mechanics. Prior familiarity with Lie groups, 6D spatial vector algebra, or automatic differentiation is helpful, but all required geometric and algebraic conventions are reviewed in Section~\ref{sec:tutorial} so the derivations remain self-contained. All algorithms are implemented in Articulus, in both dense and matrix-free form.

\begin{intuitionbox}[This Tutorial, Companion Guides, and Online Resources]
\small
This report is the reference publication for the first public release of Articulus (version~0.1.0); please cite it when using the library. It is self-contained: it derives the mathematical principles, presents 9 algorithms in pseudocode and 7 worked examples on a planar 3R arm (with NumPy code for the main algorithms), demonstrates composed applications, and reports cross-library benchmarks. Two optional companion manuals provide exhaustive depth for readers who want every proof or C++/CUDA implementation detail:
\begin{itemize}[leftmargin=1.4em,itemsep=1.5pt,topsep=2pt]
  \item \textbf{Companion Reference Guides:} \href{https://lar.upatras.gr/articulus/articulus_math.pdf}{\emph{Articulus: Mathematics and Algorithms}}~\citep{articulusmath} (complete derivations, kinematics, secondary operators, and verification identities) and \href{https://lar.upatras.gr/articulus/articulus_implementation.pdf}{\emph{Articulus: Implementation Guide}}~\citep{articulusimpl} (shared C++17 core, memory layouts, caches, SIMD/CUDA dispatch, and binding contracts). Pointers to the relevant guide sections (numbered as in version~0.1.0) appear at the end of each major section below.
  \item \textbf{Code, Docs, Video, Interactive Course \& Benchmarks:} \href{https://github.com/upatras-lar/articulus}{\texttt{github.com/upatras-lar/articulus}} \ \textbullet\ \href{https://lar.upatras.gr/articulus/}{\texttt{lar.upatras.gr/articulus}} \ \textbullet\ \href{https://www.youtube.com/watch?v=jFX26gHlG_Y}{overview video} \ \textbullet\ \href{https://lar.upatras.gr/articulus/mathematics/course/}{\emph{Robot dynamics from scratch}} \ \textbullet\ \href{https://lar.upatras.gr/articulus/benchmarks/}{\texttt{lar.upatras.gr/articulus/benchmarks}}.
\end{itemize}
\end{intuitionbox}

\paragraph{Reading paths.}
The sections need not be read in order. Depending on your background and goal, we suggest:
\begin{itemize}[leftmargin=1.8em,itemsep=1.5pt,topsep=2pt]
  \item \textbf{New to rigid-body dynamics:} Sections~\ref{sec:tutorial}--\ref{sec:tut-complexity} in order, from geometry and RNEA/ABA to derivatives and their cost.
  \item \textbf{Optimal control:} dense derivatives (Section~\ref{sec:dense-diff}), then factor reuse, contacts, and simulation steps (Sections~\ref{sec:aba-diff}, \ref{sec:constrained}, \ref{sec:steps}).
  \item \textbf{Robot learning:} matrix-free derivatives and their memory use (Sections~\ref{sec:rnea-diff}--\ref{sec:tut-complexity}), then rollouts and policies (Section~\ref{sec:steps}).
  \item \textbf{System identification:} matrix-free derivatives (Sections~\ref{sec:rnea-diff}--\ref{sec:aba-diff}), then model parameters (Section~\ref{sec:param-diff}) and the payload study (Section~\ref{sec:applications}).
  \item \textbf{Evaluating Articulus:} applications, software, and benchmarks (Sections~\ref{sec:applications}--\ref{sec:experiments}), then the selection guide (Table~\ref{tab:selection-guide}).
\end{itemize}

\subsection{A First Example}
\label{sec:quickstart}

Listing~\ref{lst:quickstart} evaluates forward dynamics, one JVP, and one VJP on the planar 3R arm used throughout this tutorial. Appendix~\ref{app:urdf} lists the model file, \texttt{planar\_3r.urdf}. The script prints
\begin{align*}
  \vb{a} &= (-10.8426,\,10.8426,\,1.5489), & \delta\vb{a} &= (-0.9474,\,11.2336,\,-5.8652), \\
  \bar{\vb{q}} &= (-11.0363,\,1.1617,\,0.5809), & \bar{\vb{\tau}} &= (-0.3158,\,-0.4342,\,4.2237),
\end{align*}
which Section~\ref{sec:aba-diff} reproduces with a hand-written NumPy implementation. The final line prints $-6.8126$ twice. This is the \emph{adjoint check} $\bar{\vb{a}}\T\delta\vb{a} = \bar{\vb{q}}\T\delta\vb{q} + \bar{\vb{v}}\T\delta\vb{v} + \bar{\vb{\tau}}\T\delta\vb{\tau}$, which any matching JVP/VJP pair must satisfy.

\begin{lstlisting}[style=mypython,caption={Forward dynamics, JVP, and VJP on the planar 3R arm (\texttt{pip install articulus}).},label={lst:quickstart}]
import numpy as np
import articulus as arti

model = arti.load_urdf("planar_3r.urdf")
q = np.array([0.0, np.pi / 2, -np.pi / 2])        # Z-pose (Fig. 2b)
v, tau = np.zeros(3), np.zeros(3)

a = arti.aba(model, q, v, tau)                    # forward dynamics
assert np.allclose(arti.rnea(model, q, v, a), tau)  # inverse dynamics recovers tau

# JVP along (dq, dv, dtau) = (e1, 0, e3), without forming a Jacobian
dq, dv, dtau = np.eye(3)[0], np.zeros(3), np.eye(3)[2]
_, da = arti.aba_jvp(model, q, v, tau, dq, dv, dtau)

# VJP of the acceleration cotangent a_bar = (1, 0, 1)
a_bar = np.array([1.0, 0.0, 1.0])
_, tau_bar, q_bar, v_bar = arti.aba_vjp(model, q, v, tau, a_bar)

print(a, da, q_bar, tau_bar, sep="\n")
print(a_bar @ da, q_bar @ dq + v_bar @ dv + tau_bar @ dtau)  # adjoint check
\end{lstlisting}

\paragraph{Two end-to-end applications.}
Section~\ref{sec:applications} combines these operators in two larger problems. On the CPU, a Unitree~G1 humanoid standing on ice plans motions that respect friction limits and identifies an unknown payload; on the GPU, $1{,}024$ Franka Panda arms train a shared policy that stacks gifts.

% =========================================================================
\section{Related Work}
\label{sec:related}
% =========================================================================

\begin{table}[t]
\centering
\caption{Capability comparison of differentiable rigid-body dynamics frameworks at the benchmarked versions (Pinocchio~4.1, GRiD~0.7.3, frax~0.2, Bard~0.4). Dashes indicate that a capability is not natively provided in the benchmarked release, not that derivatives cannot be obtained through external AD.}
\label{tab:comparison}
\small
\begin{tabular}{@{}lcccccc@{}}
\toprule
Feature & Pinocchio & Qiao'21 & GRiD & frax & Bard & \textbf{Articulus} \\
\midrule
Hand-derived matrix-free VJP & \xmark & \cmark & \xmark & AD$^\dagger$ & AD$^\dagger$ & \textbf{\cmark} \\
Hand-derived matrix-free JVP & \xmark & \xmark & \xmark & AD$^\dagger$ & AD$^\dagger$ & \textbf{\cmark} \\
Constrained/contact VJP (incl.\ $\bar{\vb{\lambda}}$) & \xmark$^*$ & \cmark & \xmark & \xmark & \xmark & \textbf{\cmark} \\
Mimic-joint ABA & \xmark & \xmark & \cmark & \xmark & \xmark & \textbf{\cmark} \\
Matrix-free mimic-joint ABA-JVP/VJP & \xmark & \xmark & \xmark & \xmark & \xmark & \textbf{\cmark} \\
Intrinsic $\SE(3)$ step JVP/VJP & \xmark & \xmark & \xmark & AD$^\dagger$ & \xmark & \textbf{\cmark} \\
CPU SIMD + codegen-free GPU & \xmark & \xmark & \xmark & \cmark & \cmark & \textbf{\cmark} \\
Graph/compile-capturable GPU & \xmark & \xmark & \xmark$^\ddagger$ & \cmark & \xmark & \textbf{\cmark} \\
\bottomrule
\end{tabular}
\\[3pt]
\footnotesize $^\dagger$Provided via generic framework AD tracing (JAX/PyTorch) over primitive array ops rather than hand-derived recursive derivative rules. $^*$Dense constrained derivatives on CPU only. $^\ddagger$GRiD's PyTorch interface builds dense Jacobians eagerly (CUDA-graph capture only via manual C++ loops); frax captures via XLA/\texttt{lax.scan}.
\end{table}

\textbf{Dense analytical derivatives.} Classical recursive rigid-body algorithms---RNEA~\citep{luh1980}, the composite rigid-body algorithm (CRBA)~\citep{walker1982}, and ABA~\citep{featherstone1983,featherstone2008}---were equipped with closed-form first-order partial derivatives by \citet{carpentier2018} in Pinocchio~\citep{carpentier2019}. \citet{singh2022,singh2024} refined these dense algorithms via spatial vector algebra and extended them to second-order tensors. \citet{plancher2022} brought dense analytical derivatives to GPUs in GRiD via per-URDF (Unified Robot Description Format) CUDA code generation and launch-configuration autotuning. While well suited to trajectory optimization methods requiring full $n_v \times n_v$ linearizations, materializing dense Jacobians during backpropagation incurs $O(n_v^2)$ storage and matrix-vector contraction cost per robot and time step.

\textbf{Generic AD and differentiable physics engines.} Hand-derived structured derivative rules and generic automatic differentiation are not mathematically disjoint: generic AD can operate matrix-free and exploit custom primitives, compilation, and checkpointing. In practice, however, measured performance depends strongly on whether recursive tree sweeps are differentiated at the spatial-algorithm level or traced at the array-primitive level. \citet{giftthaler2017} explored CppAD and source-code-generated AD of RBDL, and Tiny Differentiable Simulator (NeuralSim)~\citep{heiden2021neuralsim} similarly templates ABA and contact loops over scalar AD types. Modern GPU pipelines embed dynamics in JAX~\citep{bradbury2018jax} (Brax~\citep{freeman2021}, MuJoCo MJX~\citep{todorov2012}, frax~\citep{frax}) or PyTorch~\citep{paszke2019pytorch} (Bard~\citep{bard}), simplifying prototyping and exposing \texttt{jvp}/\texttt{vjp} automatically at the cost of unrolling recursive loops across long horizons. For contact dynamics, Nimble~\citep{werling2021nimble} and Dojo~\citep{howell2022dojo} focus on implicit differentiation through linear complementarity problem (LCP) and interior-point solvers, primarily on CPU. Closer to tree-structured solvers, \citet{carpentier2021proximal} introduced proximal sparse KKT resolution for constrained dynamics (\texttt{constraintDynamics} in Pinocchio), and \citet{sathya2025constrained,sathya2026closedloop} revisited ABA via proximal-point optimization for external contacts (\texttt{constrainedABA}) and general closed kinematic loops (\texttt{LCABA}).

\textbf{Analytical adjoints and kinematic couplings.} Closest to Articulus's matrix-free core is \citet{qiao2021}, who derived $O(N_b)$ analytical adjoints by reversing each spatial-algebra operation of ABA (including the articulated-inertia sweep) and reversing the iterations of a projected Gauss-Seidel contact solver. On unconstrained trees, Articulus computes the same VJPs, but differs in four key ways (Table~\ref{tab:comparison}). First, a single local-frame transport identity (Lemma~\ref{lem:edge}, Section~\ref{sec:rnea-diff}) yields \emph{both} JVPs and VJPs, and forward dynamics is differentiated implicitly through the equilibrium equation by reusing ABA's articulated-body factors (Section~\ref{sec:aba-diff}) rather than reversing the articulated-inertia sweep line by line. Second, bilateral contacts (proximal recursive and direct), Baumgarte stabilization, and impact impulses are differentiated implicitly at the converged solution, with saddle-point factor reuse and exact gradients with respect to contact wrenches. Third, Articulus embeds coupled mimic-joint constraints directly into $O(N_b)$ ABA, JVP, and VJP sweeps, building on constraint-embedding formulations~\citep{jain2012multibody,kumar2017,chignoli2025,volpi2026adapting}. Fourth, a single C++17 core targets scalar CPU, AVX2 SIMD, and codegen-free CUDA with native, low-overhead PyTorch and JAX integrations.

% =========================================================================
\section{Geometry, Spatial Algebra, and Recursive Dynamics}
\label{sec:tutorial}
% =========================================================================

To make this paper fully self-contained for both robotics and machine learning readers, this section reviews the geometric, algebraic, and algorithmic building blocks used throughout our derivations. Matrix-vector, matrix-matrix, and scalar products are written by juxtaposition, and all inner products and dual pairings are written explicitly via transpose ($\vb{u}\T\vb{v}$). Every symbol used across the manuscript is summarized in Table~\ref{tab:notation}, and Appendix~\ref{app:formulas} collects the main formulas.

\begin{table}[t]
\centering
\caption{Main symbols and notation. A few letters (such as $\vb{D}$ and $\vb{P}$) are reused locally and defined where they appear.}
\label{tab:notation}
\small
\begin{tabular}{@{}ll@{}}
\toprule
Symbol & Meaning \\
\midrule
$N_b,\; i,\; \pi(i),\; \bar{d}$ & Number of moving bodies, body index $i\in\{1,\dots,N_b\}$, parent index ($\pi(i)<i$, root $=0$), mean ancestor depth \\
$n_q,\; n_v,\; n_{v,i}$ & Configuration storage dimension, tangent dimension, joint-$i$ tangent dimension \\
$B,\; T,\; k$ & Batch size (parallel robots), rollout horizon steps, number of JVP perturbation directions \\
$\vb{q},\; \vb{v},\; \vb{a},\; \vb{\tau}$ & Configuration ($\mathcal{Q}$), generalized velocity, acceleration, and torque ($\R^{n_v}$) \\
$\delta(\cdot),\; \bar{(\cdot)}$ & Forward-mode tangent (JVP) and reverse-mode cotangent (VJP) \\
$\vb{T}_i := {}^{i}\vb{T}_{\pi(i)} \in \SE(3)$ & Rigid transform from parent $\pi(i)$ to body $i$; $\Ad{\vb{T}_i}$ motion map, $\Ad{\vb{T}_i}\T$ force map \\
$\sv{S}_i \in \R^{6\times n_{v,i}},\; \sv{I}_i \in \R^{6\times 6}$ & Constant body-local joint motion subspace and rigid-body spatial inertia ($\vb{I}_{C,i}$ CoM inertia) \\
$\vb{\xi}_i := \sv{S}_i\delta\vb{q}_i$ & Joint-$i$ right-trivialized pose perturbation twist in $\R^6$ ($\hat{\vb{\xi}}_i \in \mathfrak{se}(3)$) \\
$\sv{V}_i=(\vb{\omega}_i,\vb{\nu}_i),\; \sv{A}_i,\; \sv{C}_i$ & Body-local 6D spatial velocity, acceleration, and kinematic bias $\sv{V}_i\times(\sv{S}_i\vb{v}_i)$ \\
$\sv{F}_i=(\vb{n}_i,\vb{f}_i),\; \sv{B}_i,\; \sv{F}_i^{\mathrm{ext}}$ & Body-local 6D net/subtree wrench, velocity-bias minus external wrench, and prescribed external wrench \\
$[\sv{V}]_\times,\; [\sv{V}]_{\times^*}$ & $6\times 6$ motion and force cross-product matrices ($[\sv{V}]_{\times^*}=-[\sv{V}]_\times\T$) \\
$\vb{M}(\vb{q}),\; \vb{h}(\vb{q},\vb{v})$ & Joint-space mass matrix ($\R^{n_v\times n_v}$) and nonlinear bias torque ($\R^{n_v}$) \\
$\sv{I}_i^A,\; \sv{B}_i^A,\; \sv{U}_i,\; \vb{D}_i$ & ABA articulated inertia, articulated bias force, $\sv{U}_i=\sv{I}_i^A\sv{S}_i$, pivot $\vb{D}_i=\sv{S}_i\T\sv{U}_i+\vb{A}_i$ \\
$\vb{A}_i,\; \vb{D}_{\mathrm{damp},i},\; \vb{\tau}_i^{\mathrm{fric}}$ & Optional joint armature, viscous damping, and smooth Coulomb friction torque \\
$\vb{z},\; \vb{r},\; \vb{\rho}_i,\; \sv{L}_i,\; \sv{Y}_i$ & \textsc{MassSolve} solution $\vb{M}^{-1}\vb{r}$, RHS, pivot RHS, force sweep, and motion sweep \\
$\vb{r}_1,\; \vb{r}_2,\; \vb{K},\; \vb{w}=(\vb{w}_1,\vb{w}_2)$ & Constrained dynamics residuals, saddle-point Jacobian $\vb{K}$, and adjoint solution \\
$N_c,\; n_c,\; \vb{J}_c,\; \vb{J}_{\mathrm{loc}},\; \vb{\Gamma},\; \vb{\Gamma}_f$ & Contact count, total contact dim, Jacobians, Delassus $\vb{\Gamma}=\vb{J}_c\vb{M}^{-1}\vb{J}_c\T$ and $\vb{\Gamma}_f$ \\
$\vb{\gamma},\; \vb{Q},\; \vb{P},\; \vb{K}_d,\; \vb{K}_p,\; \vb{e}_c$ & Baumgarte term, coordinate map, axis selector, gains, and contact placement error \\
$\vb{\xi}_f = (\vb{\xi}_{\omega,f},\,\vb{\xi}_{\nu,f})$ & Contact-frame right-trivialized $\SE(3)$ pose tangent (angular, linear) \\
$\mu,\; \vb{\lambda},\; \vb{\Lambda},\; e$ & Proximal penalty, contact wrenches, impact impulses, and restitution coefficient \\
$\kappa_m,\; \beta_m,\; s(m),\; \vb{G},\; \vb{q}_r$ & Mimic multiplier, offset, leader index, coupling matrix ($\tilde{\vb{q}}=\vb{G}\vb{q}_r+\vb{\beta}$), reduced coords \\
$F, \Lambda;\; \vb{F}_{(\cdot)},\vb{\Lambda}_{(\cdot)}$ & Forward acceleration \& contact-wrench maps and their partial Jacobians in a fused step \\
$\vb{\Phi}_q,\; \vb{\Phi}_v,\; \vb{J}_r(\cdot)$ & Lie-group integration differentials and right Jacobian of $\SE(3)$ \\
$\vb{\pi}_i,\; \vb{J}_i,\; \vb{\eta}_i$ & Body-$i$ barycentric inertial parameters ($\R^{10}$), $4\times 4$ pseudo-inertia, and placement twist ($\R^6$) \\
\bottomrule
\end{tabular}
\end{table}

\subsection{Kinematic Trees and Product-of-Lie-Groups Configurations}
\label{sec:tut-lie}

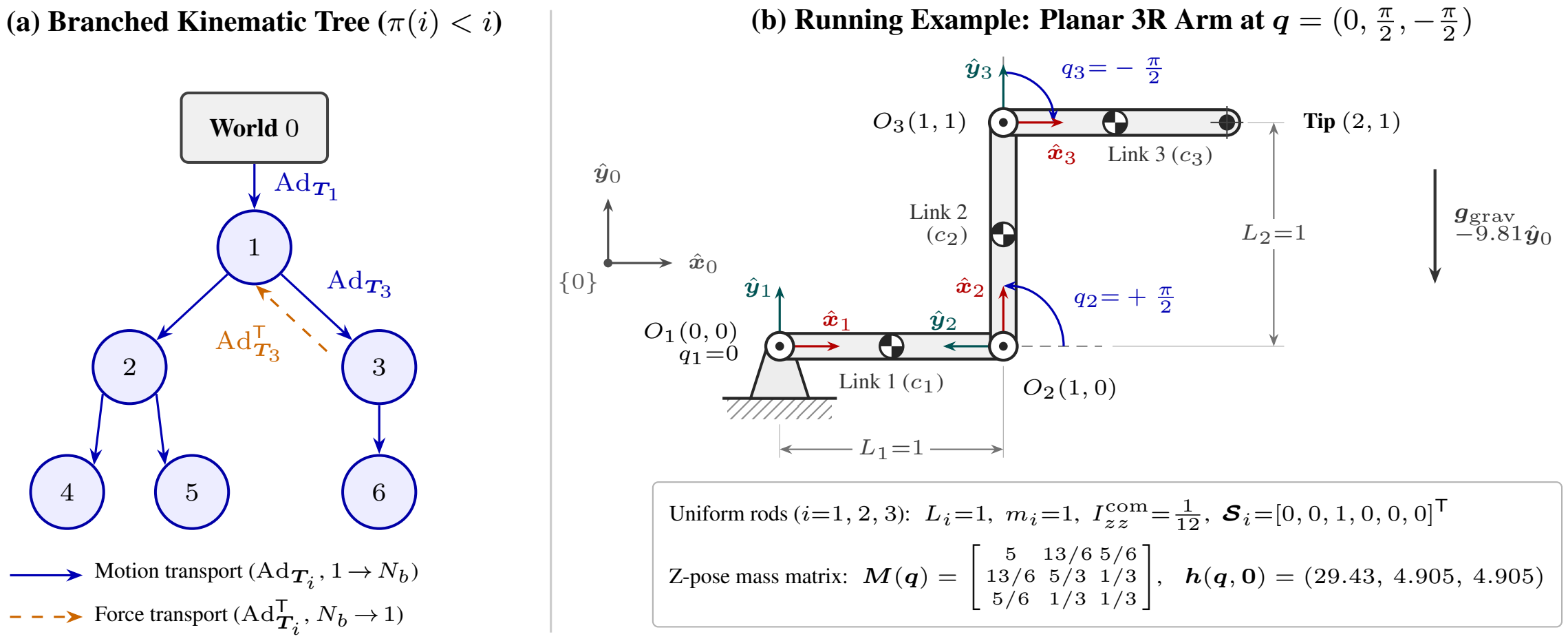
\begin{figure}[t]
\centering
\begin{tikzpicture}[
  font=\footnotesize,
  nodebox/.style={circle, draw=blue!65!black, fill=blue!7, minimum size=20pt, inner sep=1pt, font=\footnotesize\bfseries, line width=0.75pt},
  rootbox/.style={rectangle, rounded corners=2pt, draw=black!75, fill=black!6, minimum width=40pt, minimum height=19pt, font=\footnotesize\bfseries, line width=0.75pt},
  marr/.style={-{Stealth[length=4.5pt]}, semithick, blue!70!black},
  farr/.style={-{Stealth[length=4.5pt]}, semithick, dashed, orange!80!black},
  dimarr/.style={{Stealth[length=3.4pt]}-{Stealth[length=3.4pt]}, thin, black!55}
]
  % --- Left panel: general branched kinematic tree ---
  \node[font=\small\bfseries] at (2.25, 3.65) {(a) Branched Kinematic Tree ($\pi(i) < i$)};
  \node[rootbox] (b0) at (2.25, 2.65) {World $0$};
  \node[nodebox] (b1) at (2.25, 1.50) {$1$};
  \node[nodebox] (b2) at (1.05, 0.35) {$2$};
  \node[nodebox] (b3) at (3.45, 0.35) {$3$};
  \node[nodebox] (b4) at (0.45, -0.85) {$4$};
  \node[nodebox] (b5) at (1.65, -0.85) {$5$};
  \node[nodebox] (b6) at (3.45, -0.85) {$6$};

  \draw[marr] (b0.south) -- node[right=2pt, blue!70!black] {$\Ad{\vb{T}_1}$} (b1.north);
  \draw[marr] (b1.south west) -- (b2.north east);
  \draw[marr] (b1.south east) -- node[above right=-1pt, blue!70!black] {$\Ad{\vb{T}_3}$} (b3.north west);
  \draw[marr] (b2.south west) -- (b4.north east);
  \draw[marr] (b2.south east) -- (b5.north west);
  \draw[marr] (b3.south) -- (b6.north);

  \draw[farr] ([xshift=-7pt,yshift=-3pt]b3.north west) -- node[below left=-2pt, orange!80!black] {$\Ad{\vb{T}_3}\T$} ([xshift=-7pt,yshift=-3pt]b1.south east);

  \draw[marr] (-0.10, -1.65) -- (0.60, -1.65) node[right, black, font=\scriptsize] {Motion transport ($\Ad{\vb{T}_i}$, $1\!\to\!N_b$)};
  \draw[farr] (-0.10, -2.05) -- (0.60, -2.05) node[right, black, font=\scriptsize] {Force transport ($\Ad{\vb{T}_i}\T$, $N_b\!\to\!1$)};

  % Clean vertical divider
  \draw[black!20, semithick] (5.10, -2.20) -- (5.10, 3.78);

  % --- Right panel: Classical textbook schematic of the Planar 3R Elbow-Wrist Arm ---
  \node[font=\small\bfseries] at (10.50, 3.65) {(b) Running Example: Planar 3R Arm at $\vb{q}=(0,\tfrac{\pi}{2},-\tfrac{\pi}{2})$};

  % Coordinate scaling: 1 m = 2.15 cm; J1 at (7.30, 0.55)
  \coordinate (J1)  at (7.30, 0.55);
  \coordinate (C1)  at (8.375, 0.55);
  \coordinate (J2)  at (9.45, 0.55);
  \coordinate (C2)  at (9.45, 1.625);
  \coordinate (J3)  at (9.45, 2.70);
  \coordinate (C3)  at (10.525, 2.70);
  \coordinate (TIP) at (11.60, 2.70);

  % World inertial frame {0} in open space at lower-left
  \coordinate (W0) at (5.65, 1.35);
  \draw[-{Stealth[length=3.6pt]}, black!70, semithick] (W0) -- ++(0.62, 0) node[right=1pt, font=\scriptsize] {$\hat{\vb{x}}_0$};
  \draw[-{Stealth[length=3.6pt]}, black!70, semithick] (W0) -- ++(0, 0.62) node[above=1pt, font=\scriptsize] {$\hat{\vb{y}}_0$};
  \fill[black!70] (W0) circle (1.2pt);
  \node[below left=-1pt, font=\scriptsize, black!65] at (W0) {$\{0\}$};

  % Classical grounded pin support under J1
  \fill[pattern=north east lines, pattern color=black!45] (6.80, -0.15) rectangle (7.80, 0.05);
  \draw[black!85, thick] (6.75, 0.05) -- (7.85, 0.05);
  \draw[fill=black!7, draw=black!85, line width=0.75pt]
    (7.02, 0.05) -- (7.18, 0.55) -- (7.42, 0.55) -- (7.58, 0.05) -- cycle;

  % Classical slender uniform rigid links (flat engineering drawing style)
  \draw[fill=black!6, draw=black!85, line width=0.8pt, rounded corners=3.5pt]
    ([xshift=-3.5pt, yshift=-3.5pt]J1) rectangle ([xshift=3.5pt, yshift=3.5pt]J2);
  \draw[fill=black!6, draw=black!85, line width=0.8pt, rounded corners=3.5pt]
    ([xshift=-3.5pt, yshift=-3.5pt]J2) rectangle ([xshift=3.5pt, yshift=3.5pt]J3);
  \draw[fill=black!6, draw=black!85, line width=0.8pt, rounded corners=3.5pt]
    ([xshift=-3.5pt, yshift=-3.5pt]J3) rectangle ([xshift=3.5pt, yshift=3.5pt]TIP);

  % Dashed joint-angle reference extensions
  \draw[black!45, densely dashed, thin] (J2) -- ++(0.95, 0);
  \draw[black!45, densely dashed, thin] (J3) -- ++(0, 0.68);

  % Curved joint-angle indicators (classical textbook arcs)
  \draw[-{Stealth[length=3.5pt]}, blue!70!black, semithick] ([xshift=0.58cm]J2) arc (0:90:0.58cm);
  \node[blue!70!black, font=\scriptsize, anchor=west] at ([xshift=0.56cm, yshift=0.45cm]J2) {$q_2{=}+\tfrac{\pi}{2}$};

  \draw[-{Stealth[length=3.5pt]}, blue!70!black, semithick] ([yshift=0.48cm]J3) arc (90:0:0.48cm);
  \node[blue!70!black, font=\scriptsize, anchor=west] at ([xshift=0.44cm, yshift=0.50cm]J3) {$q_3{=}-\tfrac{\pi}{2}$};

  % Clean local body-frame axes (x red-brown, y teal-green), labels in clear whitespace
  \draw[-{Stealth[length=3.5pt]}, red!70!black, semithick] (J1) -- ++(0.58, 0);
  \node[red!70!black, font=\scriptsize] at (7.86, 0.80) {$\hat{\vb{x}}_1$};
  \draw[-{Stealth[length=3.5pt]}, teal!65!black, semithick] (J1) -- ++(0, 0.58);
  \node[teal!65!black, font=\scriptsize] at (7.10, 1.12) {$\hat{\vb{y}}_1$};

  \draw[-{Stealth[length=3.5pt]}, red!70!black, semithick] (J2) -- ++(0, 0.58);
  \node[red!70!black, font=\scriptsize] at (9.14, 1.12) {$\hat{\vb{x}}_2$};
  \draw[-{Stealth[length=3.5pt]}, teal!65!black, semithick] (J2) -- ++(-0.58, 0);
  \node[teal!65!black, font=\scriptsize] at (8.88, 0.80) {$\hat{\vb{y}}_2$};

  \draw[-{Stealth[length=3.5pt]}, red!70!black, semithick] (J3) -- ++(0.58, 0);
  \node[red!70!black, font=\scriptsize] at (10.02, 2.40) {$\hat{\vb{x}}_3$};
  \draw[-{Stealth[length=3.5pt]}, teal!65!black, semithick] (J3) -- ++(0, 0.56);
  \node[teal!65!black, font=\scriptsize] at (9.22, 3.22) {$\hat{\vb{y}}_3$};

  % Classical revolute pin joints (white fill, crisp dark rim, center dot)
  \foreach \pt in {J1, J2, J3} {
    \fill[white, draw=black!85, line width=0.8pt] (\pt) circle (3.8pt);
    \fill[black!85] (\pt) circle (1.2pt);
  }
  % Classical end-effector tip marker
  \fill[black!85] (TIP) circle (2.2pt);
  \draw[black!75, thin] ([xshift=-4.5pt]TIP) -- ([xshift=4.5pt]TIP) ([yshift=-4.5pt]TIP) -- ([yshift=4.5pt]TIP);

  % Classical ISO quartered CoM symbols at C1, C2, C3
  \foreach \c in {C1, C2, C3} {
    \fill[white, draw=black!85, line width=0.65pt] (\c) circle (3.2pt);
    \fill[black!85] (\c) -- ++(0,3.2pt) arc (90:180:3.2pt) -- cycle;
    \fill[black!85] (\c) -- ++(0,-3.2pt) arc (270:360:3.2pt) -- cycle;
  }

  % Engineering dimension callouts (L1 = 1, L2 = 1)
  \draw[black!35, very thin] (7.30, -0.20) -- (7.30, -0.52);
  \draw[black!35, very thin] (9.45, 0.36) -- (9.45, -0.52);
  \draw[dimarr] (7.30, -0.44) -- node[fill=white, inner sep=1.5pt, font=\scriptsize, text=black!75] {$L_1{=}1$} (9.45, -0.44);

  \draw[black!35, very thin] (10.50, 0.55) -- (12.15, 0.55);
  \draw[black!35, very thin] (11.80, 2.70) -- (12.15, 2.70);
  \draw[dimarr] (12.05, 0.55) -- node[fill=white, inner sep=1.5pt, font=\scriptsize, text=black!75] {$L_2{=}1$} (12.05, 2.70);

  % Clean, non-overlapping kinematic & link labels
  \node[font=\scriptsize, anchor=east, align=right] at (7.02, 0.58) {$O_1(0,0)$\\[-1pt]$q_1{=}0$};
  \node[font=\scriptsize, anchor=north west] at (9.52, 0.36) {$O_2(1,0)$};
  \node[font=\scriptsize, anchor=east] at (9.22, 2.70) {$O_3(1,1)$};
  \node[font=\scriptsize\bfseries, anchor=west] at (12.22, 2.70) {Tip $(2,1)$};

  \node[font=\scriptsize, black!80] at (8.375, 0.20) {Link 1 ($c_1$)};
  \node[font=\scriptsize, black!80, anchor=east, align=right] at (9.22, 1.72) {Link 2\\[-1pt]($c_2$)};
  \node[font=\scriptsize, black!80] at (10.96, 2.38) {Link 3 ($c_3$)};

  % Gravity vector in open space on far right
  \draw[-{Stealth[length=4.5pt]}, thick, black!80] (13.60, 2.25) -- (13.60, 1.15);
  \node[font=\scriptsize, black!80, right=2pt, align=left] at (13.60, 1.70) {$\vb{g}_{\mathrm{grav}}$\\[-1pt]$-9.81\hat{\vb{y}}_0$};

  % Compact classical system specification & reference mass matrix (strictly inside Panel b)
  \node[align=left, font=\scriptsize, draw=black!30, fill=white, rounded corners=1.5pt, inner sep=4.5pt] at (10.45, -1.45) {%
    Uniform rods ($i{=}1,2,3$):\; $L_i{=}1$,\; $m_i{=}1$,\; $I_{zz}^{\mathrm{com}}{=}\tfrac{1}{12}$,\; $\sv{S}_i{=}[0,0,1,0,0,0]\T$\\[3pt]
    Z-pose mass matrix:\; $\vb{M}(\vb{q}) = \left[\begin{smallmatrix}5 & 13/6 & 5/6 \\ 13/6 & 5/3 & 1/3 \\ 5/6 & 1/3 & 1/3\end{smallmatrix}\right]$,\quad
    $\vb{h}(\vb{q},\vb{0}) = (29.43,\,4.905,\,4.905)$%
  };
\end{tikzpicture}
\caption{(a)~General branched kinematic tree in topological order $\pi(i) < i$ with motion and force transport across joints. (b)~Classical schematic of the running planar 3R elbow-wrist arm at the Z-pose $\vb{q}=(0,\pi/2,-\pi/2)$ used in the worked examples throughout this paper (specialized schematics for free-fall dynamics, dense and matrix-free derivatives, 2D pinned tip contact, and level-keeping wrist mimic couplings appear inside each worked example).}
\label{fig:planar-arm-tree}
\end{figure}

An articulated robot is modeled as a rooted kinematic tree of $N_b$ moving rigid bodies indexed $i = 1, \dots, N_b$ in \emph{topological order}, meaning every body's parent satisfies $\pi(i) < i$, with $\pi(i) = 0$ denoting the fixed world frame. Each body $i$ is connected to its parent $\pi(i)$ by joint $i$, whose configuration $\vb{q}_i$ lives on a smooth Lie group $\mathcal{Q}_i$:
\begin{itemize}[leftmargin=1.8em,itemsep=2pt]
  \item $\R$ for prismatic or unbounded revolute joints ($n_{q,i} = n_{v,i} = 1$),
  \item $\SO(2)$ for continuous planar rotations stored as a wrapped principal angle in $(-\pi,\pi]$ ($n_{q,i}=1, n_{v,i}=1$),
  \item $\SO(3)$ for spherical joints stored as unit quaternions ($n_{q,i}=4, n_{v,i}=3$), and
  \item $\SE(3)$ for 6-DoF floating bases stored as unit quaternion plus translation ($n_{q,i}=7, n_{v,i}=6$).
\end{itemize}
The full robot configuration $\vb{q} \in \mathcal{Q} = \mathcal{Q}_1 \times \cdots \times \mathcal{Q}_{N_b}$ has storage dimension $n_q = \sum_i n_{q,i}$ and minimal tangent dimension $n_v = \sum_i n_{v,i}$. Generalized velocities $\vb{v}$, accelerations $\vb{a}$, and torques $\vb{\tau}$ always live in the Euclidean tangent space $\R^{n_v}$. Figure~\ref{fig:planar-arm-tree} illustrates both a general topologically indexed kinematic tree and the running planar 3R elbow-wrist arm used in the worked examples throughout this paper.

\paragraph{Running example: planar 3R elbow-wrist arm.}
To keep every algorithm concrete, we carry the planar 3R arm of Figure~\ref{fig:planar-arm-tree}(b) through all worked examples, first writing each algorithm by hand in NumPy and then calling Articulus. It consists of $N_b = 3$ uniform slender rods of length $L_i = 1\text{ m}$ and mass $m_i = 1\text{ kg}$ connected by revolute joints about $\hat{\vb{z}}$ with parent indices $\pi(1)=0$, $\pi(2)=1$, $\pi(3)=2$. Each rod has its center of mass at $\vb{c}_i = (\tfrac{1}{2}, 0, 0)\T$ in its local body frame and rotational inertia $I_{zz}^{\mathrm{com}} = \tfrac{1}{12}\text{ kg\,m}^2$ about $\vb{c}_i$ (so $I_{zz}^{O_i} = \tfrac{1}{12} + 1\cdot(\tfrac{1}{2})^2 = \tfrac{1}{3}$ about joint $O_i$). Unless stated otherwise, we evaluate at the Z-pose $\vb{q} = (0, \pi/2, -\pi/2)$ under gravity $\vb{g}_{\mathrm{grav}} = (0, -g, 0)\T$ ($g = 9.81\text{ m/s}^2$); in the companion URDF file (Appendix~\ref{app:urdf}), the same planar motion is embedded in the vertical $x$--$z$ plane so gravity points along $-\hat{\vb{z}}$. Its planar spatial inertia and inter-body transport matrices are written out at the end of Section~\ref{sec:tut-spatial}.

\paragraph{Right-trivialized Lie-group calculus.} Following standard robotics conventions~\citep{sola2018}, we identify the Lie algebra $\mathfrak{se}(3)$ with $\R^6$ via the hat map $\vb{\xi} = [\vb{\omega}\T, \vb{\nu}\T]\T \mapsto \hat{\vb{\xi}} = \left[\begin{smallmatrix}[\vb{\omega}]_\times & \vb{\nu} \\ \vb{0}\T & 0\end{smallmatrix}\right]$, where $[\vb{\omega}]_\times$ is the $3\times 3$ skew-symmetric cross-product matrix. The exponential map $\Exp:\R^6 \to \SE(3)$ and its local inverse $\Log:\SE(3) \to \R^6$ relate body-local twists to rigid poses. An infinitesimal configuration perturbation along $\delta\vb{q} \in \R^{n_v}$ is defined by right multiplication on group joints and addition on Euclidean joints:
\begin{equation}
  \vb{q} \oplus \varepsilon\delta\vb{q}: \qquad
  \begin{cases}
    \vb{q}_i + \varepsilon\delta\vb{q}_i & \text{if } \mathcal{Q}_i = \R,\\
    \vb{q}_i\,\Exp(\varepsilon\delta\vb{q}_i) & \text{if } \mathcal{Q}_i \in \{\SO(2),\SO(3),\SE(3)\}.
  \end{cases}
  \label{eq:ext-oplus}
\end{equation}
Two Lie-group operators appear repeatedly when differentiating rigid transforms and integration steps:
\begin{enumerate}[leftmargin=2em,itemsep=2pt]
  \item The \textbf{adjoint map} $\Ad{\vb{T}} \in \R^{6\times 6}$ for $\vb{T} = (\vb{R},\vb{p}) \in \SE(3)$, defined by $\widehat{\Ad{\vb{T}}\sv{V}} = \vb{T}\hat{\sv{V}}\vb{T}^{-1}$, conjugates twists from one frame to another.
  \item The \textbf{right Jacobian} $\vb{J}_r(\vb{\phi}) \in \R^{d\times d}$ (for $\SO(3)$ or $\SE(3)$), defined by the first-order Baker-Campbell-Hausdorff expansion
  \begin{equation}
    \Exp(\vb{\phi} + \delta\vb{\phi}) = \Exp(\vb{\phi})\,\Exp\bigl(\vb{J}_r(\vb{\phi})\,\delta\vb{\phi}\bigr) + O(\|\delta\vb{\phi}\|^2),
    \qquad
    \delta\bigl(\Log(\vb{M}\Exp(\vb{\xi}))\bigr) = \vb{J}_r^{-1}(\Log\vb{M})\,\vb{\xi}.
    \label{eq:ext-jr}
  \end{equation}
\end{enumerate}

\begin{intuitionbox}[Why Minimal Tangent Differentiation Matters for Floating-Base ML]
When an AD framework differentiates through raw stored unit quaternions in $\R^4$, derivatives live in the redundant ambient space $\R^{n_q}$ rather than the minimal dynamics tangent space $\R^{n_v}$; naive Euclidean updates in $\R^{n_q}$ can violate the unit-norm constraint and require extra projection or renormalization steps (see~\citet{tsiatsianas2025floatingbase} for a comparison of floating-base parameterizations in whole-body motion planning). By defining every map $\vb{y} = f(\vb{q},\vb{v},\vb{u})$ with intrinsic tangents $(\delta\vb{q},\delta\vb{v},\delta\vb{u})$ and cotangents $(\bar{\vb{q}},\bar{\vb{v}},\bar{\vb{u}})$ directly in minimal tangent coordinates $\R^{n_v}$, rotations are represented without redundancy and the first-order variation of any downstream scalar loss $\mathcal{L}(\vb{y})$ (with output gradient $\bar{\vb{y}} := \nabla_{\vb{y}}\mathcal{L}$) satisfies the exact Euclidean \emph{adjoint pairing identity}:
\begin{equation}
  \delta\mathcal{L}
  = \bar{\vb{y}}\T \delta\vb{y}
  = \bar{\vb{q}}\T\delta\vb{q} + \bar{\vb{v}}\T\delta\vb{v} + \bar{\vb{u}}\T\delta\vb{u}.
  \label{eq:ext-adjoint-pairing}
\end{equation}
Throughout this paper, ``pairing'' an output cotangent $\bar{\vb{y}}$ with a forward tangent $\delta\vb{y}$ simply means forming the scalar loss variation $\delta\mathcal{L} = \bar{\vb{y}}\T\delta\vb{y}$ and algebraically rewriting it as a linear functional of $(\delta\vb{q},\delta\vb{v},\delta\vb{u})$ so that the exact reverse-mode cotangents $(\bar{\vb{q}},\bar{\vb{v}},\bar{\vb{u}})$ can be read off directly. Equation~\eqref{eq:ext-adjoint-pairing} therefore serves both as our mathematical derivation tool and as a machine-precision numerical test.
\end{intuitionbox}

\subsection{6D Spatial Vector Algebra}
\label{sec:tut-spatial}

Following Featherstone~\citep{featherstone2008} in \emph{angular-first} ordering, every body's instantaneous motion is a 6D spatial motion vector $\sv{V} = [\vb{\omega}\T,\,\vb{\nu}\T]\T \in \mathsf{M}^6$ (angular velocity $\vb{\omega}$, linear velocity of the frame origin $\vb{\nu}$, distinct from generalized joint velocity $\vb{v} \in \R^{n_v}$), and every wrench is a 6D spatial force vector $\sv{F} = [\vb{n}\T,\,\vb{f}\T]\T \in \mathsf{F}^6$ (torque $\vb{n}$, linear force $\vb{f}$). A wrench $\sv{F}$ acting on a body moving with velocity $\sv{V}$ delivers instantaneous mechanical power $P = \sv{V}\T\sv{F} = \vb{\omega}\T\vb{n} + \vb{\nu}\T\vb{f}$. Because mechanical power is a physical scalar that must take the same value in every coordinate frame, motion and force vectors transform as algebraic duals of one another.

Let $\vb{T}_i := {}^{i}\vb{T}_{\pi(i)} = (\vb{R}_i, \vb{p}_i) \in \SE(3)$ be the transform mapping points from parent frame $\pi(i)$ into body $i$'s local frame (so ${}^{\pi(i)}\vb{T}_i = \vb{T}_i^{-1}$). In angular-first coordinates, the motion and force transport matrices across joint $i$ are exact transposes of one another:
\begin{equation}
  \Ad{\vb{T}_i} =
  \begin{bmatrix}
    \vb{R}_i & \vb{0} \\
    [\vb{p}_i]_\times \vb{R}_i & \vb{R}_i
  \end{bmatrix},
  \qquad
  \Ad{\vb{T}_i}\T =
  \begin{bmatrix}
    \vb{R}_i\T & -\vb{R}_i\T[\vb{p}_i]_\times \\
    \vb{0} & \vb{R}_i\T
  \end{bmatrix},
  \label{eq:ext-adjoint-mat}
\end{equation}
preserving power identically: $(\Ad{\vb{T}_i}\sv{V})\T\sv{F} = \sv{V}\T(\Ad{\vb{T}_i}\T\sv{F})$. Similarly, extending the 3D skew-matrix notation $[\vb{\omega}]_\times$, the $6\times 6$ spatial motion cross-product matrix $[\sv{V}]_\times$ (satisfying $[\sv{V}]_\times\sv{W} = \sv{V}\times\sv{W}$) and spatial force cross-product matrix $[\sv{V}]_{\times^*}$ (satisfying $[\sv{V}]_{\times^*}\sv{F} = \sv{V}\times^*\sv{F}$) are defined for $\sv{V} = [\vb{\omega}\T,\vb{\nu}\T]\T$ by
\begin{equation}
  [\sv{V}]_\times :=
  \begin{bmatrix}
    [\vb{\omega}]_\times & \vb{0} \\
    [\vb{\nu}]_\times & [\vb{\omega}]_\times
  \end{bmatrix},
  \qquad
  [\sv{V}]_{\times^*} := -[\sv{V}]_\times\T =
  \begin{bmatrix}
    [\vb{\omega}]_\times & [\vb{\nu}]_\times \\
    \vb{0} & [\vb{\omega}]_\times
  \end{bmatrix}.
  \label{eq:ext-cross}
\end{equation}
Because $[\sv{V}_2]_{\times^*} = -[\sv{V}_2]_\times\T$, the two cross products obey \textbf{power duality} for all motions $\sv{V}_1,\sv{V}_2 \in \mathsf{M}^6$ and forces $\sv{F} \in \mathsf{F}^6$:
\begin{equation}
  \sv{V}_1\T (\sv{V}_2 \times^* \sv{F})
  = -(\sv{V}_2 \times \sv{V}_1)\T \sv{F}
  = (\sv{V}_1 \times \sv{V}_2)\T \sv{F}.
  \label{eq:ext-duality}
\end{equation}
Finally, a rigid body of mass $m_i$, center of mass $\vb{c}_i$, and rotational inertia $\vb{I}_{C,i}$ about $\vb{c}_i$ has symmetric positive-definite $6\times 6$ spatial inertia in its local frame:
\begin{equation}
  \sv{I}_i =
  \begin{bmatrix}
    \vb{I}_{C,i} - m_i[\vb{c}_i]_\times^2 & m_i[\vb{c}_i]_\times \\
    -m_i[\vb{c}_i]_\times & m_i\vb{I}_3
  \end{bmatrix} \in \R^{6\times 6}.
\end{equation}
Each joint $i$ has a constant body-local motion subspace matrix $\sv{S}_i \in \R^{6\times n_{v,i}}$ (e.g., a unit axis vector for a revolute/prismatic joint, or $\vb{I}_6$ for a floating base), so joint velocity adds $\sv{V}_{J,i} = \sv{S}_i\vb{v}_i$ to body $i$'s spatial velocity.

\paragraph{Equations of motion: inverse and forward dynamics.}
Collecting all generalized coordinates on the kinematic tree, unconstrained articulated rigid-body motion obeys the Euler-Lagrange equation~\citep{featherstone2008}:
\begin{equation}
  \vb{M}(\vb{q})\vb{a} + \vb{h}_{\mathrm{int}}(\vb{q},\vb{v}) - \sum_{i=1}^{N_b} \vb{J}_i(\vb{q})\T \sv{F}_i^{\mathrm{ext}} = \vb{\tau},
  \label{eq:ext-eom}
\end{equation}
where $\vb{M}(\vb{q}) = \vb{M}_{\mathrm{rb}}(\vb{q}) + \vb{A} = \vb{M}(\vb{q})\T \succ 0$ is the $n_v \times n_v$ joint-space mass matrix (rigid-body inertia $\vb{M}_{\mathrm{rb}}$ plus optional diagonal rotor armatures $\vb{A} \succeq 0$), $\vb{h}_{\mathrm{int}}(\vb{q},\vb{v})$ collects Coriolis, centrifugal, gravitational, and optional joint damping and friction torques, and $\vb{J}_i(\vb{q})$ is body $i$'s body-local geometric Jacobian mapping $\vb{v}$ to $\sv{V}_i$, so $\vb{J}_i(\vb{q})\T\sv{F}_i^{\mathrm{ext}}$ projects any prescribed body-local external wrench $\sv{F}_i^{\mathrm{ext}}$ into generalized torque space. For brevity, we fold the external-wrench contribution into the total bias torque $\vb{h}(\vb{q},\vb{v}) := \vb{h}_{\mathrm{int}}(\vb{q},\vb{v}) - \sum_{i=1}^{N_b}\vb{J}_i(\vb{q})\T\sv{F}_i^{\mathrm{ext}}$ and write Eq.~\eqref{eq:ext-eom} compactly as $\vb{M}(\vb{q})\vb{a} + \vb{h}(\vb{q},\vb{v}) = \vb{\tau}$. Equation~\eqref{eq:ext-eom} defines two complementary computational problems:
\begin{itemize}[leftmargin=1.8em,itemsep=2pt]
  \item \textbf{Inverse dynamics:} given $(\vb{q},\vb{v},\vb{a})$ and optional external wrenches $\{\sv{F}_i^{\mathrm{ext}}\}$, evaluate the required generalized torques $\vb{\tau} = \vb{M}(\vb{q})\vb{a} + \vb{h}(\vb{q},\vb{v})$.
  \item \textbf{Forward dynamics:} given $(\vb{q},\vb{v},\vb{\tau})$ and optional external wrenches $\{\sv{F}_i^{\mathrm{ext}}\}$, solve Eq.~\eqref{eq:ext-eom} for the resulting generalized accelerations $\vb{a}^* = \vb{M}(\vb{q})^{-1}\bigl(\vb{\tau} - \vb{h}(\vb{q},\vb{v})\bigr)$.
\end{itemize}
Under bilateral contact constraints $\vb{J}_c(\vb{q})\vb{a} + \dot{\vb{J}}_c(\vb{q},\vb{v})\vb{v} + \vb{\gamma}(\vb{q},\vb{v}) = \vb{0}$, the equation of motion extends to $\vb{M}(\vb{q})\vb{a} + \vb{h}(\vb{q},\vb{v}) = \vb{\tau} + \vb{J}_c(\vb{q})\T\vb{\lambda}$ for unknown accelerations and contact wrenches $(\vb{a}^*,\vb{\lambda}^*)$, which we treat in Section~\ref{sec:constrained}.

\paragraph{Planar 3R spatial operators at the Z-pose.}
Restricting 6D spatial vectors on the running planar 3R arm (Section~\ref{sec:tut-lie}) to the active planar coordinates $(z\text{-ang},\, x,\, y)$ gives each link the constant motion subspace $\sv{S}_i = [1, 0, 0]\T$ and spatial inertia
\begin{equation}
  \sv{I}_i =
  \begin{bmatrix}
    1/3 & 0 & 1/2 \\
    0 & 1 & 0 \\
    1/2 & 0 & 1
  \end{bmatrix} \qquad (i = 1,2,3).
  \label{eq:ext-3r-inertia}
\end{equation}
At the Z-pose $\vb{q} = (0, \pi/2, -\pi/2)$, $\Ad{\vb{T}_1} = \vb{I}_3$, and the two inter-body planar motion transport matrices are
\begin{equation}
  \Ad{\vb{T}_2} =
  \begin{bmatrix}
    1 & 0 & 0 \\
    1 & 0 & 1 \\
    0 & -1 & 0
  \end{bmatrix},
  \qquad
  \Ad{\vb{T}_3} =
  \begin{bmatrix}
    1 & 0 & 0 \\
    -1 & 0 & -1 \\
    0 & 1 & 0
  \end{bmatrix}.
  \label{eq:ext-3r-ad}
\end{equation}
Below, we derive the $O(N_b)$ primal algorithms for unconstrained inverse dynamics (RNEA) and forward dynamics (ABA).

\subsection{Primal Inverse Dynamics (RNEA)}
\label{sec:tut-rnea}

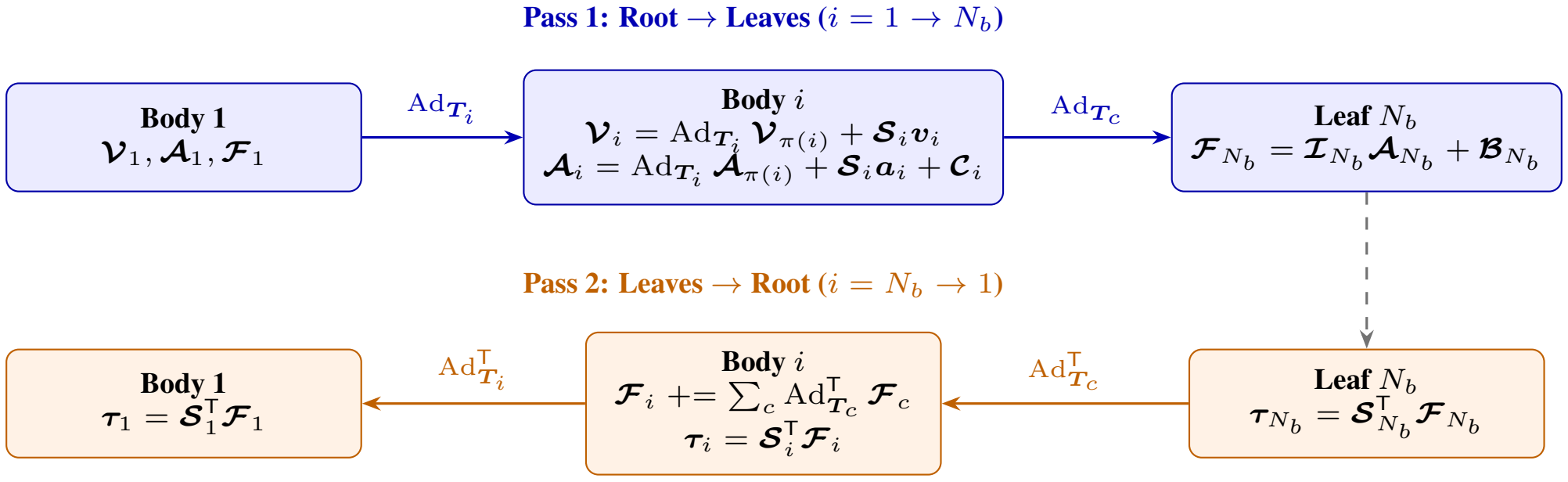
\begin{figure}[t]
\centering
\begin{tikzpicture}[
  font=\footnotesize,
  stage/.style={draw=black!70, rounded corners=3pt, align=center, inner sep=4.5pt, minimum width=3.0cm, minimum height=26pt},
  fwd/.style={stage, fill=blue!8, draw=blue!65!black},
  bwd/.style={stage, fill=orange!10, draw=orange!75!black},
  arr/.style={-{Stealth[length=4.5pt]}, semithick}
]
  \node[font=\footnotesize\bfseries, blue!70!black] at (0.0, 1.65) {Pass 1: Root $\to$ Leaves ($i=1\to N_b$)};
  \node[fwd] (f1) at (-4.9, 0.65) {\textbf{Body 1}\\$\sv{V}_1, \sv{A}_1, \sv{F}_1$};
  \node[fwd] (f2) at (0.0, 0.65) {\textbf{Body $i$}\\$\sv{V}_i = \Ad{\vb{T}_i}\sv{V}_{\pi(i)} + \sv{S}_i\vb{v}_i$\\$\sv{A}_i = \Ad{\vb{T}_i}\sv{A}_{\pi(i)} + \sv{S}_i\vb{a}_i + \sv{C}_i$};
  \node[fwd] (f3) at (5.1, 0.65) {\textbf{Leaf $N_b$}\\$\sv{F}_{N_b} = \sv{I}_{N_b}\sv{A}_{N_b} + \sv{B}_{N_b}$};
  \draw[arr, blue!70!black] (f1) -- node[above, font=\scriptsize] {$\Ad{\vb{T}_i}$} (f2);
  \draw[arr, blue!70!black] (f2) -- node[above, font=\scriptsize] {$\Ad{\vb{T}_c}$} (f3);

  \node[font=\footnotesize\bfseries, orange!75!black] at (0.0, -0.60) {Pass 2: Leaves $\to$ Root ($i=N_b\to 1$)};
  \node[bwd] (b3) at (5.1, -1.60) {\textbf{Leaf $N_b$}\\$\vb{\tau}_{N_b} = \sv{S}_{N_b}\T\sv{F}_{N_b}$};
  \node[bwd] (b2) at (0.0, -1.60) {\textbf{Body $i$}\\$\sv{F}_i \mathrel{+}= \sum_c \Ad{\vb{T}_c}\T\sv{F}_c$\\$\vb{\tau}_i = \sv{S}_i\T\sv{F}_i$};
  \node[bwd] (b1) at (-4.9, -1.60) {\textbf{Body 1}\\$\vb{\tau}_1 = \sv{S}_1\T\sv{F}_1$};
  \draw[arr, orange!75!black] (b3) -- node[above, font=\scriptsize] {$\Ad{\vb{T}_c}\T$} (b2);
  \draw[arr, orange!75!black] (b2) -- node[above, font=\scriptsize] {$\Ad{\vb{T}_i}\T$} (b1);
  \draw[arr, black!55, dashed] (f3.south) -- (b3.north);
\end{tikzpicture}
\caption{Primal RNEA two-sweep dataflow: a root-to-leaves broadcast computes body kinematics and local wrenches, followed by a leaves-to-root reduction that accumulates subtree wrenches and projects joint torques.}
\label{fig:rnea-sweeps}
\end{figure}

Because each body's velocity and acceleration depend on its parent $\pi(i)$, kinematics must be propagated top-down from the root to the leaves. Conversely, each joint must support the net wrench of its own body together with all downstream descendants, so forces must be accumulated bottom-up from the leaves to the root. Given $(\vb{q},\vb{v},\vb{a})$ and optional body-local external wrenches $\{\sv{F}_i^{\mathrm{ext}}\}$, the \textbf{Recursive Newton-Euler Algorithm (RNEA)}~\citep{luh1980,featherstone2008} exploits this two-way tree dependency to solve Eq.~\eqref{eq:ext-eom} in $O(N_b)$ via two sweeps (Algorithm~\ref{alg:primal-rnea} and Figure~\ref{fig:rnea-sweeps}):
\begin{enumerate}[leftmargin=2em,itemsep=3pt]
  \item \textbf{Forward kinematics and body forces ($i = 1 \to N_b$, root to leaves):} Starting from root velocity $\sv{V}_0 = \vb{0}$ and gravity-encoded root acceleration $\sv{A}_0 = [\vb{0}\T,\,-\vb{g}_{\mathrm{grav}}\T]\T$ (which injects gravitational forces automatically without separate per-body gravity terms), propagate
  \begin{align}
    \sv{V}_i^{\mathrm{p}} &= \Ad{\vb{T}_i}\sv{V}_{\pi(i)}, \qquad
    \sv{V}_{J,i} = \sv{S}_i\vb{v}_i, \qquad
    \sv{V}_i = \sv{V}_i^{\mathrm{p}} + \sv{V}_{J,i}, \label{eq:ext-rnea-v}\\
    \sv{A}_i^{\mathrm{p}} &= \Ad{\vb{T}_i}\sv{A}_{\pi(i)}, \qquad
    \sv{C}_i = \sv{V}_i \times \sv{V}_{J,i}, \qquad
    \sv{A}_i = \sv{A}_i^{\mathrm{p}} + \sv{S}_i\vb{a}_i + \sv{C}_i, \label{eq:ext-rnea-a}\\
    \sv{B}_i &= \sv{V}_i \times^* (\sv{I}_i\sv{V}_i) - \sv{F}_i^{\mathrm{ext}}, \qquad
    \sv{F}_i = \sv{I}_i\sv{A}_i + \sv{B}_i. \label{eq:ext-rnea-f}
  \end{align}
  Equation~\eqref{eq:ext-rnea-a} is the inertial time derivative of Eq.~\eqref{eq:ext-rnea-v} expressed in the moving body frame, where the Coriolis term $\sv{C}_i = \sv{V}_i\times\sv{V}_{J,i}$ arises from differentiating in a moving frame whose spatial velocity is $\sv{V}_i$ (even though $\sv{S}_i$ is constant in body-local coordinates); Eq.~\eqref{eq:ext-rnea-f} is the 6D Newton-Euler equation in body-local coordinates, $\sv{F}_i = \frac{d^{\mathrm{in}}}{dt}(\sv{I}_i\sv{V}_i) - \sv{F}_i^{\mathrm{ext}} = \sv{I}_i\sv{A}_i + \sv{V}_i\times^*(\sv{I}_i\sv{V}_i) - \sv{F}_i^{\mathrm{ext}}$, where $\frac{d^{\mathrm{in}}}{dt}$ denotes the inertial (covariant) time derivative expressed in body~$i$'s frame.
  \item \textbf{Backward force accumulation and torque projection ($i = N_b \to 1$, leaves to root):} Each joint $i$ must supply the net wrench of its entire subtree, so
  \begin{equation}
    \vb{\tau}_i = \sv{S}_i\T\sv{F}_i, \qquad
    \text{if } \pi(i) > 0:\; \sv{F}_{\pi(i)} \mathrel{+}= \Ad{\vb{T}_i}\T\sv{F}_i.
    \label{eq:ext-rnea-bwd}
  \end{equation}
  Optional joint armature $A_k \ge 0$, viscous damping $D_k \ge 0$, and smooth hyperbolic Coulomb friction $\tau_k^{\mathrm{fric}}(v_k) = F_k\,v_k / \sqrt{v_k^2 + s_k^2}$ (Coulomb limit $F_k \ge 0$, smoothing velocity $s_k > 0$) add componentwise to the projected torque: $\tau_k \mathrel{+}= A_k a_k + D_k v_k + \tau_k^{\mathrm{fric}}(v_k)$ (grouped per joint in Algorithm~\ref{alg:primal-rnea} as diagonal blocks $\vb{A}_i, \vb{D}_{\mathrm{damp},i}$ and vector $\vb{\tau}_i^{\mathrm{fric}}(\vb{v}_i)$).
\end{enumerate}

\begin{algorithm}[t]
\caption{Primal Recursive Newton-Euler Algorithm (\textsc{RNEA}) in $O(N_b)$}
\label{alg:primal-rnea}
\begin{algorithmic}[1]
\small
\REQUIRE $(\vb{q},\vb{v},\vb{a})$, gravity $\vb{g}_{\mathrm{grav}}$, external wrenches $\{\sv{F}_i^{\mathrm{ext}}\}$.
\STATE Set $\sv{V}_0 \leftarrow \vb{0}$, $\sv{A}_0 \leftarrow [\vb{0}\T, -\vb{g}_{\mathrm{grav}}\T]\T$.
\FOR{$i = 1, \dots, N_b$}
  \STATE Compute $\vb{T}_i(\vb{q}_i)$, $\sv{V}_i^{\mathrm{p}} \leftarrow \Ad{\vb{T}_i}\sv{V}_{\pi(i)}$, $\sv{V}_{J,i} \leftarrow \sv{S}_i\vb{v}_i$, $\sv{V}_i \leftarrow \sv{V}_i^{\mathrm{p}} + \sv{V}_{J,i}$.
  \STATE $\sv{A}_i^{\mathrm{p}} \leftarrow \Ad{\vb{T}_i}\sv{A}_{\pi(i)}$, $\sv{A}_i \leftarrow \sv{A}_i^{\mathrm{p}} + \sv{S}_i\vb{a}_i + \sv{V}_i \times \sv{V}_{J,i}$.
  \STATE $\sv{F}_i \leftarrow \sv{I}_i\sv{A}_i + \sv{V}_i \times^* (\sv{I}_i\sv{V}_i) - \sv{F}_i^{\mathrm{ext}}$.
\ENDFOR
\FOR{$i = N_b, \dots, 1$}
  \STATE $\vb{\tau}_i \leftarrow \sv{S}_i\T\sv{F}_i + \vb{A}_i\vb{a}_i + \vb{D}_{\mathrm{damp},i}\vb{v}_i + \vb{\tau}_i^{\mathrm{fric}}(\vb{v}_i)$.
  \IF{$\pi(i) > 0$}
    \STATE $\sv{F}_{\pi(i)} \mathrel{+}= \Ad{\vb{T}_i}\T\sv{F}_i$.
  \ENDIF
\ENDFOR
\RETURN $\vb{\tau}$ (retaining $\vb{T}_i, \sv{V}_i, \sv{A}_i$, and accumulated subtree forces $\sv{F}_i$ for differentiation).
\end{algorithmic}
\end{algorithm}

\begin{examplebox}[Planar 3R Elbow-Wrist Arm: Primal RNEA]
\begin{minipage}{\linewidth}
Evaluate Algorithm~\ref{alg:primal-rnea} on the planar 3R arm of Sections~\ref{sec:tut-lie}--\ref{sec:tut-spatial} at $\vb{a}=\vb{0}$ with root gravity acceleration $\sv{A}_0 = (0;\, 0, g)\T$, $\sv{I}_i$ from Eq.~\eqref{eq:ext-3r-inertia}, and $\Ad{\vb{T}_2}, \Ad{\vb{T}_3}$ from Eq.~\eqref{eq:ext-3r-ad}, comparing zero velocity ($\vb{v}=\vb{0}$, Case~1, shown in the free-body diagram, FBD) against non-zero velocity ($\vb{v}=(1,1,0)\T$, Case~2).
\exfig{%
\begin{tikzpicture}[
  font=\scriptsize,
  link/.style={fill=black!6, draw=black!85, line width=0.75pt, rounded corners=2.7pt},
  fvec/.style={-{Stealth[length=3.6pt]}, semithick, red!72!black},
  tarc/.style={-{Stealth[length=3.4pt]}, semithick, blue!70!black},
  avec/.style={-{Stealth[length=3.5pt]}, semithick, teal!70!black},
  cnode/.style={rectangle, rounded corners=2pt, draw=black!65, fill=black!3, minimum width=24pt, minimum height=16pt, inner sep=2pt, align=center, font=\scriptsize\bfseries}
]
  % --- Panel (i): Larger Classical Static FBD with Explicit Moment Arms ---
  \node[font=\scriptsize\bfseries] at (2.85, 3.24) {(i) Classical Gravity FBD \& Moment Arms ($\vb{a}=\vb{0}$)};
  \coordinate (A1)  at (1.25, 0.65);
  \coordinate (AC1) at (2.15, 0.65);
  \coordinate (A2)  at (3.05, 0.65);
  \coordinate (AC2) at (3.05, 1.55);
  \coordinate (A3)  at (3.05, 2.45);
  \coordinate (AC3) at (3.95, 2.45);
  \coordinate (AT)  at (4.85, 2.45);

  % Grounded base under A1
  \fill[pattern=north east lines, pattern color=black!40] (0.85, 0.08) rectangle (1.65, 0.24);
  \draw[black!85, semithick] (0.80, 0.24) -- (1.70, 0.24);
  \draw[fill=black!7, draw=black!85, thin] (1.03, 0.24) -- (1.15, 0.65) -- (1.35, 0.65) -- (1.47, 0.24) -- cycle;

  % Rigid links
  \draw[link] ([xshift=-2.7pt,yshift=-2.7pt]A1) rectangle ([xshift=2.7pt,yshift=2.7pt]A2);
  \draw[link] ([xshift=-2.7pt,yshift=-2.7pt]A2) rectangle ([xshift=2.7pt,yshift=2.7pt]A3);
  \draw[link] ([xshift=-2.7pt,yshift=-2.7pt]A3) rectangle ([xshift=2.7pt,yshift=2.7pt]AT);

  % Explicit horizontal lever-arm dimension lines
  \draw[black!35, densely dotted, thin] (A1) -- (1.25, -0.10) (AC1) -- (2.15, -0.10);
  \draw[{Stealth[length=2.8pt]}-{Stealth[length=2.8pt]}, thin, black!50] (1.25, -0.04) -- node[below=-1pt, font=\tiny, text=black!65] {$\tfrac{1}{2}$} (2.15, -0.04);
  \draw[black!35, densely dotted, thin] (A3) -- (3.05, 2.86) (AC3) -- (3.95, 2.86);
  \draw[{Stealth[length=2.8pt]}-{Stealth[length=2.8pt]}, thin, black!50] (3.05, 2.80) -- node[above=-1pt, font=\tiny, text=black!65] {$\tfrac{1}{2}$} (3.95, 2.80);

  % Gravity forces at CoMs
  \draw[fvec] (AC1) -- ++(0, -0.62) node[right=1pt, yshift=4pt, red!72!black] {$m_1 g$};
  \draw[fvec] (AC2) -- ++(0, -0.58) node[right=2pt, yshift=5pt, red!72!black] {$m_2 g$};
  \draw[fvec] (AC3) -- ++(0, -0.62) node[below=-1pt, red!72!black] {$m_3 g$};
  \node[black!58, font=\tiny, align=left] at (4.58, 1.38) {Link~2 vertical:\\[-1pt]own moment $=0$};

  % Upward root acceleration A_0
  \draw[avec, densely dashed] (0.42, 0.25) -- (0.42, 1.05) node[above=-1pt, teal!70!black] {$\sv{A}_0$};

  % Holding torques (CCW)
  \draw[tarc] ([shift=(-45:0.35cm)]A1) arc (-45:125:0.35cm);
  \node[blue!70!black, anchor=south] at (1.28, 1.08) {$\tau_1{=}3g$};
  \draw[tarc] ([shift=(-40:0.33cm)]A2) arc (-40:75:0.33cm);
  \node[blue!70!black, anchor=west] at (3.36, 0.72) {$\tau_2{=}\tfrac{1}{2}g$};
  \draw[tarc] ([shift=(110:0.33cm)]A3) arc (110:250:0.33cm);
  \node[blue!70!black, anchor=east] at (2.68, 2.50) {$\tau_3{=}\tfrac{1}{2}g$};

  % Joints & ISO CoMs
  \foreach \p in {A1, A2, A3} {\fill[white, draw=black!85, semithick] (\p) circle (2.8pt); \fill[black!85] (\p) circle (0.9pt);}
  \comdot{AC1} \comdot{AC2} \comdot{AC3}
  \fill[black!85] (AT) circle (1.7pt);

  % Divider
  \draw[black!18, semithick] (5.72, -0.22) -- (5.72, 3.36);

  % --- Panel (ii): Numerical RNEA Two-Sweep Chain (Case 1 vs Case 2) ---
  \node[font=\scriptsize\bfseries] at (9.65, 3.24) {(ii) Two-Sweep Flow on $1 \leftrightarrow 2 \leftrightarrow 3$ (Case 1 vs.\ Case 2)};

  \node[cnode, fill=teal!8, draw=teal!65!black] (b0) at (6.55, 1.55) {Root\\$0$};
  \node[cnode] (b1) at (8.30, 1.55) {Body 1};
  \node[cnode] (b2) at (10.25, 1.55) {Body 2};
  \node[cnode] (b3) at (12.20, 1.55) {Body 3};

  % Pass 1 (top): Root -> Leaves accelerations
  \draw[-{Stealth[length=3.5pt]}, semithick, blue!70!black] (b0.north east) to[bend left=22] node[above=1pt, font=\tiny, blue!70!black] {$\sv{A}_0$} (b1.north west);
  \draw[-{Stealth[length=3.5pt]}, semithick, blue!70!black] (b1.north east) to[bend left=22] node[above=1pt, font=\tiny, blue!70!black] {$\Ad{\vb{T}_2}$} (b2.north west);
  \draw[-{Stealth[length=3.5pt]}, semithick, blue!70!black] (b2.north east) to[bend left=22] node[above=1pt, font=\tiny, blue!70!black] {$\Ad{\vb{T}_3}$} (b3.north west);
  \node[blue!70!black, font=\tiny\bfseries] at (9.45, 2.74) {Pass 1 ($1\!\to\!3$): gravity-shifted accelerations $\sv{A}_i$};

  % Pass 2 (bottom): Leaves -> Root subtree wrenches
  \draw[-{Stealth[length=3.5pt]}, semithick, orange!82!black] (b3.south west) to[bend left=22] node[below=1pt, font=\tiny, orange!82!black] {$\Ad{\vb{T}_3}\T\sv{F}_3$} (b2.south east);
  \draw[-{Stealth[length=3.5pt]}, semithick, orange!82!black] (b2.south west) to[bend left=22] node[below=1pt, font=\tiny, orange!82!black] {$\Ad{\vb{T}_2}\T\sv{F}_2$} (b1.south east);
  \node[orange!82!black, font=\tiny\bfseries] at (10.25, 0.56) {Pass 2 ($3\!\to\!1$): accumulate $\sv{F}_i$, project $\tau_i = \sv{S}_i\T\sv{F}_i$};

  % Compact Case 1 / Case 2 torque readout below chain
  \node[align=left, draw=black!22, fill=black!2, rounded corners=1.5pt, inner sep=3.5pt] at (9.65, -0.02) {%
    Case 1 ($\vb{v}{=}\vb{0}$): $\vb{\tau} = (29.43,\,4.905,\,4.905)$\quad$|$\quad
    Case 2 ($\vb{v}{=}(1,1,0)$): $\vb{\tau} = (24.93,\,6.405,\,2.905)$%
  };
\end{tikzpicture}}
\end{minipage}
\byhand{rnea}{RNEA by hand in NumPy, and with Articulus. The arm is planar, so 3-vectors $(\omega_z;\,v_x,v_y)$ replace 6D twists.}{lst:rnea}
\noindent Listings~\ref{lst:rnea}--\ref{lst:mimic-check} are consecutive parts of one script and can be pasted and run in order. They omit the optional external wrenches, armature, damping, and friction. Listing~\ref{lst:rnea} prints $\vb{\tau} = (29.43,\,4.905,\,4.905)\T$ at rest and $\vb{\tau} = (24.93,\,6.405,\,2.905)\T$ at $\vb{v}=(1,1,0)\T$. The values at rest can be checked by eye: joint~1 carries three links whose centers of mass lie $\tfrac12$, $1$, and $\tfrac32$~m away, so $\tau_1 = 3g$, while joints~2 and~3 each carry only the moment $\tfrac{1}{2}g$ of link~3. In motion, the Coriolis term $\sv{V}_i\times\sv{V}_{J,i}$ and the bias wrench $\sv{V}_i\times^*(\sv{I}_i\sv{V}_i)$ account for the difference. The \href{https://lar.upatras.gr/articulus/mathematics/rnea/}{online course} builds the same algorithm more slowly, in 3D and for branched robots.
\end{examplebox}

\subsection{Primal Forward Dynamics (ABA)}
\label{sec:tut-aba}

\begin{figure}[t]
\centering
\begin{tikzpicture}[
  font=\footnotesize,
  pbox/.style={draw=black!70, rounded corners=3pt, align=center, inner sep=4.5pt, minimum height=30pt},
  p1/.style={pbox, fill=black!4, draw=black!55, text width=3.6cm},
  p2/.style={pbox, fill=blue!9, draw=blue!65!black, line width=0.8pt, text width=5.6cm},
  p3/.style={pbox, fill=teal!9, draw=teal!65!black, text width=3.8cm},
  cache/.style={draw=blue!70!black, dashed, fill=blue!4, rounded corners=3pt, align=center, inner sep=4pt, text width=6.6cm},
  arr/.style={-{Stealth[length=4.5pt]}, semithick}
]
  \node[p1] (a1) at (-5.2, 0.7) {\textbf{Pass 1 ($1\to N_b$)}\\$\vb{T}_i, \sv{V}_i, \sv{C}_i$\\Init $\sv{I}_i^A\!\leftarrow\!\sv{I}_i$, $\sv{B}_i^A\!\leftarrow\!\sv{B}_i$};
  \node[p2] (a2) at (0.0, 0.7) {\textbf{Pass 2 ($N_b\to 1$): Schur Elimination}\\$\sv{U}_i = \sv{I}_i^A\sv{S}_i,\quad \vb{D}_i = \sv{S}_i\T\sv{U}_i + \vb{A}_i$\\$\vb{u}_i = \vb{\tau}_i - \sv{S}_i\T\sv{B}_i^A,\quad \sv{I}_i^r = \sv{I}_i^A - \sv{U}_i\vb{D}_i^{-1}\sv{U}_i\T$};
  \node[p3] (a3) at (5.3, 0.7) {\textbf{Pass 3 ($1\to N_b$)}\\$\sv{A}_i^{\mathrm{lock}} = \Ad{\vb{T}_i}\sv{A}_{\pi(i)} + \sv{C}_i$\\$\vb{a}_i^* = \vb{D}_i^{-1}(\vb{u}_i - \sv{U}_i\T\sv{A}_i^{\mathrm{lock}})$};
  \node[cache] (c) at (0.0, -0.95) {\textbf{Retained $\vb{q}$-only ABA factors:} $\{(\sv{U}_i, \vb{D}_i)\}_{i=1}^{N_b}$\\Reused directly by \textsc{MassSolve} ($\vb{M}^{-1}\vb{r}$) in ABA-JVP, ABA-VJP, and direct $\vb{M}^{-1}$};

  \draw[arr] (a1) -- (a2);
  \draw[arr] (a2) -- (a3);
  \draw[arr, blue!70!black, dashed] (a2.south) -- (c.north);
\end{tikzpicture}
\caption{Three-pass ABA elimination pipeline highlighting the configuration-only articulated factors $\{(\sv{U}_i,\vb{D}_i)\}$ retained from Pass~2 for matrix-free solves in forward and reverse differentiation.}
\label{fig:aba-elimination}
\end{figure}
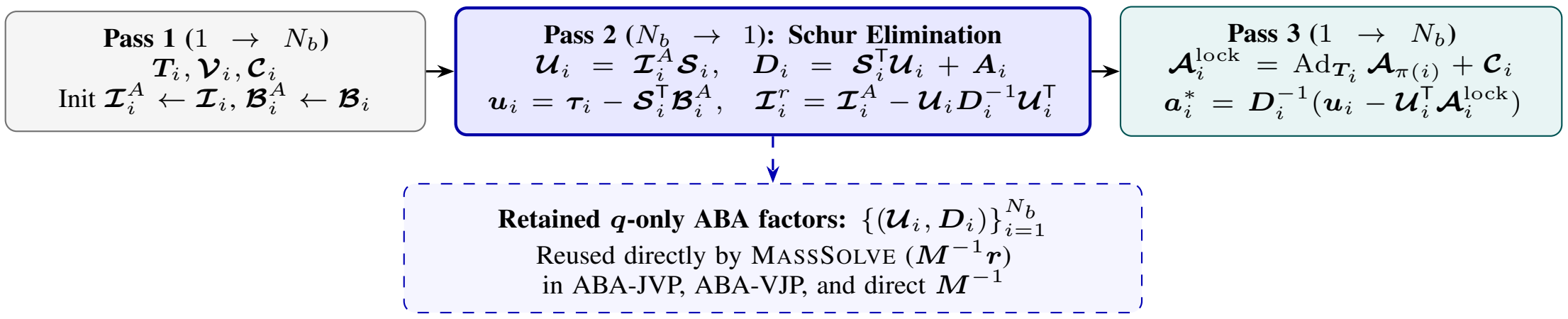

Forward dynamics solves Eq.~\eqref{eq:ext-eom} for $\vb{a}^*$ given $(\vb{q},\vb{v},\vb{\tau})$. Forming the dense mass matrix $\vb{M}(\vb{q})$ explicitly (Section~\ref{sec:dense-diff}) and inverting it via dense Cholesky factorization scales as $O(n_v^3)$ with degrees of freedom. Featherstone's \textbf{Articulated-Body Algorithm (ABA)}~\citep{featherstone1983,featherstone2008} solves the same system in $O(N_b)$ by performing sparse block-Gaussian elimination directly on the kinematic tree (Algorithm~\ref{alg:primal-aba} and Figure~\ref{fig:aba-elimination}).

\paragraph{Inductive derivation of articulated-body elimination.} For each body $i$, Newton-Euler equilibrium with all child bodies $c$ satisfying $\pi(c) = i$ reads
\begin{equation}
  \sv{F}_i = \sv{I}_i\sv{A}_i + \sv{B}_i + \sum_{c:\,\pi(c)=i} \Ad{\vb{T}_c}\T \sv{F}_c,
  \qquad
  \sv{B}_i := \sv{V}_i \times^* (\sv{I}_i\sv{V}_i) - \sv{F}_i^{\mathrm{ext}}.
  \label{eq:ext-aba-body}
\end{equation}
Unlike RNEA, where $\vb{a}$ is prescribed, here both the body accelerations $\sv{A}_i$ and the joint accelerations $\vb{a}_i$ are unknown, coupled by the acceleration recursion $\sv{A}_i = \Ad{\vb{T}_i}\sv{A}_{\pi(i)} + \sv{C}_i + \sv{S}_i\vb{a}_i$ from Eq.~\eqref{eq:ext-rnea-a} and the joint torque balance $\vb{\tau}_i = \sv{S}_i\T\sv{F}_i + \vb{A}_i\vb{a}_i$ (with optional diagonal rotor armature $\vb{A}_i \succeq 0$; viscous damping and friction are subtracted directly from $\vb{\tau}_i$).

Observe that for a leaf body $i$ (which has no children), the sum in Eq.~\eqref{eq:ext-aba-body} is empty, so its wrench is already an \emph{affine} function of its own spatial acceleration: $\sv{F}_i = \sv{I}_i\sv{A}_i + \sv{B}_i$. The key idea of ABA is that eliminating each child's unknown joint acceleration $\vb{a}_c$ via its torque balance expresses $\sv{F}_c$ affinely in terms of its parent's acceleration $\sv{A}_i$, preserving the exact same affine structure up the tree from leaves to root:
\begin{equation}
  \sv{F}_i = \sv{I}_i^A \sv{A}_i + \sv{B}_i^A,
  \label{eq:ext-aba-affine}
\end{equation}
where $\sv{I}_i^A \succeq 0$ is the \emph{articulated-body inertia} (the apparent inertia of body $i$ when all joints below it are free to move) and $\sv{B}_i^A$ is the \emph{articulated bias force}.
\begin{enumerate}[leftmargin=2em,itemsep=3pt]
  \item \textbf{Base case (leaf):} A leaf has no children, so Eq.~\eqref{eq:ext-aba-body} already satisfies Eq.~\eqref{eq:ext-aba-affine} with $\sv{I}_i^A = \sv{I}_i$ and $\sv{B}_i^A = \sv{B}_i$.
  \item \textbf{Joint elimination:} Suppose Eq.~\eqref{eq:ext-aba-affine} holds for a child $c$ of parent $i$. From Eq.~\eqref{eq:ext-rnea-a}, child $c$'s spatial acceleration splits into two parts:
  \begin{equation}
    \sv{A}_c = \underbrace{\Ad{\vb{T}_c}\sv{A}_i + \sv{C}_c}_{\displaystyle \sv{A}_c^{\mathrm{lock}}} + \sv{S}_c\vb{a}_c,
    \label{eq:ext-aba-alock}
  \end{equation}
  where $\sv{A}_c^{\mathrm{lock}}$ is the acceleration child $c$ would have if joint $c$ were momentarily \emph{locked} ($\vb{a}_c = \vb{0}$), depending only on the known bias $\sv{C}_c$ and parent $i$'s acceleration $\sv{A}_i$. Substituting Eq.~\eqref{eq:ext-aba-alock} into $\sv{F}_c = \sv{I}_c^A\sv{A}_c + \sv{B}_c^A$ and projecting onto joint $c$'s torque balance $\vb{\tau}_c = \sv{S}_c\T\sv{F}_c + \vb{A}_c\vb{a}_c$ gives
  \begin{equation}
    \vb{\tau}_c = \sv{S}_c\T\sv{I}_c^A\sv{A}_c^{\mathrm{lock}} + \bigl(\sv{S}_c\T\sv{I}_c^A\sv{S}_c + \vb{A}_c\bigr)\vb{a}_c + \sv{S}_c\T\sv{B}_c^A.
  \end{equation}
  Defining the three joint-$c$ elimination quantities
  \begin{equation}
    \sv{U}_c := \sv{I}_c^A \sv{S}_c \in \R^{6\times n_{v,c}}, \qquad
    \vb{D}_c := \sv{S}_c\T \sv{U}_c + \vb{A}_c \in \R^{n_{v,c}\times n_{v,c}}, \qquad
    \vb{u}_c := \vb{\tau}_c - \sv{S}_c\T \sv{B}_c^A \in \R^{n_{v,c}},
    \label{eq:ext-aba-factors}
  \end{equation}
  we can isolate $\vb{a}_c$ in terms of the \emph{still-unknown parent acceleration} $\sv{A}_i$:
  \begin{equation}
    \vb{a}_c = \vb{D}_c^{-1}\bigl(\vb{u}_c - \sv{U}_c\T\sv{A}_c^{\mathrm{lock}}\bigr).
    \label{eq:ext-aba-acc}
  \end{equation}
  \item \textbf{Schur complement and parent fold:} Plugging Eq.~\eqref{eq:ext-aba-acc} back into $\sv{F}_c = \sv{I}_c^A(\sv{A}_c^{\mathrm{lock}} + \sv{S}_c\vb{a}_c) + \sv{B}_c^A$ eliminates $\vb{a}_c$ completely:
  \begin{equation}
    \sv{F}_c = \sv{I}_c^r \Ad{\vb{T}_c}\sv{A}_i + \sv{B}_c^r, \quad
    \sv{I}_c^r := \sv{I}_c^A - \sv{U}_c\vb{D}_c^{-1}\sv{U}_c\T, \quad
    \sv{B}_c^r := \sv{B}_c^A + \sv{I}_c^r \sv{C}_c + \sv{U}_c\vb{D}_c^{-1}\vb{u}_c.
    \label{eq:ext-aba-schur}
  \end{equation}
  Note the negative semidefinite Schur term $-\sv{U}_c\vb{D}_c^{-1}\sv{U}_c\T$: in the positive-semidefinite (Loewner) ordering, $\sv{I}_c^r \preceq \sv{I}_c^A$, reflecting the rank-$n_{v,c}$ inertia reduction along directions in which joint $c$ can accelerate freely (leaving $\sv{I}_c^r$ positive semidefinite rather than strictly positive definite when $\vb{A}_c = \vb{0}$). Substituting Eq.~\eqref{eq:ext-aba-schur} into Eq.~\eqref{eq:ext-aba-body} recovers Eq.~\eqref{eq:ext-aba-affine} for parent $i$ via the congruence folds
  \begin{equation}
    \sv{I}_i^A = \sv{I}_i + \sum_{c:\,\pi(c)=i} \Ad{\vb{T}_c}\T \sv{I}_c^r \Ad{\vb{T}_c}, \qquad
    \sv{B}_i^A = \sv{B}_i + \sum_{c:\,\pi(c)=i} \Ad{\vb{T}_c}\T \sv{B}_c^r.
    \label{eq:ext-aba-fold}
  \end{equation}
  \item \textbf{Forward recovery ($i=1\to N_b$):} Once Pass~2 reaches the root (Algorithm~\ref{alg:primal-aba}, Figure~\ref{fig:aba-elimination}), $\sv{A}_0 = [\vb{0}\T, -\vb{g}_{\mathrm{grav}}\T]\T$ is known. Sweeping top-down from $i=1$ to $N_b$ computes $\sv{A}_i^{\mathrm{lock}} = \Ad{\vb{T}_i}\sv{A}_{\pi(i)} + \sv{C}_i$, recovers $\vb{a}_i^*$ via Eq.~\eqref{eq:ext-aba-acc}, and updates $\sv{A}_i = \sv{A}_i^{\mathrm{lock}} + \sv{S}_i\vb{a}_i^*$ for body $i$'s children.
\end{enumerate}

\begin{algorithm}[t]
\caption{Primal Articulated-Body Algorithm (\textsc{ABA}) with Factor Retention in $O(N_b)$}
\label{alg:primal-aba}
\begin{algorithmic}[1]
\small
\REQUIRE $(\vb{q},\vb{v},\vb{\tau})$, gravity $\vb{g}_{\mathrm{grav}}$, external wrenches $\{\sv{F}_i^{\mathrm{ext}}\}$.
\STATE Set $\sv{V}_0 \leftarrow \vb{0}$.
\FOR{$i = 1, \dots, N_b$}
  \STATE Compute $\vb{T}_i(\vb{q}_i)$, $\sv{V}_i \leftarrow \Ad{\vb{T}_i}\sv{V}_{\pi(i)} + \sv{S}_i\vb{v}_i$, $\sv{C}_i \leftarrow \sv{V}_i \times (\sv{S}_i\vb{v}_i)$.
  \STATE Initialize $\sv{I}_i^A \leftarrow \sv{I}_i$, $\sv{B}_i^A \leftarrow \sv{V}_i \times^* (\sv{I}_i\sv{V}_i) - \sv{F}_i^{\mathrm{ext}}$.
\ENDFOR
\FOR{$i = N_b, \dots, 1$}
  \STATE $\sv{U}_i \leftarrow \sv{I}_i^A \sv{S}_i$, \; $\vb{D}_i \leftarrow \sv{S}_i\T\sv{U}_i + \vb{A}_i$, \; $\vb{u}_i \leftarrow (\vb{\tau}_i - \vb{D}_{\mathrm{damp},i}\vb{v}_i - \vb{\tau}_i^{\mathrm{fric}}(\vb{v}_i)) - \sv{S}_i\T\sv{B}_i^A$.
  \IF{$\pi(i) > 0$}
    \STATE $\sv{I}_i^r \leftarrow \sv{I}_i^A - \sv{U}_i\vb{D}_i^{-1}\sv{U}_i\T$, \; $\sv{B}_i^r \leftarrow \sv{B}_i^A + \sv{I}_i^r\sv{C}_i + \sv{U}_i\vb{D}_i^{-1}\vb{u}_i$.
    \STATE $\sv{I}_{\pi(i)}^A \mathrel{+}= \Ad{\vb{T}_i}\T \sv{I}_i^r \Ad{\vb{T}_i}$, \; $\sv{B}_{\pi(i)}^A \mathrel{+}= \Ad{\vb{T}_i}\T \sv{B}_i^r$.
  \ENDIF
\ENDFOR
\STATE Set $\sv{A}_0 \leftarrow [\vb{0}\T, -\vb{g}_{\mathrm{grav}}\T]\T$.
\FOR{$i = 1, \dots, N_b$}
  \STATE $\sv{A}_i^{\mathrm{lock}} \leftarrow \Ad{\vb{T}_i}\sv{A}_{\pi(i)} + \sv{C}_i$, \; $\vb{a}_i^* \leftarrow \vb{D}_i^{-1}(\vb{u}_i - \sv{U}_i\T\sv{A}_i^{\mathrm{lock}})$, \; $\sv{A}_i \leftarrow \sv{A}_i^{\mathrm{lock}} + \sv{S}_i\vb{a}_i^*$.
\ENDFOR
\RETURN $\vb{a}^*$ and retained configuration-only factors $\{(\sv{U}_i, \vb{D}_i)\}_{i=1}^{N_b}$.
\end{algorithmic}
\end{algorithm}

\begin{intuitionbox}[Key Observation for Differentiation]
Inspect lines~7--10 of Algorithm~\ref{alg:primal-aba} (and Figure~\ref{fig:aba-elimination}): the articulated factors $(\sv{U}_i, \vb{D}_i)$ depend \emph{exclusively on configuration $\vb{q}$}, and never on $\vb{v}$, $\vb{\tau}$, gravity, or external forces. Because ABA performs sparse block-LDL elimination of $\vb{M}(\vb{q})$, retaining $\{(\sv{U}_i, \vb{D}_i)\}$ provides an exact $O(N_b)$ solver for $\vb{M}(\vb{q})\vb{z} = \vb{r}$ for \emph{any} right-hand side $\vb{r}$, which enables both direct $\vb{M}^{-1}$ assembly in dense analytical derivatives (Section~\ref{sec:dense-diff}) and matrix-free ABA-JVP/VJP (Section~\ref{sec:aba-diff}).
\end{intuitionbox}

\begin{examplebox}[Planar 3R Elbow-Wrist Arm: Primal ABA]
\begin{minipage}{\linewidth}
Evaluate Algorithm~\ref{alg:primal-aba} on the planar 3R arm of Section~\ref{sec:tut-lie} under zero torque ($\vb{\tau}=\vb{0}$) for the same two velocity states as in the RNEA example: Case~1 ($\vb{v}=\vb{0}$, free fall from rest) and Case~2 ($\vb{v}=(1,1,0)\T$, free fall with initial motion). Eliminating each free downstream joint replaces its rigid inertia with a smaller articulated inertia $\sv{I}_i^r = \sv{I}_i^A - \sv{U}_i D_i^{-1}\sv{U}_i\T$ having zero rotational resistance about $z$.
\exfig{%
\begin{tikzpicture}[
  font=\scriptsize,
  link/.style={fill=black!6, draw=black!85, line width=0.75pt, rounded corners=2.7pt},
  aarc/.style={-{Stealth[length=3.4pt]}, semithick, orange!85!black},
  cnode/.style={rectangle, rounded corners=2pt, draw=black!65, fill=black!3, minimum width=46pt, minimum height=17pt, inner sep=2.5pt, align=center, font=\scriptsize}
]
  % --- Panel (i): Larger Physical Free-Fall & Articulated Mass Reduction ---
  \node[font=\scriptsize\bfseries] at (2.85, 2.96) {(i) Free-Fall Motion ($\vb{\tau}=\vb{0}$) \& Reduced Mass};
  \coordinate (B1)  at (1.25, 0.55);
  \coordinate (B2)  at (2.95, 0.55);
  \coordinate (B3)  at (2.95, 2.25);
  \coordinate (BT)  at (4.65, 2.25);
  \coordinate (BC1) at (2.10, 0.55);
  \coordinate (BC2) at (2.95, 1.40);
  \coordinate (BC3) at (3.80, 2.25);

  % Translucent shaded free-fall posture (theta1 drops CW, theta2 stays vertical, theta3 pitches slightly CCW)
  \coordinate (G2) at ($(B1) + (-14:1.70)$);
  \coordinate (G3) at ($(G2) + (0, 1.70)$);
  \coordinate (GT) at ($(G3) + (4:1.70)$);
  \ghostarm{orange}{B1}{G2}{G3}{GT}

  % Grounded base
  \fill[pattern=north east lines, pattern color=black!40] (0.88, 0.02) rectangle (1.62, 0.18);
  \draw[black!85, semithick] (0.83, 0.18) -- (1.67, 0.18);
  \draw[fill=black!7, draw=black!85, thin] (1.04, 0.18) -- (1.16, 0.55) -- (1.34, 0.55) -- (1.46, 0.18) -- cycle;

  % Nominal Z-pose links
  \draw[link] ([xshift=-2.7pt,yshift=-2.7pt]B1) rectangle ([xshift=2.7pt,yshift=2.7pt]B2);
  \draw[link] ([xshift=-2.7pt,yshift=-2.7pt]B2) rectangle ([xshift=2.7pt,yshift=2.7pt]B3);
  \draw[link] ([xshift=-2.7pt,yshift=-2.7pt]B3) rectangle ([xshift=2.7pt,yshift=2.7pt]BT);

  % Physical articulated-mass reduction ellipse at O3 (m_x=1 along link 3, m_y=1/4 transverse)
  \draw[blue!70!black, fill=blue!12, opacity=0.85, semithick] (B3) ellipse (0.36cm and 0.13cm);
  \node[blue!70!black, font=\tiny, align=right, anchor=east] at (2.52, 2.38) {$\sv{I}_3^r{=}\operatorname{diag}(0,1,\tfrac{1}{4})$\\[-1pt]at $O_3$ (free wrist)};

  % Curved acceleration arrows at joints
  \draw[aarc] ([shift=(55:0.36cm)]B1) arc (55:-50:0.36cm);
  \node[orange!85!black, anchor=east] at (0.88, 0.92) {$a_1^*{\approx}{-}10.84$};
  \draw[aarc] ([shift=(-20:0.36cm)]B2) arc (-20:72:0.36cm);
  \node[orange!85!black, anchor=west] at (3.32, 0.85) {$a_2^*{\approx}{+}10.84$};
  \draw[aarc] ([shift=(-25:0.34cm)]B3) arc (-25:65:0.34cm);
  \node[orange!85!black, anchor=west] at (3.25, 2.60) {$a_3^*{\approx}{+}1.55$};

  \node[black!60, font=\tiny, anchor=west, align=left] at (3.55, 1.52) {$\ddot{\theta}_2{=}a_1^*{+}a_2^*{=}0$\\[-1pt](world angle $\theta_2{=}q_1{+}q_2$;\\[-1pt]link~2 drops straight)};

  \foreach \p in {B1, B2, B3} {\fill[white, draw=black!85, semithick] (\p) circle (2.8pt); \fill[black!85] (\p) circle (0.9pt);}
  \comdot{BC1} \comdot{BC2} \comdot{BC3}
  \fill[black!85] (BT) circle (1.7pt);

  % Divider
  \draw[black!18, semithick] (5.68, -0.10) -- (5.68, 3.10);

  % --- Panel (ii): Pass 2 Folding & Pass 3 Recovery Chain ---
  \node[font=\scriptsize\bfseries] at (9.45, 2.96) {(ii) Pass~2 Folding ($3\!\to\!1$) \& Pass~3 Recovery ($1\!\to\!3$)};

  \node[cnode] (n1) at (6.85, 1.45) {\textbf{Body 1}\\$D_1{=}\tfrac{19}{12}$};
  \node[cnode] (n2) at (9.45, 1.45) {\textbf{Body 2}\\$D_2{=}\tfrac{4}{3}$};
  \node[cnode] (n3) at (12.05, 1.45) {\textbf{Body 3}\\$D_3{=}\tfrac{1}{3}$};

  % Pass 2 (top, right-to-left)
  \draw[-{Stealth[length=3.5pt]}, semithick, blue!70!black] (n3.north west) to[bend right=22] node[above=1pt, font=\tiny, blue!70!black] {fold $\sv{I}_3^r$} (n2.north east);
  \draw[-{Stealth[length=3.5pt]}, semithick, blue!70!black] (n2.north west) to[bend right=22] node[above=1pt, font=\tiny, blue!70!black] {fold $\sv{I}_2^r$} (n1.north east);
  \node[blue!70!black, font=\tiny\bfseries] at (9.45, 2.52) {Pass 2 ($3\!\to\!1$): $D_i < M_{ii}$,\; $\prod D_i = \tfrac{19}{27} = \det(\vb{M})$};

  % Pass 3 (bottom, left-to-right)
  \draw[-{Stealth[length=3.5pt]}, semithick, orange!85!black] (n1.south east) to[bend right=22] node[below=1pt, font=\tiny, orange!85!black] {$\sv{A}_1 \to a_2^*$} (n2.south west);
  \draw[-{Stealth[length=3.5pt]}, semithick, orange!85!black] (n2.south east) to[bend right=22] node[below=1pt, font=\tiny, orange!85!black] {$\sv{A}_2 \to a_3^*$} (n3.south west);
  \node[orange!85!black, font=\tiny\bfseries] at (9.45, 0.36) {Pass 3 ($1\!\to\!3$): $a_i^* = -D_i^{-1}\sv{U}_i\T\sv{A}_i^{\mathrm{lock}}$};

  \node[black!68, font=\scriptsize] at (9.45, -0.02) {Cached $\vb{q}$-only factors $\{(\sv{U}_i, D_i)\}$ reused by \textsc{Minv}, ABA-JVP, ABA-VJP};
\end{tikzpicture}}
\end{minipage}
\byhand{aba}{ABA by hand, continuing Listing~\ref{lst:rnea}, and with Articulus. The factors $(\sv{U}_i, D_i)$ are returned for reuse in Section~\ref{sec:aba-diff}.}{lst:aba}
\noindent Listing~\ref{lst:aba} prints $\vb{a}^* = (-10.8426,\,10.8426,\,1.5489)\T$ at rest and $\vb{a}^* = (-8.9479,\,6.3229,\,7.3318)\T$ at $\vb{v}=(1,1,0)\T$. The pivots $D = (\tfrac{19}{12},\,\tfrac{4}{3},\,\tfrac{1}{3})$ are the same in both cases because they depend only on $\vb{q}$. The first two are smaller than the corresponding rigid diagonals ($D_1 < M_{11} = 5$, $D_2 < M_{22} = \tfrac{5}{3}$), because the joints further out are free to move. See also the \href{https://lar.upatras.gr/articulus/mathematics/aba/}{online course}.
\end{examplebox}

\paragraph{Standing assumptions for Sections~\ref{sec:dense-diff}--\ref{sec:param-diff}.}
With the kinematic tree, spatial algebra, and primal equations of motion in place, the derivative derivations that follow operate under standard regularity assumptions: rooted, topologically indexed trees with bounded joint tangent dimensions ($\max_i n_{v,i} = O(1)$), physically valid inertias with $\vb{M}(\vb{q}) \succ 0$, body-local right-trivialized tangent coordinates with constant $\sv{S}_i$, and smooth local Lie-group charts away from $\SO(3)$ logarithm cut-locus discontinuities ($\theta = \pi$). Throughout, ``exact'' derivatives mean exact derivatives of the stated smooth mathematical model, evaluated subject to floating-point roundoff and solver tolerances. Model parameters, gravity, joint geometry, and external-wrench conventions are held fixed when differentiating with respect to state and torque (parameter differentiation is treated separately in Section~\ref{sec:param-diff}). Complexity bounds for sparse tree sweeps exclude dense output buffer zero-initialization ($\Omega(n_v^2)$ when materializing full $n_v\times n_v$ matrices). For constrained dynamics (Section~\ref{sec:constrained}) and mimic couplings (Section~\ref{sec:mimic}), we assume a fixed contact schedule, fixed geometry and restitution $e$, consistent bilateral constraints (with locally constant rank and frame-local minimum-norm selection when rank-deficient), converged equilibria for implicit differentiation (as distinct from differentiating a prematurely truncated iterative solver), and bounded mimic-cluster widths; direct dense Delassus contact solves additionally scale with constraint dimension $n_c$ ($O(n_c^3)$ factorization), while recursive proximal solves scale with iteration count $k_{\mathrm{iter}}$.

\noindent\emph{Companion guides:} Full Lie-group proofs, kinematics/Jacobians, and numerical limits appear in \href{https://lar.upatras.gr/articulus/articulus_math.pdf}{\emph{Mathematics and Algorithms}}~\citep{articulusmath}, Sections~3~(Global conventions), 4~(Rotation and rigid-motion manifolds), 5~(Spatial vector algebra), 6~(Coordinate dictionary), 12~(RNEA), 13~(CRBA), and~14~(ABA); C++ workspace and cache contracts appear in \href{https://lar.upatras.gr/articulus/articulus_implementation.pdf}{\emph{Implementation Guide}}~\citep{articulusimpl}, Sections~10~(Configuration and manifold algorithms), 15~(RNEA), 16~(CRBA), and~17~(ABA).

% =========================================================================
\section{Dense Analytical Derivatives}
\label{sec:dense-diff}
% =========================================================================

Trajectory optimizers such as DDP, iLQR, and SQP consume the full $n_v \times n_v$ linearizations $\partial\vb{\tau}/\partial(\vb{q},\vb{v},\vb{a})$ and $\partial\vb{a}/\partial(\vb{q},\vb{v},\vb{\tau})$ at every knot~\citep{carpentier2018,singh2022,karydakis2026ssqp}. When every column is needed, assembling these matrices analytically is the fastest route at practical robot sizes (Section~\ref{sec:tut-complexity}). This section presents the structure of that computation and the two results reused later: implicit differentiation at frozen $\vb{a}^*$, and the sparsity that is lost when passing from inverse to forward dynamics. The complete derivations and pseudocode are in Sections~13 (CRBA), 15 (Direct inverse mass matrix), 27.1 (Dense RNEA derivatives), and~28.1 (Dense ABA derivatives) of \emph{Mathematics and Algorithms}~\citep{articulusmath}.

\subsection{Inverse Dynamics: Composite Sweeps in World Coordinates}
\label{sec:dense-id}

Because the equation of motion (Eq.~\eqref{eq:ext-eom}) is affine in $\vb{a}$, the acceleration Jacobian of RNEA is the mass matrix itself, $\partial\vb{\tau}/\partial\vb{a} = \vb{M}(\vb{q})$. In world coordinates, subtree inertias add without frame transforms, and the \textbf{Composite Rigid-Body Algorithm (CRBA)}~\citep{walker1982} fills one entry per ancestor--descendant pair, $\vb{M}_{kl} = (\sv{S}_k^W)\T\sv{I}_{b(l)}^c\sv{S}_l^W$ for $b(k)\preceq b(l)$ (where $b(k)\preceq b(l)$ denotes that body $b(k)$ is an ancestor of or equal to body $b(l)$), where $\sv{S}_k^W$ is the world-frame joint axis of coordinate $k$ on body $b(k)$ and $\sv{I}_i^c$ is the composite inertia of the subtree of body $i$.

The derivatives with respect to $\vb{q}$ and $\vb{v}$ follow the same pattern. Perturbing $q_k$ displaces the whole subtree of body $b(k)$ \emph{rigidly}, while everything above the joint stays still. Each body wrench therefore changes by a rigid rotation of itself plus a correction that depends only on coordinate $k$, and never on which descendant is being differentiated. Two consequences make the algorithm efficient: the corrections can be summed over a subtree in one leaves-to-root sweep of composite $6\times 6$ matrices, and for $b(k) \preceq b(l)$ the rigid terms cancel exactly by power duality, so they are dropped symbolically rather than numerically. The nonzero entries of $\partial\vb{\tau}/\partial\vb{q}$ and $\partial\vb{\tau}/\partial\vb{v}$ then reduce to 6D inner products over ancestor--descendant pairs, for a total of $O(N_b\bar{d})$ arithmetic, where $\bar{d}$ is the average ancestor depth (plus $O(n_v^2)$ to zero-initialize a dense output).

\subsection{Forward Dynamics: Implicit Differentiation and Fill-In}
\label{sec:dense-aba}

Rather than differentiating primal ABA's three-pass articulated-inertia Schur complements directly (which would require propagating derivatives of every $6\times 6$ articulated inertia $\sv{I}_i^A$ and pivot inverse $\vb{D}_i^{-1}$), we apply implicit differentiation to the equilibrium residual that forward dynamics solves~\citep{carpentier2018}:
\begin{equation}
  \vb{r}_{\mathrm{id}}\bigl(\vb{q},\vb{v},\vb{a}^*(\vb{q},\vb{v},\vb{\tau}),\vb{\tau}\bigr)
  := \mathrm{RNEA}\bigl(\vb{q},\vb{v},\vb{a}^*(\vb{q},\vb{v},\vb{\tau})\bigr) - \vb{\tau}
  \equiv \vb{0}.
  \label{eq:ext-dense-implicit}
\end{equation}
Because RNEA is affine in $\vb{a}$, its acceleration Jacobian is $\partial\vb{r}_{\mathrm{id}}/\partial\vb{a} = \vb{M}(\vb{q}) \succ 0$, which is invertible everywhere. Applying the multivariable chain rule to Eq.~\eqref{eq:ext-dense-implicit} with respect to each input block separately balances direct and indirect variations:
\begin{align}
  \frac{\partial\mathrm{RNEA}}{\partial\vb{q}}\Big|_{\vb{a}=\vb{a}^*}
  + \vb{M}(\vb{q})\frac{\partial\vb{a}^*}{\partial\vb{q}} &= \vb{0}, &
  \frac{\partial\mathrm{RNEA}}{\partial\vb{v}}\Big|_{\vb{a}=\vb{a}^*}
  + \vb{M}(\vb{q})\frac{\partial\vb{a}^*}{\partial\vb{v}} &= \vb{0}, &
  \vb{M}(\vb{q})\frac{\partial\vb{a}^*}{\partial\vb{\tau}} - \vb{I}_{n_v} &= \vb{0}.
  \label{eq:ext-dense-ift-raw}
\end{align}
Left-multiplying each equation in Eq.~\eqref{eq:ext-dense-ift-raw} by $\vb{M}(\vb{q})^{-1}$ isolates all three dense $n_v \times n_v$ forward-dynamics Jacobians:
\begin{equation}
  \frac{\partial\vb{a}}{\partial\vb{\tau}} = \vb{M}(\vb{q})^{-1}, \qquad
  \frac{\partial\vb{a}}{\partial\vb{q}} = -\vb{M}(\vb{q})^{-1}\,\frac{\partial\vb{\tau}}{\partial\vb{q}}\Big|_{\vb{a}=\vb{a}^*}, \qquad
  \frac{\partial\vb{a}}{\partial\vb{v}} = -\vb{M}(\vb{q})^{-1}\,\frac{\partial\vb{\tau}}{\partial\vb{v}}\Big|_{\vb{a}=\vb{a}^*}.
  \label{eq:ext-dense-aba-chain}
\end{equation}

The derivative $\partial\vb{\tau}/\partial\vb{q}$ must be evaluated with $\vb{a}$ frozen at $\vb{a}^*$, since
\[
  \frac{\partial\vb{\tau}}{\partial q_k}\Big|_{\vb{a}=\vb{a}^*}
  = \frac{\partial\vb{h}(\vb{q},\vb{v})}{\partial q_k} + \frac{\partial\vb{M}(\vb{q})}{\partial q_k}\,\vb{a}^* .
\]
Evaluating it at $\vb{a}=\vb{0}$ silently drops the second term and gives wrong derivatives, even wrong signs, whenever the robot is accelerating.

The inverse $\vb{M}^{-1}$ does not require forming or factoring $\vb{M}$. Running ABA with zero velocity and gravity under a unit torque $\vb{e}_c$ returns column $c$ of $\vb{M}^{-1}$, so the retained factors $\{(\sv{U}_i,\vb{D}_i)\}$ yield the full inverse in $O(N_b n_v)$ (\textsc{Minv}~\citep{carpentier2018}). Articulus fuses primal ABA, the RNEA derivatives, and \textsc{Minv} so that kinematics and the articulated-inertia sweep each run once.

\paragraph{Sparsity-aware chain rule and dense fill-in.}
Naively multiplying $-\vb{M}^{-1}(\partial\vb{\tau}/\partial\vb{x})$ costs $O(n_v^3)$ flops, yet both operands have exploitable structure: column $c$ of $\partial\vb{\tau}/\partial\vb{x}$ is structurally nonzero only on rows $k \in \operatorname{anc}(c)\cup\operatorname{sub}(c)$ (the ancestor and subtree-descendant coordinates of $c$), and $\vb{M}^{-1}$ is symmetric so its column $(\vb{M}^{-1})_{:,k}$ equals the transpose of its contiguous row $(\vb{M}^{-1})_{k,:}$. Each output column is therefore a sparse linear combination of contiguous rows of $\vb{M}^{-1}$:
\begin{equation}
  \Bigl(\frac{\partial\vb{a}}{\partial\vb{x}}\Bigr)_{:,c}
  = -\sum_{k \in \operatorname{anc}(c)\cup\operatorname{sub}(c)}
     \Bigl(\frac{\partial\vb{\tau}}{\partial\vb{x}}\Bigr)_{k,c}\,\bigl((\vb{M}^{-1})_{k,:}\bigr)\T
  \qquad (\vb{x} \in \{\vb{q}, \vb{v}\}),
  \label{eq:ext-sparse-chain}
\end{equation}
where $\partial\vb{a}/\partial\vb{q}$ and $\partial\vb{a}/\partial\vb{v}$ share the cache loads of $(\vb{M}^{-1})_{k,:}$.

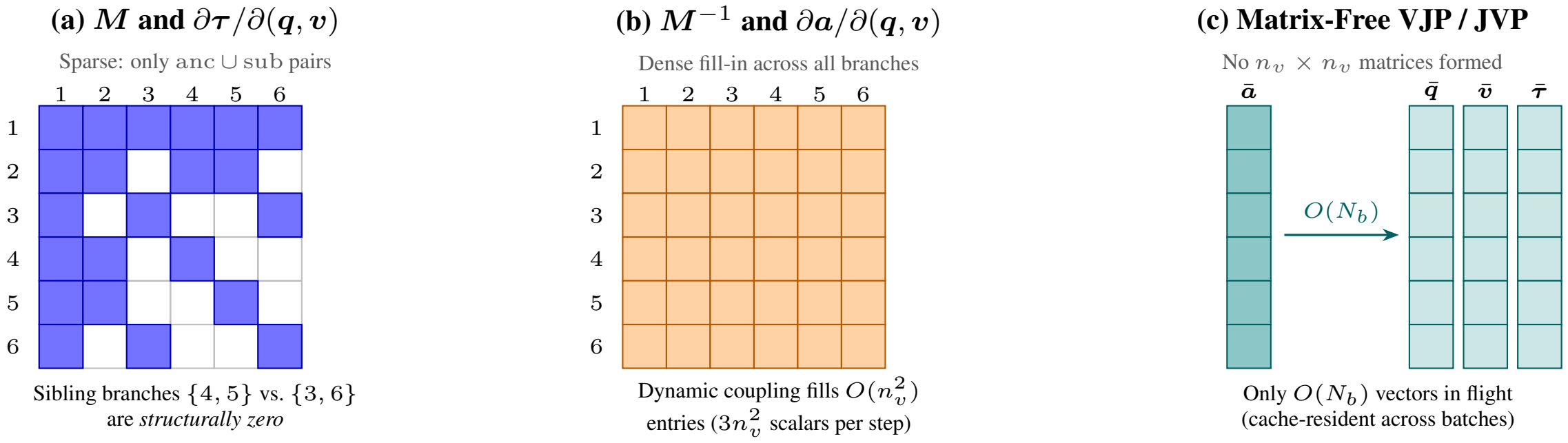
\begin{figure}[t]
\centering
\begin{tikzpicture}[font=\footnotesize]
  % Left matrix: M and dtau/dq sparsity for the 6-body branched tree of Fig. 1(a)
  % Tree: 1 -> {2 -> {4, 5}, 3 -> {6}}
  \node[font=\small\bfseries] at (1.5, 3.35) {(a) $\vb{M}$ and $\partial\vb{\tau}/\partial(\vb{q},\vb{v})$};
  \node[font=\scriptsize, black!65] at (1.5, 2.95) {Sparse: only $\operatorname{anc}\cup\operatorname{sub}$ pairs};
  \foreach \r in {1,...,6} {
    \node[font=\scriptsize] at (-0.25, 2.75 - 0.42*\r) {$\r$};
    \node[font=\scriptsize] at (-0.21 + 0.42*\r, 2.65) {$\r$};
  }
  % Draw grid and fill structurally nonzero pairs for tree 1->{2->{4,5}, 3->{6}}
  \foreach \r in {1,...,6} {
    \foreach \c in {1,...,6} {
      \draw[black!25] (-0.42 + 0.42*\c, 2.54 - 0.42*\r) rectangle ++(0.42, 0.42);
    }
  }
  \foreach \r/\c in {
    1/1,1/2,1/3,1/4,1/5,1/6,
    2/1,2/2,2/4,2/5,
    3/1,3/3,3/6,
    4/1,4/2,4/4,
    5/1,5/2,5/5,
    6/1,6/3,6/6
  } {
    \fill[blue!55!white, draw=blue!70!black] (-0.42 + 0.42*\c, 2.54 - 0.42*\r) rectangle ++(0.42, 0.42);
  }
  \node[font=\scriptsize, align=center] at (1.5, -0.35) {Sibling branches $\{4,5\}$ vs.\ $\{3,6\}$\\are \emph{structurally zero}};

  % Middle matrix: M^{-1} and da/dq dense fill-in
  \begin{scope}[xshift=5.6cm]
    \node[font=\small\bfseries] at (1.5, 3.35) {(b) $\vb{M}^{-1}$ and $\partial\vb{a}/\partial(\vb{q},\vb{v})$};
    \node[font=\scriptsize, black!65] at (1.5, 2.95) {Dense fill-in across all branches};
    \foreach \r in {1,...,6} {
      \node[font=\scriptsize] at (-0.25, 2.75 - 0.42*\r) {$\r$};
      \node[font=\scriptsize] at (-0.21 + 0.42*\r, 2.65) {$\r$};
    }
    \foreach \r in {1,...,6} {
      \foreach \c in {1,...,6} {
        \fill[orange!35!white, draw=orange!70!black] (-0.42 + 0.42*\c, 2.54 - 0.42*\r) rectangle ++(0.42, 0.42);
      }
    }
    \node[font=\scriptsize, align=center] at (1.5, -0.35) {Dynamic coupling fills $O(n_v^2)$\\entries ($3n_v^2$ scalars per step)};
  \end{scope}

  % Right: Matrix-free VJP/JVP vectors
  \begin{scope}[xshift=11.4cm]
    \node[font=\small\bfseries] at (1.3, 3.35) {(c) Matrix-Free VJP / JVP};
    \node[font=\scriptsize, black!65] at (1.3, 2.95) {No $n_v\times n_v$ matrices formed};
    % Input vector bar{a}
    \foreach \r in {1,...,6} {
      \fill[teal!45!white, draw=teal!75!black] (0.0, 2.54 - 0.42*\r) rectangle ++(0.42, 0.42);
    }
    \node[font=\scriptsize] at (0.21, 2.68) {$\bar{\vb{a}}$};
    \draw[-{Stealth[length=4.5pt]}, semithick, teal!75!black] (0.55, 1.3) -- node[above, font=\scriptsize] {$O(N_b)$} (1.65, 1.3);
    % Output vectors bar{q}, bar{v}, bar{tau}
    \foreach \col/\lbl in {0/$\bar{\vb{q}}$, 1/$\bar{\vb{v}}$, 2/$\bar{\vb{\tau}}$} {
      \node[font=\scriptsize] at (1.96 + 0.52*\col, 2.68) {\lbl};
      \foreach \r in {1,...,6} {
        \fill[teal!20!white, draw=teal!75!black] (1.75 + 0.52*\col, 2.54 - 0.42*\r) rectangle ++(0.42, 0.42);
      }
    }
    \node[font=\scriptsize, align=center] at (1.45, -0.35) {Only $O(N_b)$ vectors in flight\\(cache-resident across batches)};
  \end{scope}
\end{tikzpicture}
\caption{Sparsity and memory footprint on the 6-body branched tree of Figure~\ref{fig:planar-arm-tree}(a). (a)~$\vb{M}$ and $\partial\vb{\tau}/\partial(\vb{q},\vb{v})$ are structurally sparse between independent branches. (b)~Pass~3 of \textsc{Minv} couples all branches through shared ancestors, making $\vb{M}^{-1}$ and $\partial\vb{a}/\partial(\vb{q},\vb{v})$ fully dense ($O(n_v^2)$ storage). (c)~Matrix-free JVPs/VJPs (Sections~\ref{sec:rnea-diff}--\ref{sec:aba-diff}) map $O(N_b)$ vectors directly without materializing any $n_v\times n_v$ matrix.}
\label{fig:structural-sparsity}
\end{figure}

Let $\mathrm{nnz}(\partial\vb{\tau}/\partial\vb{x})$ denote the number of structurally nonzero entries of $\partial\vb{\tau}/\partial\vb{x}$, which scales as $O(N_b\bar{d})$ for average ancestor depth $\bar{d}$ (and bounded joint dimensions). Evaluating Eq.~\eqref{eq:ext-sparse-chain} across all $n_v$ columns costs $O\bigl(n_v\,\mathrm{nnz}(\partial\vb{\tau}/\partial\vb{x})\bigr) = O(N_b n_v \bar{d})$ flops alongside $O(N_b n_v)$ for \textsc{Minv}. On branched robots such as fixed-base quadrupeds and humanoids, only $\approx 25\%$--$27\%$ of $\partial\vb{\tau}/\partial\vb{x}$ is structurally nonzero, cutting chain-rule arithmetic by $\approx 4\times$ relative to dense $O(n_v^3)$ multiplication (on a deep serial chain, $\bar{d} = \Theta(n_v)$ and the cost reverts to $O(N_b n_v^2)$). Even with this sparse chain rule, however, Figure~\ref{fig:structural-sparsity} shows that $\vb{M}^{-1}$ and $\partial\vb{a}/\partial(\vb{q},\vb{v})$ fill in densely across every dynamically coupled component (only independent fixed-base root branches remain block-diagonal). Materializing dense forward-dynamics Jacobians therefore still requires $\Theta(n_v^2)$ storage ($3n_v^2$ scalars per robot per step) and $O(N_b n_v \bar{d} + n_v^2)$ arithmetic, motivating the $O(N_b)$ matrix-free JVPs and VJPs of Sections~\ref{sec:rnea-diff}--\ref{sec:aba-diff}.

\noindent\emph{Companion guides:} The backend implementations are described in \href{https://lar.upatras.gr/articulus/articulus_implementation.pdf}{\emph{Implementation Guide}}~\citep{articulusimpl}, Sections~16~(CRBA), 18~(Inverse mass matrix), and~25~(Analytical derivatives, JVP, and VJP).

% =========================================================================
\section{Matrix-Free Inverse Dynamics Derivatives}
\label{sec:rnea-diff}
% =========================================================================

When an optimizer or learning loop requires only a directional sensitivity $\delta\vb{\tau}$ (JVP) or a scalar-loss pullback $(\bar{\vb{q}}, \bar{\vb{v}}, \bar{\vb{a}})$ (VJP), assembling $n_v \times n_v$ matrices is unnecessary. A joint perturbation $\delta\vb{q}_i$ changes the rigid transform between body $i$ and its parent $\pi(i)$; it therefore changes not only the body's velocity or wrench, but also how those quantities are expressed in the moving frame. Rather than derive a separate formula for every spatial quantity, we differentiate the common parent--child transport operation once in body-local coordinates and reuse it wherever it occurs in RNEA.

\subsection{Joint-Transport Differentials}
\label{sec:edge-lemma}

Every body-local kinematic and dynamic sweep transmits motions from parent to child via $\Ad{\vb{T}_i}$ and forces from child to parent via $\Ad{\vb{T}_i}\T$. Writing the joint-$i$ right-trivialized pose perturbation twist as $\vb{\xi}_i := \sv{S}_i\delta\vb{q}_i \in \R^6$, every configuration derivative in RNEA-JVP and RNEA-VJP follows from one elementary lemma.

\begin{lemma}[Local-Frame Transport Identities]
\label{lem:edge}
For a $\vb{q}_i$-independent parent-frame spatial motion $\sv{V} \in \mathsf{M}^6$ and child-frame spatial force $\sv{F} \in \mathsf{F}^6$, the first-order differentials of motion and force transport across joint $i$ are
\begin{align}
  \delta(\Ad{\vb{T}_i}\sv{V}) &= \Ad{\vb{T}_i}\delta\sv{V} - \vb{\xi}_i \times (\Ad{\vb{T}_i}\sv{V}), \label{eq:ext-edge-motion}\\
  \delta(\Ad{\vb{T}_i}\T\sv{F}) &= \Ad{\vb{T}_i}\T(\delta\sv{F} + \vb{\xi}_i \times^* \sv{F}). \label{eq:ext-edge-force}
\end{align}
Moreover, pairing either transport with an output cotangent $\bar{\sv{Z}}$ yields one unified configuration-cotangent pullback:
\begin{equation}
  \bar{\vb{q}}_i \mathrel{+}= -\sv{S}_i\T(\sv{W} \times^* \sv{X}),
  \label{eq:ext-edge-vjp}
\end{equation}
where $(\sv{W},\sv{X}) = (\Ad{\vb{T}_i}\sv{V},\,\bar{\sv{Z}})$ for motion transport $\sv{Z}=\Ad{\vb{T}_i}\sv{V}$, and $(\sv{W},\sv{X}) = (\Ad{\vb{T}_i}\bar{\sv{Z}},\,\sv{F})$ for force transport $\sv{Z}=\Ad{\vb{T}_i}\T\sv{F}$.
\end{lemma}
\begin{proof}
Right-perturbing ${}^{\pi(i)}\vb{T}_i(\varepsilon) = {}^{\pi(i)}\vb{T}_i\,\Exp(\varepsilon\vb{\xi}_i)$ inverts to the child-frame transform $\vb{T}_i(\varepsilon) = \Exp(-\varepsilon\vb{\xi}_i)\,\vb{T}_i$. Differentiating the adjoint map gives $\frac{d}{d\varepsilon}\big|_0 \Ad{\Exp(-\varepsilon\vb{\xi}_i)} = -[\vb{\xi}_i]_\times$, so applying the product rule to $\Ad{\vb{T}_i(\varepsilon)}\sv{V}(\varepsilon)$ proves Eq.~\eqref{eq:ext-edge-motion}.

For Eq.~\eqref{eq:ext-edge-force}, differentiate the power-preservation identity $\sv{V}\T(\Ad{\vb{T}_i}\T\sv{F}) = (\Ad{\vb{T}_i}\sv{V})\T\sv{F}$ for an arbitrary constant motion $\sv{V}$ ($\delta\sv{V}=\vb{0}$) and substitute Eq.~\eqref{eq:ext-edge-motion} and power duality (Eq.~\eqref{eq:ext-duality}):
\begin{align*}
  \sv{V}\T\delta(\Ad{\vb{T}_i}\T\sv{F})
  &= \bigl(-\vb{\xi}_i\times(\Ad{\vb{T}_i}\sv{V})\bigr)\T\sv{F} + (\Ad{\vb{T}_i}\sv{V})\T\delta\sv{F} \\
  &= (\Ad{\vb{T}_i}\sv{V})\T(\vb{\xi}_i\times^*\sv{F}) + (\Ad{\vb{T}_i}\sv{V})\T\delta\sv{F}
   = \sv{V}\T\Ad{\vb{T}_i}\T(\delta\sv{F} + \vb{\xi}_i\times^*\sv{F}).
\end{align*}
Since $\sv{V}$ is arbitrary, Eq.~\eqref{eq:ext-edge-force} holds.

Finally, for the reverse pullback (Eq.~\eqref{eq:ext-edge-vjp}):
\begin{itemize}[leftmargin=1.8em,itemsep=2pt]
  \item \emph{Motion transport} ($\sv{Z} = \Ad{\vb{T}_i}\sv{V}$, $\bar{\sv{Z}} \in \mathsf{F}^6$): Set $\sv{W} := \Ad{\vb{T}_i}\sv{V}$ and $\sv{X} := \bar{\sv{Z}}$. Using antisymmetry $\vb{\xi}_i\times\sv{W} = -\sv{W}\times\vb{\xi}_i$ and Eq.~\eqref{eq:ext-duality}, the configuration term pairs as
  \[
    \bar{\sv{Z}}\T(-\vb{\xi}_i\times\sv{W}) = (\sv{W}\times\vb{\xi}_i)\T\sv{X} = -\vb{\xi}_i\T(\sv{W}\times^*\sv{X}) = \delta\vb{q}_i\T\bigl[-\sv{S}_i\T(\sv{W}\times^*\sv{X})\bigr].
  \]
  \item \emph{Force transport} ($\sv{Z} = \Ad{\vb{T}_i}\T\sv{F}$, $\bar{\sv{Z}} \in \mathsf{M}^6$): Set $\sv{W} := \Ad{\vb{T}_i}\bar{\sv{Z}}$ and $\sv{X} := \sv{F}$. Then
  \[
    \bar{\sv{Z}}\T\Ad{\vb{T}_i}\T(\vb{\xi}_i\times^*\sv{F})
    = \sv{W}\T(\vb{\xi}_i\times^*\sv{X})
    = -(\vb{\xi}_i\times\sv{W})\T\sv{X}
    = -\vb{\xi}_i\T(\sv{W}\times^*\sv{X})
    = \delta\vb{q}_i\T\bigl[-\sv{S}_i\T(\sv{W}\times^*\sv{X})\bigr].
  \]
\end{itemize}
Both transport maps produce the exact same formula (Eq.~\eqref{eq:ext-edge-vjp}), completing the proof.
\end{proof}

\subsection{Forward Mode: RNEA-JVP}
\label{sec:rnea-jvp}

Applying Lemma~\ref{lem:edge} and bilinearity of $\times$ and $\times^*$ directly to each primal assignment of RNEA (Algorithm~\ref{alg:primal-rnea}) produces a tangent companion along the exact same two passes:
\begin{align}
  \delta\sv{V}_i &= \Ad{\vb{T}_i}\delta\sv{V}_{\pi(i)} - \vb{\xi}_i\times\sv{V}_i^{\mathrm{p}} + \sv{S}_i\delta\vb{v}_i, \label{eq:ext-rnea-jvp-v}\\
  \delta\sv{A}_i &= \Ad{\vb{T}_i}\delta\sv{A}_{\pi(i)} - \vb{\xi}_i\times\sv{A}_i^{\mathrm{p}} + \sv{S}_i\delta\vb{a}_i + \delta\sv{V}_i\times\sv{V}_{J,i} + \sv{V}_i\times(\sv{S}_i\delta\vb{v}_i), \label{eq:ext-rnea-jvp-a}\\
  \delta\sv{F}_i &= \sv{I}_i\delta\sv{A}_i + \delta\sv{V}_i\times^*(\sv{I}_i\sv{V}_i) + \sv{V}_i\times^*(\sv{I}_i\delta\sv{V}_i) - \delta\sv{F}_i^{\mathrm{ext}}, \label{eq:ext-rnea-jvp-f}
\end{align}
with $\delta\sv{V}_0 = \delta\sv{A}_0 = \vb{0}$ (unless gravity itself is perturbed). In the backward pass ($i = N_b \to 1$),
\begin{equation}
  \delta\vb{\tau}_i = \sv{S}_i\T\delta\sv{F}_i + \vb{A}_i\delta\vb{a}_i + \bigl(\vb{D}_{\mathrm{damp},i} + \tfrac{\partial\vb{\tau}_i^{\mathrm{fric}}}{\partial\vb{v}_i}\bigr)\delta\vb{v}_i,
  \qquad
  \delta\sv{F}_{\pi(i)} \mathrel{+}= \Ad{\vb{T}_i}\T(\delta\sv{F}_i + \vb{\xi}_i\times^*\sv{F}_i),
  \label{eq:ext-rnea-jvp-bwd}
\end{equation}
where $\sv{F}_i$ is the \emph{accumulated subtree force} of body $i$ from the primal backward pass. Algorithm~\ref{alg:rnea-jvp} summarizes the full $O(N_b)$ procedure.

\begin{algorithm}[t]
\caption{Matrix-Free \textsc{RNEA-JVP} in $O(N_b)$}
\label{alg:rnea-jvp}
\begin{algorithmic}[1]
\small
\REQUIRE Primal RNEA quantities $\{\vb{T}_i, \sv{V}_i, \sv{V}_i^{\mathrm{p}}, \sv{V}_{J,i}, \sv{A}_i^{\mathrm{p}}, \text{subtree }\sv{F}_i\}$, tangents $(\delta\vb{q},\delta\vb{v},\delta\vb{a},\delta\sv{F}^{\mathrm{ext}})$.
\STATE Set $\delta\sv{V}_0 \leftarrow \vb{0}$, $\delta\sv{A}_0 \leftarrow \vb{0}$.
\FOR{$i = 1, \dots, N_b$}
  \STATE $\vb{\xi}_i \leftarrow \sv{S}_i\delta\vb{q}_i$.
  \STATE $\delta\sv{V}_i \leftarrow \Ad{\vb{T}_i}\delta\sv{V}_{\pi(i)} - \vb{\xi}_i\times\sv{V}_i^{\mathrm{p}} + \sv{S}_i\delta\vb{v}_i$.
  \STATE $\delta\sv{A}_i \leftarrow \Ad{\vb{T}_i}\delta\sv{A}_{\pi(i)} - \vb{\xi}_i\times\sv{A}_i^{\mathrm{p}} + \sv{S}_i\delta\vb{a}_i + \delta\sv{V}_i\times\sv{V}_{J,i} + \sv{V}_i\times(\sv{S}_i\delta\vb{v}_i)$.
  \STATE $\delta\sv{F}_i \leftarrow \sv{I}_i\delta\sv{A}_i + \delta\sv{V}_i\times^*(\sv{I}_i\sv{V}_i) + \sv{V}_i\times^*(\sv{I}_i\delta\sv{V}_i) - \delta\sv{F}_i^{\mathrm{ext}}$.
\ENDFOR
\FOR{$i = N_b, \dots, 1$}
  \STATE $\delta\vb{\tau}_i \leftarrow \sv{S}_i\T\delta\sv{F}_i + \vb{A}_i\delta\vb{a}_i + \bigl(\vb{D}_{\mathrm{damp},i} + \partial\vb{\tau}_i^{\mathrm{fric}}/\partial\vb{v}_i\bigr)\delta\vb{v}_i$.
  \IF{$\pi(i) > 0$}
    \STATE $\delta\sv{F}_{\pi(i)} \mathrel{+}= \Ad{\vb{T}_i}\T(\delta\sv{F}_i + \vb{\xi}_i\times^*\sv{F}_i)$.
  \ENDIF
\ENDFOR
\RETURN $\delta\vb{\tau}$.
\end{algorithmic}
\end{algorithm}

\begin{examplebox}[Planar 3R Elbow-Wrist Arm: Forward-Mode RNEA-JVP]
\begin{minipage}{\linewidth}
Evaluate Algorithm~\ref{alg:rnea-jvp} on the planar 3R arm of Section~\ref{sec:tut-lie} at the moving Z-pose $\vb{v}=(1,1,1)\T$, $\vb{a}=\vb{0}$ (primal $\vb{\tau} = (27.43,\,8.905,\,2.905)\T$, with Coriolis, centrifugal, and gravity terms all active) along the mixed tangent $(\delta\vb{q},\,\delta\vb{v},\,\delta\vb{a}) = (\vb{e}_1,\,\vb{e}_2,\,\vb{e}_3)$.
\exfig{%
\begin{tikzpicture}[
  font=\scriptsize,
  link/.style={fill=black!6, draw=black!85, line width=0.75pt, rounded corners=2.7pt},
  vel/.style={-{Stealth[length=3.0pt]}, thin, black!45},
  jvp/.style={-{Stealth[length=3.4pt]}, semithick, blue!72!black},
  cnode/.style={rectangle, rounded corners=2pt, draw=black!65, fill=black!3, minimum width=44pt, minimum height=17pt, inner sep=2.5pt, align=center, font=\scriptsize}
]
  % --- Panel (i): Moving 3R Arm with Translucent delta q_1 & Tangent Seeds ---
  \node[font=\scriptsize\bfseries] at (2.75, 3.08) {(i) Moving $\vb{v}=(1,1,1)$ \& JVP Tangent Seeds};
  \coordinate (A1) at (1.20, 0.55);
  \coordinate (A2) at (2.85, 0.55);
  \coordinate (A3) at (2.85, 2.20);
  \coordinate (AT) at (4.50, 2.20);

  % Translucent shaded base perturbation delta q_1 = 1
  \coordinate (P2) at ($(A1) + (11:1.65)$);
  \coordinate (P3) at ($(P2) + (101:1.65)$);
  \coordinate (PT) at ($(P3) + (11:1.65)$);
  \ghostarm{blue}{A1}{P2}{P3}{PT}

  \fill[pattern=north east lines, pattern color=black!40] (0.85, 0.06) rectangle (1.55, 0.21);
  \draw[black!85, semithick] (0.80, 0.21) -- (1.60, 0.21);
  \draw[fill=black!7, draw=black!85, thin] (1.00, 0.21) -- (1.12, 0.55) -- (1.28, 0.55) -- (1.40, 0.21) -- cycle;

  \draw[link] ([xshift=-2.6pt,yshift=-2.6pt]A1) rectangle ([xshift=2.6pt,yshift=2.6pt]A2);
  \draw[link] ([xshift=-2.6pt,yshift=-2.6pt]A2) rectangle ([xshift=2.6pt,yshift=2.6pt]A3);
  \draw[link] ([xshift=-2.6pt,yshift=-2.6pt]A3) rectangle ([xshift=2.6pt,yshift=2.6pt]AT);

  % Active CCW velocities
  \draw[vel] ([shift=(-15:0.25cm)]A1) arc (-15:95:0.25cm);
  \draw[vel] ([shift=(-15:0.25cm)]A2) arc (-15:85:0.25cm);
  \draw[vel] ([shift=(120:0.25cm)]A3) arc (120:230:0.25cm);

  % Distinct JVP tangent seeds at J1, J2, J3
  \draw[jvp] ([shift=(-35:0.38cm)]A1) arc (-35:125:0.38cm);
  \node[blue!72!black, font=\scriptsize\bfseries, anchor=east] at (0.82, 0.90) {$\delta q_1{=}1$};
  \draw[jvp] ([shift=(-25:0.38cm)]A2) arc (-25:70:0.38cm);
  \node[blue!72!black, font=\scriptsize\bfseries, anchor=west] at (3.25, 0.65) {$\delta v_2{=}1$};
  \draw[jvp] ([shift=(105:0.38cm)]A3) arc (105:245:0.38cm);
  \node[blue!72!black, font=\scriptsize\bfseries, anchor=east] at (2.44, 2.28) {$\delta a_3{=}1$};

  \node[black!58, font=\tiny, align=left] at (4.10, 1.45) {$v_1{=}v_2{=}v_3{=}1$\\[-1pt](Coriolis active)};

  \foreach \p in {A1, A2, A3} {\fill[white, draw=black!85, semithick] (\p) circle (2.7pt); \fill[black!85] (\p) circle (0.9pt);}
  \comdot{2.025, 0.55} \comdot{2.85, 1.375} \comdot{3.675, 2.20}
  \fill[black!85] (AT) circle (1.7pt);

  % Divider
  \draw[black!18, semithick] (5.58, -0.26) -- (5.58, 3.22);

  % --- Panel (ii): Two-Pass RNEA-JVP Flow on 1 <-> 2 <-> 3 ---
  \node[font=\scriptsize\bfseries] at (9.45, 3.08) {(ii) Two-Pass Tangent Flow on $1 \leftrightarrow 2 \leftrightarrow 3$};

  \node[cnode, draw=blue!65!black, fill=blue!5] (j1) at (6.72, 1.50) {\textbf{Body 1}\\$\delta\tau_1{=}-18.88$};
  \node[cnode] (j2) at (9.45, 1.50) {\textbf{Body 2}\\$\delta\tau_2{=}-13.38$};
  \node[cnode] (j3) at (12.18, 1.50) {\textbf{Body 3}\\$\delta\tau_3{=}-1.67$};

  % Pass 1: Root -> Leaves (top)
  \draw[-{Stealth[length=3.5pt]}, semithick, blue!70!black] (j1.north east) to[bend left=20] node[above=1pt, font=\tiny, blue!70!black] {$\Ad{\vb{T}_2}(\delta\sv{V}_1,\delta\sv{A}_1)$} (j2.north west);
  \draw[-{Stealth[length=3.5pt]}, semithick, blue!70!black] (j2.north east) to[bend left=20] node[above=1pt, font=\tiny, blue!70!black] {$\Ad{\vb{T}_3}(\delta\sv{V}_2,\delta\sv{A}_2)$} (j3.north west);
  \node[blue!70!black, font=\tiny\bfseries] at (9.45, 2.72) {Pass 1 ($1\!\to\!3$): $-\vb{\xi}_1{\times}\sv{A}_1^{\mathrm{p}}=(0;9.81,0)$ tilts gravity into link~1};

  % Pass 2: Leaves -> Root (bottom)
  \draw[-{Stealth[length=3.5pt]}, semithick, teal!70!black] (j3.south west) to[bend left=20] node[below=1pt, font=\tiny, teal!70!black] {$\Ad{\vb{T}_3}\T\delta\sv{F}_3$} (j2.south east);
  \draw[-{Stealth[length=3.5pt]}, semithick, teal!70!black] (j2.south west) to[bend left=20] node[below=1pt, font=\tiny, teal!70!black] {$\Ad{\vb{T}_2}\T\delta\sv{F}_2$} (j1.south east);
  \node[teal!70!black, font=\tiny\bfseries] at (9.45, 0.28) {Pass 2 ($3\!\to\!1$): transport $\delta\sv{F}_i + \vb{\xi}_i{\times^*}\sv{F}_i$, project $\delta\tau_i = \sv{S}_i\T\delta\sv{F}_i$};

  \node[blue!72!black, font=\scriptsize] at (9.45, -0.14) {Output tangent:\; $\delta\vb{\tau} = (-18.8817,\,-13.3817,\,-1.6667)$ in $O(N_b)$};
\end{tikzpicture}}
\end{minipage}
\byhand{rneajvp}{RNEA-JVP by hand, continuing Listing~\ref{lst:aba}, and with Articulus.}{lst:rnea-jvp}
\noindent Listing~\ref{lst:rnea-jvp} prints $\delta\vb{\tau} = (-18.8817,\,-13.3817,\,-1.6667)\T$ without assembling any $3\times 3$ Jacobian. The two \texttt{xi} terms and the \texttt{crf(S*dq[i]) @ F[i]} term are the motion and force rules of Lemma~\ref{lem:edge}; everything else is the product rule. At the root, $\vb{\xi}_1\times\sv{A}_1^{\mathrm{p}}$ is nonzero even though the base does not move, because $\sv{A}_1^{\mathrm{p}}$ carries gravity. See also the \href{https://lar.upatras.gr/articulus/mathematics/jvp/}{online course}.
\end{examplebox}

\subsection{Reverse Mode: RNEA-VJP via Adjoint Pairing}
\label{sec:rnea-vjp}

In robot learning and optimal control, we typically differentiate a scalar loss $\mathcal{L}(\vb{\tau})$ with incoming torque gradient $\bar{\vb{\tau}} := \nabla_{\vb{\tau}}\mathcal{L} \in \R^{n_v}$. Rather than forming dense Jacobians $\partial\vb{\tau}/\partial(\vb{q},\vb{v},\vb{a})$ and multiplying by $\bar{\vb{\tau}}\T$, reverse-mode \textsc{RNEA-VJP} seeks the input cotangents $(\bar{\vb{q}}, \bar{\vb{v}}, \bar{\vb{a}}, \bar{\sv{F}}^{\mathrm{ext}})$ satisfying the adjoint pairing identity (Eq.~\eqref{eq:ext-adjoint-pairing}):
\begin{equation}
  \delta\mathcal{L}
  = \bar{\vb{\tau}}\T \delta\vb{\tau}
  = \bar{\vb{q}}\T\delta\vb{q} + \bar{\vb{v}}\T\delta\vb{v} + \bar{\vb{a}}\T\delta\vb{a} + \sum_{i=1}^{N_b} (\bar{\sv{F}}_i^{\mathrm{ext}})\T \delta\sv{F}_i^{\mathrm{ext}}
  \label{eq:ext-rnea-vjp-goal}
\end{equation}
for every forward tangent $(\delta\vb{q}, \delta\vb{v}, \delta\vb{a}, \delta\sv{F}^{\mathrm{ext}})$ propagated by Eqs.~\eqref{eq:ext-rnea-jvp-v}--\eqref{eq:ext-rnea-jvp-bwd}.

\begin{figure}[H]
\centering
\begin{tikzpicture}[
  scale=0.88, transform shape,
  font=\footnotesize,
  sbox/.style={draw=black!65, rounded corners=3pt, align=center, inner sep=4pt, minimum height=24pt, text width=4.8cm},
  fwd/.style={sbox, fill=blue!8, draw=blue!60!black},
  rev/.style={sbox, fill=orange!10, draw=orange!70!black},
  qbox/.style={draw=teal!65!black, fill=teal!8, rounded corners=2pt, font=\scriptsize, inner sep=3pt, align=center},
  arr/.style={-{Stealth[length=4.5pt]}, semithick}
]
  \node[font=\small\bfseries, blue!70!black] at (-3.8, 2.35) {Primal RNEA \& RNEA-JVP};
  \node[font=\small\bfseries, orange!75!black] at (3.8, 2.35) {Reverse RNEA-VJP (Flipped Sweeps)};

  \node[fwd] (p1) at (-3.8, 1.45) {\textbf{1. Velocity broadcast} ($1\!\to\!N_b$)\\$\sv{V}_i = \Ad{\vb{T}_i}\sv{V}_{\pi(i)} + \sv{S}_i\vb{v}_i$};
  \node[fwd] (p2) at (-3.8, 0.15) {\textbf{2. Accel \& body wrench} ($1\!\to\!N_b$)\\$\sv{A}_i, \sv{F}_i = \sv{I}_i\sv{A}_i + \sv{V}_i\times^*(\sv{I}_i\sv{V}_i) - \sv{F}_i^{\mathrm{ext}}$};
  \node[fwd] (p3) at (-3.8, -1.15) {\textbf{3. Subtree force reduction} ($N_b\!\to\!1$)\\$\sv{F}_{\pi(i)} \mathrel{+}= \Ad{\vb{T}_i}\T\sv{F}_i$, \; $\vb{\tau}_i = \sv{S}_i\T\sv{F}_i$};

  \node[rev] (r3) at (3.8, -1.15) {\textbf{1. Force cotangent broadcast} ($1\!\to\!N_b$)\\$\bar{\sv{F}}_i \mathrel{+}= \sv{S}_i\bar{\vb{\tau}}_i + \Ad{\vb{T}_i}\bar{\sv{F}}_{\pi(i)}$ (motion-typed)};
  \node[rev] (r2) at (3.8, 0.15) {\textbf{2. Accel \& bias reduction} ($N_b\!\to\!1$)\\$\bar{\sv{A}}_{\pi(i)} \mathrel{+}= \Ad{\vb{T}_i}\T\bar{\sv{A}}_i$, \; $\bar{\vb{a}}_i \mathrel{+}= \sv{S}_i\T\bar{\sv{A}}_i$};
  \node[rev] (r1) at (3.8, 1.45) {\textbf{3. Velocity reduction} ($N_b\!\to\!1$)\\$\bar{\sv{V}}_{\pi(i)} \mathrel{+}= \Ad{\vb{T}_i}\T\bar{\sv{V}}_i$, \; $\bar{\vb{v}}_i \mathrel{+}= \sv{S}_i\T\bar{\sv{V}}_i$};

  \node[qbox] (q3) at (0.0, -1.15) {Lemma~\ref{lem:edge}:\\$(\sv{W}_i,\sv{F}_i)\!\to\!\bar{\vb{q}}_i$};
  \node[qbox] (q2) at (0.0, 0.15) {Lemma~\ref{lem:edge}:\\$(\sv{A}_i^{\mathrm{p}},\bar{\sv{A}}_i)\!\to\!\bar{\vb{q}}_i$};
  \node[qbox] (q1) at (0.0, 1.45) {Lemma~\ref{lem:edge}:\\$(\sv{V}_i^{\mathrm{p}},\bar{\sv{V}}_i)\!\to\!\bar{\vb{q}}_i$};

  \draw[arr, blue!70!black] (p1) -- (p2);
  \draw[arr, blue!70!black] (p2) -- (p3);
  \draw[arr, orange!75!black] (r3) -- (r2);
  \draw[arr, orange!75!black] (r2) -- (r1);
  \draw[arr, teal!65!black, dashed] (p3.east) -- (q3.west);
  \draw[arr, teal!65!black, dashed] (q3.east) -- (r3.west);
  \draw[arr, teal!65!black, dashed] (p2.east) -- (q2.west);
  \draw[arr, teal!65!black, dashed] (q2.east) -- (r2.west);
  \draw[arr, teal!65!black, dashed] (p1.east) -- (q1.west);
  \draw[arr, teal!65!black, dashed] (q1.east) -- (r1.west);
\end{tikzpicture}
\caption{Sweep-direction duality between primal RNEA / RNEA-JVP and reverse-mode RNEA-VJP. Every broadcast ($1\to N_b$) reverses into a reduction ($N_b\to 1$), every reduction reverses into a broadcast, and all three joint-transport pullbacks invoke the single unified formula of Lemma~\ref{lem:edge}.}
\label{fig:rnea-vjp-reversal}
\end{figure}
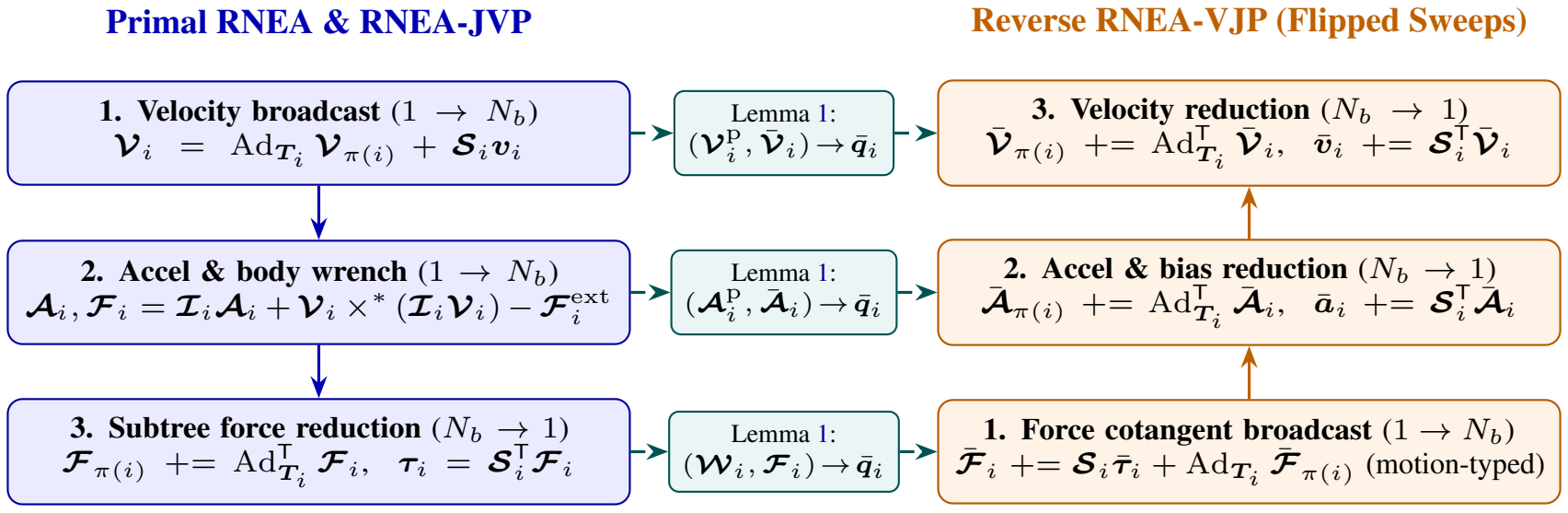

Two structural dualities govern the reverse sweeps (Figure~\ref{fig:rnea-vjp-reversal}):
\begin{itemize}[leftmargin=1.8em,itemsep=2pt]
  \item \textbf{Dual spatial types (motion $\leftrightarrow$ force):} Because every intermediate cotangent pairs with a forward tangent to form a scalar contribution to $\delta\mathcal{L}$, spatial types flip: force tangents $\delta\sv{F}_i \in \mathsf{F}^6$ pair with \emph{motion-typed} cotangents $\bar{\sv{F}}_i \in \mathsf{M}^6$, whereas motion tangents $\delta\sv{A}_i, \delta\sv{V}_i \in \mathsf{M}^6$ pair with \emph{force-typed} cotangents $\bar{\sv{A}}_i, \bar{\sv{V}}_i \in \mathsf{F}^6$.
  \item \textbf{Reversed traversal order (broadcast $\leftrightarrow$ reduction):} Every primal pass is either a \emph{broadcast} (root $\to$ leaves, where each child reads its parent) or a \emph{reduction} (leaves $\to$ root, where each parent accumulates from its children). Reversing an assignment flips its traversal direction so each cotangent is fully accumulated before it is read: the primal force reduction ($N_b\to 1$) reverses to a root-to-leaves broadcast ($1\to N_b$) of $\bar{\sv{F}}_i$, whereas the primal acceleration and velocity broadcasts ($1\to N_b$) reverse to leaves-to-root reductions ($N_b\to 1$) of $\bar{\sv{A}}_i$ and $\bar{\sv{V}}_i$.
\end{itemize}

Initializing all internal and output cotangents to zero, we walk backward through Eqs.~\eqref{eq:ext-rnea-jvp-bwd}--\eqref{eq:ext-rnea-jvp-v} and read off each adjoint update by inner-product pairing:
\begin{enumerate}[leftmargin=2em,itemsep=4pt]
  \item \textbf{Reverse torque projection and force accumulation ($i = 1 \to N_b$):}
  Pairing $\bar{\vb{\tau}}_i\T(\sv{S}_i\T\delta\sv{F}_i) = (\sv{S}_i\bar{\vb{\tau}}_i)\T\delta\sv{F}_i$ seeds $\bar{\sv{F}}_i \mathrel{+}= \sv{S}_i\bar{\vb{\tau}}_i$. Next, reversing the force transfer $\delta\sv{F}_{\pi(i)} \mathrel{+}= \Ad{\vb{T}_i}\T(\delta\sv{F}_i + \vb{\xi}_i\times^*\sv{F}_i)$ pairs parent cotangent $\bar{\sv{F}}_{\pi(i)}$ against the transferred tangent:
  \[
    \bar{\sv{F}}_{\pi(i)}\T \Ad{\vb{T}_i}\T(\delta\sv{F}_i + \vb{\xi}_i\times^*\sv{F}_i)
    = \underbrace{(\Ad{\vb{T}_i}\bar{\sv{F}}_{\pi(i)})}_{\displaystyle \sv{W}_i}\T \delta\sv{F}_i
    + \sv{W}_i\T(\vb{\xi}_i\times^*\sv{F}_i).
  \]
  Because $\bar{\sv{F}}_{\pi(i)}$ is motion-typed, $\sv{W}_i := \Ad{\vb{T}_i}\bar{\sv{F}}_{\pi(i)}$ transports it downward into child~$i$'s frame, updating $\bar{\sv{F}}_i \mathrel{+}= \sv{W}_i$, while the second term invokes Lemma~\ref{lem:edge} (Eq.~\eqref{eq:ext-edge-vjp}) with $(\sv{W}_i, \sv{F}_i)$:
  \begin{equation}
    \bar{\vb{q}}_i \mathrel{+}= -\sv{S}_i\T(\sv{W}_i \times^* \sv{F}_i).
  \end{equation}
  \item \textbf{Reverse body Newton-Euler equation (local to body $i$, right after $\bar{\sv{F}}_i$ is final):}
  Because $\bar{\sv{F}}_i$ receives no further contributions once body~$i$ is visited in Pass~1, we immediately pull $\bar{\sv{F}}_i$ back through Eq.~\eqref{eq:ext-rnea-jvp-f}. Let $\sv{H}_i := \sv{I}_i\sv{V}_i$ be body~$i$'s spatial momentum. Using symmetry $\sv{I}_i\T = \sv{I}_i$ and power duality (Eq.~\eqref{eq:ext-duality}):
  \begin{align*}
    \bar{\sv{F}}_i\T(\sv{I}_i\delta\sv{A}_i) &= (\sv{I}_i\bar{\sv{F}}_i)\T\delta\sv{A}_i,\\
    \bar{\sv{F}}_i\T(\delta\sv{V}_i\times^*\sv{H}_i) &= -(\delta\sv{V}_i\times\bar{\sv{F}}_i)\T\sv{H}_i = (\bar{\sv{F}}_i\times\delta\sv{V}_i)\T\sv{H}_i = -\delta\sv{V}_i\T(\bar{\sv{F}}_i\times^*\sv{H}_i),\\
    \bar{\sv{F}}_i\T\bigl(\sv{V}_i\times^*(\sv{I}_i\delta\sv{V}_i)\bigr) &= -(\sv{V}_i\times\bar{\sv{F}}_i)\T(\sv{I}_i\delta\sv{V}_i) = -\delta\sv{V}_i\T\sv{I}_i(\sv{V}_i\times\bar{\sv{F}}_i),
  \end{align*}
  and $-\bar{\sv{F}}_i\T\delta\sv{F}_i^{\mathrm{ext}}$ yields $\bar{\sv{F}}_i^{\mathrm{ext}} = -\bar{\sv{F}}_i$. Hence
  \begin{equation}
    \bar{\sv{A}}_i \mathrel{+}= \sv{I}_i\bar{\sv{F}}_i, \qquad
    \bar{\sv{V}}_i \mathrel{+}= -\bigl(\bar{\sv{F}}_i\times^*(\sv{I}_i\sv{V}_i)\bigr) - \sv{I}_i(\sv{V}_i\times\bar{\sv{F}}_i).
    \label{eq:ext-vjp-body}
  \end{equation}
  \item \textbf{Reverse acceleration and Coriolis bias ($i = N_b \to 1$):}
  In the first leaves-to-root reduction, $\bar{\sv{A}}_i$ has accumulated all descendant contributions before body~$i$ is processed. From Eq.~\eqref{eq:ext-rnea-jvp-a}, $\bar{\sv{A}}_i\T(\sv{S}_i\delta\vb{a}_i)$ gives $\bar{\vb{a}}_i \mathrel{+}= \sv{S}_i\T\bar{\sv{A}}_i$. For the two Coriolis terms, Eq.~\eqref{eq:ext-duality} gives
  \begin{align*}
    \bar{\sv{A}}_i\T(\delta\sv{V}_i\times\sv{V}_{J,i}) &= -(\sv{V}_{J,i}\times\delta\sv{V}_i)\T\bar{\sv{A}}_i = \delta\sv{V}_i\T(\sv{V}_{J,i}\times^*\bar{\sv{A}}_i),\\
    \bar{\sv{A}}_i\T\bigl(\sv{V}_i\times(\sv{S}_i\delta\vb{v}_i)\bigr) &= -(\sv{S}_i\delta\vb{v}_i)\T(\sv{V}_i\times^*\bar{\sv{A}}_i) = \delta\vb{v}_i\T\bigl[-\sv{S}_i\T(\sv{V}_i\times^*\bar{\sv{A}}_i)\bigr].
  \end{align*}
  Thus $\bar{\sv{V}}_i \mathrel{+}= \sv{V}_{J,i}\times^*\bar{\sv{A}}_i$ and $\bar{\vb{v}}_i \mathrel{+}= -\sv{S}_i\T(\sv{V}_i\times^*\bar{\sv{A}}_i)$. Reversing $\Ad{\vb{T}_i}\delta\sv{A}_{\pi(i)} - \vb{\xi}_i\times\sv{A}_i^{\mathrm{p}}$ always applies Lemma~\ref{lem:edge} with $(\sv{A}_i^{\mathrm{p}}, \bar{\sv{A}}_i)$---including at root joints $\pi(i) = 0$, because primal RNEA initializes $\sv{A}_0 = [\vb{0}\T, -\vb{g}_{\mathrm{grav}}\T]\T \neq \vb{0}$ so $\sv{A}_i^{\mathrm{p}} = \Ad{\vb{T}_i}\sv{A}_0$ depends on $\vb{q}_i$ under gravity---and propagates $\bar{\sv{A}}_{\pi(i)} \mathrel{+}= \Ad{\vb{T}_i}\T\bar{\sv{A}}_i$ whenever $\pi(i) > 0$.
  \item \textbf{Reverse velocity ($i = N_b \to 1$):}
  Running the velocity reduction as a second leaves-to-root pass guarantees that every Coriolis contribution $\sv{V}_{J,i}\times^*\bar{\sv{A}}_i$ from Step~3 has already landed in $\bar{\sv{V}}_i$. Reversing Eq.~\eqref{eq:ext-rnea-jvp-v} then gives $\bar{\vb{v}}_i \mathrel{+}= \sv{S}_i\T\bar{\sv{V}}_i$; for $\pi(i) > 0$ (since $\sv{V}_0 = \vb{0}$ implies $\sv{V}_i^{\mathrm{p}} = \vb{0}$ at root joints), it propagates $\bar{\sv{V}}_{\pi(i)} \mathrel{+}= \Ad{\vb{T}_i}\T\bar{\sv{V}}_i$ and applies Lemma~\ref{lem:edge} with $(\sv{V}_i^{\mathrm{p}}, \bar{\sv{V}}_i)$.
  \item \textbf{Reverse diagonal joint dynamics:} Add $\bar{\vb{a}}_i \mathrel{+}= \vb{A}_i\bar{\vb{\tau}}_i$ and $\bar{\vb{v}}_i \mathrel{+}= \bigl(\vb{D}_{\mathrm{damp},i} + \partial\vb{\tau}_i^{\mathrm{fric}}/\partial\vb{v}_i\bigr)\bar{\vb{\tau}}_i$.
\end{enumerate}
Table~\ref{tab:edge-instances} summarizes all three configuration pullbacks, Figure~\ref{fig:rnea-vjp-reversal} illustrates the forward/reverse sweep duality, and Algorithm~\ref{alg:rnea-vjp} gives the full $O(N_b)$ routine.

\begin{table}[t]
\centering
\caption{All three configuration-cotangent updates in RNEA-VJP are instances of Lemma~\ref{lem:edge}, Eq.~\eqref{eq:ext-edge-vjp}: $\bar{\vb{q}}_i \mathrel{+}= -\sv{S}_i\T(\sv{W}\times^*\sv{X})$.}
\label{tab:edge-instances}
\small
\begin{tabular}{@{}lcccc@{}}
\toprule
Primal RNEA Transport & Type & Reverse Sweep Order & $\sv{W}$ (motion-typed) & $\sv{X}$ (force-typed) \\
\midrule
Subtree force: $\sv{F}_{\pi(i)} \mathrel{+}= \Ad{\vb{T}_i}\T\sv{F}_i$ & Force & Root $\to$ leaves & $\Ad{\vb{T}_i}\bar{\sv{F}}_{\pi(i)}$ & $\sv{F}_i$ (subtree) \\
Acceleration: $\sv{A}_i^{\mathrm{p}} = \Ad{\vb{T}_i}\sv{A}_{\pi(i)}$ & Motion & Leaves $\to$ root & $\sv{A}_i^{\mathrm{p}}$ & $\bar{\sv{A}}_i$ \\
Velocity: $\sv{V}_i^{\mathrm{p}} = \Ad{\vb{T}_i}\sv{V}_{\pi(i)}$ & Motion & Leaves $\to$ root & $\sv{V}_i^{\mathrm{p}}$ & $\bar{\sv{V}}_i$ \\
\bottomrule
\end{tabular}
\end{table}

\begin{algorithm}[t]
\caption{Matrix-Free \textsc{RNEA-VJP} in $O(N_b)$}
\label{alg:rnea-vjp}
\begin{algorithmic}[1]
\small
\REQUIRE Primal RNEA quantities $\{\vb{T}_i, \sv{V}_i, \sv{V}_i^{\mathrm{p}}, \sv{V}_{J,i}, \sv{A}_i^{\mathrm{p}}, \text{subtree }\sv{F}_i\}$, output cotangent $\bar{\vb{\tau}}$.
\STATE Initialize $\bar{\sv{F}}_i, \bar{\sv{A}}_i, \bar{\sv{V}}_i \leftarrow \vb{0}$ and $\bar{\vb{q}}, \bar{\vb{v}}, \bar{\vb{a}} \leftarrow \vb{0}$.
\FOR{$i = 1, \dots, N_b$}
  \STATE $\bar{\sv{F}}_i \mathrel{+}= \sv{S}_i\bar{\vb{\tau}}_i$.
  \IF{$\pi(i) > 0$}
    \STATE $\sv{W}_i \leftarrow \Ad{\vb{T}_i}\bar{\sv{F}}_{\pi(i)}$, \; $\bar{\sv{F}}_i \mathrel{+}= \sv{W}_i$, \; $\bar{\vb{q}}_i \mathrel{+}= -\sv{S}_i\T(\sv{W}_i \times^* \sv{F}_i)$.
  \ENDIF
  \STATE $\bar{\sv{A}}_i \mathrel{+}= \sv{I}_i\bar{\sv{F}}_i$, \; $\bar{\sv{V}}_i \mathrel{+}= -(\bar{\sv{F}}_i\times^*(\sv{I}_i\sv{V}_i)) - \sv{I}_i(\sv{V}_i\times\bar{\sv{F}}_i)$, \; $\bar{\sv{F}}_i^{\mathrm{ext}} \leftarrow -\bar{\sv{F}}_i$.
\ENDFOR
\FOR{$i = N_b, \dots, 1$}
  \STATE $\bar{\vb{a}}_i \mathrel{+}= \sv{S}_i\T\bar{\sv{A}}_i + \vb{A}_i\bar{\vb{\tau}}_i$, \; $\bar{\sv{V}}_i \mathrel{+}= \sv{V}_{J,i}\times^*\bar{\sv{A}}_i$, \; $\bar{\vb{v}}_i \mathrel{+}= -\sv{S}_i\T(\sv{V}_i\times^*\bar{\sv{A}}_i) + \bigl(\vb{D}_{\mathrm{damp},i} + \partial\vb{\tau}_i^{\mathrm{fric}}/\partial\vb{v}_i\bigr)\bar{\vb{\tau}}_i$.
  \STATE $\bar{\vb{q}}_i \mathrel{+}= -\sv{S}_i\T(\sv{A}_i^{\mathrm{p}} \times^* \bar{\sv{A}}_i)$. \COMMENT{always computed, incl.\ root joints $\pi(i)=0$ since $\sv{A}_0 \neq \vb{0}$}
  \IF{$\pi(i) > 0$}
    \STATE $\bar{\sv{A}}_{\pi(i)} \mathrel{+}= \Ad{\vb{T}_i}\T\bar{\sv{A}}_i$.
  \ENDIF
\ENDFOR
\FOR{$i = N_b, \dots, 1$}
  \STATE $\bar{\vb{v}}_i \mathrel{+}= \sv{S}_i\T\bar{\sv{V}}_i$.
  \IF{$\pi(i) > 0$}
    \STATE $\bar{\sv{V}}_{\pi(i)} \mathrel{+}= \Ad{\vb{T}_i}\T\bar{\sv{V}}_i$, \; $\bar{\vb{q}}_i \mathrel{+}= -\sv{S}_i\T(\sv{V}_i^{\mathrm{p}} \times^* \bar{\sv{V}}_i)$.
  \ENDIF
\ENDFOR
\RETURN $(\bar{\vb{q}}, \bar{\vb{v}}, \bar{\vb{a}}, \bar{\sv{F}}^{\mathrm{ext}})$.
\end{algorithmic}
\end{algorithm}

\begin{examplebox}[Planar 3R Elbow-Wrist Arm: Reverse-Mode RNEA-VJP and Adjoint Check]
\begin{minipage}{\linewidth}
Continuing at the same moving Z-pose as Section~\ref{sec:rnea-jvp} ($\vb{v}=(1,1,1)\T$, $\vb{a}=\vb{0}$), evaluate Algorithm~\ref{alg:rnea-vjp} for output torque cotangent $\bar{\vb{\tau}}=(1,2,-1)\T$ and verify exact adjointness (Eq.~\eqref{eq:ext-rnea-vjp-goal}) against Section~\ref{sec:rnea-jvp}'s forward tangent $\delta\vb{\tau} = (-18.8817,\,-13.3817,\,-1.6667)\T$.
\exfig{%
\begin{tikzpicture}[
  font=\scriptsize,
  link/.style={fill=black!6, draw=black!85, line width=0.75pt, rounded corners=2.7pt},
  vel/.style={-{Stealth[length=3.0pt]}, thin, black!45},
  vjp/.style={-{Stealth[length=3.4pt]}, semithick, orange!85!black},
  cnode/.style={rectangle, rounded corners=2pt, draw=black!65, fill=black!3, minimum width=44pt, minimum height=17pt, inner sep=2.5pt, align=center, font=\scriptsize}
]
  % --- Panel (i): Moving 3R Arm with Output Torque Cotangent Seeds ---
  \node[font=\scriptsize\bfseries] at (2.75, 3.08) {(i) Output Cotangent Seeds $\bar{\vb{\tau}}=(1,2,-1)$};
  \coordinate (A1) at (1.25, 0.55);
  \coordinate (A2) at (2.90, 0.55);
  \coordinate (A3) at (2.90, 2.20);
  \coordinate (AT) at (4.55, 2.20);

  \fill[pattern=north east lines, pattern color=black!40] (0.90, 0.06) rectangle (1.60, 0.21);
  \draw[black!85, semithick] (0.85, 0.21) -- (1.65, 0.21);
  \draw[fill=black!7, draw=black!85, thin] (1.05, 0.21) -- (1.17, 0.55) -- (1.33, 0.55) -- (1.45, 0.21) -- cycle;

  \draw[link] ([xshift=-2.6pt,yshift=-2.6pt]A1) rectangle ([xshift=2.6pt,yshift=2.6pt]A2);
  \draw[link] ([xshift=-2.6pt,yshift=-2.6pt]A2) rectangle ([xshift=2.6pt,yshift=2.6pt]A3);
  \draw[link] ([xshift=-2.6pt,yshift=-2.6pt]A3) rectangle ([xshift=2.6pt,yshift=2.6pt]AT);

  % Active CCW velocities
  \draw[vel] ([shift=(-15:0.25cm)]A1) arc (-15:95:0.25cm);
  \draw[vel] ([shift=(-15:0.25cm)]A2) arc (-15:85:0.25cm);
  \draw[vel] ([shift=(120:0.25cm)]A3) arc (120:230:0.25cm);

  % VJP cotangent seeds at joints
  \draw[vjp] ([shift=(-35:0.38cm)]A1) arc (-35:125:0.38cm);
  \node[orange!85!black, font=\scriptsize\bfseries, anchor=east] at (0.86, 0.90) {$\bar{\tau}_1{=}1$};
  \draw[vjp] ([shift=(-25:0.38cm)]A2) arc (-25:70:0.38cm);
  \node[orange!85!black, font=\scriptsize\bfseries, anchor=west] at (3.30, 0.65) {$\bar{\tau}_2{=}2$};
  \draw[vjp] ([shift=(245:0.38cm)]A3) arc (245:105:0.38cm);
  \node[orange!85!black, font=\scriptsize\bfseries, anchor=east] at (2.48, 2.28) {$\bar{\tau}_3{=}-1$};

  \node[black!58, font=\tiny, align=left] at (4.10, 1.45) {$v_1{=}v_2{=}v_3{=}1$\\[-1pt](Coriolis active)};

  \foreach \p in {A1, A2, A3} {\fill[white, draw=black!85, semithick] (\p) circle (2.7pt); \fill[black!85] (\p) circle (0.9pt);}
  \comdot{2.075, 0.55} \comdot{2.90, 1.375} \comdot{3.725, 2.20}
  \fill[black!85] (AT) circle (1.7pt);

  % Divider
  \draw[black!18, semithick] (5.58, -0.26) -- (5.58, 3.22);

  % --- Panel (ii): Reversed Sweeps & Root Gravity Pullback on Chain ---
  \node[font=\scriptsize\bfseries] at (9.45, 3.08) {(ii) Reversed RNEA-VJP Sweeps \& Root Gravity Pullback};

  \node[cnode, draw=orange!70!black, fill=orange!6] (v1) at (6.72, 1.50) {\textbf{Body 1}\\$\bar{q}_1{=}-44.15$};
  \node[cnode] (v2) at (9.45, 1.50) {\textbf{Body 2}\\$\bar{q}_2{=}-47.65$};
  \node[cnode] (v3) at (12.18, 1.50) {\textbf{Body 3}\\$\bar{q}_3{=}-3.50$};

  % Force cotangent broadcast 1 -> 3 (top)
  \draw[-{Stealth[length=3.5pt]}, semithick, blue!70!black] (v1.north east) to[bend left=20] node[above=1pt, font=\tiny, blue!70!black] {$\Ad{\vb{T}_2}\bar{\sv{F}}_1$} (v2.north west);
  \draw[-{Stealth[length=3.5pt]}, semithick, blue!70!black] (v2.north east) to[bend left=20] node[above=1pt, font=\tiny, blue!70!black] {$\Ad{\vb{T}_3}\bar{\sv{F}}_2$} (v3.north west);
  \node[blue!70!black, font=\tiny\bfseries] at (9.45, 2.72) {Broadcast $\bar{\sv{F}}_i$ ($1\!\to\!3$): motion-typed, adds $\bar{q}_i^{(\sv{F})}$};

  % Accel/Vel cotangent reduction 3 -> 1 (bottom)
  \draw[-{Stealth[length=3.5pt]}, semithick, orange!85!black] (v3.south west) to[bend left=20] node[below=1pt, font=\tiny, orange!85!black] {$\Ad{\vb{T}_3}\T(\bar{\sv{A}}_3,\bar{\sv{V}}_3)$} (v2.south east);
  \draw[-{Stealth[length=3.5pt]}, semithick, orange!85!black] (v2.south west) to[bend left=20] node[below=1pt, font=\tiny, orange!85!black] {$\Ad{\vb{T}_2}\T(\bar{\sv{A}}_2,\bar{\sv{V}}_2)$} (v1.south east);
  \node[orange!85!black, font=\tiny\bfseries] at (9.45, 0.28) {Reduce $\bar{\sv{A}}_i,\bar{\sv{V}}_i$ ($3\!\to\!1$): root $\sv{A}_0\!\neq\!\vb{0} \implies \bar{q}_1^{(\sv{A})}{=}-44.145$};

  \node[teal!70!black, font=\scriptsize] at (9.45, -0.14) {Pairing (Eq.~\eqref{eq:ext-adjoint-pairing}):\; $\bar{\vb{\tau}}\T\delta\vb{\tau} = -43.9783 = \bar{\vb{q}}\T\delta\vb{q} + \bar{\vb{v}}\T\delta\vb{v} + \bar{\vb{a}}\T\delta\vb{a}$};
\end{tikzpicture}}
\end{minipage}
\byhand{rneavjp}{RNEA-VJP by hand, continuing Listing~\ref{lst:rnea-jvp}, and with Articulus. Passes~2 and~3 of Algorithm~\ref{alg:rnea-vjp} share one loop.}{lst:rnea-vjp}
\noindent Listing~\ref{lst:rnea-vjp} prints $\bar{\vb{q}} = (-44.145,\,-47.645,\,-3.5)\T$, $\bar{\vb{v}} = (8,\,-1,\,9)\T$, and $\bar{\vb{a}} = (8.5,\,5.1667,\,1.1667)\T$. The last assertion is the adjoint check of Eq.~\eqref{eq:ext-rnea-vjp-goal}: $\bar{\vb{\tau}}\T\delta\vb{\tau} = -43.9783 = \bar{\vb{q}}\T\delta\vb{q} + \bar{\vb{v}}\T\delta\vb{v} + \bar{\vb{a}}\T\delta\vb{a}$. It needs no finite differences, which makes it a good first test for any hand-written JVP/VJP pair. See also the \href{https://lar.upatras.gr/articulus/mathematics/vjp/}{online course}.
\end{examplebox}

\noindent\emph{Companion guides:} Assignment-by-assignment derivations and external-force derivatives appear in \href{https://lar.upatras.gr/articulus/articulus_math.pdf}{\emph{Mathematics and Algorithms}}~\citep{articulusmath}, Sections~23~(Differentials and joint transport) and~27~(RNEA derivatives); buffer-aliasing pitfalls and backend parity tests appear in \href{https://lar.upatras.gr/articulus/articulus_implementation.pdf}{\emph{Implementation Guide}}~\citep{articulusimpl}, Section~25~(Analytical derivatives, JVP, and VJP).

% =========================================================================
\section{Matrix-Free Forward Dynamics Derivatives}
\label{sec:aba-diff}
% =========================================================================

Differentiating forward dynamics $\vb{a}^* = \mathrm{ABA}(\vb{q},\vb{v},\vb{\tau})$ directly through ABA's articulated-inertia Schur complements is algebraically verbose and requires storing or recomputing intermediate articulated inertias. Instead, implicit differentiation of the inverse-dynamics equilibrium $\mathrm{RNEA}(\vb{q},\vb{v},\vb{a}^*) = \vb{\tau}$ reduces both modes to two paired $O(N_b)$ operations reusing primal ABA's retained factors $(\sv{U}_i,\vb{D}_i)$:
\emph{JVP} runs \textsc{RNEA-JVP} at frozen $\vb{a}^*$ followed by a matrix-free mass solve, while \emph{VJP} runs the same mass solve on $\bar{\vb{a}}$ followed by a negated \textsc{RNEA-VJP} pullback at $\vb{a}^*$.

\subsection{Implicit-Function Differentiation (ABA-JVP)}
\label{sec:aba-jvp}

We apply the same implicit-differentiation strategy used for dense ABA derivatives in Section~\ref{sec:dense-aba}, now in matrix-free form: rather than assembling full $n_v \times n_v$ Jacobians, we differentiate the equilibrium residual (Eq.~\eqref{eq:ext-dense-implicit}) directionally:
\begin{equation}
  \mathrm{RNEA}(\vb{q},\vb{v},\vb{a}^*) - \vb{\tau} = \vb{0},
  \qquad \text{at } \vb{a}^* = \mathrm{ABA}(\vb{q},\vb{v},\vb{\tau}).
  \label{eq:ext-aba-implicit}
\end{equation}
Perturbing $(\vb{q},\vb{v},\vb{\tau})$ along $(\delta\vb{q},\delta\vb{v},\delta\vb{\tau})$ forces the acceleration to shift by $\delta\vb{a}$ so that the total directional derivative vanishes:
\begin{equation}
  \underbrace{\frac{\partial\mathrm{RNEA}}{\partial\vb{q}}\Big|_{\vb{a}^*}\delta\vb{q}
  + \frac{\partial\mathrm{RNEA}}{\partial\vb{v}}\Big|_{\vb{a}^*}\delta\vb{v}}_{\displaystyle\vb{g}}
  + \underbrace{\frac{\partial\mathrm{RNEA}}{\partial\vb{a}}\Big|_{\vb{a}^*}}_{\displaystyle\vb{M}(\vb{q})}\delta\vb{a}
  - \delta\vb{\tau} = \vb{0}.
  \label{eq:ext-aba-total-diff}
\end{equation}
Because $\mathrm{RNEA}(\vb{q},\vb{v},\vb{a}) = \vb{M}(\vb{q})\vb{a} + \vb{h}(\vb{q},\vb{v})$ is affine in $\vb{a}$, its Jacobian with respect to $\vb{a}$ is the symmetric positive-definite mass matrix $\vb{M}(\vb{q}) \succ 0$. Meanwhile, the vector $\vb{g}$ is a single call to \textsc{RNEA-JVP} evaluated \emph{at the ABA solution $\vb{a}^*$} with $\delta\vb{a} = \vb{0}$. As in Section~\ref{sec:dense-aba}, holding $\vb{a}$ at $\vb{a}^*$ rather than $\vb{0}$ is what captures the mass-matrix variation $(\delta\vb{M})\vb{a}^*$. Isolating $\delta\vb{a}$ gives
\begin{equation}
  \vb{M}(\vb{q})\,\delta\vb{a} = \delta\vb{\tau} - \vb{g}, \qquad
  \vb{g} := \mathrm{RNEA\text{-}JVP}(\vb{q},\vb{v},\vb{a}^*;\,\delta\vb{q},\delta\vb{v},\vb{0}).
  \label{eq:ext-aba-jvp}
\end{equation}
Equation~\eqref{eq:ext-aba-jvp} reduces forward-dynamics directional differentiation to two matrix-free operations: one $O(N_b)$ call to \textsc{RNEA-JVP} (Algorithm~\ref{alg:rnea-jvp}) to form the right-hand side $\vb{r} = \delta\vb{\tau} - \vb{g}$, followed by a single linear solve $\vb{M}(\vb{q})\,\delta\vb{a} = \vb{r}$. Crucially, we never assemble or factor $\vb{M}(\vb{q})$ to perform this solve: Section~\ref{sec:mass-solve} shows how reusing primal ABA's cached factors $\{(\sv{U}_i, \vb{D}_i)\}$ solves $\vb{M}(\vb{q})\vb{z} = \vb{r}$ for any right-hand side in $O(N_b)$ via \textsc{MassSolve}.

\subsection{Reverse-Mode Implicit Differentiation (ABA-VJP)}
\label{sec:aba-vjp}

In reverse mode, suppose a downstream scalar loss $\mathcal{L}(\vb{a}^*)$ provides an incoming acceleration cotangent $\bar{\vb{a}} := \nabla_{\vb{a}^*}\mathcal{L} \in \R^{n_v}$. We seek input cotangents $(\bar{\vb{q}}, \bar{\vb{v}}, \bar{\vb{\tau}}, \bar{\sv{F}}^{\mathrm{ext}})$ satisfying the adjoint pairing identity (Eq.~\eqref{eq:ext-adjoint-pairing}):
\begin{equation}
  \delta\mathcal{L}
  = \bar{\vb{a}}\T\delta\vb{a}
  = \bar{\vb{q}}\T\delta\vb{q} + \bar{\vb{v}}\T\delta\vb{v} + \bar{\vb{\tau}}\T\delta\vb{\tau}
  + \sum_{i=1}^{N_b} (\bar{\sv{F}}_i^{\mathrm{ext}})\T \delta\sv{F}_i^{\mathrm{ext}}
  \label{eq:ext-aba-vjp-goal}
\end{equation}
for every forward tangent $(\delta\vb{q}, \delta\vb{v}, \delta\vb{\tau}, \delta\sv{F}^{\mathrm{ext}})$ satisfying Eq.~\eqref{eq:ext-aba-jvp}.

\paragraph{Step 1: Adjoint linear solve via mass-matrix symmetry.}
Substituting $\delta\vb{a} = \vb{M}(\vb{q})^{-1}(\delta\vb{\tau} - \vb{g})$ into Eq.~\eqref{eq:ext-aba-vjp-goal} and exploiting symmetry $\vb{M}(\vb{q})\T = \vb{M}(\vb{q})$ (so $(\vb{M}(\vb{q})^{-1})\T = \vb{M}(\vb{q})^{-1}$) moves $\vb{M}(\vb{q})^{-1}$ from the tangent onto the cotangent $\bar{\vb{a}}$:
\begin{equation}
  \bar{\vb{a}}\T\delta\vb{a}
  = \bar{\vb{a}}\T\vb{M}(\vb{q})^{-1}(\delta\vb{\tau} - \vb{g})
  = \underbrace{\bigl(\vb{M}(\vb{q})^{-1}\bar{\vb{a}}\bigr)\T}_{\displaystyle\vb{z}\T}\delta\vb{\tau} - \vb{z}\T\vb{g}.
  \label{eq:ext-aba-vjp-pair}
\end{equation}
Reading off the coefficient of $\delta\vb{\tau}$ immediately gives $\bar{\vb{\tau}} = \vb{z} := \vb{M}(\vb{q})^{-1}\bar{\vb{a}}$. Notice the exact order reversal relative to Eq.~\eqref{eq:ext-aba-jvp}: whereas ABA-JVP evaluates \textsc{RNEA-JVP} \emph{first} and solves with $\vb{M}(\vb{q})$ \emph{second}, ABA-VJP solves $\vb{M}(\vb{q})\vb{z} = \bar{\vb{a}}$ \emph{first} and pulls $\vb{z}$ back through RNEA \emph{second} (Figure~\ref{fig:aba-vjp-pipeline}).

\paragraph{Step 2: Pullback through frozen-$\vb{a}^*$ \textsc{RNEA-VJP}.}
Expanding $\vb{g} = \mathrm{RNEA\text{-}JVP}(\vb{q},\vb{v},\vb{a}^*;\,\delta\vb{q},\delta\vb{v},\vb{0},\delta\sv{F}^{\mathrm{ext}})$ in the remaining term $-\vb{z}\T\vb{g}$ gives
\begin{equation}
  -\vb{z}\T\vb{g}
  = -\vb{z}\T\left(
    \frac{\partial\mathrm{RNEA}}{\partial\vb{q}}\Big|_{\vb{a}^*}\delta\vb{q}
    + \frac{\partial\mathrm{RNEA}}{\partial\vb{v}}\Big|_{\vb{a}^*}\delta\vb{v}
    + \sum_{i=1}^{N_b}\frac{\partial\mathrm{RNEA}}{\partial\sv{F}_i^{\mathrm{ext}}}\Big|_{\vb{a}^*}\delta\sv{F}_i^{\mathrm{ext}}
  \right).
\end{equation}
By the RNEA adjoint identity (Eq.~\eqref{eq:ext-rnea-vjp-goal}), calling \textsc{RNEA-VJP} (Algorithm~\ref{alg:rnea-vjp}) at the frozen acceleration $\vb{a}^*$ with torque cotangent $\bar{\vb{\tau}}_{\mathrm{r}} = \vb{z}$ evaluates the exact inner product $\vb{z}\T\vb{g} = \bar{\vb{q}}_{\mathrm{r}}\T\delta\vb{q} + \bar{\vb{v}}_{\mathrm{r}}\T\delta\vb{v} + \sum_i (\bar{\sv{F}}_i^{\mathrm{ext,r}})\T\delta\sv{F}_i^{\mathrm{ext}}$. Negating these cotangents yields the complete $O(N_b)$ forward-dynamics pullback:
\begin{equation}
  \bar{\vb{\tau}} = \vb{z} := \vb{M}(\vb{q})^{-1}\bar{\vb{a}}, \qquad
  (\bar{\vb{q}}, \bar{\vb{v}}) = -\mathrm{RNEA\text{-}VJP}(\vb{q},\vb{v},\vb{a}^*;\,\bar{\vb{\tau}}=\vb{z}), \qquad
  \bar{\sv{F}}_i^{\mathrm{ext}} = -\bar{\sv{F}}_i^{\mathrm{ext,r}} = +\bar{\sv{F}}_i.
  \label{eq:ext-aba-vjp}
\end{equation}
Two sign and bookkeeping checks are worth noting. First, because $\sv{F}_i^{\mathrm{ext}}$ enters RNEA with a minus sign in Eq.~\eqref{eq:ext-rnea-f}, RNEA-VJP returns $\bar{\sv{F}}_i^{\mathrm{ext,r}} = -\bar{\sv{F}}_i$ (where $\bar{\sv{F}}_i$ is the internal force cotangent from Algorithm~\ref{alg:rnea-vjp}), so negating in Eq.~\eqref{eq:ext-aba-vjp} gives $+\bar{\sv{F}}_i$ (physically, applying an external wrench along $\bar{\sv{F}}_i$ increases acceleration along $\bar{\vb{a}}$). Second, RNEA-VJP's acceleration cotangent output $\bar{\vb{a}}_{\mathrm{r}} = \vb{M}(\vb{q})\T\vb{z} = \bar{\vb{a}}$ simply recovers the incoming cotangent and is discarded because $\vb{a}^*$ is an output of ABA rather than an input.

\begin{cautionbox}[Subtree Forces vs.\ Articulated Bias Forces]
Primal ABA computes articulated bias forces $\sv{B}_i^A$, \emph{not} true Newton-Euler subtree forces $\sv{F}_i$. Because RNEA-VJP requires the true subtree forces $\sv{F}_i$ at $\vb{a}^*$ in its reverse force-transfer pullback $(\sv{W}_i,\sv{F}_i)$, ABA-VJP reconstructs $\sv{F}_i$ via one lightweight RNEA pass at $\vb{a}^*$ (reusing already-computed $\vb{T}_i$ and $\sv{V}_i$). Substituting $\sv{B}_i^A$ for $\sv{F}_i$ is a subtle bug that breaks the adjoint identity (Eq.~\eqref{eq:ext-adjoint-pairing}).
\end{cautionbox}

\subsection{Matrix-Free Mass Solve via Retained ABA Factors (\textsc{MassSolve})}
\label{sec:mass-solve}

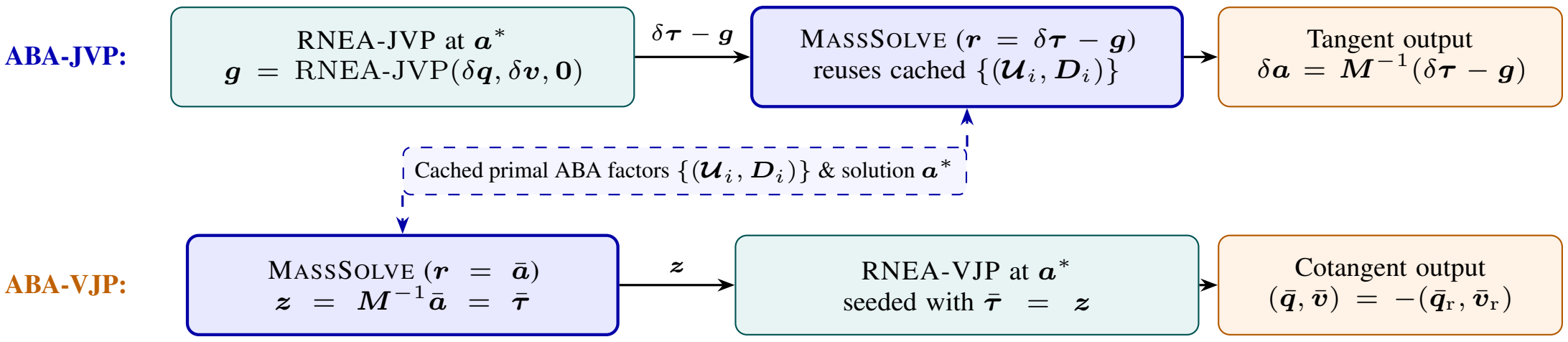
\begin{figure}[t]
\centering
\begin{tikzpicture}[
  font=\footnotesize,
  nodebox/.style={draw=black!70, rounded corners=3pt, align=center, inner sep=4.5pt, minimum height=26pt},
  solve/.style={nodebox, fill=blue!9, draw=blue!65!black, line width=0.8pt, text width=3.65cm},
  rnea/.style={nodebox, fill=teal!9, draw=teal!65!black, text width=3.95cm},
  outb/.style={nodebox, fill=orange!10, draw=orange!70!black, text width=2.85cm},
  arr/.style={-{Stealth[length=4.5pt]}, semithick}
]
  % Top row: ABA-JVP
  \node[font=\footnotesize\bfseries, blue!70!black] at (-5.85, 1.55) {ABA-JVP:};
  \node[rnea] (jg) at (-2.75, 1.55) {\textsc{RNEA-JVP} at $\vb{a}^*$\\$\vb{g} = \mathrm{RNEA\text{-}JVP}(\delta\vb{q},\delta\vb{v},\vb{0})$};
  \node[solve] (jm) at (2.45, 1.55) {\textsc{MassSolve} ($\vb{r}=\delta\vb{\tau}-\vb{g}$)\\reuses cached $\{(\sv{U}_i,\vb{D}_i)\}$};
  \node[outb] (jo) at (6.35, 1.55) {Tangent output\\$\delta\vb{a} = \vb{M}^{-1}(\delta\vb{\tau}-\vb{g})$};
  \draw[arr] (jg) -- node[above, font=\scriptsize] {$\delta\vb{\tau}-\vb{g}$} (jm);
  \draw[arr] (jm) -- (jo);

  % Bottom row: ABA-VJP
  \node[font=\footnotesize\bfseries, orange!75!black] at (-5.85, -0.55) {ABA-VJP:};
  \node[solve] (vm) at (-2.75, -0.55) {\textsc{MassSolve} ($\vb{r}=\bar{\vb{a}}$)\\$\vb{z} = \vb{M}^{-1}\bar{\vb{a}} = \bar{\vb{\tau}}$};
  \node[rnea] (vr) at (2.45, -0.55) {\textsc{RNEA-VJP} at $\vb{a}^*$\\seeded with $\bar{\vb{\tau}}=\vb{z}$};
  \node[outb] (vo) at (6.35, -0.55) {Cotangent output\\$(\bar{\vb{q}}, \bar{\vb{v}}) = -(\bar{\vb{q}}_{\mathrm{r}}, \bar{\vb{v}}_{\mathrm{r}})$};
  \draw[arr] (vm) -- node[above, font=\scriptsize] {$\vb{z}$} (vr);
  \draw[arr] (vr) -- (vo);

  % Shared cached factors badge in center
  \node[draw=blue!65!black, dashed, fill=blue!4, rounded corners=2pt, font=\scriptsize, inner sep=3pt] (fac) at (-0.15, 0.5) {Cached primal ABA factors $\{(\sv{U}_i,\vb{D}_i)\}$ \& solution $\vb{a}^*$};
  \draw[arr, blue!65!black, dashed] (fac.north east) -- (jm.south);
  \draw[arr, blue!65!black, dashed] (fac.south west) -- (vm.north);
\end{tikzpicture}
\caption{Symmetric structure of factor-reusing ABA-JVP and ABA-VJP. Both execute in $O(N_b)$ by combining one RNEA tangent/cotangent pass at $\vb{a}^*$ with the identical two-sweep \textsc{MassSolve} on cached primal ABA factors $\{(\sv{U}_i,\vb{D}_i)\}$.}
\label{fig:aba-vjp-pipeline}
\end{figure}

Both Eqs.~\eqref{eq:ext-aba-jvp} and~\eqref{eq:ext-aba-vjp} require solving the \emph{same} linear system $\vb{M}(\vb{q})\vb{z} = \vb{r}$ (with $\vb{r} = \delta\vb{\tau} - \vb{g}$ for JVP, and $\vb{r} = \bar{\vb{a}}$ for VJP). Observe that setting velocities, gravity, Coriolis terms, and external wrenches to zero in Algorithm~\ref{alg:primal-aba} reduces $\vb{M}(\vb{q})\vb{z} = \vb{r}$ to primal ABA evaluated at $\vb{v}=\vb{0}, \sv{A}_0=\vb{0}, \sv{C}_i=\vb{0}, \vb{\tau}=\vb{r}$:
\begin{itemize}[leftmargin=1.8em,itemsep=2pt]
  \item Pass~1 of Algorithm~\ref{alg:primal-aba} vanishes entirely.
  \item In Pass~2, the configuration-only articulated inertias $\sv{I}_i^A, \sv{I}_i^r$ and factors $\{(\sv{U}_i,\vb{D}_i)\}$ are unchanged and already cached from primal ABA; only the articulated bias force (denoted $\sv{L}_i$ here to distinguish it from primal $\sv{B}_i^A$) and pivot right-hand side $\vb{\rho}_i$ propagate upward from leaves to root.
  \item In Pass~3, starting from $\sv{Y}_0 = \vb{0}$ (denoting the zero-gravity spatial acceleration by $\sv{Y}_i$ to distinguish it from primal $\sv{A}_i$), each joint recovers $\vb{z}_i$ and updates $\sv{Y}_i$ from root to leaves.
\end{itemize}
Two $O(N_b)$ sweeps therefore solve $\vb{M}(\vb{q})\vb{z} = \vb{r}$ without ever recomputing $\sv{I}_i^A$, $\sv{I}_i^r$, $\sv{U}_i$, or $\vb{D}_i$ (Algorithm~\ref{alg:aba-jvp-vjp} and Figure~\ref{fig:aba-vjp-pipeline}):
\begin{align}
  \text{Leaves $\to$ root:}\quad
  &\vb{\rho}_i = \vb{r}_i - \sv{S}_i\T\sv{L}_i, \qquad
  \sv{L}_{\pi(i)} \mathrel{+}= \Ad{\vb{T}_i}\T(\sv{L}_i + \sv{U}_i\vb{D}_i^{-1}\vb{\rho}_i), \label{eq:ext-ms-bwd}\\
  \text{Root $\to$ leaves:}\quad
  &\sv{Y}_i = \Ad{\vb{T}_i}\sv{Y}_{\pi(i)}, \qquad
  \vb{z}_i = \vb{D}_i^{-1}(\vb{\rho}_i - \sv{U}_i\T\sv{Y}_i), \qquad
  \sv{Y}_i \mathrel{+}= \sv{S}_i\vb{z}_i. \label{eq:ext-ms-fwd}
\end{align}
Notice the direct relationship with \textsc{Minv} (Section~\ref{sec:dense-aba}): \textsc{Minv} runs Eqs.~\eqref{eq:ext-ms-bwd}--\eqref{eq:ext-ms-fwd} simultaneously across all $n_v$ unit basis vectors $\vb{r} = \vb{e}_1,\dots,\vb{e}_{n_v}$ in $O(N_b n_v)$, whereas ABA-JVP and ABA-VJP invoke \textsc{MassSolve} on a single right-hand side $\vb{r}$ in $O(N_b)$.

\begin{algorithm}[t]
\caption{Reusable $O(N_b)$ \textsc{MassSolve}, \textsc{ABA-JVP}, and \textsc{ABA-VJP}}
\label{alg:aba-jvp-vjp}
\begin{algorithmic}[1]
\small
\STATE \textbf{function} \textsc{MassSolve}$(\vb{r};\,\{\vb{T}_i,\sv{U}_i,\vb{D}_i\})$
  \STATE \quad Initialize $\sv{L}_i \leftarrow \vb{0}$ for $i=1,\dots,N_b$.
  \STATE \quad \textbf{for} $i = N_b, \dots, 1$: \; $\vb{\rho}_i \leftarrow \vb{r}_i - \sv{S}_i\T\sv{L}_i$; \; \textbf{if} $\pi(i)>0$: $\sv{L}_{\pi(i)} \mathrel{+}= \Ad{\vb{T}_i}\T(\sv{L}_i + \sv{U}_i\vb{D}_i^{-1}\vb{\rho}_i)$.
  \STATE \quad Set $\sv{Y}_0 \leftarrow \vb{0}$.
  \STATE \quad \textbf{for} $i = 1, \dots, N_b$: \; $\sv{Y}_i \leftarrow \Ad{\vb{T}_i}\sv{Y}_{\pi(i)}$; \; $\vb{z}_i \leftarrow \vb{D}_i^{-1}(\vb{\rho}_i - \sv{U}_i\T\sv{Y}_i)$; \; $\sv{Y}_i \mathrel{+}= \sv{S}_i\vb{z}_i$.
  \STATE \quad \textbf{return} $\vb{z} = \vb{M}(\vb{q})^{-1}\vb{r}$.
\STATE
\STATE \textbf{function} \textsc{ABA-JVP}$(\vb{q},\vb{v},\vb{\tau};\,\delta\vb{q},\delta\vb{v},\delta\vb{\tau})$
  \STATE \quad Run primal \textsc{ABA} (or reuse cached $\vb{a}^*$ and $\{\sv{U}_i,\vb{D}_i\}$); reconstruct subtree forces $\sv{F}_i$ at $\vb{a}^*$.
  \STATE \quad $\vb{g} \leftarrow \textsc{RNEA-JVP}(\vb{q},\vb{v},\vb{a}^*;\,\delta\vb{q},\delta\vb{v},\vb{0})$.
  \STATE \quad \textbf{return} $\delta\vb{a} \leftarrow \textsc{MassSolve}(\delta\vb{\tau} - \vb{g};\,\{\vb{T}_i,\sv{U}_i,\vb{D}_i\})$.
\STATE
\STATE \textbf{function} \textsc{ABA-VJP}$(\vb{q},\vb{v},\vb{\tau};\,\bar{\vb{a}})$
  \STATE \quad Run primal \textsc{ABA} (or reuse cached $\vb{a}^*$ and $\{\sv{U}_i,\vb{D}_i\}$); reconstruct subtree forces $\sv{F}_i$ at $\vb{a}^*$.
  \STATE \quad $\vb{z} \leftarrow \textsc{MassSolve}(\bar{\vb{a}};\,\{\vb{T}_i,\sv{U}_i,\vb{D}_i\})$.
  \STATE \quad $(\bar{\vb{q}}_{\mathrm{r}}, \bar{\vb{v}}_{\mathrm{r}}, \_) \leftarrow \textsc{RNEA-VJP}(\vb{q},\vb{v},\vb{a}^*;\,\bar{\vb{\tau}}=\vb{z})$.
  \STATE \quad \textbf{return} $(\bar{\vb{q}} \leftarrow -\bar{\vb{q}}_{\mathrm{r}},\;\bar{\vb{v}} \leftarrow -\bar{\vb{v}}_{\mathrm{r}},\;\bar{\vb{\tau}} \leftarrow \vb{z})$.
\end{algorithmic}
\end{algorithm}

\begin{examplebox}[Planar 3R Elbow-Wrist Arm: ABA-JVP and ABA-VJP Adjoint Check]
\begin{minipage}{\linewidth}
Evaluate Algorithm~\ref{alg:aba-jvp-vjp} at the free-fall Z-pose ($\vb{v}=\vb{0}$, $\vb{\tau}=\vb{0}$, $\vb{a}^*=(-10.8426,\,10.8426,\,1.5489)\T$) reusing the cached primal ABA factors $\{(\sv{U}_i, D_i)\}$ from Section~\ref{sec:tut-aba}, for JVP seed $(\delta\vb{q},\delta\vb{v},\delta\vb{\tau})=(\vb{e}_1,\vb{0},\vb{e}_3)$ and VJP cotangent $\bar{\vb{a}}=(1,0,1)\T$.
\exfig{%
\begin{tikzpicture}[
  font=\scriptsize,
  link/.style={fill=black!6, draw=black!85, line width=0.75pt, rounded corners=2.7pt},
  jvp/.style={-{Stealth[length=3.4pt]}, semithick, blue!72!black},
  vjp/.style={-{Stealth[length=3.4pt]}, semithick, orange!85!black},
  op/.style={draw=black!50, fill=black!3, rounded corners=2pt, inner sep=3pt, align=center, font=\tiny}
]
  % --- Panel (i): Single Larger 3R Arm with Color-Coded JVP & VJP Seeds ---
  \node[font=\scriptsize\bfseries] at (2.40, 2.95) {(i) Z-Pose: JVP (blue) \& VJP (orange)};
  \coordinate (A1) at (1.15, 0.55);
  \coordinate (A2) at (2.75, 0.55);
  \coordinate (A3) at (2.75, 2.15);
  \coordinate (AT) at (4.35, 2.15);

  \fill[pattern=north east lines, pattern color=black!40] (0.80, 0.06) rectangle (1.50, 0.21);
  \draw[black!85, semithick] (0.75, 0.21) -- (1.55, 0.21);
  \draw[fill=black!7, draw=black!85, thin] (0.95, 0.21) -- (1.07, 0.55) -- (1.23, 0.55) -- (1.35, 0.21) -- cycle;

  \draw[link] ([xshift=-2.6pt,yshift=-2.6pt]A1) rectangle ([xshift=2.6pt,yshift=2.6pt]A2);
  \draw[link] ([xshift=-2.6pt,yshift=-2.6pt]A2) rectangle ([xshift=2.6pt,yshift=2.6pt]A3);
  \draw[link] ([xshift=-2.6pt,yshift=-2.6pt]A3) rectangle ([xshift=2.6pt,yshift=2.6pt]AT);

  \draw[jvp] ([shift=(-35:0.36cm)]A1) arc (-35:125:0.36cm);
  \node[anchor=east, align=right] at (0.76, 0.90) {\textcolor{blue!72!black}{\textbf{$\delta q_1{=}1$}}\\[-1pt]\textcolor{orange!85!black}{$\bar{a}_1{=}1$}};
  \draw[jvp] ([shift=(108:0.35cm)]A3) arc (108:250:0.35cm);
  \node[anchor=east, align=right] at (2.35, 2.25) {\textcolor{blue!72!black}{\textbf{$\delta\tau_3{=}1$}}\\[-1pt]\textcolor{orange!85!black}{$\bar{a}_3{=}1$}};
  \node[black!58, font=\tiny, anchor=west, align=left] at (3.00, 1.32) {Zero matrix\\[-1pt]assembly ($O(N_b)$)};

  \foreach \p in {A1, A2, A3} {\fill[white, draw=black!85, semithick] (\p) circle (2.7pt); \fill[black!85] (\p) circle (0.9pt);}
  \comdot{1.95, 0.55} \comdot{2.75, 1.35} \comdot{3.55, 2.15}
  \fill[black!85] (AT) circle (1.7pt);

  % Divider
  \draw[black!18, semithick] (4.82, -0.18) -- (4.82, 3.08);

  % --- Panel (ii): Concrete Numerical Pipeline Reusing Cached Factors ---
  \node[font=\scriptsize\bfseries] at (9.05, 2.95) {(ii) Symmetric Factor-Reusing Pipelines (Concrete Numbers)};

  % Top row: JVP
  \node[op, draw=blue!65!black, fill=blue!5] (jr) at (6.52, 2.22) {\textbf{RNEA-JVP} at $\vb{a}^*$\\$\vb{g}=(-14.72,-14.72,0)$};
  \node[op, draw=teal!65!black, fill=teal!5] (jm) at (11.20, 2.22) {\textbf{\textsc{MassSolve}} ($\vb{r}{=}\delta\vb{\tau}{-}\vb{g}$)\\$\delta\vb{a}=(-0.95,\,11.23,\,-5.87)$};
  \draw[jvp] (jr.east) -- node[above=1pt, font=\tiny, blue!72!black] {$\delta\vb{\tau}-\vb{g}$} (jm.west);

  % Middle shared cache bar
  \node[draw=teal!65!black, densely dashed, fill=teal!4, rounded corners=2pt, font=\tiny, inner sep=2.5pt] (cache) at (8.88, 1.38) {Cached primal ABA factors $\{(\sv{U}_i, D_i)\}$ ($D = (\tfrac{19}{12},\,\tfrac{4}{3},\,\tfrac{1}{3})$)};
  \draw[-{Stealth[length=3.0pt]}, teal!70!black, densely dashed] (cache.north east) -- (jm.south);
  \draw[-{Stealth[length=3.0pt]}, teal!70!black, densely dashed] (cache.south west) -- (6.52, 0.88);

  % Bottom row: VJP
  \node[op, draw=teal!65!black, fill=teal!5] (vm) at (6.52, 0.56) {\textbf{\textsc{MassSolve}} ($\bar{\vb{a}}$)\\$\vb{z}=\bar{\vb{\tau}}=(-0.32,-0.43,4.22)$};
  \node[op, draw=orange!70!black, fill=orange!6] (vr) at (11.20, 0.56) {\textbf{$-\text{RNEA-VJP}$} at $\vb{a}^*$\\$\bar{\vb{q}}=(-11.04,\,1.16,\,0.58)$};
  \draw[vjp] (vm.east) -- node[above=1pt, font=\tiny, orange!85!black] {$\bar{\vb{\tau}}=\vb{z}$} (vr.west);

  \node[teal!70!black, font=\scriptsize] at (9.05, -0.04) {Pairing (Eq.~\eqref{eq:ext-adjoint-pairing}):\; $\bar{\vb{a}}\T\delta\vb{a} = -6.8126 = \bar{\vb{q}}\T\delta\vb{q} + \bar{\vb{\tau}}\T\delta\vb{\tau}$};
\end{tikzpicture}}
\end{minipage}
\byhand{abaderivs}{ABA-JVP and ABA-VJP by hand, reusing Listings~\ref{lst:rnea}--\ref{lst:rnea-vjp}.}{lst:aba-derivatives}
\noindent Once RNEA and its derivatives exist, each forward-dynamics derivative takes only a few more lines (Listing~\ref{lst:aba-derivatives}): one RNEA derivative at $\vb{a}^*$ and one \textsc{MassSolve} with the stored factors, in opposite orders for the two modes. Listing~\ref{lst:aba-check} compares both with Articulus.

\noindent\begin{minipage}{\linewidth}
\byhand{abacheck}{Checking Listing~\ref{lst:aba-derivatives} against Articulus and against the adjoint identity.}{lst:aba-check}
\end{minipage}

\noindent Listing~\ref{lst:aba-check} prints $\delta\vb{a} = (-0.9474,\,11.2336,\,-5.8652)\T$, $\bar{\vb{\tau}} = (-0.3158,\,-0.4342,\,4.2237)\T$, and $\bar{\vb{q}} = (-11.0363,\,1.1617,\,0.5809)\T$, the values of Section~\ref{sec:quickstart}, and both sides of the adjoint check equal $-6.8126$.
\end{examplebox}

\noindent\emph{Companion guides:} Complete ABA-JVP/VJP and mass-matrix-product derivations appear in \href{https://lar.upatras.gr/articulus/articulus_math.pdf}{\emph{Mathematics and Algorithms}}~\citep{articulusmath}, Sections~28~(ABA derivatives) and~29~(Mass-matrix products); kept-factor handles (\texttt{AbaFactors}) for split forward/backward calls appear in \href{https://lar.upatras.gr/articulus/articulus_implementation.pdf}{\emph{Implementation Guide}}~\citep{articulusimpl}, Section~25~(Analytical derivatives, JVP, and VJP).

% =========================================================================
\section{Complexity and Memory Trade-Offs}
\label{sec:tut-complexity}
% =========================================================================

We compare three ways to differentiate a $T$-step rollout of $B$ robots with $N_b$ bodies each: dense analytical Jacobians, generic traced AD over array primitives (JAX/PyTorch), and matrix-free JVPs/VJPs. Table~\ref{tab:complexity} gives the asymptotic costs under the standing assumptions of Section~\ref{sec:tutorial}, where the average ancestor depth $\bar{d}$ ranges from $O(1)$ or $O(\log N_b)$ on shallow branched trees to $\Theta(n_v)$ on serial chains. Contacts add the constraint-size terms of Section~\ref{sec:constrained}.

\begin{table}[t]
\centering
\caption{Asymptotic time and memory complexity for a $T$-step rollout across $B$ robots ($n_v \sim N_b$, average ancestor depth $\bar{d}$, $k$ forward tangent directions).}
\label{tab:complexity}
\small
\setlength{\tabcolsep}{4pt}
\begin{tabular}{@{}lcccc@{}}
\toprule
Differentiation Paradigm & 1-Loss Backward & $k$-Dir.\ Forward & Full $n_v\times n_v$ Jacobian & Rollout Memory \\
\midrule
Dense analytical (Sec.~\ref{sec:dense-diff}) & $O(BT(N_b n_v \bar{d} + n_v^2))$ & $O(BT(N_b n_v \bar{d} + k n_v^2))$ & $O(BT(N_b n_v \bar{d} + n_v^2))$ & $O(BT n_v^2)$ \\
Traced AD (JAX / PyTorch) & $O(BTN_b)$ + graph & $O(kBTN_b)$ + graph & $O(BTN_b n_v)$ + graph & $O(BTN_b c_{\mathrm{tape}})$ \\
\textbf{Matrix-free VJP (Algs.~\ref{alg:rnea-vjp}, \ref{alg:aba-jvp-vjp})} & $\mathbf{O(BTN_b)}$ & -- & $O(BTN_b n_v)$ & $\mathbf{O(BTN_b)}$ \\
\textbf{Matrix-free JVP (Algs.~\ref{alg:rnea-jvp}, \ref{alg:aba-jvp-vjp})} & -- & $\mathbf{O(kBTN_b)}$ & $O(BTN_b n_v)$ & $\mathbf{O(kBN_b)}$ \\
\bottomrule
\end{tabular}
\end{table}

\subsection{Arithmetic Scaling and the Crossover in Direction Count}
\label{sec:complexity-arith}

\begin{itemize}[leftmargin=1.8em,itemsep=3pt]
  \item \textbf{Scalar loss (reverse mode):} \textsc{ABA-VJP} needs one \textsc{MassSolve} and one \textsc{RNEA-VJP} per step, so a rollout costs $O(BTN_b)$. The dense route forms $\partial\vb{\tau}/\partial(\vb{q},\vb{v})$ in $O(N_b\bar{d})$, $\vb{M}^{-1}$ in $O(N_b n_v)$, their product in $O(N_b n_v\bar{d})$, and contracts the result in $O(n_v^2)$, which is a factor of $\Theta(n_v\bar{d})$ more arithmetic.
  \item \textbf{Few directions ($k \ll n_v$, forward mode):} \textsc{ABA-JVP} factors ABA once per step and reuses the factors for all $k$ tangents, for $O(kBTN_b)$ in total. The dense route still assembles all $n_v$ columns first.
  \item \textbf{Full linearizations ($k \approx n_v$):} Asymptotically, $n_v$ calls to \textsc{ABA-JVP} cost $O(N_b n_v)$ and beat the $O(N_b n_v\bar{d})$ chain rule on deep chains. At practical sizes ($n_v \le 50$) the dense algorithm is nevertheless faster, because its composite sweeps run once and all columns share the rows of $\vb{M}^{-1}$ (Eq.~\eqref{eq:ext-sparse-chain}).
  \item \textbf{Traced AD:} The operation count matches the matrix-free sweeps, but every body unrolls into hundreds of array primitives. The constant factor therefore grows with dispatch latency (PyTorch) or compilation time (XLA/JAX).
\end{itemize}

\subsection{Rollout Memory, Tape Inflation, and Cache Pressure}
\label{sec:complexity-memory}

On GPUs, memory often limits differentiable rollouts before arithmetic does:
\begin{itemize}[leftmargin=1.8em,itemsep=3pt]
  \item \textbf{Forward mode, $O(kBN_b)$:} Tangents move in lockstep with the simulation, so memory does not depend on $T$ as long as outputs or residual statistics are streamed. Accumulating Gauss-Newton normal equations adds only $O(k^2)$.
  \item \textbf{Matrix-free reverse mode, $O(BTN_b)$:} Each step stores either the state $(\vb{q}_t,\vb{v}_t,\vb{\tau}_t)$, recomputing ABA in the backward pass, or the kinematics and ABA factors.
  \item \textbf{Dense Jacobians, $O(BTn_v^2)$:} Three $n_v\times n_v$ blocks per step take $n_v$ times the minimal VJP state: $6.14$~GB instead of $123$~MB for floating TALOS at $B=4{,}096$, $T=50$ (Table~\ref{tab:memory-concrete}). On CPUs, the same matrices spill out of the L1 and L2 caches at humanoid scale.
  \item \textbf{Traced AD, $O(BTN_b c_{\mathrm{tape}})$:} There are no $n_v\times n_v$ matrices, but recording every primitive gives a large tape factor $c_{\mathrm{tape}}$. In Section~\ref{sec:exp-memory}, traced JAX exhausts a 10~GB GPU on TALOS, where the matrix-free VJP needs $697$~MB.
\end{itemize}

\begin{table}[t]
\centering
\caption{Concrete memory footprint (decimal KB/MB/GB) across representative robots for a $T = 50$ rollout at $B = 4{,}096$ in float32 ($4\text{ B}$/scalar), alongside single-robot float64 dense Jacobian size ($3 n_v^2 \times 8\text{ B}$). Minimal VJP counts $(\vb{q}_t,\vb{v}_t,\vb{\tau}_t) \approx 3 n_v$ scalars/step; 1-dir.\ JVP counts primal + tangent state $\approx 6 n_v$ scalars ($T$-independent).}
\label{tab:memory-concrete}
\small
\setlength{\tabcolsep}{4.5pt}
\begin{tabular}{@{}lcccccc@{}}
\toprule
Robot Model & $n_v$ & Dense Jacobians & Minimal VJP State & Dense / VJP & 1-Dir.\ JVP & Single-Step Dense \\
 & & ($3BTn_v^2$, f32) & ($3BTn_v$, f32) & Ratio & ($6Bn_v$, f32) & ($3n_v^2$, f64/robot) \\
\midrule
Franka Panda (fixed) & 9 & $0.20\text{ GB}$ & $22.1\text{ MB}$ & $9\times$ & $0.88\text{ MB}$ & $1.9\text{ KB}$ \\
Unitree Go2 (floating) & 18 & $0.80\text{ GB}$ & $44.2\text{ MB}$ & $18\times$ & $1.77\text{ MB}$ & $7.8\text{ KB}$ \\
Unitree G1 (floating) & 29 & $2.07\text{ GB}$ & $71.3\text{ MB}$ & $29\times$ & $2.85\text{ MB}$ & $20.2\text{ KB}$ \\
PAL TALOS (fixed) & 44 & $4.76\text{ GB}$ & $108.1\text{ MB}$ & $44\times$ & $4.33\text{ MB}$ & $46.5\text{ KB}$ \\
PAL TALOS (floating) & 50 & $6.14\text{ GB}$ & $122.9\text{ MB}$ & $50\times$ & $4.92\text{ MB}$ & $60.0\text{ KB}$ \\
\bottomrule
\end{tabular}
\end{table}

No single representation is best for every workload; Table~\ref{tab:selection-guide} turns these trade-offs into recommendations. The next four sections extend the matrix-free machinery to contacts and impacts, mimic couplings, simulation steps, and model parameters.

\noindent\emph{Companion guides:} Additional operation counts and rollout memory trade-offs appear in \href{https://lar.upatras.gr/articulus/articulus_math.pdf}{\emph{Mathematics and Algorithms}}~\citep{articulusmath}, Sections~23~(Differentials and joint transport) and~35~(Differentiable simulation and learning), and \href{https://lar.upatras.gr/articulus/articulus_implementation.pdf}{\emph{Implementation Guide}}~\citep{articulusimpl}, Sections~25~(Analytical derivatives, JVP, and VJP) and~31~(Performance).

% =========================================================================
\section{Constrained Contact Dynamics and Impact Impulses}
\label{sec:constrained}
% =========================================================================

Legged locomotion and fixed-contact manipulation impose kinematic constraints on body frames and produce contact wrenches $\vb{\lambda}$ that objectives often penalize directly (for example, to keep foot forces inside friction cones). This section extends the implicit-differentiation and factor-reuse pattern of Section~\ref{sec:aba-diff} to bilateral equality constraints and rigid impacts, showing how a sign flip on the contact block lets reverse mode reuse the exact primal saddle-point factorization---including exact derivatives under constant-rank redundant contacts.

\subsection{Problem Formulation, Notation, and Saddle-Point Properties}
\label{sec:constrained-problem}

To keep the derivations clean and unified, we formulate constrained dynamics throughout Sections~\ref{sec:constrained-problem}--\ref{sec:constrained-redundant} for the most general case: \emph{6D wrench contacts expressed in the world frame}. Appendix~\ref{sec:constrained-frames} then summarizes the compact modifications needed for local or local-world-aligned reference frames and 3D point contacts.

Consider a set of $N_c$ bilateral 6D wrench contacts attached to robot frames $f_c$ on bodies $b_c$ ($c = 1,\dots,N_c$), with total scalar contact dimension $n_c = 6 N_c$. Letting $\vb{T}_{f_k} := {}^{f_k}\vb{T}_{b_k}$ be the fixed transform from body $b_k$ to contact frame $f_k$ and ${}^{W}\vb{T}_{f_k}$ be the pose of $f_k$ in the world frame, let $\vb{J}_{c,k} = \Ad{{}^{W}\vb{T}_{f_k}}\Ad{\vb{T}_{f_k}}\vb{J}_{b_k} \in \R^{6\times n_v}$ denote the world-frame spatial Jacobian of contact frame $f_k$, stacked across contacts into $\vb{J}_c \in \R^{n_c \times n_v}$, and let $\vb{\lambda} \in \R^{n_c}$ stack the corresponding world-frame 6D contact wrenches. Each contact constrains the spatial acceleration of frame $f_c$ while applying reaction wrench $\vb{\lambda}_c$ back onto body $b_c$.

To prevent numerical drift of the contact pose during time integration, we add a geometric Baumgarte stabilization term. Let $\sv{V}_{f_c} = [\vb{\omega}_{f_c}\T, \vb{\nu}_{f_c}\T]\T \in \R^6$ be the frame-local spatial velocity of $f_c$, let $\vb{e}_c := \Log(\vb{T}_{\mathrm{ref},c}^{-1}\,{}^{W}\vb{T}_{f_c}) \in \R^6$ be its $\SE(3)$ placement error relative to the reference contact pose $\vb{T}_{\mathrm{ref},c}$, and let $\vb{K}_{d,c}, \vb{K}_{p,c} \in \R^{6\times 6}$ (or scalar gains) be velocity and position stabilization gains. Defining the frame-local Baumgarte feedback $\vb{g}_c := \vb{K}_{d,c}\sv{V}_{f_c} + \vb{K}_{p,c}\vb{e}_c \in \R^6$ and mapping it into world coordinates via $\vb{Q}_c := \Ad{{}^{W}\vb{T}_{f_c}}$ (stacked block-diagonally as $\vb{Q} \in \R^{n_c \times n_c}$) yields
\begin{equation}
  \vb{\gamma}(\vb{q},\vb{v}) = \vb{Q}\bigl(\vb{K}_d\sv{V}_f + \vb{K}_p\vb{e}\bigr) = \vb{Q}\vb{g}.
  \label{eq:ext-baumgarte}
\end{equation}
Because $\dot{\vb{e}}_c = \vb{J}_r^{-1}(\vb{e}_c)\sv{V}_{f_c}$ on $\SE(3)$, Eq.~\eqref{eq:ext-baumgarte} acts as a geometric proportional-derivative (PD) feedback imposing the classical second-order error ODE $\ddot{\vb{e}}_c + \vb{K}_{d,c}\dot{\vb{e}}_c + \vb{K}_{p,c}\vb{e}_c = \vb{0}$ locally around $\vb{e}_c = \vb{0}$ (and our analytical derivatives differentiate Eq.~\eqref{eq:ext-baumgarte} verbatim).

The constrained joint acceleration $\vb{a}^* \in \R^{n_v}$ and world-frame contact wrenches $\vb{\lambda}^* \in \R^{n_c}$ are defined as the zero ($\vb{r}_1 = \vb{0},\,\vb{r}_2 = \vb{0}$) of two affine-in-$(\vb{a},\vb{\lambda})$ residuals:
\begin{equation}
  \vb{r}_1(\vb{q},\vb{v},\vb{\tau};\vb{a},\vb{\lambda}) := \mathrm{RNEA}(\vb{q},\vb{v},\vb{a};\vb{\lambda}) - \vb{\tau}, \qquad
  \vb{r}_2(\vb{q},\vb{v};\vb{a}) := \vb{J}_c\vb{a} + \dot{\vb{J}}_c\vb{v} + \vb{\gamma}(\vb{q},\vb{v}),
  \label{eq:ext-constrained-res}
\end{equation}
where $\mathrm{RNEA}(\vb{q},\vb{v},\vb{a};\vb{\lambda}) = \vb{M}(\vb{q})\vb{a} + \vb{h}(\vb{q},\vb{v}) - \vb{J}_c(\vb{q})\T\vb{\lambda}$ incorporates the external contact wrenches $-\vb{J}_c\T\vb{\lambda}$. Writing Eq.~\eqref{eq:ext-constrained-res} in block-matrix form gives the constrained saddle-point linear system
\begin{equation}
  \vb{K}\begin{bmatrix}\vb{a}^* \\ \vb{\lambda}^*\end{bmatrix}
  = \begin{bmatrix}\vb{\tau} - \vb{h} \\ \vb{b}\end{bmatrix},
  \qquad
  \vb{K} := \begin{bmatrix}\vb{M} & -\vb{J}_c\T \\ \vb{J}_c & \vb{0}\end{bmatrix},
  \qquad
  \vb{b} := -\bigl(\dot{\vb{J}}_c\vb{v} + \vb{\gamma}(\vb{q},\vb{v})\bigr).
  \label{eq:ext-primal-saddle}
\end{equation}
Three algebraic properties of Eq.~\eqref{eq:ext-primal-saddle} govern both primal solvers and analytical differentiation:
\begin{enumerate}[leftmargin=2em,itemsep=2pt]
  \item \textbf{Schur complement (Delassus matrix):} Since $\vb{M} \succ 0$, eliminating $\vb{a}$ yields the symmetric positive-semidefinite \emph{Delassus matrix} $\vb{\Gamma} := \vb{J}_c\vb{M}^{-1}\vb{J}_c\T \succeq 0$. The saddle-point matrix $\vb{K}$ is nonsingular if and only if $\vb{J}_c$ has full row rank (equivalently, $\vb{\Gamma} \succ 0$).
  \item \textbf{Skew-sign symmetry:} Although $\vb{K}$ is nonsymmetric, it satisfies the sign-flip similarity identity
  \begin{equation}
    \vb{K}\T = \vb{D}\vb{K}\vb{D}, \qquad \vb{D} := \operatorname{blkdiag}(\vb{I}_{n_v},\, -\vb{I}_{n_c}),
    \label{eq:ext-K-sym}
  \end{equation}
  which lets reverse-mode differentiation reuse the exact primal factorization of $\vb{K}$ without factoring $\vb{K}\T$ (Section~\ref{sec:constrained-vjp}).
  \item \textbf{Local-frame representation:} Pulling the world-frame Jacobian and wrenches back into the contacts' local frames via $\vb{J}_{\mathrm{loc}} := \vb{Q}^{-1}\vb{J}_c$ and $\vb{\lambda}_f := \vb{Q}\T\vb{\lambda}$ preserves virtual work ($\vb{J}_c\T\vb{\lambda} = \vb{J}_{\mathrm{loc}}\T\vb{\lambda}_f$). Differentiating $\vb{J}_c = \vb{Q}\vb{J}_{\mathrm{loc}}$ gives $\dot{\vb{J}}_c\vb{v} = \vb{Q}\dot{\vb{J}}_{\mathrm{loc}}\vb{v} + \dot{\vb{Q}}\vb{J}_{\mathrm{loc}}\vb{v}$, so the frame-local constraint equation is $\vb{J}_{\mathrm{loc}}\vb{a} + \vb{o} = \vb{0}$ with frame-local kinematic plus Baumgarte bias
  \begin{equation}
    \vb{o} := \vb{Q}^{-1}\bigl(\dot{\vb{J}}_c\vb{v} + \vb{\gamma}\bigr) = \dot{\vb{J}}_{\mathrm{loc}}\vb{v} + \vb{Q}^{-1}\dot{\vb{Q}}\vb{J}_{\mathrm{loc}}\vb{v} + \vb{g}.
    \label{eq:ext-contact-bias}
  \end{equation}
\end{enumerate}

\subsection{Primal Constrained Dynamics Solvers: Direct Delassus and Proximal-ABA}
\label{sec:constrained-primal}

Articulus provides two primal solvers for Eq.~\eqref{eq:ext-primal-saddle}: a direct Schur-complement solver (best when $n_c$ is small or dense contact factors are reused) and a recursive proximal-ABA solver (best for large batches and GPU/SIMD execution, avoiding dense $n_c\times n_c$ Cholesky factorizations).

\paragraph{1.\ Direct Delassus solver~\citep{carpentier2021proximal}.}
From the upper block of Eq.~\eqref{eq:ext-primal-saddle}, $\vb{M}\vb{a} - \vb{J}_c\T\vb{\lambda} = \vb{\tau} - \vb{h}$, we decompose the constrained acceleration into the unconstrained free-motion acceleration $\vb{a}_{\mathrm{free}} := \vb{M}^{-1}(\vb{\tau}-\vb{h})$ plus the contact-wrench response:
\begin{equation}
  \vb{a} = \vb{a}_{\mathrm{free}} + \vb{M}^{-1}\vb{J}_c\T\vb{\lambda}.
  \label{eq:ext-direct-decomp}
\end{equation}
Substituting Eq.~\eqref{eq:ext-direct-decomp} into the constraint equation $\vb{J}_c\vb{a} + \dot{\vb{J}}_c\vb{v} + \vb{\gamma} = \vb{0}$ eliminates $\vb{a}$ and yields the $n_c \times n_c$ Schur-complement (Delassus) linear system
\begin{equation}
  \vb{\Gamma}\,\vb{\lambda}^* = -\bigl(\vb{J}_c\vb{a}_{\mathrm{free}} + \dot{\vb{J}}_c\vb{v} + \vb{\gamma}\bigr), \qquad
  \vb{\Gamma} := \vb{J}_c\vb{M}^{-1}\vb{J}_c\T.
  \label{eq:ext-direct-delassus}
\end{equation}
Algorithm~\ref{alg:constrained-direct} assembles the frame-local matrix $\vb{\Gamma}_f = \vb{J}_{\mathrm{loc}}\vb{M}^{-1}\vb{J}_{\mathrm{loc}}\T$ from CRBA (Section~\ref{sec:dense-id}) and the tree-sparse factorization $\vb{M} = \vb{L}\T\vb{D}\vb{L}$, without forming $\vb{M}^{-1}$. Building the factors costs $O(n_c N_b + n_c^2 n_v + n_c^3)$, and each later JVP or VJP solve costs $O(N_b + n_c^2)$. Frame-local coordinates also make the minimum-norm choice under redundant contacts consistent (Section~\ref{sec:constrained-redundant}).

\begin{algorithm}[t]
\caption{Direct Delassus Constrained Dynamics Solver (\textsc{Direct-Delassus-ABA})}
\label{alg:constrained-direct}
\begin{algorithmic}[1]
\small
\REQUIRE $(\vb{q},\vb{v},\vb{\tau})$, contact list $\{f_c, b_c, \vb{K}_{p,c}, \vb{K}_{d,c}\}$.
\STATE Compute $\vb{M} \leftarrow \textsc{CRBA}(\vb{q})$ (Section~\ref{sec:dense-id}) and tree-sparse factorization $\vb{M} = \vb{L}\T\vb{D}\vb{L}$ (zero fill-in).
\STATE Run gravity-included \textsc{RNEA}$(\vb{q},\vb{v},\vb{0}) \to \vb{h}$ and form frame-local contact biases $\vb{o}$ via Eqs.~\eqref{eq:ext-baumgarte} and~\eqref{eq:ext-contact-bias}.
\STATE Solve $\vb{a}_{\mathrm{free}} \leftarrow \vb{L}^{-1}\vb{D}^{-1}\vb{L}^{-\mathsf{T}}(\vb{\tau}-\vb{h})$, \; $\vb{\rho}_{\mathrm{free}} \leftarrow \vb{J}_{\mathrm{loc}}\vb{a}_{\mathrm{free}} + \vb{o}$.
\STATE Form $\vb{U}_c \leftarrow \vb{J}_{\mathrm{loc}}\vb{L}^{-1}$ (ancestor-sparse $\vb{L}^{-\mathsf{T}}$ solve per contact row) and Delassus $\vb{\Gamma}_f \leftarrow \vb{U}_c\vb{D}^{-1}\vb{U}_c\T$.
\STATE Factor $\vb{\Gamma}_f$ via Cholesky (or range projection $\vb{\Gamma}_f^+$ if redundant); solve $\vb{\lambda}_f^* \leftarrow -\vb{\Gamma}_f^+\vb{\rho}_{\mathrm{free}}$.
\STATE Recover $\vb{a}^* \leftarrow \vb{a}_{\mathrm{free}} + \vb{L}^{-1}\vb{D}^{-1}\vb{L}^{-\mathsf{T}}(\vb{J}_{\mathrm{loc}}\T\vb{\lambda}_f^*)$, \; $\vb{\lambda}^* \leftarrow \vb{Q}^{-\mathsf{T}}\vb{\lambda}_f^*$.
\RETURN $(\vb{a}^*, \vb{\lambda}^*)$ and cached $(\vb{L}, \vb{D}, \vb{\Gamma}_f\text{ factor})$.
\end{algorithmic}
\end{algorithm}

\paragraph{2.\ Recursive proximal-ABA solver~\citep{sathya2025constrained}.}
When $n_c$ grows (e.g., multi-contact humanoids) or when running across large SIMD/CUDA batches where dense $n_c\times n_c$ Cholesky factorizations create register and shared-memory pressure, we can solve the exact same system (Eq.~\eqref{eq:ext-primal-saddle}) purely through $O(N_b + N_c)$ tree sweeps without ever assembling $\vb{M}$ or $\vb{\Gamma}_f$.

\emph{Step A (Augmented-Lagrangian splitting).} Starting from the frame-local equations $\vb{M}\vb{a} + \vb{h} - \vb{J}_{\mathrm{loc}}\T\vb{\lambda}_f = \vb{\tau}$ and $\vb{J}_{\mathrm{loc}}\vb{a} + \vb{o} = \vb{0}$, add the zero quantity $\mu^{-1}\vb{J}_{\mathrm{loc}}\T(\vb{J}_{\mathrm{loc}}\vb{a} + \vb{o}) = \vb{0}$ (for a scalar proximal parameter $\mu > 0$) to the equation of motion:
\begin{equation}
  \tilde{\vb{M}}\vb{a} = \vb{\tau} - \vb{h} + \vb{J}_{\mathrm{loc}}\T\bigl(\vb{\lambda}_f - \mu^{-1}\vb{o}\bigr),
  \qquad
  \tilde{\vb{M}} := \vb{M} + \mu^{-1}\vb{J}_{\mathrm{loc}}\T\vb{J}_{\mathrm{loc}}.
  \label{eq:ext-prox-split}
\end{equation}
Equation~\eqref{eq:ext-prox-split} defines the proximal (augmented-Lagrangian) fixed-point iteration: given multiplier iterate $\vb{\lambda}_{f,j}$, solve for $\vb{a}_j$, evaluate the constraint residual $\vb{\rho}_j$, and perform a dual ascent update:
\begin{equation}
  \tilde{\vb{M}}\vb{a}_j = \vb{\tau} - \vb{h} + \vb{J}_{\mathrm{loc}}\T(\vb{\lambda}_{f,j} - \mu^{-1}\vb{o}), \qquad
  \vb{\rho}_j = \vb{J}_{\mathrm{loc}}\vb{a}_j + \vb{o}, \qquad
  \vb{\lambda}_{f,j+1} = \vb{\lambda}_{f,j} - \mu^{-1}\vb{\rho}_j.
  \label{eq:ext-prox-iter}
\end{equation}

\emph{Step B (Inertia-augmentation identity).} The key insight that makes Eq.~\eqref{eq:ext-prox-iter} run in $O(N_b + N_c)$ is that $\tilde{\vb{M}}$ is still the exact joint-space mass matrix of the \emph{same} kinematic tree! Because each contact's local Jacobian satisfies $\vb{J}_{\mathrm{loc},c} = \Ad{\vb{T}_{f_c}}\vb{J}_{b_c}$, the quadratic penalty decomposes into positive-semidefinite $6\times 6$ spatial inertias added directly to the contact bodies:
\begin{equation}
  \mu^{-1}\vb{J}_{\mathrm{loc}}\T\vb{J}_{\mathrm{loc}}
  = \sum_{c=1}^{N_c} \vb{J}_{b_c}\T \bigl(\mu^{-1}\Ad{\vb{T}_{f_c}}\T \Ad{\vb{T}_{f_c}}\bigr) \vb{J}_{b_c}.
  \label{eq:ext-inertia-identity}
\end{equation}
Thus $\tilde{\vb{M}}$ is the mass matrix of the tree with body inertias $\tilde{\sv{I}}_{b_c} = \sv{I}_{b_c} + \mu^{-1}\Ad{\vb{T}_{f_c}}\T\Ad{\vb{T}_{f_c}}$. We factor it \emph{once} with ABA's backward inertia pass and cache $\{(\tilde{\sv{U}}_i, \tilde{\vb{D}}_i)\}$, so every refinement in Eq.~\eqref{eq:ext-prox-iter} is one \textsc{MassSolve} (Algorithm~\ref{alg:aba-jvp-vjp}) in $O(N_b + N_c)$. The bias $\vb{h}$ is computed separately with the original inertias. \textsc{MassSolve} includes no gravity or Coriolis terms and returns $\sv{Y}_i = \vb{J}_i\vb{a}_j$, so nothing is counted twice (Algorithm~\ref{alg:constrained-primal}).

\emph{Step C (Geometric contraction and $\mu$-independence).} Let $\vb{e}_j := \vb{\lambda}_{f,j} - \vb{\lambda}_f^*$ be the multiplier error. Subtracting the exact equilibrium from Eq.~\eqref{eq:ext-prox-iter} gives $\vb{a}_j - \vb{a}^* = \tilde{\vb{M}}^{-1}\vb{J}_{\mathrm{loc}}\T\vb{e}_j$, and the Woodbury identity then gives $\vb{\rho}_j = \vb{\Gamma}_f(\vb{I}+\mu^{-1}\vb{\Gamma}_f)^{-1}\vb{e}_j$. The dual update therefore contracts the error at every refinement:
\begin{equation}
  \vb{e}_{j+1} = \vb{e}_j - \mu^{-1}\vb{\rho}_j
  = (\vb{I} + \mu^{-1}\vb{\Gamma}_f)^{-1}\vb{e}_j.
  \label{eq:ext-prox-contract}
\end{equation}
When $\vb{J}_c$ has full row rank, each sweep shrinks the error by at least $\mu/(\mu + \gamma_{\min}) < 1$, where $\gamma_{\min} > 0$ is the smallest eigenvalue of $\vb{\Gamma}_f$, and $k_{\mathrm{iter}}$ refinements cost $O(k_{\mathrm{iter}}(N_b + N_c))$. A smaller $\mu$ converges in fewer sweeps but worsens the conditioning of $\tilde{\vb{M}}$; $\mu = 10^{-4}$ is a reasonable compromise. At convergence the added term vanishes, so the solution does not depend on $\mu$, unlike compliance regularization, which changes the constraint itself. When $\vb{J}_c$ is rank-deficient, the iteration still contracts on $\operatorname{range}(\vb{\Gamma}_f)$ and leaves $\ker(\vb{\Gamma}_f)$ unchanged (Section~\ref{sec:constrained-redundant}).

\begin{algorithm}[t]
\caption{Recursive Proximal-ABA Constrained Dynamics Solver (\textsc{Proximal-Constrained-ABA})}
\label{alg:constrained-primal}
\begin{algorithmic}[1]
\small
\REQUIRE $(\vb{q},\vb{v},\vb{\tau})$, contact list $\{f_c, b_c, \vb{K}_{p,c}, \vb{K}_{d,c}\}$, proximal parameter $\mu > 0$, tolerance $\mathrm{tol}$.
\STATE Compute unaugmented bias $\vb{h} \leftarrow \textsc{RNEA}(\vb{q},\vb{v},\vb{0})$ (original inertias $\{\sv{I}_i\}$, with gravity \& external wrenches) and frame-local contact biases $\vb{o}_c = \vb{Q}_c^{-1}(\dot{\vb{J}}_c\vb{v} + \vb{\gamma}_c)$ via Eqs.~\eqref{eq:ext-baumgarte} and~\eqref{eq:ext-contact-bias}.
\STATE Initialize $\tilde{\sv{I}}_b \leftarrow \sv{I}_b$ for all $b = 1,\dots,N_b$; for each contact $c$, accumulate $\tilde{\sv{I}}_{b_c} \mathrel{+}= \mu^{-1}\Ad{\vb{T}_{f_c}}\T\Ad{\vb{T}_{f_c}}$ \COMMENT{Eq.~\eqref{eq:ext-inertia-identity}; accumulates when multiple contacts share body $b$; insert $\vb{P}_c\T\vb{P}_c$ for 3D point contacts (App.~\ref{sec:constrained-frames})}
\STATE Run ABA backward inertia factorization once on $\{\tilde{\sv{I}}_i\}$, retaining augmented factors $\{(\tilde{\sv{U}}_i, \tilde{\vb{D}}_i)\}$ of $\tilde{\vb{M}} = \vb{M} + \mu^{-1}\vb{J}_{\mathrm{loc}}\T\vb{J}_{\mathrm{loc}}$.
\STATE Initialize $\vb{\lambda}_f \leftarrow \vb{0}$ (or warm start in $\operatorname{range}(\vb{\Gamma}_f)$); set $\vb{r}_{\mathrm{base}} \leftarrow \vb{\tau} - \vb{h}$.
\REPEAT
  \STATE Form RHS $\vb{r} \leftarrow \vb{r}_{\mathrm{base}} + \vb{J}_{\mathrm{loc}}\T(\vb{\lambda}_f - \mu^{-1}\vb{o})$ (equivalently, seed \textsc{MassSolve} with $\vb{r}_{\mathrm{base}}$ and initial spatial loads $\sv{L}_{b_c} \mathrel{+}= \Ad{\vb{T}_{f_c}}\T(\mu^{-1}\vb{o}_c - \vb{\lambda}_{f,c})$).
  \STATE Solve $(\vb{a}, \{\sv{Y}_i\}) \leftarrow \textsc{MassSolve}(\vb{r};\,\{\vb{T}_i,\tilde{\sv{U}}_i,\tilde{\vb{D}}_i\})$ (Algorithm~\ref{alg:aba-jvp-vjp}: $\sv{Y}_0 = \vb{0}$, no Coriolis/gravity, so $\sv{Y}_i = \vb{J}_i\vb{a}$).
  \STATE For each contact $c$: $\vb{\rho}_c \leftarrow \Ad{\vb{T}_{f_c}}\sv{Y}_{b_c} + \vb{o}_c$ ($= \vb{J}_{\mathrm{loc},c}\vb{a} + \vb{o}_c$), \; $\vb{\lambda}_{f,c} \mathrel{-}= \mu^{-1}\vb{\rho}_c$.
\UNTIL{$\|\vb{\rho}\|_\infty \le \mathrm{tol}$ or max iterations}
\RETURN $\vb{a}^* \leftarrow \vb{a}$, \; $\vb{\lambda}^* \leftarrow \vb{Q}^{-\mathsf{T}}\vb{\lambda}_f$, and cached $\{(\tilde{\sv{U}}_i, \tilde{\vb{D}}_i)\}$.
\end{algorithmic}
\end{algorithm}

\begin{remark}[Relation to Pinocchio's constrained solvers]
At the primal level, our \texttt{Direct} Delassus solver mirrors Pinocchio's \texttt{constraint\allowbreak Dynamics}~\citep{carpentier2021proximal}, while our \texttt{Recursive} solver follows the proximal inertia-augmentation principle of \texttt{constrained\allowbreak ABA}~\citep{sathya2025constrained} (extended to internal loops by \texttt{LCABA}~\citep{sathya2026closedloop}). Articulus equips both with retained-factor matrix-free JVPs/VJPs (including $\bar{\vb{\lambda}}$ and redundant-contact pullbacks, Sections~\ref{sec:constrained-jvp}--\ref{sec:constrained-redundant}) across CPU, SIMD, and CUDA.
\end{remark}

\subsection{Linearized Saddle-Point System (Constrained-ABA JVP)}
\label{sec:constrained-jvp}

Let $\delta\vb{r}_1$ and $\delta\vb{r}_2$ be the changes of the residuals in Eq.~\eqref{eq:ext-constrained-res} caused by $(\delta\vb{q},\delta\vb{v})$ while $(\vb{a}^*,\vb{\lambda}^*)$ is held fixed. The Jacobian of the residuals with respect to $(\vb{a},\vb{\lambda})$ is the matrix $\vb{K}$ of Eq.~\eqref{eq:ext-primal-saddle}, so setting their total differential to zero gives the linearized saddle-point system
\begin{equation}
  \vb{K}\begin{bmatrix}\delta\vb{a} \\ \delta\vb{\lambda}\end{bmatrix}
  = \begin{bmatrix}\delta\vb{\tau} - \delta\vb{r}_1 \\ -\delta\vb{r}_2\end{bmatrix}.
  \label{eq:ext-constrained-jvp}
\end{equation}
This is the primal system with a new right-hand side, so both solvers reuse their cached factors unchanged (in Algorithm~\ref{alg:constrained-primal}, $\vb{r}_{\mathrm{base}} = \delta\vb{\tau}-\delta\vb{r}_1$ and $\vb{o} = \vb{Q}^{-1}\delta\vb{r}_2$). Both drifts cost $O(N_b + N_c)$ and need no Jacobian:
\begin{itemize}[leftmargin=1.8em,itemsep=2pt]
  \item $\delta\vb{r}_1$ is an \textsc{RNEA-JVP} (Algorithm~\ref{alg:rnea-jvp}) at $(\vb{q},\vb{v},\vb{a}^*,\vb{\lambda}^*)$ with $\delta\vb{a}=\vb{0}, \delta\vb{\lambda}=\vb{0}$. It includes the turning of world-frame contact wrenches relative to their bodies.
  \item $\delta\vb{r}_2$ is the tangent of $\vb{r}_{2,c} = \vb{Q}_c\sv{A}_{f_c}^{\mathrm{kin}} + \vb{\gamma}_c$ for each contact, where $\sv{A}_{f_c}^{\mathrm{kin}}$ is the gravity-free acceleration of the contact frame. We compute it in three steps.
\end{itemize}
\emph{Step 1 (pose tangent).} The forward sweep of \textsc{RNEA-JVP} already provides $\delta\sv{V}_{f_c}$ and $\delta\sv{A}_{f_c}^{\mathrm{kin}}$. In the same sweep we accumulate each body's pose tangent, $\vb{\xi}_i^{\mathrm{body}} = \Ad{\vb{T}_i}\vb{\xi}_{\pi(i)}^{\mathrm{body}} + \sv{S}_i\delta\vb{q}_i$ with $\vb{\xi}_0^{\mathrm{body}} = \vb{0}$, and carry it to the contact frame, $\vb{\xi}_f = \Ad{\vb{T}_{f_c}}\vb{\xi}_{b_c}^{\mathrm{body}} = (\vb{\xi}_{\omega,f}, \vb{\xi}_{\nu,f})$. The perturbed contact pose is then ${}^{W}\vb{T}_{f_c}\,\Exp(\varepsilon\vb{\xi}_f)$ (in components, $\delta\vb{R}_{f_c} = \vb{R}_{f_c}[\vb{\xi}_{\omega,f}]_\times$ and $\delta\vb{x}_{f_c} = \vb{R}_{f_c}\vb{\xi}_{\nu,f}$).

\noindent\emph{Step 2 (placement error).} The reference pose is fixed, so the perturbation multiplies $\Exp(\vb{e}_c)$ from the right, and Eq.~\eqref{eq:ext-jr} gives
\begin{equation}
  \delta\vb{e}_c = \vb{J}_r^{-1}(\vb{e}_c)\,\vb{\xi}_f.
  \label{eq:ext-ec-tangent}
\end{equation}
\emph{Step 3 (coordinate turn).} The world-frame map changes by $\delta\vb{Q}_c = \vb{Q}_c(\vb{\xi}_f\times)$, with a plus sign because the perturbation is not inverted as it is in Lemma~\ref{lem:edge}. The product rule on $\vb{\gamma}_c = \vb{Q}_c\vb{g}_c$ gives
\begin{equation}
  \delta\vb{\gamma}_c
  = \vb{Q}_c\bigl(\underbrace{\vb{K}_{d,c}\delta\sv{V}_{f_c} + \vb{K}_{p,c}\delta\vb{e}_c}_{\delta\vb{g}_c} + \underbrace{\vb{\xi}_f\times\vb{g}_c}_{\mathclap{\text{coordinate turn}}}\bigr),
  \label{eq:ext-baumgarte-tangent}
\end{equation}
and in the same way $\delta(\vb{Q}_c\sv{A}_{f_c}^{\mathrm{kin}}) = \vb{Q}_c(\delta\sv{A}_{f_c}^{\mathrm{kin}} + \vb{\xi}_f\times\sv{A}_{f_c}^{\mathrm{kin}})$. Their sum is $\delta\vb{r}_{2,c}$.

\subsection{Adjoints of Constrained Dynamics and \texorpdfstring{$\mu$}{mu}-Independence (Constrained-ABA VJP)}
\label{sec:constrained-vjp}

\begin{proposition}[Saddle-Point Dualization with Factor Reuse]
\label{prop:saddle}
Assume the contact Jacobian $\vb{J}_c$ has full row rank (so $\vb{\Gamma} := \vb{J}_c\vb{M}^{-1}\vb{J}_c\T \succ 0$ and $\vb{K}$ is nonsingular), and let $(\bar{\vb{a}},\bar{\vb{\lambda}})$ be output cotangents of constrained dynamics. Introducing the adjoint vector $\vb{w}=(\vb{w}_1,\vb{w}_2)$ solving $\vb{K}\T\vb{w} = (\bar{\vb{a}},\bar{\vb{\lambda}})$, the transposed saddle-point system is algebraically equivalent to
\begin{equation}
  \vb{K}\begin{bmatrix}\vb{w}_1 \\ -\vb{w}_2\end{bmatrix} = \begin{bmatrix}\bar{\vb{a}} \\ -\bar{\vb{\lambda}}\end{bmatrix}.
  \label{eq:ext-saddle-signflip}
\end{equation}
The exact reverse-mode pullback is $\bar{\vb{\tau}} = \vb{w}_1$ and
\begin{equation}
  (\bar{\vb{q}},\bar{\vb{v}}) = -\Bigl(\frac{\partial\vb{r}_1}{\partial(\vb{q},\vb{v})}\T\vb{w}_1 + \frac{\partial\vb{r}_2}{\partial(\vb{q},\vb{v})}\T\vb{w}_2\Bigr),
  \label{eq:ext-constrained-vjp}
\end{equation}
using the same linear solver and cached primal factors as the forward constrained solve (either the direct Cholesky factor of $\vb{\Gamma}_f$ or the recursive proximal-ABA factors of $\vb{M}+\mu^{-1}\vb{J}_{\mathrm{loc}}\T\vb{J}_{\mathrm{loc}}$). Because the proximal penalty $\mu$ cancels at convergence, the recursive solver converges to the exact equilibrium derivative independently of $\mu$ (up to solver tolerance at finite iterations).
\end{proposition}
\begin{proof}
By Eq.~\eqref{eq:ext-K-sym}, $\vb{K}\T\vb{w} = \vb{D}\vb{K}\vb{D}\vb{w}$. Multiplying $\vb{K}\T\vb{w} = (\bar{\vb{a}},\bar{\vb{\lambda}})$ by $\vb{D} = \vb{D}^{-1}$ gives $\vb{K}(\vb{D}\vb{w}) = \vb{D}(\bar{\vb{a}},\bar{\vb{\lambda}})$, which is Eq.~\eqref{eq:ext-saddle-signflip}. For the pullback, let $\mathcal{L}(\vb{a}^*,\vb{\lambda}^*)$ be a loss with output gradients $(\bar{\vb{a}},\bar{\vb{\lambda}})$. Adjoint pairing (Eq.~\eqref{eq:ext-adjoint-pairing}) and the linearized system (Eq.~\eqref{eq:ext-constrained-jvp}) give
\[
  \delta\mathcal{L}
  = \begin{bmatrix}\bar{\vb{a}}\\\bar{\vb{\lambda}}\end{bmatrix}\T\begin{bmatrix}\delta\vb{a}\\\delta\vb{\lambda}\end{bmatrix}
  = \vb{w}\T\vb{K}\begin{bmatrix}\delta\vb{a}\\\delta\vb{\lambda}\end{bmatrix}
  = \vb{w}_1\T\delta\vb{\tau} - \vb{w}_1\T\delta\vb{r}_1 - \vb{w}_2\T\delta\vb{r}_2.
\]
Writing $\delta\vb{r}_k = (\partial\vb{r}_k/\partial\vb{q})\delta\vb{q} + (\partial\vb{r}_k/\partial\vb{v})\delta\vb{v}$ ($k\in\{1,2\}$) and matching the coefficients of $\delta\vb{\tau}$, $\delta\vb{q}$, and $\delta\vb{v}$ gives $\bar{\vb{\tau}} = \vb{w}_1$ and Eq.~\eqref{eq:ext-constrained-vjp}. Because Eq.~\eqref{eq:ext-saddle-signflip} has the primal matrix $\vb{K}$, the proximal iteration converges at the rate of Eq.~\eqref{eq:ext-prox-contract} to its unique solution, which does not depend on $\mu$.
\end{proof}

Figure~\ref{fig:saddle-signflip} summarizes how primal constrained dynamics, forward JVP, and sign-flipped VJP share a single cached saddle-point factorization (Algorithm~\ref{alg:constrained-vjp} at the end of Section~\ref{sec:constrained-redundant} combines this with the redundant-contact handling below).

\begin{figure}[t]
\centering
\begin{tikzpicture}[
  font=\footnotesize,
  box/.style={draw=black!70, rounded corners=3pt, align=center, inner sep=4.5pt, minimum height=26pt},
  primal/.style={box, fill=blue!9, draw=blue!65!black, line width=0.8pt},
  jvp/.style={box, fill=teal!9, draw=teal!65!black},
  vjp/.style={box, fill=orange!10, draw=orange!70!black},
  fac/.style={draw=blue!65!black, dashed, fill=blue!4, rounded corners=3pt, align=center, inner sep=4.5pt, font=\scriptsize},
  arr/.style={-{Stealth[length=4.5pt]}, semithick}
]
  % Center cached factorization hub
  \node[fac, text width=6.1cm] (hub) at (0, 0) {%
    \textbf{Single Cached Saddle-Point Solver $\vb{K}^{-1}$}\\[1pt]
    Cholesky factor of Delassus $\vb{\Gamma} = \vb{J}_c\vb{M}^{-1}\vb{J}_c\T$\\
    \emph{or} Proximal-ABA factors of $\vb{M}+\mu^{-1}\vb{J}_{\mathrm{loc}}\T\vb{J}_{\mathrm{loc}}$
  };

  % Top: Primal
  \node[primal, text width=6.6cm] (p) at (0, 1.75) {%
    \textbf{Primal:} $\vb{K}\begin{bmatrix}\vb{a}^*\\ \vb{\lambda}^*\end{bmatrix} = \begin{bmatrix}\vb{\tau}-\vb{h}\\ \vb{b}\end{bmatrix}$ \quad (builds factors once)
  };
  \draw[arr, blue!65!black] (p.south) -- node[right, font=\scriptsize] {cache $(\vb{a}^*,\vb{\lambda}^*)$ \& factors} (hub.north);

  % Bottom-left: JVP
  \node[jvp, text width=5.6cm] (j) at (-4.1, -1.95) {%
    \textbf{Constrained JVP (same $\vb{K}$):}\\[2pt]
    $\vb{K}\begin{bmatrix}\delta\vb{a}\\ \delta\vb{\lambda}\end{bmatrix} = \begin{bmatrix}\delta\vb{\tau}-\delta\vb{r}_1\\ -\delta\vb{r}_2\end{bmatrix}$
  };
  \draw[arr, teal!65!black, dashed] (hub.south west) -- node[above left, font=\scriptsize, xshift=4pt] {reuse $\vb{K}^{-1}$} (j.north);

  % Bottom-right: VJP with sign flip
  \node[vjp, text width=6.8cm] (v) at (3.9, -1.95) {%
    \textbf{Constrained VJP via Sign-Flip (same $\vb{K}$, not $\vb{K}\T$):}\\[2pt]
    $\vb{K}\begin{bmatrix}\vb{w}_1\\ -\vb{w}_2\end{bmatrix} = \begin{bmatrix}\bar{\vb{a}}\\ -\bar{\vb{\lambda}}\end{bmatrix}
    \;\Rightarrow\;
    \bar{\vb{\tau}}=\vb{w}_1$\\[3pt]
    $(\bar{\vb{q}},\bar{\vb{v}}) = -\mathrm{RNEA\text{-}VJP}(\vb{w}_1)-\mathrm{ContactAccel{+}Baumgarte\text{-}VJP}(\vb{w}_2)$
  };
  \draw[arr, orange!75!black, dashed] (hub.south east) -- node[above right, font=\scriptsize, xshift=-4pt] {flip $\bar{\vb{\lambda}}\!\mapsto\!-\bar{\vb{\lambda}}$} (v.north);
\end{tikzpicture}
\caption{Saddle-point sign-flip duality (Proposition~\ref{prop:saddle}). Although the constrained saddle matrix $\vb{K}$ in Eq.~\eqref{eq:ext-primal-saddle} is a nonsymmetric saddle-point matrix with skew-signed off-diagonal blocks ($\vb{K}\T = \vb{D}\vb{K}\vb{D}$ for $\vb{D}=\operatorname{blkdiag}(\vb{I},-\vb{I})$), negating $\bar{\vb{\lambda}}$ and $\vb{w}_2$ maps $\vb{K}\T\vb{w}=(\bar{\vb{a}},\bar{\vb{\lambda}})$ to a linear solve with the \emph{exact} primal matrix $\vb{K}$, allowing primal, JVP, and VJP to share one cached factorization.}
\label{fig:saddle-signflip}
\end{figure}

\paragraph{Pullback of the two residuals.}
The first pullback in Eq.~\eqref{eq:ext-constrained-vjp} is \textsc{RNEA-VJP} (Algorithm~\ref{alg:rnea-vjp}) seeded with $\bar{\vb{\tau}}=\vb{w}_1$ at the frozen equilibrium $(\vb{a}^*,\vb{\lambda}^*)$. The second reverses the three steps of Section~\ref{sec:constrained-jvp}. Let $\bar{\vb{g}}_c^{\mathrm{loc}} := \vb{Q}_c\T\vb{w}_{2,c}$ be the adjoint of contact $c$ in its own frame. Pairing it with $\vb{Q}_c^{-1}\delta\vb{r}_{2,c}$ and moving each factor onto $\bar{\vb{g}}_c^{\mathrm{loc}}$, with power duality (Eq.~\eqref{eq:ext-duality}) for the cross products, gives the contact-frame cotangents
\begin{equation}
  \bar{\sv{A}}_{f_c}^{\mathrm{kin}} \mathrel{+}= \bar{\vb{g}}_c^{\mathrm{loc}}, \qquad
  \bar{\sv{V}}_{f_c} \mathrel{+}= \vb{K}_{d,c}\T\bar{\vb{g}}_c^{\mathrm{loc}}, \qquad
  \bar{\vb{\xi}}_f \mathrel{+}= \underbrace{\vb{J}_r^{-\mathsf{T}}(\vb{e}_c)\vb{K}_{p,c}\T\bar{\vb{g}}_c^{\mathrm{loc}}}_{\text{placement error}} + \underbrace{(\vb{g}_c + \sv{A}_{f_c}^{\mathrm{kin}})\times^*\bar{\vb{g}}_c^{\mathrm{loc}}}_{\text{coordinate turn}}.
  \label{eq:ext-contact-cotangents}
\end{equation}
Each is carried to body $b_c$ by $\Ad{\vb{T}_{f_c}}\T$. One leaves-to-root sweep then reduces them to $(\bar{\vb{q}}_2,\bar{\vb{v}}_2)$: the acceleration and velocity cotangents follow the kinematic part of Algorithm~\ref{alg:rnea-vjp} without gravity, and the pose cotangent follows $\bar{\vb{q}}_{2,i} \mathrel{+}= \sv{S}_i\T\bar{\vb{\xi}}_i^{\mathrm{body}}$, $\bar{\vb{\xi}}_{\pi(i)}^{\mathrm{body}} \mathrel{+}= \Ad{\vb{T}_i}\T\bar{\vb{\xi}}_i^{\mathrm{body}}$.

\subsection{Redundant Contacts}
\label{sec:constrained-redundant}

\paragraph{What is and is not unique.}
When $\vb{J}_c$ is rank-deficient (for example, four 3D point contacts on one rigid foot, which impose 12 constraints on a 6-DoF body), $\vb{K}$ is singular. Take $(\vb{x},\vb{y}) \in \ker\vb{K}$, so that $\vb{x} = \vb{M}^{-1}\vb{J}_c\T\vb{y}$ and $\vb{J}_c\vb{x} = \vb{0}$. Then $\vb{y}\T\vb{\Gamma}\vb{y} = 0$, and $\vb{M}^{-1} \succ 0$ implies $\vb{J}_c\T\vb{y} = \vb{0}$ and $\vb{x} = \vb{0}$:
\begin{equation}
  \ker\vb{K} = \{\vb{0}\}\times\ker\vb{\Gamma},
  \qquad \ker\vb{\Gamma} = \ker(\vb{J}_c\T).
  \label{eq:ext-ker-K}
\end{equation}
The acceleration $\vb{a}^*$ is therefore still unique, while the wrenches are determined only up to internal forces that cancel each other. A solution exists only if the constraints are \emph{compatible}, $-\dot{\vb{J}}_c\vb{v} - \vb{\gamma} \in \operatorname{range}(\vb{J}_c)$; inconsistent Baumgarte targets can violate this and make the proximal iterates diverge.

\paragraph{Minimum-norm selection.}
Let $\vb{P}_f := \vb{\Gamma}_f\vb{\Gamma}_f^+ = \vb{J}_{\mathrm{loc}}\vb{J}_{\mathrm{loc}}^+$ be the orthogonal projector onto $\operatorname{range}(\vb{J}_{\mathrm{loc}})$. From a zero initial guess, Algorithms~\ref{alg:constrained-direct}--\ref{alg:constrained-primal} return the frame-local minimum-norm wrench, characterized by $(\vb{I}-\vb{P}_f)\vb{\lambda}_f^* = \vb{0}$ with $\vb{\lambda}^* = \vb{Q}^{-\mathsf{T}}\vb{\lambda}_f^*$. Compliance regularization ($\vb{\Gamma}+\epsilon\vb{I}$) would also remove the ambiguity, but it changes the constraint and hence $\vb{a}^*$, so our solvers do not use it.

\paragraph{Why the plain adjoint solve fails.}
Assume that $\vb{J}_c$ has constant rank near the nominal state (at rank changes or contact switches a derivative need not exist), and that the solver has converged: the formulas differentiate the equilibrium, not a truncated iteration. Because $\vb{K}$ is singular, $\vb{K}\T\vb{w} = (\bar{\vb{a}},\bar{\vb{\lambda}})$ is solvable only if $\bar{\vb{\lambda}} \perp \ker\vb{\Gamma}$, or $\vb{Q}^{-1}\bar{\vb{\lambda}} \perp \ker\vb{\Gamma}_f$ in local coordinates. A loss on a single foot corner force violates this condition. We must then also differentiate the minimum-norm rule itself.

\paragraph{Exact JVP and VJP of the minimum-norm map.}
The system in Eq.~\eqref{eq:ext-constrained-jvp} determines only the range component of $\delta\vb{\lambda}^*$, given by its minimum-norm solution $\delta\vb{\lambda}_{\mathrm{mn}}$. The subspace $\operatorname{range}(\vb{J}_{\mathrm{loc}}(\vb{q}))$ also rotates with $\vb{q}$, which adds a null-space component. We obtain it in three steps:
\begin{enumerate}[leftmargin=2em,itemsep=2pt]
  \item Differentiating $(\vb{I}-\vb{P}_f)\vb{\lambda}_f^* = \vb{0}$ gives $(\vb{I}-\vb{P}_f)\delta\vb{\lambda}_f^* = (\delta\vb{P}_f)\vb{\lambda}_f^*$.
  \item To avoid differentiating the pseudoinverse, differentiate $(\vb{I}-\vb{P}_f)\vb{J}_{\mathrm{loc}} = \vb{0}$ instead, which gives $(\delta\vb{P}_f)\vb{J}_{\mathrm{loc}} = (\vb{I}-\vb{P}_f)\delta\vb{J}_{\mathrm{loc}}$. The lift $\vb{u} := \vb{M}^{-1}\vb{J}_{\mathrm{loc}}\T\vb{\Gamma}_f^+\vb{\lambda}_f^*$ reuses the cached solver and satisfies $\vb{J}_{\mathrm{loc}}\vb{u} = \vb{\lambda}_f^*$, so $(\delta\vb{P}_f)\vb{\lambda}_f^* = (\vb{I}-\vb{P}_f)(\delta\vb{J}_{\mathrm{loc}})\vb{u}$.
  \item Returning to world coordinates with $\vb{\lambda}_f^* = \vb{Q}\T\vb{\lambda}^*$ adds the frame rotation $-(\delta\vb{Q}\T)\vb{\lambda}^*$.
\end{enumerate}
Together, the range and null-space components give the exact tangent
\begin{equation}
  \delta\vb{\lambda}^*
  = \vb{Q}^{-\mathsf{T}}\Bigl[\vb{P}_f(\vb{Q}\T\delta\vb{\lambda}_{\mathrm{mn}})
    + (\vb{I}-\vb{P}_f)\bigl((\delta\vb{J}_{\mathrm{loc}})\vb{u} - (\delta\vb{Q}\T)\vb{\lambda}^*\bigr)\Bigr].
  \label{eq:ext-redundant-proj}
\end{equation}
For the VJP, pair Eq.~\eqref{eq:ext-redundant-proj} with $\bar{\vb{\lambda}}$ and use $\vb{P}_f\T = \vb{P}_f$. This splits $\bar{\vb{\lambda}}$ into a range part $\bar{\vb{\lambda}}_{\mathrm{proj}} := \vb{Q}\vb{P}_f\vb{Q}^{-1}\bar{\vb{\lambda}}$ and a null-space part $\vb{\eta} := (\vb{I}-\vb{P}_f)\vb{Q}^{-1}\bar{\vb{\lambda}}$:
\begin{equation}
  \bar{\vb{\lambda}}\T\delta\vb{\lambda}^*
  = \bar{\vb{\lambda}}_{\mathrm{proj}}\T\delta\vb{\lambda}_{\mathrm{mn}}
    + \vb{\eta}\T\bigl((\delta\vb{J}_{\mathrm{loc}})\vb{u} - (\delta\vb{Q}\T)\vb{\lambda}^*\bigr).
  \label{eq:ext-redundant-vjp}
\end{equation}
The exact VJP therefore solves Eq.~\eqref{eq:ext-saddle-signflip} with $\bar{\vb{\lambda}}_{\mathrm{proj}}$, which is always consistent, and adds the configuration pullback of the second term to $\bar{\vb{q}}$. That term vanishes for losses on accelerations or on the net wrench of a rigid body. It matters when a loss penalizes \emph{individual} redundant contact forces, such as per-corner foot forces.

The practical counterparts of these formulas (rank detection, matrix-free evaluation of $\vb{I}-\vb{P}_f$, and fixed warm starts) are described in Appendix~\ref{app:rank}. Algorithm~\ref{alg:constrained-vjp} summarizes the complete factor-reusing JVP and VJP, including the redundant-contact branches.

\begin{algorithm}[t]
\caption{Factor-Reusing \textsc{Constrained-ABA-JVP} and \textsc{Constrained-ABA-VJP}}
\label{alg:constrained-vjp}
\begin{algorithmic}[1]
\small
\STATE \textbf{function} \textsc{Constrained-ABA-JVP}$(\vb{q},\vb{v},\vb{\tau};\,\delta\vb{q},\delta\vb{v},\delta\vb{\tau})$
  \STATE \quad Reuse primal solution $(\vb{a}^*,\vb{\lambda}^*)$ and cached Delassus ($\vb{\Gamma}_f$) or proximal-ABA factors.
  \STATE \quad $\delta\vb{r}_1 \leftarrow \textsc{RNEA-JVP}(\vb{q},\vb{v},\vb{a}^*,\vb{\lambda}^*;\,\delta\vb{q},\delta\vb{v},\vb{0},\vb{0})$ \COMMENT{incl.\ world-frame contact-wrench turn}
  \STATE \quad $\delta\vb{r}_2 \leftarrow \textsc{ContactAccel+Baumgarte-JVP}(\vb{q},\vb{v},\vb{a}^*;\,\delta\vb{q},\delta\vb{v},\vb{0})$ \COMMENT{Eqs.~\eqref{eq:ext-ec-tangent}--\eqref{eq:ext-baumgarte-tangent}, Table~\ref{tab:contact-frames}}
  \STATE \quad Solve $\vb{K}\begin{bmatrix}\delta\vb{a}\\ \delta\vb{\lambda}_{\mathrm{mn}}\end{bmatrix} = \begin{bmatrix}\delta\vb{\tau}-\delta\vb{r}_1\\ -\delta\vb{r}_2\end{bmatrix}$ reusing cached primal factors; if $\vb{J}_c$ is rank-deficient, obtain $\delta\vb{\lambda}$ via Eq.~\eqref{eq:ext-redundant-proj} (else $\delta\vb{\lambda}\leftarrow\delta\vb{\lambda}_{\mathrm{mn}}$).
  \STATE \quad \textbf{return} $(\delta\vb{a}, \delta\vb{\lambda})$.
\STATE
\STATE \textbf{function} \textsc{Constrained-ABA-VJP}$(\vb{q},\vb{v},\vb{\tau};\,\bar{\vb{a}},\bar{\vb{\lambda}})$
  \STATE \quad Reuse primal solution $(\vb{a}^*,\vb{\lambda}^*)$ and cached Delassus ($\vb{\Gamma}_f$) or proximal-ABA factors.
  \STATE \quad If $\vb{J}_c$ is rank-deficient, split $\bar{\vb{\lambda}}_{\mathrm{proj}} \leftarrow \vb{Q}\vb{P}_f\vb{Q}^{-1}\bar{\vb{\lambda}}$ and $\vb{\eta} \leftarrow (\vb{I}-\vb{P}_f)\vb{Q}^{-1}\bar{\vb{\lambda}}$ via Eq.~\eqref{eq:ext-redundant-vjp} (else $\bar{\vb{\lambda}}_{\mathrm{proj}}\leftarrow\bar{\vb{\lambda}},\,\vb{\eta}\leftarrow\vb{0}$).
  \STATE \quad Solve $\vb{K}\begin{bmatrix}\vb{w}_1\\-\vb{w}_2\end{bmatrix} = \begin{bmatrix}\bar{\vb{a}}\\-\bar{\vb{\lambda}}_{\mathrm{proj}}\end{bmatrix}$ reusing cached primal factors \COMMENT{Proposition~\ref{prop:saddle}}
  \STATE \quad $(\bar{\vb{q}}_1,\bar{\vb{v}}_1,\_) \leftarrow \textsc{RNEA-VJP}(\vb{q},\vb{v},\vb{a}^*,\vb{\lambda}^*;\,\bar{\vb{\tau}}=\vb{w}_1)$.
  \STATE \quad $(\bar{\vb{q}}_2,\bar{\vb{v}}_2) \leftarrow \textsc{ContactAccel+Baumgarte-VJP}(\vb{q},\vb{v},\vb{a}^*;\,\bar{\vb{r}}_2=\vb{w}_2)$.
  \STATE \quad Set $\bar{\vb{q}}_{\mathrm{null}} \leftarrow$ configuration pullback of $\vb{\eta}\T((\delta\vb{J}_{\mathrm{loc}})\vb{u} - (\delta\vb{Q}\T)\vb{\lambda}^*)$ via Eq.~\eqref{eq:ext-redundant-vjp} if $\vb{\eta}\neq\vb{0}$ (else $\vb{0}$).
  \STATE \quad \textbf{return} $(\bar{\vb{q}} \leftarrow -(\bar{\vb{q}}_1+\bar{\vb{q}}_2) + \bar{\vb{q}}_{\mathrm{null}},\;\bar{\vb{v}} \leftarrow -(\bar{\vb{v}}_1+\bar{\vb{v}}_2),\;\bar{\vb{\tau}} \leftarrow \vb{w}_1)$.
\end{algorithmic}
\end{algorithm}

\subsection{Other Reference Frames, Point Contacts, and a Worked Example}
\label{sec:constrained-frames-main}

The derivation above carries over to local and local-world-aligned frames, and to 3D point contacts, by changing three per-contact ingredients: an axis selector $\vb{P}_c$ that keeps the constrained directions, the coordinate map $\vb{Q}_c$ with its derivative, and the spatial or classical acceleration convention. The saddle-point structure, the sign flip, and the factor reuse are unchanged. Appendix~\ref{sec:constrained-frames} and Table~\ref{tab:contact-frames} list all five combinations. The example below uses a planar point contact.

\begin{examplebox}[Planar 3R Elbow-Wrist Arm: 2D Pinned Tip Contact]
\begin{minipage}{\linewidth}
Pin the tip of the planar 3R arm at $\vb{p}_{\mathrm{tip}}=(2,1)$ in world coordinates ($N_c{=}1$, $d_c{=}2$, leaving 1 free internal DoF; $\vb{v}{=}\vb{0}, \vb{\tau}{=}\vb{0}, K_p{=}K_d{=}0$). Differentiating $\vb{p}_{\mathrm{tip}}(\vb{q})$ gives $\vb{J}_c = \bigl[\begin{smallmatrix}-1 & -1 & 0 \\ 2 & 1 & 1\end{smallmatrix}\bigr]$ and diagonal Delassus matrix $\vb{\Gamma} = \vb{J}_c\vb{M}^{-1}\vb{J}_c\T = \operatorname{diag}\!\bigl(\tfrac{3}{4},\,\tfrac{60}{19}\bigr)$.
\exfig{%
\begin{tikzpicture}[
  font=\scriptsize,
  link/.style={fill=black!6, draw=black!85, line width=0.75pt, rounded corners=2.7pt},
  fvec/.style={-{Stealth[length=3.8pt]}, thick, teal!70!black},
  marr/.style={-{Stealth[length=3.4pt]}, semithick, orange!85!black},
  sbox/.style={draw=black!45, fill=black!3, rounded corners=2pt, inner sep=3.5pt, align=center}
]
  % --- Panel (i): Pinned-tip closed loop & 1D nullspace collapse ---
  \node[font=\scriptsize\bfseries] at (3.10, 3.12) {(i) 2D Pinned Tip $(2,1)$ \& 1D Nullspace Collapse};
  \coordinate (A1) at (1.05, 0.55);
  \coordinate (A2) at (2.65, 0.55);
  \coordinate (A3) at (2.65, 2.15);
  \coordinate (AT) at (4.25, 2.15);

  % Translucent shaded 1D nullspace collapse arm (tip pinned at AT!)
  \coordinate (G2) at (2.60, 0.14);
  \coordinate (G3) at (2.60, 1.74);
  \ghostarm{orange}{A1}{G2}{G3}{AT}
  \draw[marr] (2.86, 1.30) -- (2.86, 0.72) node[right=1pt, orange!85!black, align=left] {1D nullspace\\[-1pt]collapse $\vb{a}^*$};

  % Grounded pin support at base J1
  \fill[pattern=north east lines, pattern color=black!40] (0.70, 0.06) rectangle (1.40, 0.21);
  \draw[black!85, semithick] (0.65, 0.21) -- (1.45, 0.21);
  \draw[fill=black!7, draw=black!85, thin] (0.85, 0.21) -- (0.97, 0.55) -- (1.13, 0.55) -- (1.25, 0.21) -- cycle;

  % Grounded pin support locking Tip (2,1)
  \fill[pattern=north east lines, pattern color=black!40] (4.68, 1.82) rectangle (4.83, 2.48);
  \draw[black!85, semithick] (4.68, 1.78) -- (4.68, 2.52);
  \draw[fill=teal!10, draw=teal!70!black, thin] (4.68, 1.94) -- (4.25, 2.07) -- (4.25, 2.23) -- (4.68, 2.36) -- cycle;

  % Nominal Z-pose links
  \draw[link] ([xshift=-2.6pt,yshift=-2.6pt]A1) rectangle ([xshift=2.6pt,yshift=2.6pt]A2);
  \draw[link] ([xshift=-2.6pt,yshift=-2.6pt]A2) rectangle ([xshift=2.6pt,yshift=2.6pt]A3);
  \draw[link] ([xshift=-2.6pt,yshift=-2.6pt]A3) rectangle ([xshift=2.6pt,yshift=2.6pt]AT);

  % Upward vertical reaction force lambda* = (0, 2.943) at pinned tip
  \draw[fvec] (AT) -- ++(0, 0.62) node[right=2pt, yshift=-2pt, teal!70!black, font=\scriptsize\bfseries] {$\vb{\lambda}^*{=}(0,\,2.943)$};
  \node[teal!70!black, anchor=west, font=\tiny, align=left] at (4.88, 2.13) {pinned\\[-1pt]$\vb{J}_c\vb{a}^*{=}\vb{0}$};

  \foreach \p in {A1, A2, A3} {\fill[white, draw=black!85, semithick] (\p) circle (2.7pt); \fill[black!85] (\p) circle (0.9pt);}
  \comdot{1.85, 0.55} \comdot{2.65, 1.35} \comdot{3.45, 2.15}
  \fill[white, draw=teal!70!black, thick] (AT) circle (3.1pt);
  \fill[teal!70!black] (AT) circle (1.1pt);

  \node[black!70, anchor=west] at (0.35, -0.15) {$\vb{a}^* = (-11.77,\,+11.77,\,+11.77)$};

  % Divider
  \draw[black!18, semithick] (6.15, -0.32) -- (6.15, 3.25);

  % --- Panel (ii): Sign-flip saddle-point reuse ---
  \node[font=\scriptsize\bfseries] at (9.80, 3.12) {(ii) Reuse Primal $\vb{K}$ via Sign-Flip Adjoint};

  \node[sbox, draw=blue!60!black, fill=blue!5] (jvpbox) at (7.80, 1.92) {%
    \textbf{JVP} ($\delta q_1{=}1,\;\delta\tau_3{=}1$)\\[1pt]
    $\vb{K}\!\begin{bmatrix}\delta\vb{a}\\ \delta\vb{\lambda}\end{bmatrix} = \begin{bmatrix}\delta\vb{\tau}-\delta\vb{r}_1\\ -\delta\vb{r}_2\end{bmatrix}$%
  };

  \node[sbox, draw=orange!70!black, fill=orange!6] (vjpbox) at (11.75, 1.92) {%
    \textbf{VJP} ($\bar{a}_1{=}1,\;\bar{\vb{\lambda}}{=}(1,1)$)\\[1pt]
    $\vb{K}\!\begin{bmatrix}\vb{w}_1\\ \textcolor{red!70!black}{-\vb{w}_2}\end{bmatrix} = \begin{bmatrix}\bar{\vb{a}}\\ \textcolor{red!70!black}{-\bar{\vb{\lambda}}}\end{bmatrix}$%
  };

  \node[sbox, draw=teal!65!black, fill=teal!5] (kbox) at (9.78, 0.65) {%
    \textbf{Same primal factorization:} $\vb{\Gamma} = \operatorname{diag}\!\bigl(\tfrac{3}{4},\tfrac{60}{19}\bigr)$\\
    $\vb{K} = \bigl[\begin{smallmatrix}\vb{M} & -\vb{J}_c\T \\ \vb{J}_c & \vb{0}\end{smallmatrix}\bigr]$ (non-symmetric, never refactored for $\vb{K}\T$)%
  };

  \draw[-{Stealth[length=3.4pt]}, blue!70!black, semithick] (kbox.north west) -- (jvpbox.south);
  \draw[-{Stealth[length=3.4pt]}, orange!80!black, semithick] (kbox.north east) -- (vjpbox.south);

  \node[teal!70!black] at (9.78, -0.15) {Pairing:\; $\bar{\vb{a}}\T\delta\vb{a} + \bar{\vb{\lambda}}\T\delta\vb{\lambda} = 9.072 = \bar{\vb{q}}\T\delta\vb{q} + \bar{\vb{\tau}}\T\delta\vb{\tau}$};
\end{tikzpicture}}
\end{minipage}
\byhand{contact}{Pinned-tip dynamics, JVP, and VJP by hand, reusing the RNEA derivatives and \textsc{MassSolve} of Listings~\ref{lst:rnea}--\ref{lst:aba-derivatives}.}{lst:contact}
\noindent All three functions in Listing~\ref{lst:contact} call the same \texttt{saddle\_solve}: free motion through \textsc{MassSolve}, then a small system in the Delassus matrix $\vb{\Gamma}$. The primal passes $(\vb{\tau}-\vb{h},\,-\dot{\vb{J}}_c\vb{v})$, the JVP passes the drifts at frozen $(\vb{a}^*,\vb{\lambda}^*)$, and the VJP passes $(\bar{\vb{a}},\,-\bar{\vb{\lambda}})$ and negates the second output, which is the sign flip of Proposition~\ref{prop:saddle}. No transposed system is ever factored. The terms in \texttt{lam @ E} account for the contact force turning relative to the links as $\vb{q}$ changes.

\noindent\begin{minipage}{\linewidth}
\byhand{contactcheck}{The same pinned tip with Articulus, continuing from the state and seeds of Listing~\ref{lst:aba-check}.}{lst:contact-check}
\end{minipage}

\noindent Listing~\ref{lst:contact-check} prints $\vb{a}^* = (-11.772,\,11.772,\,11.772)\T$ and $\vb{\lambda}^* = (0,\,2.943)\T$; for $\delta\vb{q}=\vb{e}_1$, $\delta\vb{\tau}=\vb{e}_3$, the tangents $\delta\vb{a} = (-0.6,\,0.6,\,0.6)\T$ and $\delta\vb{\lambda} = (10.772,\,-1.1)\T$; and for $\bar{\vb{a}}=\vb{e}_1$, $\bar{\vb{\lambda}}=(1,1)\T$, the cotangents $\bar{\vb{\tau}} = (0.7,\,0.3,\,-2.7)\T$ and $\bar{\vb{q}} = (11.772,\,9.81,\,9.81)\T$. The adjoint pairing holds: $\bar{\vb{a}}\T\delta\vb{a} + \bar{\vb{\lambda}}\T\delta\vb{\lambda} = 9.072 = \bar{\vb{q}}\T\delta\vb{q} + \bar{\vb{\tau}}\T\delta\vb{\tau}$. Articulus treats the tip as a 3D point, so its contact Jacobian has a zero row normal to the plane of motion. That makes the contact redundant (Section~\ref{sec:constrained-redundant}), and the least-norm solution sets the corresponding force to zero.
\end{examplebox}

\subsection{Impact Dynamics JVP and VJP}
\label{sec:impulses}

Rigid impacts with restitution coefficient $e \in [0, 1]$ solve the velocity-level saddle-point system
\begin{equation}
  \vb{M}(\vb{v}^+ - \vb{v}) - \vb{J}_c\T\vb{\Lambda} = \vb{0}, \qquad
  \vb{J}_c\vb{v}^+ + e\vb{J}_c\vb{v} = \vb{0},
  \label{eq:ext-impulse}
\end{equation}
whose Jacobian with respect to $(\vb{v}^+,\vb{\Lambda})$ is the \emph{same} saddle-point matrix $\vb{K}$ of Eq.~\eqref{eq:ext-primal-saddle}. Differentiating Eq.~\eqref{eq:ext-impulse} at a prescribed impact configuration, contact set, and fixed restitution $e$ yields $\vb{K}(\delta\vb{v}^+,\delta\vb{\Lambda}) = \allowbreak (\vb{M}\delta\vb{v} - \delta\vb{r}_1^{\mathrm{imp}},\;\allowbreak -e\vb{J}_c\delta\vb{v} - \delta\vb{r}_2^{\mathrm{imp}})$, where $\delta\vb{r}_1^{\mathrm{imp}} := (\delta\vb{M})(\vb{v}^+-\vb{v}) - (\delta\vb{J}_c\T)\vb{\Lambda}$ and $\delta\vb{r}_2^{\mathrm{imp}} := (\delta\vb{J}_c)(\vb{v}^+ + e\vb{v})$ are the configuration drifts at fixed $(\vb{v}^+,\vb{\Lambda})$ (if $e$ is differentiated, add $-(\delta e)\vb{J}_c\vb{v}$ to the lower RHS and $\bar{e}=-\vb{w}_2\T\vb{J}_c\vb{v}$ to the VJP; event-triggered impact-time sensitivities additionally require saltation matrices). Proposition~\ref{prop:saddle} therefore applies verbatim via $\vb{K}(\vb{w}_1,-\vb{w}_2) = (\bar{\vb{v}}^+,-\bar{\vb{\Lambda}})$ for full-row-rank $\vb{J}_c$ (with the same redundant-contact qualification in Eqs.~\eqref{eq:ext-redundant-proj}--\eqref{eq:ext-redundant-vjp} when $\vb{J}_c$ is rank-deficient), reusing the identical primal Delassus or proximal-ABA factors; the configuration pullback follows from gravity-free, zero-velocity \textsc{RNEA-VJP} at $\Delta\vb{v} = \vb{v}^+ - \vb{v}$ plus the kinematic frame-velocity pullback, and the pre-impact velocity cotangent is $\bar{\vb{v}} = \vb{M}\vb{w}_1 - e\vb{J}_c\T\vb{w}_2$.

\noindent\emph{Companion guides:} Dense constrained derivatives, support-path contact walks, and full impulse pseudocode appear in \href{https://lar.upatras.gr/articulus/articulus_math.pdf}{\emph{Mathematics and Algorithms}}~\citep{articulusmath}, Sections~19~(Contacts), 20~(Constrained dynamics), 31~(Derivatives of contacts), and~32~(Derivatives of the constrained dynamics); SIMD/CUDA solver details and rank-check thresholds appear in \href{https://lar.upatras.gr/articulus/articulus_implementation.pdf}{\emph{Implementation Guide}}~\citep{articulusimpl}, Sections~22~(Contacts) and~23~(Constrained dynamics).

% =========================================================================
\section{Affine Mimic-Joint Couplings}
\label{sec:mimic}
% =========================================================================

Parallel grippers (such as the Franka Panda's two symmetric fingers) and geared transmissions enforce fixed affine couplings $q_m = \kappa_m q_{s(m)} + \beta_m$ between follower and leader joints. Enforcing these couplings via Lagrange multipliers breaks tree sparsity and adds extra solver iterations; this section eliminates them directly in minimal reduced coordinates via bordered cluster elimination while preserving $O(N_b)$ forward, JVP, and VJP scaling for bounded cluster width.

\subsection{Affine Couplings and RNEA Differentiation}
\label{sec:mimic-rnea}

Let $m$ denote a scalar follower joint and $s(m)$ its independent scalar leader. Following the constraint-embedding perspective of \citet{jain2012multibody} and its specialization to mimic joints by \citet{kumar2017}, we eliminate follower coordinates directly in minimal reduced coordinates. Non-Euclidean manifold joints (e.g., spherical $\SO(3)$ or floating-base $\SE(3)$ joints) are always independent and enter via identity maps on their intrinsic tangent spaces; mimic dependencies must be cycle-free, and chained couplings are composed at model construction ($q_2 = \kappa_2 q_1 + \beta_2,\; q_3 = \kappa_3 q_2 + \beta_3 \Rightarrow q_3 = \kappa_3\kappa_2 q_1 + \kappa_3\beta_2 + \beta_3$) so every follower maps directly to an independent scalar leader.

Collecting the independent tangent coordinates in $\vb{v}_r \in \R^{n_v}$ and the full tree tangent coordinates in $\tilde{\vb{v}} \in \R^{\tilde{n}_v}$ defines the constant, full-column-rank embedding matrix $\vb{G} \in \R^{\tilde{n}_v \times n_v}$ (containing an $n_v\times n_v$ identity submatrix on the independent coordinates and a single entry $\kappa_m$ in row $m$, column $s(m)$ for each follower, so $\operatorname{rank}\vb{G} = n_v$). By virtual work invariance, $\vb{\tau}_r\T\delta\vb{q}_r = \tilde{\vb{\tau}}\T\delta\tilde{\vb{q}} = \tilde{\vb{\tau}}\T(\vb{G}\delta\vb{q}_r) = (\vb{G}\T\tilde{\vb{\tau}})\T\delta\vb{q}_r$ for all $\delta\vb{q}_r$, which gives the reduced equations of motion with $\vb{M}_r = \vb{G}\T\tilde{\vb{M}}\vb{G} \succ 0$ whenever $\tilde{\vb{M}} \succ 0$:
\begin{equation}
  \tilde{\vb{q}} = \vb{G}\vb{q}_r + \vb{\beta}, \qquad
  \tilde{\vb{v}} = \vb{G}\vb{v}_r, \qquad
  \tilde{\vb{a}} = \vb{G}\vb{a}_r, \qquad
  \vb{M}_r = \vb{G}\T\tilde{\vb{M}}\vb{G}, \qquad
  \vb{\tau}_r = \vb{G}\T\tilde{\vb{\tau}},
  \label{eq:ext-mimic-def}
\end{equation}
where $\tilde{\vb{q}} = \vb{G}\vb{q}_r + \vb{\beta}$ is shorthand for applying the affine coupling $q_m = \kappa_m q_{s(m)} + \beta_m$ to each follower joint while passing independent (including non-Euclidean manifold) joints through identically. In practice $\vb{G}$ is never materialized as a matrix: multiplying by $\vb{G}$ expands each follower from its leader in $O(1)$, and multiplying by $\vb{G}\T$ folds each follower entry onto its leader scaled by $\kappa_m$. Because $\vb{G}$ is constant (general nonlinear constraint embeddings $\tilde{\vb{q}}=\Psi(\vb{q}_r)$ with configuration-dependent $\vb{G}(\vb{q}_r)$ introduce an extra acceleration bias $\dot{\vb{G}}\vb{v}_r$ and configuration-dependent Jacobian derivatives~\citep{jain2012multibody,volpi2026adapting}), differentiating reduced inverse dynamics $\mathrm{RNEA}_r(\vb{q}_r,\vb{v}_r,\vb{a}_r) = \vb{G}\T\mathrm{RNEA}(\vb{G}\vb{q}_r+\vb{\beta},\,\vb{G}\vb{v}_r,\,\vb{G}\vb{a}_r)$ requires no structural change to the tree sweeps:
\begin{itemize}[leftmargin=1.8em,itemsep=2pt]
  \item \textbf{Mimic RNEA-JVP:} Differentiating Eq.~\eqref{eq:ext-mimic-def} with constant $\vb{G}$ gives $\delta\vb{\tau}_r = \vb{G}\T\delta\tilde{\vb{\tau}}$: expand tangents $(\delta\tilde{\vb{q}},\delta\tilde{\vb{v}},\delta\tilde{\vb{a}}) = (\vb{G}\delta\vb{q}_r, \vb{G}\delta\vb{v}_r, \vb{G}\delta\vb{a}_r)$, run Algorithm~\ref{alg:rnea-jvp} on the tree, and fold each follower's tangent torque onto its leader via $\delta\tau_{r,s(m)} \mathrel{+}= \kappa_m\delta\tilde{\tau}_m$. Because Articulus defines joint-level dynamics (armature $\vb{A}_i$, damping $\vb{D}_{\mathrm{damp},i}$, friction $\vb{\tau}_i^{\mathrm{fric}}$) on the independent actuated coordinates $\vb{q}_r$, follower joint-level terms vanish and only the spatial wrench projection $\kappa_m\sv{S}_m\T\delta\sv{F}_m$ is folded.
  \item \textbf{Mimic RNEA-VJP:} Pairing $\bar{\vb{\tau}}_r\T\delta\vb{\tau}_r = \bar{\vb{\tau}}_r\T(\vb{G}\T\delta\tilde{\vb{\tau}}) = (\vb{G}\bar{\vb{\tau}}_r)\T\delta\tilde{\vb{\tau}}$ shows that the tree-level output cotangent is $\bar{\tilde{\vb{\tau}}} = \vb{G}\bar{\vb{\tau}}_r$ (seeding each mimic body $m$ with $\bar{\sv{F}}_m \mathrel{+}= \sv{S}_m\kappa_m\bar{\tau}_{r,s(m)}$ before the root-to-leaves sweep of Algorithm~\ref{alg:rnea-vjp}). Running Algorithm~\ref{alg:rnea-vjp} returns $(\bar{\tilde{\vb{q}}},\bar{\tilde{\vb{v}}},\bar{\tilde{\vb{a}}})$, which pair with $(\vb{G}\delta\vb{q}_r,\vb{G}\delta\vb{v}_r,\vb{G}\delta\vb{a}_r)$ to give $(\bar{\vb{q}}_r,\bar{\vb{v}}_r,\bar{\vb{a}}_r) = (\vb{G}\T\bar{\tilde{\vb{q}}},\,\vb{G}\T\bar{\tilde{\vb{v}}},\,\vb{G}\T\bar{\tilde{\vb{a}}})$, folding each follower's cotangents onto column $s(m)$ scaled by $\kappa_m$.
\end{itemize}
\subsection{Clustered Constraint-Embedding ABA-JVP and ABA-VJP}
\label{sec:mimic-aba}

In reduced coordinates $\vb{q}_r$, the forward-dynamics equilibrium $\vb{M}_r(\vb{q}_r)\vb{a}_r^* + \vb{G}\T\tilde{\vb{h}} = \vb{\tau}_r$ has the same affine form as Eq.~\eqref{eq:ext-aba-implicit}. Therefore both implicit differentiation identities (Eqs.~\eqref{eq:ext-aba-jvp} and~\eqref{eq:ext-aba-vjp}) hold verbatim with $\vb{M}_r$ in place of $\vb{M}$ and $\mathrm{RNEA}_r$-JVP/VJP in place of RNEA-JVP/VJP. The only component that changes is the matrix-free linear solve $\vb{z} = \vb{M}_r(\vb{q}_r)^{-1}\vb{r}$.

\paragraph{Clustered elimination.}
Standard ABA eliminates each joint acceleration as soon as its body is visited. With a mimic coupling $a_m = \kappa_m a_{r,s(m)}$, a leader and its followers share one scalar acceleration $y_c := a_{r,s(m)}$, which cannot be eliminated until all of them have contributed. Following \citet{jain2012multibody}, \citet{kumar2017}, and \citet{chignoli2025}, we group each leader and its followers into a \emph{cluster} $c$ with scaled motion axes $\tilde{\sv{S}}_b = \kappa_b\sv{S}_b$ ($\kappa_b = 1$ at the leader). In the leaves-to-root sweep, $y_c$ stays \emph{open} from the cluster's members up to their lowest common ancestor (LCA), where it is eliminated. In between, each body $b$ carries its open accelerations $\vb{y}_{\operatorname{alive}(b)}$ next to its spatial acceleration:
\begin{equation}
  \begin{bmatrix}\sv{F}_b \\ \vb{\eta}_{\mathrm{res},b}\end{bmatrix}
  = \begin{bmatrix}\sv{I}_b^A & \sv{U}_{y,b} \\ \sv{U}_{y,b}\T & \vb{D}_{y,b}\end{bmatrix}
    \begin{bmatrix}\sv{A}_b \\ \vb{y}_{\operatorname{alive}(b)}\end{bmatrix}
  + \begin{bmatrix}\sv{B}_b^A \\ -\vb{\eta}_b\end{bmatrix},
  \label{eq:ext-mimic-invariant}
\end{equation}
where $\sv{U}_{y,b}$ couples spatial and open accelerations, $\vb{D}_{y,b}$ is the inertia of the open accelerations, $\vb{\eta}_b$ collects their right-hand sides, and $\vb{\eta}_{\mathrm{res},b}$ is the torque balance still missing. Four local operations preserve this form at each body:
\begin{enumerate}[leftmargin=2em,itemsep=2pt]
  \item \emph{Insert a cluster member:} if $b \in c$, substitute $\sv{A}_b = \sv{A}_b^{\mathrm{lock}} + \tilde{\sv{S}}_b y_c$ and add the projected torque balance $\tilde{\sv{S}}_b\T\sv{F}_b$ to row $c$. The leader also adds its joint-level terms (torque, damping, friction, and armature).
  \item \emph{Eliminate a regular joint:} as in ABA, form $\sv{U}_b = \sv{I}_b^A\sv{S}_b$ and $\vb{D}_b = \sv{S}_b\T\sv{U}_b + \vb{A}_b$. The Schur complement on $\vb{D}_b$ now also updates the open blocks, through the coupling $\vb{W}_b := \sv{S}_b\T\sv{U}_{y,b}$; we mark the updated blocks ($\sv{U}_E^*, \vb{D}_{EE}^*, \vb{D}_{OE}^*, \vb{\eta}_b^*$) with a star.
  \item \emph{Close clusters:} let $E$ be the clusters whose LCA is $b$ and $O$ the ones that remain open. All members of $E$ have contributed, so $\vb{\eta}_{\mathrm{res},E} = \vb{0}$, and a Schur complement on $\vb{D}_{EE}^*$ eliminates $\vb{y}_E$, updating the body through $\sv{U}_E^*$ and the open clusters through $\vb{D}_{OE}^*$.
  \item \emph{Fold into the parent:} transport the remaining blocks to $\pi(b)$. Clusters that span several root branches close at the world, $b=0$.
\end{enumerate}
The root-to-leaves sweep recovers $\vb{y}_E$ at each LCA and the regular accelerations at each joint. The cost is $O(N_b k_{\max}^2 + \sum_{\mathrm{LCA}} |E|^3)$, where $k_{\max}$ is the largest number of clusters open at once, which is $O(N_b)$ for grippers, hands, and similar local couplings. Section~22 (Mimic ABA) of \emph{Mathematics and Algorithms}~\citep{articulusmath} gives the full pseudocode.

\begin{lemma}[Factor Reuse for Mimic Joints]
\label{lem:mimic-rhs}
The factors $\sv{U}_b$, $\vb{D}_b$, $\vb{W}_b$, $\sv{U}_E^*$, $\vb{D}_{EE}^*$, and $\vb{D}_{OE}^*$ kept from the clustered ABA depend only on $\vb{q}_r$. Repeating its sweeps on a right-hand side $\vb{r}$ alone (\textup{\textsc{ClusteredMassSolve}}, Algorithm~\ref{alg:mimic-solve}) computes $\vb{z} = \vb{M}_r(\vb{q}_r)^{-1}\vb{r}$ exactly, in $O(N_b k_{\max}^2 + \sum_{\mathrm{LCA}} |E|^2)$, without assembling $\vb{M}_r$.
\end{lemma}

\begin{proof}
The four operations are exact block eliminations, so the clustered ABA factors $\vb{M}_r = \vb{G}\T\tilde{\vb{M}}\vb{G}$~\citep{chignoli2025}. Torques, damping, friction, gravity, and Coriolis terms enter only the right-hand sides $(\sv{B}_b^A, \vb{\eta}_b)$ and never the factors. Setting $\vb{\tau}_r = \vb{r}$ and all other bias terms to zero therefore applies $\vb{M}_r^{-1}$ to $\vb{r}$.
\end{proof}

\begin{remark}[Relation to constraint-embedding dynamics derivatives]
Recently, \citet{volpi2026adapting} extended first-order analytical rigid-body dynamics derivatives to general \emph{nonlinear} constraint-embedding closed-chain models (where $\vb{G}(\vb{q}_r)$ depends on configuration), targeting dense Jacobians. For affine mimic couplings ($\dot{\vb{G}} = \vb{0}$), Lemma~\ref{lem:mimic-rhs} and Algorithm~\ref{alg:mimic-solve} exploit the constant embedding directly to obtain matrix-free $O(N_b)$ JVPs and VJPs on retained clustered-ABA factors across CPU, SIMD, and CUDA without assembling $\vb{M}_r$ or dense Jacobians.
\end{remark}

\begin{algorithm}[t]
\caption{Mimic-Joint \textsc{ClusteredMassSolve}, \textsc{Mimic-ABA-JVP}, and \textsc{Mimic-ABA-VJP}}
\label{alg:mimic-solve}
\begin{algorithmic}[1]
\small
\STATE \textbf{function} \textsc{ClusteredMassSolve}$(\vb{r};\,\text{cached primal cluster factors})$
  \STATE \quad Initialize $\sv{R}_b \leftarrow \vb{0}$ ($b=1,\dots,N_b$) and $\vb{\eta}_b \leftarrow \vb{0}$ ($b=0,\dots,N_b$).
  \STATE \quad \textbf{for} $b = N_b, \dots, 1$:
    \STATE \qquad If $b \in c$: $\vb{\eta}_b[c] \mathrel{+}= (r_{\mathrm{leader}} \text{ if leader else } 0) - \tilde{\sv{S}}_b\T\sv{R}_b$.
    \STATE \qquad If regular joint: $\vb{\rho}_b \leftarrow \vb{r}_b - \sv{S}_b\T\sv{R}_b$, \; $\vb{\eta}_b^* \leftarrow \vb{\eta}_b - \vb{W}_b\T\vb{D}_b^{-1}\vb{\rho}_b$, \; $\sv{R}_b \mathrel{+}= \sv{U}_b\vb{D}_b^{-1}\vb{\rho}_b$.
    \STATE \qquad If LCA $E$ at $b$: $\vb{z}_E \leftarrow (\vb{D}_{EE}^*)^{-1}\vb{\eta}_{b,E}^*$, \; $\sv{R}_b \mathrel{+}= \sv{U}_E^*\vb{z}_E$, \; $\vb{\eta}_{b,O}^* \mathrel{-}= \vb{D}_{OE}^*\vb{z}_E$.
    \STATE \qquad If $\pi(b) > 0$: $\sv{R}_{\pi(b)} \mathrel{+}= \Ad{\vb{T}_b}\T\sv{R}_b$; merge open entries $\vb{\eta}_{b,O}^*$ into parent $\pi(b)$ (incl.\ $\pi(b)=0$).
  \STATE \quad Set $\sv{Y}_0 \leftarrow \vb{0}$; if world-LCA set $E_0$ closed at $b=0$: $\vb{z}_{E_0} \leftarrow (\vb{D}_{0,E_0E_0}^*)^{-1}\vb{\eta}_{0,E_0}^*$.
  \STATE \quad \textbf{for} $b = 1, \dots, N_b$:
    \STATE \qquad $\sv{Y}_b^{\mathrm{lock}} \leftarrow \Ad{\vb{T}_b}\sv{Y}_{\pi(b)}$.
    \STATE \qquad If LCA $E$ closed at $b$: $\vb{z}_E \leftarrow (\vb{D}_{EE}^*)^{-1}\bigl(\vb{\eta}_{b,E}^* - (\sv{U}_E^*)\T\sv{Y}_b^{\mathrm{lock}} - \sum_{o\in O}\vb{D}_{Eo}^* z_o\bigr)$.
    \STATE \qquad If regular joint: $\vb{z}_b \leftarrow \vb{D}_b^{-1}\bigl(\vb{\rho}_b - \sv{U}_b\T\sv{Y}_b^{\mathrm{lock}} - \sum_t \vb{W}_{b,t} z_t\bigr)$, \; $\sv{Y}_b \leftarrow \sv{Y}_b^{\mathrm{lock}} + \sv{S}_b\vb{z}_b$; else ($b \in c$): $\sv{Y}_b \leftarrow \sv{Y}_b^{\mathrm{lock}} + \tilde{\sv{S}}_b z_c$ and record $z_c$ at leader slot.
  \STATE \quad \textbf{return} $\vb{z} = \vb{M}_r(\vb{q}_r)^{-1}\vb{r}$.
\STATE
\STATE \textbf{function} \textsc{Mimic-ABA-JVP}$(\vb{q}_r,\vb{v}_r,\vb{\tau}_r;\,\delta\vb{q}_r,\delta\vb{v}_r,\delta\vb{\tau}_r)$
  \STATE \quad $\vb{g}_r \leftarrow \textsc{Mimic-RNEA-JVP}(\vb{q}_r,\vb{v}_r,\vb{a}_r^*;\,\delta\vb{q}_r,\delta\vb{v}_r,\vb{0})$ (Section~\ref{sec:mimic-rnea}).
  \STATE \quad \textbf{return} $\delta\vb{a}_r \leftarrow \textsc{ClusteredMassSolve}(\delta\vb{\tau}_r - \vb{g}_r)$.
\STATE
\STATE \textbf{function} \textsc{Mimic-ABA-VJP}$(\vb{q}_r,\vb{v}_r,\vb{\tau}_r;\,\bar{\vb{a}}_r)$
  \STATE \quad $\vb{z}_r \leftarrow \textsc{ClusteredMassSolve}(\bar{\vb{a}}_r)$; \; $(\bar{\vb{q}}_r^{\mathrm{id}}, \bar{\vb{v}}_r^{\mathrm{id}}, \_) \leftarrow \textsc{Mimic-RNEA-VJP}(\vb{q}_r,\vb{v}_r,\vb{a}_r^*;\,\bar{\vb{\tau}}_r=\vb{z}_r)$.
  \STATE \quad \textbf{return} $(\bar{\vb{q}}_r \leftarrow -\bar{\vb{q}}_r^{\mathrm{id}},\;\bar{\vb{v}}_r \leftarrow -\bar{\vb{v}}_r^{\mathrm{id}},\;\bar{\vb{\tau}}_r \leftarrow \vb{z}_r)$.
\end{algorithmic}
\end{algorithm}

\begin{examplebox}[Planar 3R Elbow-Wrist Arm with Level-Keeping Mimic Wrist ($q_3 = -q_2$)]
\begin{minipage}{\linewidth}
Couple wrist joint~3 to elbow leader joint~2 via $q_3 = -q_2$ (keeping link~3 parallel to link~1, $\theta_3 = q_1 + q_2 + q_3 = q_1$). With reduced coordinates $\vb{q}_r=(q_1,q_2)$ and $\vb{G}=\bigl[\begin{smallmatrix}1&0\\0&1\\0&-1\end{smallmatrix}\bigr]$, releasing from $\vb{q}_r=(0,\pi/2)$, $\vb{v}_r=\vb{0}$, $\vb{\tau}_r=\vb{0}$ expands to the Z-pose $\tilde{\vb{q}}=(0,\pi/2,-\pi/2)$ with $\vb{M}_r = \bigl[\begin{smallmatrix}5 & 4/3 \\ 4/3 & 4/3\end{smallmatrix}\bigr]$ and $\vb{M}_r^{-1} = \tfrac{1}{44}\bigl[\begin{smallmatrix}12 & -12 \\ -12 & 45\end{smallmatrix}\bigr]$.
\exfig{%
\begin{tikzpicture}[
  font=\scriptsize,
  link/.style={fill=black!6, draw=black!85, line width=0.75pt, rounded corners=2.7pt},
  belt/.style={draw=teal!70!black, densely dashed, semithick},
  tnode/.style={circle, draw=black!75, fill=black!5, minimum size=15pt, inner sep=0.5pt, font=\scriptsize\bfseries}
]
  % --- Panel (i): Level-keeping parallelogram / pulley transmission ---
  \node[font=\scriptsize\bfseries] at (3.00, 2.86) {(i) Level-Keeping Mimic Wrist ($q_3 = -q_2$)};
  \coordinate (A1) at (1.10, 0.55);
  \coordinate (A2) at (2.70, 0.55);
  \coordinate (A3) at (2.70, 2.15);
  \coordinate (AT) at (4.30, 2.15);

  % Translucent shaded free-fall pose: link 1 & link 3 stay strictly parallel (-14 deg), link 2 stays vertical!
  \coordinate (G2) at ($(A1) + (-14:1.60)$);
  \coordinate (G3) at ($(G2) + (0, 1.60)$);
  \coordinate (GT) at ($(G3) + (-14:1.60)$);
  \ghostarm{teal}{A1}{G2}{G3}{GT}

  % Ground under A1
  \fill[pattern=north east lines, pattern color=black!40] (0.75, 0.06) rectangle (1.45, 0.21);
  \draw[black!85, semithick] (0.70, 0.21) -- (1.50, 0.21);
  \draw[fill=black!7, draw=black!85, thin] (0.90, 0.21) -- (1.02, 0.55) -- (1.18, 0.55) -- (1.30, 0.21) -- cycle;

  % Nominal Z-pose links
  \draw[link] ([xshift=-2.6pt,yshift=-2.6pt]A1) rectangle ([xshift=2.6pt,yshift=2.6pt]A2);
  \draw[link] ([xshift=-2.6pt,yshift=-2.6pt]A2) rectangle ([xshift=2.6pt,yshift=2.6pt]A3);
  \draw[link] ([xshift=-2.6pt,yshift=-2.6pt]A3) rectangle ([xshift=2.6pt,yshift=2.6pt]AT);

  % 1:1 timing-belt / pulley coupling between leader J2 and follower J3
  \draw[teal!70!black, semithick] (A2) circle (6.8pt);
  \draw[teal!70!black, semithick] (A3) circle (6.8pt);
  \draw[belt] ([xshift=-6.8pt]A2) -- ([xshift=-6.8pt]A3);
  \draw[belt] ([xshift=6.8pt]A2) -- ([xshift=6.8pt]A3);

  \node[teal!70!black, anchor=west, align=left] at (3.05, 0.62) {Leader $q_2$\\[-1pt]$a_2^*{=}{+}8.03$};
  \node[teal!70!black, anchor=east, align=right] at (2.34, 2.20) {Follower\\[-1pt]$q_3{=}{-}q_2$};
  \node[black!62, anchor=west, align=left] at (4.42, 1.75) {Link~3 stays\\[-1pt]parallel to\\[-1pt]Link~1 ($\theta_3{=}\theta_1$)};

  \foreach \p in {A1, A2, A3} {\fill[white, draw=black!85, semithick] (\p) circle (2.7pt); \fill[black!85] (\p) circle (0.9pt);}
  \comdot{1.90, 0.55} \comdot{2.70, 1.35} \comdot{3.50, 2.15}
  \fill[black!85] (AT) circle (1.7pt);

  % Divider
  \draw[black!18, semithick] (6.30, -0.18) -- (6.30, 3.00);

  % --- Panel (ii): Mimic Cluster & LCA Elimination ---
  \node[font=\scriptsize\bfseries] at (9.75, 2.86) {(ii) Mimic Cluster Tree \& Pivots (LCA = Body~2)};

  \node[draw=black!70, fill=black!5, rounded corners=1.5pt, inner sep=2.5pt, font=\scriptsize\bfseries] (t0) at (7.05, 1.62) {$0$};
  \node[tnode] (t1) at (8.20, 1.62) {$1$};

  \draw[teal!65!black, densely dashed, fill=teal!6, rounded corners=3pt, line width=0.7pt] (8.78, 0.92) rectangle (12.38, 2.30);
  \node[teal!70!black, font=\tiny\bfseries] at (10.58, 2.12) {Mimic Cluster $E$ (LCA $=$ Body~2)};
  \node[tnode, draw=teal!70!black, fill=white] (t2) at (9.72, 1.50) {$2$};
  \node[tnode, draw=teal!70!black, fill=white] (t3) at (11.65, 1.50) {$3$};

  \draw[-{Stealth[length=3.4pt]}, semithick] (t0) -- (t1);
  \draw[-{Stealth[length=3.4pt]}, semithick] (t1) -- (t2);
  \draw[-{Stealth[length=3.4pt]}, teal!70!black, semithick] (t2) -- node[above=1pt, font=\tiny, teal!70!black] {$\kappa_3{=}-1$} (t3);

  \node[font=\tiny, black!70] at (8.20, 1.04) {$D_1{=}\tfrac{11}{3}$};
  \node[font=\tiny, teal!70!black] at (9.72, 1.08) {close $D_{EE}^*{=}\tfrac{4}{3}$};
  \node[font=\tiny, teal!70!black] at (11.65, 1.08) {open $D_y{=}\tfrac{1}{3}$};

  \node[align=left, draw=black!22, fill=black!2, rounded corners=1.5pt, inner sep=3.5pt] at (9.75, 0.24) {%
    $h_{r,2} = \tilde{h}_2 - \tilde{h}_3 = 4.905 - 4.905 = 0$,\quad $D_1 D_{EE}^* = \tfrac{44}{9} = \det(\vb{M}_r)$%
  };
\end{tikzpicture}}
\end{minipage}
\byhand{mimic}{The mimic wrist by hand, by projecting the open-chain functions with $\vb{G}$.}{lst:mimic}
\noindent Listing~\ref{lst:mimic} projects the open-chain functions onto the independent coordinates: expand with $\vb{G}$, run RNEA or its derivative, and fold back with $\vb{G}\T$. It forms $\vb{M}_r$ explicitly, which shows the mathematics but costs more than $O(N_b)$; the clustered elimination that Articulus runs gives the same results without assembling it.

\noindent\begin{minipage}{\linewidth}
\byhand{mimiccheck}{The mimic wrist with Articulus. A \texttt{<mimic>} tag added to the URDF couples the joints.}{lst:mimic-check}
\end{minipage}

\noindent With Articulus, only the model changes; the calls are those of Listings~\ref{lst:aba} and~\ref{lst:aba-check}. Listing~\ref{lst:mimic-check} prints $\vb{a}_r^* = (-8.0264,\,8.0264)\T$; for $\delta\vb{q}_r=\vb{e}_2$, $\delta\vb{a}_r = (0,\,-1.0033)\T$; and for $\bar{\vb{a}}_r=\vb{e}_2$, $\bar{\vb{\tau}}_r = (-0.2727,\,1.0227)\T$ and $\bar{\vb{q}}_r = (11.0363,\,-1.0033)\T$. Hence $\bar{\vb{a}}_r\T\delta\vb{a}_r = -1.0033 = \bar{\vb{q}}_r\T\delta\vb{q}_r$. The pivots in the sketch satisfy $D_1 D_{EE}^* = \tfrac{11}{3}\cdot\tfrac{4}{3} = \tfrac{44}{9} = \det\vb{M}_r$, a quick check for an implementation of the clustered elimination.
\end{examplebox}

\noindent\emph{Companion guides:} Cluster precomputation, mimic CRBA/$\vb{M}_r^{-1}$, and dense projections appear in \href{https://lar.upatras.gr/articulus/articulus_math.pdf}{\emph{Mathematics and Algorithms}}~\citep{articulusmath}, Sections~21~(Mimic joints), 22~(Mimic ABA), and~33~(Mimic-joint derivatives); memory layouts and measured mimic overhead appear in \href{https://lar.upatras.gr/articulus/articulus_implementation.pdf}{\emph{Implementation Guide}}~\citep{articulusimpl}, Section~24~(Mimic joints).

% =========================================================================
\section{Differentiable Simulation and Closed-Loop Policy BPTT}
\label{sec:steps}
% =========================================================================

Real trajectory optimization and policy-learning loops differentiate \emph{discrete-time simulation steps}, not isolated continuous accelerations. Because a semi-implicit Euler integrator updates velocity before integrating configuration on the Lie-group manifold, the integrator contributes its own $(\Delta t)^2$ coupling and manifold Jacobian differentials; fusing dynamics and integration into one differentiable operator avoids unrolling internal physics sweeps into the ML autograd graph.

\subsection{Semi-Implicit Euler Step and Manifold Integration Differentials}
\label{sec:step-jvp-vjp}

Let $\vb{x} = (\vb{q},\vb{v})$ and write $\vb{a} = F(\vb{q},\vb{v},\vb{\tau})$ for unconstrained ABA, or $(\vb{a}, \vb{\lambda}) = (F(\vb{q},\vb{v},\vb{\tau}),\,\Lambda(\vb{q},\vb{v},\vb{\tau}))$ for constrained ABA (with partial Jacobians $\vb{F}_q, \vb{F}_v, \vb{F}_\tau$ and $\vb{\Lambda}_q, \vb{\Lambda}_v, \vb{\Lambda}_\tau$). Below, bracketed contact terms apply to constrained steps and are omitted for unconstrained steps. One semi-implicit Euler step of fixed size $\Delta t$ updates velocity \emph{before} integrating configuration on the Lie-group manifold:
\begin{equation}
  \vb{a} = F(\vb{q},\vb{v},\vb{\tau}), \quad
  [\vb{\lambda} = \Lambda(\vb{q},\vb{v},\vb{\tau})], \quad
  \vb{v}^+ = \vb{v} + \Delta t\,\vb{a}, \quad
  \vb{q}^+ = \operatorname{integrate}(\vb{q}, \vb{v}^+, \Delta t) = \vb{q} \oplus (\Delta t\,\vb{v}^+).
  \label{eq:ext-step-primal}
\end{equation}
Linearizing $\vb{q}^+ = \vb{q}\,\Exp(\Delta t\,\vb{v}^+)$ on each group joint via right-perturbation conjugation and Eq.~\eqref{eq:ext-jr} gives $\delta\vb{q}^+ = \vb{\Phi}_q\delta\vb{q} + \vb{\Phi}_v\delta\vb{v}^+$ with block-diagonal integration differentials:
\begin{equation}
  \vb{\Phi}_q = \Ad{\Exp(-\Delta t\,\vb{v}^+)}, \qquad
  \vb{\Phi}_v = \Delta t\,\vb{J}_r(\Delta t\,\vb{v}^+)
  \label{eq:ext-phi}
\end{equation}
on group joints, and $(\vb{I}, \Delta t\,\vb{I})$ on Euclidean joints.

\paragraph{Fused Step-JVP.} Differentiating Eq.~\eqref{eq:ext-step-primal} in forward dependency order requires one dynamics JVP followed by vector updates:
\begin{equation}
  \delta\vb{a} = \vb{F}_q\delta\vb{q} + \vb{F}_v\delta\vb{v} + \vb{F}_\tau\delta\vb{\tau}, \quad
  [\delta\vb{\lambda} = \vb{\Lambda}_q\delta\vb{q} + \vb{\Lambda}_v\delta\vb{v} + \vb{\Lambda}_\tau\delta\vb{\tau}], \quad
  \delta\vb{v}^+ = \delta\vb{v} + \Delta t\,\delta\vb{a}, \quad
  \delta\vb{q}^+ = \vb{\Phi}_q\delta\vb{q} + \vb{\Phi}_v\delta\vb{v}^+.
  \label{eq:ext-step-jvp}
\end{equation}

\paragraph{Fused Step-VJP.} Given output cotangents $(\bar{\vb{q}}^+,\bar{\vb{v}}^+)$ (and $\bar{\vb{\lambda}}$ for a constrained step), expand the pairing $(\bar{\vb{q}}^+)\T\delta\vb{q}^+ + (\bar{\vb{v}}^+)\T\delta\vb{v}^+ + [\bar{\vb{\lambda}}\T\delta\vb{\lambda}]$ from last assignment to first:
\begin{align*}
  (\bar{\vb{q}}^+)\T\delta\vb{q}^+ + (\bar{\vb{v}}^+)\T\delta\vb{v}^+ + [\bar{\vb{\lambda}}\T\delta\vb{\lambda}]
  &= (\vb{\Phi}_q\T\bar{\vb{q}}^+)\T\delta\vb{q} + (\bar{\vb{v}}^+ + \vb{\Phi}_v\T\bar{\vb{q}}^+)\T\delta\vb{v}^+ + [\bar{\vb{\lambda}}\T\delta\vb{\lambda}] \\
  &= \bar{\vb{q}}_{\mathrm{int}}\T\delta\vb{q} + \bar{\vb{v}}_{\mathrm{int}}\T\delta\vb{v} + (\Delta t\,\bar{\vb{v}}_{\mathrm{int}})\T\delta\vb{a} + [\bar{\vb{\lambda}}\T\delta\vb{\lambda}].
\end{align*}
Therefore, pulling back through integration yields
\begin{equation}
  \bar{\vb{q}}_{\mathrm{int}} = \vb{\Phi}_q\T\bar{\vb{q}}^+, \qquad
  \bar{\vb{v}}_{\mathrm{int}} = \bar{\vb{v}}^+ + \vb{\Phi}_v\T\bar{\vb{q}}^+,
  \label{eq:ext-step-int-vjp}
\end{equation}
followed by a single dynamics VJP seeded with $\bar{\vb{a}} = \Delta t\,\bar{\vb{v}}_{\mathrm{int}}$ (and $\bar{\vb{\lambda}}$ if constrained):
\begin{equation}
  \bar{\vb{q}} = \bar{\vb{q}}_{\mathrm{int}} + \vb{F}_q\T\bar{\vb{a}} + [\vb{\Lambda}_q\T\bar{\vb{\lambda}}], \qquad
  \bar{\vb{v}} = \bar{\vb{v}}_{\mathrm{int}} + \vb{F}_v\T\bar{\vb{a}} + [\vb{\Lambda}_v\T\bar{\vb{\lambda}}], \qquad
  \bar{\vb{\tau}} = \vb{F}_\tau\T\bar{\vb{a}} + [\vb{\Lambda}_\tau\T\bar{\vb{\lambda}}],
  \label{eq:ext-step-vjp}
\end{equation}
where the bracketed contact-multiplier terms are present for constrained steps and vanish for unconstrained steps. Notice that feeding $\bar{\vb{v}}_{\mathrm{int}} = \bar{\vb{v}}^+ + \vb{\Phi}_v\T\bar{\vb{q}}^+$ into $\bar{\vb{a}} = \Delta t\,\bar{\vb{v}}_{\mathrm{int}}$ automatically captures the $O((\Delta t)^2)$ torque-to-next-position sensitivity of semi-implicit Euler in one dynamics VJP. Articulus exposes Eqs.~\eqref{eq:ext-step-jvp}--\eqref{eq:ext-step-vjp} as a single fused PyTorch/JAX custom operator. In PyTorch, each rollout step then adds one autograd node instead of at least four (dynamics, scaling by $\Delta t$, velocity addition, and integration), with or without contacts, and floating-base gradients remain exact on $\SE(3)$.

\subsection{Closed-Loop Neural Policy BPTT and Forward Sensitivities}
\label{sec:closed-loop-bptt}

Consider a $T$-step closed-loop rollout from a fixed initial state $\vb{x}_0$ under a differentiable feedback policy $\vb{\tau}_t = \pi_{\vb{\theta}}(\vb{x}_t)$ with policy parameters $\vb{\theta}$ (which may include an internal observation map $\vb{o}(\vb{x}_t)$) and a fixed contact schedule. Writing the fused step transition as $\vb{x}_{t+1} = S_t(\vb{x}_t, \vb{\tau}_t)$ and contact wrench as $\vb{\lambda}_t = \Lambda_t(\vb{x}_t, \vb{\tau}_t)$, the scalar trajectory loss is
\begin{equation}
  \mathcal{L}(\vb{\theta}) = \phi(\vb{x}_T) + \sum_{t=0}^{T-1}\ell_t(\vb{x}_t, \vb{\tau}_t, \vb{\lambda}_t),
  \label{eq:ext-rollout-loss}
\end{equation}
where the $\vb{\lambda}_t$ argument is omitted for unconstrained rollouts. Denote the local Jacobians at step $t$ by $\vb{\pi}_{t,x} := \partial_{\vb{x}}\pi_{\vb{\theta}}(\vb{x}_t)$, $\vb{\pi}_{t,\theta} := \partial_{\vb{\theta}}\pi_{\vb{\theta}}(\vb{x}_t)$, $(\vb{S}_{t,x}, \vb{S}_{t,\tau})$, and $(\vb{\Lambda}_{t,x}, \vb{\Lambda}_{t,\tau})$; none of these matrices are assembled, as every product is applied matrix-free via Step-JVP/VJP (Eqs.~\eqref{eq:ext-step-jvp}--\eqref{eq:ext-step-vjp}) and the policy's own JVP/VJP.

\paragraph{Forward-mode sensitivity (JVP, tape-free).}
Given a parameter perturbation $\delta\vb{\theta}$ (with $\delta\vb{x}_0 = \vb{0}$), propagate state, control, and contact tangents alongside the primal rollout for $t = 0, \dots, T-1$:
\begin{equation}
  \delta\vb{\tau}_t = \vb{\pi}_{t,x}\delta\vb{x}_t + \vb{\pi}_{t,\theta}\delta\vb{\theta}, \qquad
  [\delta\vb{\lambda}_t = \vb{\Lambda}_{t,x}\delta\vb{x}_t + \vb{\Lambda}_{t,\tau}\delta\vb{\tau}_t], \qquad
  \delta\vb{x}_{t+1} = \vb{S}_{t,x}\delta\vb{x}_t + \vb{S}_{t,\tau}\delta\vb{\tau}_t,
  \label{eq:ext-policy-jvp}
\end{equation}
and accumulate $\delta\mathcal{L} = (\nabla_{\vb{x}}\phi(\vb{x}_T))\T\delta\vb{x}_T + \sum_{t=0}^{T-1}\bigl(\nabla_{\vb{x}}\ell_t\T\delta\vb{x}_t + \nabla_{\vb{\tau}}\ell_t\T\delta\vb{\tau}_t + [\nabla_{\vb{\lambda}}\ell_t\T\delta\vb{\lambda}_t]\bigr)$ on the fly. Because intermediate states are not saved for a backward pass, working memory is independent of horizon length $T$ for fixed robot, batch, and tangent count when outputs are streamed (accumulating Gauss-Newton normal equations over $k$ parameters adds only $O(k^2)$ storage).

\begin{figure}[t]
\centering
\begin{tikzpicture}[
  font=\footnotesize,
  state/.style={draw=black!70, rounded corners=3pt, fill=black!4, align=center, inner sep=4pt, minimum width=1.25cm, minimum height=22pt},
  stepbox/.style={draw=blue!65!black, rounded corners=3pt, fill=blue!9, line width=0.8pt, align=center, inner sep=4.5pt, minimum width=2.2cm, minimum height=26pt},
  pol/.style={draw=teal!65!black, rounded corners=3pt, fill=teal!9, align=center, inner sep=4pt, minimum width=1.65cm, minimum height=22pt},
  loss/.style={draw=orange!70!black, rounded corners=3pt, fill=orange!10, align=center, inner sep=4pt, minimum width=1.35cm, minimum height=22pt},
  farr/.style={-{Stealth[length=4.5pt]}, semithick, blue!70!black},
  barr/.style={-{Stealth[length=4.5pt]}, semithick, orange!75!black, dashed}
]
  % Forward rollout chain (top)
  \node[state]   (x0) at (-5.8, 1.35) {$\vb{x}_t$\\$(\vb{q}_t,\vb{v}_t)$};
  \node[stepbox] (s0) at (-2.4, 1.35) {\textbf{Fused Step} $S_t$\\ABA / Contact + $\SE(3)$};
  \node[state]   (x1) at ( 1.0, 1.35) {$\vb{x}_{t+1}$\\$(\vb{q}_{t+1},\vb{v}_{t+1})$};
  \node[stepbox] (s1) at ( 4.4, 1.35) {\textbf{Fused Step} $S_{t+1}$\\ABA / Contact + $\SE(3)$};
  \node[loss]    (lT) at ( 7.2, 1.35) {Loss $\mathcal{L}$};

  % Policies below
  \node[pol] (p0) at (-4.1, -0.35) {Policy $\pi_\theta$};
  \node[pol] (p1) at ( 2.7, -0.35) {Policy $\pi_\theta$};

  % Forward arrows
  \draw[farr] (x0) -- (s0);
  \draw[farr] (s0) -- (x1);
  \draw[farr] (x1) -- (s1);
  \draw[farr] (s1) -- (lT);
  \draw[farr, teal!65!black] ([xshift=-5pt]x0.south) |- ([yshift=-3pt]p0.west);
  \draw[farr, teal!65!black] ([yshift=3pt]p0.east) -| node[pos=0.72, left, font=\scriptsize] {$\vb{\tau}_t$} ([xshift=-0.35cm]s0.south);
  \draw[farr, teal!65!black] ([xshift=-5pt]x1.south) |- ([yshift=-3pt]p1.west);
  \draw[farr, teal!65!black] ([yshift=3pt]p1.east) -| node[pos=0.72, left, font=\scriptsize] {$\vb{\tau}_{t+1}$} ([xshift=-0.35cm]s1.south);

  % Reverse BPTT arrows (above, into policy, and closed-loop feedback to state)
  \draw[barr] (lT.north west) to[bend right=18] node[above, font=\scriptsize] {$\bar{\vb{x}}_{t+2}$} (s1.north east);
  \draw[barr] (s1.north west) to[bend right=18] node[above, font=\scriptsize] {$\bar{\vb{x}}_{t+1}^{\mathrm{step}}$} (x1.north east);
  \draw[barr] (x1.north west) to[bend right=18] node[above, font=\scriptsize] {$\bar{\vb{x}}_{t+1}$} (s0.north east);
  \draw[barr] (s0.north west) to[bend right=18] node[above, font=\scriptsize] {$\bar{\vb{x}}_t^{\mathrm{step}}$} (x0.north east);
  \draw[barr] ([xshift=0.35cm]s0.south) |- node[pos=0.28, right, font=\scriptsize] {$\bar{\vb{\tau}}_t^{\mathrm{step}}$} ([yshift=-3pt]p0.east);
  \draw[barr] ([xshift=0.35cm]s1.south) |- node[pos=0.28, right, font=\scriptsize] {$\bar{\vb{\tau}}_{t+1}^{\mathrm{step}}$} ([yshift=-3pt]p1.east);
  \draw[barr] ([yshift=3pt]p0.west) -| node[pos=0.74, right, font=\scriptsize] {$\vb{\pi}_{t,x}\T\bar{\vb{\tau}}_t$} ([xshift=5pt]x0.south);
  \draw[barr] ([yshift=3pt]p1.west) -| node[pos=0.74, right, font=\scriptsize] {$\vb{\pi}_{t+1,x}\T\bar{\vb{\tau}}_{t+1}$} ([xshift=5pt]x1.south);
  \draw[barr] (p0.south west) -- ++(-0.45, -0.35) node[below, font=\scriptsize, orange!75!black] {$\bar{\vb{\theta}} \mathrel{+}= \vb{\pi}_{t,\theta}\T\bar{\vb{\tau}}_t$};
  \draw[barr] (p1.south west) -- ++(-0.45, -0.35) node[below, font=\scriptsize, orange!75!black] {$\bar{\vb{\theta}} \mathrel{+}= \vb{\pi}_{t+1,\theta}\T\bar{\vb{\tau}}_{t+1}$};

  % Internal fused Step-VJP callout bar at bottom
  \node[draw=blue!55!black, fill=blue!3, rounded corners=3pt, text width=14.0cm, align=center, inner sep=4pt, font=\scriptsize] at (0.7, -2.35) {%
    \textbf{Inside one Fused Step-VJP (Eqs.~\eqref{eq:ext-step-int-vjp}--\eqref{eq:ext-step-vjp}):}\quad
    $(\bar{\vb{q}}^+,\bar{\vb{v}}^+,[\bar{\vb{\lambda}}])
    \;\xrightarrow{\;\vb{\Phi}_q\T,\;\vb{\Phi}_v\T\;}\;
    \bar{\vb{q}}_{\mathrm{int}},\; \bar{\vb{v}}_{\mathrm{int}} = \bar{\vb{v}}^+ + \vb{\Phi}_v\T\bar{\vb{q}}^+$\\[2pt]
    $\xrightarrow{\;\bar{\vb{a}}=\Delta t\,\bar{\vb{v}}_{\mathrm{int}},\;[\bar{\vb{\lambda}}]\;}\;
    \text{ABA / Constrained VJP}
    \;\longrightarrow\;
    (\bar{\vb{q}},\,\bar{\vb{v}},\,\bar{\vb{\tau}})$
    \ \textbullet\ captures the $(\Delta t)^2$ semi-implicit coupling automatically
  };
\end{tikzpicture}
\caption{Closed-loop neural policy BPTT through fused Lie-group simulation steps. Solid arrows show the forward rollout $\vb{x}_t \xrightarrow{\pi_\theta} \vb{\tau}_t \xrightarrow{S_t} \vb{x}_{t+1}$; dashed orange arrows show the exact reverse cotangent flow (Eq.~\eqref{eq:ext-policy-bptt}), combining the direct physics pullback $\bar{\vb{x}}_t^{\mathrm{step}}$ with the closed-loop policy feedback $\vb{\pi}_{t,x}\T\bar{\vb{\tau}}_t$. Fusing Eqs.~\eqref{eq:ext-step-int-vjp}--\eqref{eq:ext-step-vjp} into one custom operator avoids unrolling the internal ABA, contact, and $\SE(3)$ integration sweeps.}
\label{fig:bptt-unroll}
\end{figure}
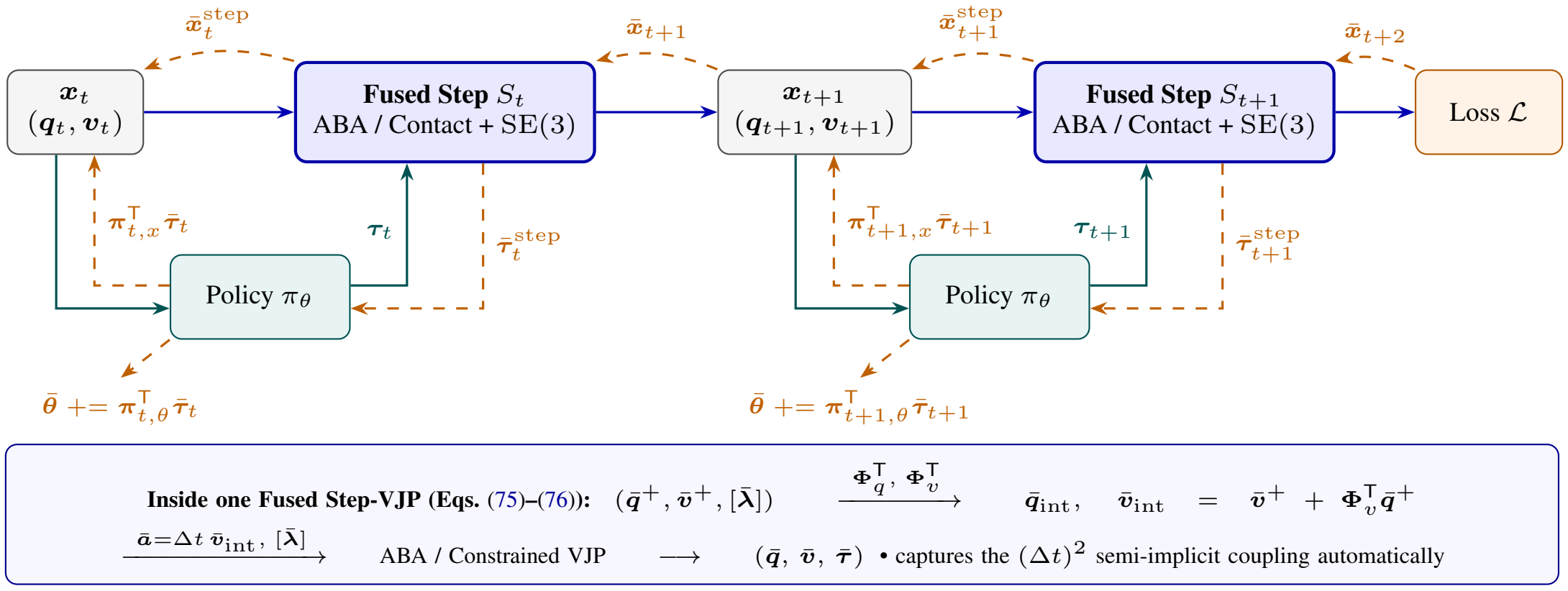

\paragraph{Reverse-mode closed-loop BPTT (VJP).}
To compute the full gradient $\bar{\vb{\theta}} = \nabla_{\vb{\theta}}\mathcal{L}$ in one backward pass, initialize $\bar{\vb{x}}_T = \nabla_{\vb{x}}\phi(\vb{x}_T)$ and step $t = T-1, \dots, 0$ in two stages:
\begin{enumerate}[leftmargin=1.6em, itemsep=2pt, topsep=2pt]
  \item \emph{Physics pullback (Step-VJP):} Seed Eq.~\eqref{eq:ext-step-vjp} with $(\bar{\vb{x}}_{t+1}, [\bar{\vb{\lambda}}_t = \nabla_{\vb{\lambda}}\ell_t])$ to obtain the direct state pullback $\bar{\vb{x}}_t^{\mathrm{step}} = \vb{S}_{t,x}\T\bar{\vb{x}}_{t+1} + [\vb{\Lambda}_{t,x}\T\bar{\vb{\lambda}}_t]$ and torque pullback $\bar{\vb{\tau}}_t^{\mathrm{step}} = \vb{S}_{t,\tau}\T\bar{\vb{x}}_{t+1} + [\vb{\Lambda}_{t,\tau}\T\bar{\vb{\lambda}}_t]$.
  \item \emph{Policy pullback and state accumulation:} Form the total torque cotangent $\bar{\vb{\tau}}_t = \nabla_{\vb{\tau}}\ell_t + \bar{\vb{\tau}}_t^{\mathrm{step}}$ and pull it back through $\pi_{\vb{\theta}}$, combining the direct physics branch with the closed-loop policy feedback branch into $\bar{\vb{x}}_t$ while accumulating $\bar{\vb{\theta}}$:
  \begin{equation}
    \bar{\vb{x}}_t = \nabla_{\vb{x}}\ell_t + \bar{\vb{x}}_t^{\mathrm{step}} + \vb{\pi}_{t,x}\T\bar{\vb{\tau}}_t, \qquad
    \bar{\vb{\theta}} = \sum_{t=0}^{T-1}\vb{\pi}_{t,\theta}\T\bar{\vb{\tau}}_t.
    \label{eq:ext-policy-bptt}
  \end{equation}
\end{enumerate}
If $\vb{x}_0$ depends on $\vb{\theta}$, add $(\partial_{\vb{\theta}}\vb{x}_0)\T\bar{\vb{x}}_0$ to $\bar{\vb{\theta}}$; for recurrent policies, augment $\vb{x}_t$ with the hidden state. Exposing Eqs.~\eqref{eq:ext-step-int-vjp}--\eqref{eq:ext-step-vjp} as custom operators lets PyTorch and JAX execute Eq.~\eqref{eq:ext-policy-bptt} automatically across arbitrary neural policies (Figure~\ref{fig:bptt-unroll}).

\noindent\emph{Companion guides:} Explicit Euler, Lie-group RK, checkpointed BPTT, and multi-stage rollout validation appear in \href{https://lar.upatras.gr/articulus/articulus_math.pdf}{\emph{Mathematics and Algorithms}}~\citep{articulusmath}, Section~35~(Differentiable simulation and learning); kept-factor step handles and CUDA-graph/XLA capture appear in \href{https://lar.upatras.gr/articulus/articulus_implementation.pdf}{\emph{Implementation Guide}}~\citep{articulusimpl}, Sections~27~(Differentiable simulation steps) and~28~(Python, PyTorch, and JAX).

% =========================================================================
\section{Model, Inertial, and Placement Parameter Differentiation}
\label{sec:param-diff}
% =========================================================================

Suppose a humanoid lifts an unknown payload and we want to identify its mass, center of mass, and rotational inertia from measured joint states and torques by minimizing a torque residual $\sum_t \|\mathrm{RNEA}(\vb{q}_t,\vb{v}_t,\vb{a}_t;\,\vb{\theta}) - \vb{\tau}_t^{\mathrm{meas}}\|_2^2$, or optimize link lengths and inertias jointly with a control policy. This section shows how the local-frame transport lemma (Lemma~\ref{lem:edge}) and factor-reusing implicit differentiation (Sections~\ref{sec:aba-diff}--\ref{sec:steps}) extend directly to physical model parameters---body inertias, parent-to-child body placements, world gravity, and joint armature, damping, and friction---with \emph{zero extra tree sweeps} in reverse mode and $O(N_b)$ cost per tangent in forward mode.

\subsection{Parameterizations and Local Differentials}
\label{sec:param-local}

\paragraph{Inertial parameters: physical, standard barycentric, and Log-Cholesky pseudo-inertia.}
Each rigid body $i \in \{1,\dots,N_b\}$ is parameterized physically by $(m_i, \vb{c}_i, \vb{I}_{C,i})$, where $m_i > 0$ is its mass, $\vb{c}_i \in \R^3$ is its center of mass in body $i$'s frame, and $\vb{I}_{C,i} = \vb{I}_{C,i}\T \in \R^{3\times 3}$ is its rotational inertia about $\vb{c}_i$. For system identification and physically consistent learning, the \emph{standard barycentric vector}
\begin{equation}
  \vb{\pi}_i = \bigl(m_i,\; h_{x,i},\; h_{y,i},\; h_{z,i},\; I_{xx,i}^o,\; I_{xy,i}^o,\; I_{yy,i}^o,\; I_{xz,i}^o,\; I_{yz,i}^o,\; I_{zz,i}^o\bigr)\T \in \R^{10},
  \label{eq:ext-param-pi}
\end{equation}
with first moment $\vb{h}_i = m_i\vb{c}_i$ and origin-frame rotational inertia $\vb{I}_{o,i} = \vb{I}_{C,i} - m_i[\vb{c}_i]_\times^2$, makes both the $6\times 6$ spatial inertia $\sv{I}_i(\vb{\pi}_i)$ and the net rigid-body wrench linear in $\vb{\pi}_i$:
\begin{equation}
  \sv{I}_i(\vb{\pi}_i)
  = \begin{bmatrix} \vb{I}_{o,i} & [\vb{h}_i]_\times \\ -[\vb{h}_i]_\times & m_i\vb{I}_3 \end{bmatrix},
  \qquad
  \sv{F}_i^{\mathrm{body}}
  = \sv{I}_i\sv{A}_i + \sv{V}_i\times^*(\sv{I}_i\sv{V}_i)
  = \vb{Y}_i(\sv{V}_i, \sv{A}_i)\,\vb{\pi}_i,
  \quad \vb{Y}_i \in \R^{6\times 10}.
  \label{eq:ext-param-body-reg}
\end{equation}
Physical tangents $(\delta m_i, \delta\vb{c}_i, \delta\vb{I}_{C,i})$ and cotangents $(\bar{m}_i, \bar{\vb{c}}_i, \bar{\vb{I}}_{C,i})$ convert locally in registers to and from $(\delta\vb{\pi}_i, \bar{\vb{\pi}}_i)$ via the exact Jacobian of $(m_i,\vb{c}_i,\vb{I}_{C,i})\mapsto \vb{\pi}_i$:
\begin{align}
  \delta\vb{h}_i &= \delta m_i\,\vb{c}_i + m_i\,\delta\vb{c}_i,
  & \delta\vb{I}_{o,i} &= \delta\vb{I}_{C,i} - \delta m_i\,[\vb{c}_i]_\times^2
    - m_i\bigl([\delta\vb{c}_i]_\times[\vb{c}_i]_\times + [\vb{c}_i]_\times[\delta\vb{c}_i]_\times\bigr),
  \label{eq:ext-param-phys-jvp}\\
  \bar{m}_i &= \bar{\pi}_{m,i} + \vb{c}_i\T\bar{\vb{h}}_i - \operatorname{tr}\!\bigl(\bar{\vb{I}}_{o,i}[\vb{c}_i]_\times^2\bigr),
  & \bar{\vb{c}}_i &= m_i\,\bar{\vb{h}}_i + 2m_i\bigl(\operatorname{tr}(\bar{\vb{I}}_{o,i})\vb{c}_i - \bar{\vb{I}}_{o,i}\vb{c}_i\bigr),
  \quad \bar{\vb{I}}_{C,i} = \bar{\vb{I}}_{o,i}.
  \label{eq:ext-param-phys-vjp}
\end{align}
Here symmetric $3\times 3$ rotational-inertia cotangents $\bar{\vb{I}}_{C,i} = \bar{\vb{I}}_{C,i}\T$ and $\bar{\vb{I}}_{o,i} = \bar{\vb{I}}_{o,i}\T$ use the full Frobenius pairing $\operatorname{tr}(\bar{\vb{I}}_{C,i}\delta\vb{I}_{C,i})$, so relative to the six independent symmetric entries in $\vb{\pi}_i$ the off-diagonal entries satisfy $\bar{I}_{ab,i}^o = \tfrac{1}{2}\bar{\pi}_{ab,i}$ for $a\neq b$.

Unconstrained optimization directly in $\vb{\pi}_i \in \R^{10}$ can violate physical consistency (positive mass, symmetric positive-definite (SPD) rotational inertia, and the principal triangle inequalities). As shown by \citet{wensing2018}, the full barycentric space $\vb{\pi}_i \in \R^{10}$ is in linear bijection with the space of symmetric $4\times 4$ matrices $\mathcal{S}^4$, and restricting to the strictly physically consistent subset maps bijectively onto the SPD $4\times 4$ \emph{pseudo-inertia} cone $\mathcal{S}_{++}^4$:
\begin{equation}
  \vb{J}_i = \begin{bmatrix}\vb{\Sigma}_i & \vb{h}_i \\ \vb{h}_i\T & m_i\end{bmatrix} \in \mathcal{S}^4,
  \qquad
  \vb{I}_{o,i} = \operatorname{tr}(\vb{\Sigma}_i)\vb{I}_3 - \vb{\Sigma}_i,
  \quad
  \vb{\Sigma}_i = \tfrac{1}{2}\operatorname{tr}(\vb{I}_{o,i})\vb{I}_3 - \vb{I}_{o,i},
  \label{eq:ext-param-pseudo-inertia}
\end{equation}
where $\vb{J}_i \in \mathcal{S}_{++}^4$ ($\vb{J}_i \succ 0$) characterizes the strict interior of physically realizable 3D inertias (degenerate thin rods and plates lie on the boundary $\partial\mathcal{S}_+^4$). To enforce $\vb{J}_i \succ 0$ without inequality constraints, we adopt the smooth \emph{Log-Cholesky} diffeomorphism $\vb{\theta}_i \in \R^{10} \leftrightarrow \mathcal{S}_{++}^4$~\citep{rucker2022,martinez2025}: $\vb{J}_i = \vb{L}_i(\vb{\theta}_i)\vb{L}_i(\vb{\theta}_i)\T$, where $\vb{L}_i$ is lower-triangular with positive diagonal $\exp(\theta_{i,0}), \dots, \exp(\theta_{i,3})$ and unconstrained off-diagonals $\theta_{i,4}, \dots, \theta_{i,9}$. Articulus exposes the map $\vb{\theta}_i \mapsto \vb{\pi}_i(\vb{\theta}_i)$ and its exact analytical JVP/VJP directly, turning physically consistent system identification into unconstrained smooth optimization. Note that physical consistency ($\vb{J}_i \succ 0$) guarantees realizability of the identified pseudo-inertia, which is separate from structural identifiability and excitation conditioning of $\vb{\pi}_i$ on a given trajectory.

\paragraph{Body placements and 3D link offsets.}
Let ${}^{\pi(i)}\vb{T}_i^0 = (\vb{R}_i^0, \vb{p}_i^0) \in \SE(3)$ denote body $i$'s zero-configuration mount pose in its parent frame, so ${}^{\pi(i)}\vb{T}_i = {}^{\pi(i)}\vb{T}_i^0\,\vb{T}_{J,i}(\vb{q}_i)$ and $\vb{T}_i = {}^{\pi(i)}\vb{T}_i^{-1}$. A right-trivialized 6D placement twist perturbation ${}^{\pi(i)}\vb{T}_i^0(\varepsilon) = {}^{\pi(i)}\vb{T}_i^0\,\Exp(\varepsilon\,\delta\vb{\eta}_i)$ ($\delta\vb{\eta}_i \in \R^6$) induces an effective child-frame edge twist $\tilde{\vb{\xi}}_i \in \R^6$ that simply replaces $\vb{\xi}_i = \sv{S}_i\delta\vb{q}_i$ in Lemma~\ref{lem:edge}:
\begin{equation}
  \tilde{\vb{\xi}}_i = \sv{S}_i\,\delta\vb{q}_i + \Ad{\vb{T}_{J,i}^{-1}}\,\delta\vb{\eta}_i.
  \label{eq:ext-param-edge-twist}
\end{equation}
A pure 3D link-offset perturbation $\delta\vb{p}_i^0 \in \R^3$ (fixed orientation $\vb{R}_i^0$) is the special case $\delta\vb{\eta}_i = \bigl(\vb{0},\;(\vb{R}_i^0)\T\delta\vb{p}_i^0\bigr)$. In reverse mode, every parent-child transport (velocity, acceleration, force, and contact kinematics) already accumulates the child-frame edge cotangent wrench $\bar{\vb{\xi}}_i \in \R^6$ whose projection $\sv{S}_i\T\bar{\vb{\xi}}_i$ yields $\bar{\vb{q}}_i$; pulling back through Eq.~\eqref{eq:ext-param-edge-twist} therefore adds zero extra tree sweeps:
\begin{equation}
  \bar{\vb{\eta}}_i \mathrel{+}= \Ad{\vb{T}_{J,i}^{-1}}\T\bar{\vb{\xi}}_i,
  \qquad
  \bar{\vb{p}}_i^0 \mathrel{+}= \vb{R}_i^0\,(\bar{\vb{\eta}}_i)_{\mathrm{lin}}.
  \label{eq:ext-param-placement-vjp}
\end{equation}

\paragraph{Gravity and joint-level dynamics.}
World gravity enters RNEA solely through the root spatial acceleration $\sv{A}_0 = (\vb{0}, -\vb{g}_{\mathrm{grav}})$, giving $\delta\sv{A}_0 = (\vb{0}, -\delta\vb{g}_{\mathrm{grav}})$ in forward mode and $\bar{\vb{g}}_{\mathrm{grav}} = -(\bar{\sv{A}}_0)_{\mathrm{lin}}$ from $\bar{\sv{A}}_0 = \sum_{\pi(i)=0}\Ad{\vb{T}_i}\T\bar{\sv{A}}_i$ in reverse mode. For joint-level armature $A_k$, viscous damping $D_k$, and smooth Coulomb friction $F_k v_k / \sqrt{v_k^2 + s_k^2}$,
\begin{equation}
  \delta\tau_k \mathrel{+}= \delta A_k\,a_k + \delta D_k\,v_k + \delta F_k\,\frac{v_k}{\sqrt{v_k^2+s_k^2}},
  \qquad
  (\bar{A}_k,\,\bar{D}_k,\,\bar{F}_k) = \left(a_k,\; v_k,\; \frac{v_k}{\sqrt{v_k^2+s_k^2}}\right)\bar{\tau}_k.
  \label{eq:ext-param-joint-dyn}
\end{equation}

\subsection{Matrix-Free Parameter JVP/VJP Across All Dynamics Operators}
\label{sec:param-operators}

Because ABA, constrained dynamics, impact impulses, and semi-implicit Euler steps all differentiate through RNEA and contact-kinematics transport, parameter derivatives compose uniformly across the entire library:
\begin{itemize}[leftmargin=1.8em,itemsep=2pt]
  \item \textbf{RNEA-JVP / RNEA-VJP:} Forward mode substitutes $\tilde{\vb{\xi}}_i$ (Eq.~\eqref{eq:ext-param-edge-twist}), sets $\delta\sv{A}_0 = (\vb{0}, -\delta\vb{g}_{\mathrm{grav}})$, adds $\delta\sv{F}_i^{\mathrm{inert}} = \delta\sv{I}_i\sv{A}_i + \sv{V}_i\times^*(\delta\sv{I}_i\sv{V}_i)$, and adds Eq.~\eqref{eq:ext-param-joint-dyn}. Reverse mode accumulates $\bar{\vb{\pi}}_i = \vb{Y}_i(\sv{V}_i,\sv{A}_i)\T\bar{\sv{F}}_i$, Eq.~\eqref{eq:ext-param-placement-vjp}, $\bar{\vb{g}}_{\mathrm{grav}}$, and Eq.~\eqref{eq:ext-param-joint-dyn}.
  \item \textbf{ABA-JVP / ABA-VJP:} Reusing the retained ABA factorization for $\vb{M}^{-1}$, forward mode evaluates $\delta\vb{a} = \vb{M}^{-1}(\delta\vb{\tau} - \delta\vb{\tau}_{\mathrm{RNEA}}(\vb{a}^*;\,\delta\vb{\theta}))$ and reverse mode evaluates all parameter cotangents via one negated RNEA-VJP call at $\vb{z} = \vb{M}^{-1}\bar{\vb{a}}$: $\bar{\vb{\theta}}_{\mathrm{ABA}} = -\bar{\vb{\theta}}_{\mathrm{RNEA}}(\vb{z})$.
  \item \textbf{Constrained ABA and impact impulses:} Inertias, gravity, and joint dynamics enter only the dynamics residual $\vb{r}_1$ via RNEA-JVP/VJP at $(\vb{a}^*, \vb{\lambda}^*)$ (or zero-velocity, gravity-free RNEA at $\Delta\vb{v}$ for impulses). Body placements also enter the kinematic constraint residual $\vb{r}_2$ (contact Jacobians, Baumgarte stabilization, reference-frame coordinate turns, and redundant-contact null-space pullback); substituting $\tilde{\vb{\xi}}_i$ and accumulating $\bar{\vb{\xi}}_i$ in contact-kinematics transport captures every placement term identically for both the Direct and Recursive solvers.
\end{itemize}

\subsection{Dense \texorpdfstring{$O(N_b\bar{d})$}{O(Nb d)} RNEA Torque Regressor and Parameter Jacobians}
\label{sec:param-regressor}

For linear-in-parameters system identification ($\vb{\tau} = \vb{Y}(\vb{q},\vb{v},\vb{a})\vb{\pi}$) and Gauss-Newton estimation, the dense inertial torque regressor $\vb{Y} = \partial\vb{\tau}/\partial\vb{\pi} \in \R^{n_v \times 10 N_b}$ is assembled in $O(N_b\bar{d})$ operations (where $\bar{d}$ is the mean ancestor depth) in two steps:
\begin{enumerate}[leftmargin=1.8em,itemsep=2pt]
  \item \textbf{Forward sweep (root to leaves):} compute gravity-included local motions $(\sv{V}_i, \sv{A}_i)$, world poses ${}^W\vb{T}_i$, world joint subspaces $\sv{S}_i^W = \Ad{{}^W\vb{T}_i}\sv{S}_i$, and each body's world-frame $6\times 10$ regressor $\vb{Y}_i^W = \Ad{{}^W\vb{T}_i}^{-\mathsf{T}}\vb{Y}_i(\sv{V}_i,\sv{A}_i)$.
  \item \textbf{Ancestor fill:} for each body $i$ and each ancestor-or-self joint $j \preceq i$, write $(\sv{S}_j^W)\T\vb{Y}_i^W$ into body $i$'s 10-column block of joint $j$'s rows (all non-ancestor entries vanish). On mimic models, tree rows fold onto independent leaders via $\vb{G}\T\tilde{\vb{Y}}$.
\end{enumerate}
The same traversal yields the dense placement Jacobian $\partial\vb{\tau}/\partial\vb{\eta} \in \R^{n_v \times 6N_b}$ (applying the world-frame composite-inertia RNEA derivative formulas of Section~\ref{sec:dense-diff} along the six mount basis twists $\sv{E}_{i,m}^W = \Ad{{}^W\vb{T}_{\pi(i)}{}^{\pi(i)}\vb{T}_i^0}\vb{e}_m$), the gravity Jacobian $\partial\vb{\tau}/\partial\vb{g}_{\mathrm{grav}} \in \R^{n_v \times 3}$ (computable standalone in $O(N_b)$ via a backward composite-inertia accumulation), and the diagonal joint-dynamics Jacobians $\partial\vb{\tau}/\partial(\vb{A},\vb{D},\vb{F}) \in \R^{n_v}$ (standalone $O(n_v)$ directly from Eq.~\eqref{eq:ext-param-joint-dyn}).

\noindent\emph{Companion guides:} Complete Log-Cholesky JVP/VJP formulas and regressor passes appear in \href{https://lar.upatras.gr/articulus/articulus_math.pdf}{\emph{Mathematics and Algorithms}}~\citep{articulusmath}, Section~34~(Parameter derivatives); SFINAE zero-overhead parameter hooks and per-robot upload APIs appear in \href{https://lar.upatras.gr/articulus/articulus_implementation.pdf}{\emph{Implementation Guide}}~\citep{articulusimpl}, Section~25~(Analytical derivatives, JVP, and VJP).

% =========================================================================
\section{End-to-End Case Studies: Santa G1 \& Elf-Arm Workshop}
\label{sec:applications}
% =========================================================================

With all core operators in place---bilateral constrained dynamics (Section~\ref{sec:constrained}), affine mimic-joint elimination (Section~\ref{sec:mimic}), fused Lie-group simulation steps (Section~\ref{sec:steps}), and Log-Cholesky inertial parameter differentiation (Section~\ref{sec:param-diff})---we return to the two applications introduced in Section~\ref{sec:intro}. Rather than testing isolated kernels, both case studies compose multiple differentiable operators inside end-to-end control, system-identification, and learning loops under exact URDF joint and torque limits using \texttt{articulus.jax} (Section~\ref{sec:sys-python}, imported below as \texttt{aj}) and the built-in browser viewer \texttt{articulus.viz}. Table~\ref{tab:case-studies} maps each demonstration to its exact mathematical operators, quantitative evidence, and modeled-physics scope.

\begin{table}[H]
\centering
\caption{Summary of the two end-to-end case studies connecting Sections~\ref{sec:constrained}--\ref{sec:param-diff} to practical CPU and GPU workflows (reproducible scripts and configs at \href{https://lar.upatras.gr/articulus/examples/}{\texttt{lar.upatras.gr/articulus/examples}}).}
\label{tab:case-studies}
\footnotesize
\renewcommand{\arraystretch}{1.15}
\setlength{\tabcolsep}{4.5pt}
\begin{tabular}{@{} >{\raggedright\arraybackslash}p{2.3cm} >{\raggedright\arraybackslash}p{5.8cm} >{\raggedright\arraybackslash}p{5.8cm} @{}}
\toprule
\textbf{Dimension} & \textbf{Case Study I: Santa G1 (CPU)} & \textbf{Case Study II: Elf-Arm Workshop (GPU)} \\
\midrule
\textbf{Problem} & Reach, hang ornament, identify unknown payload, squat-place, and stand up on low-friction ice & Train one shared blind-mass closed-loop policy to stack 4 consecutive gifts across randomized payloads \\
\textbf{Model} & Floating-base Unitree~G1 ($29$~DoF), bilateral $2{\times}6\text{D}$ foot contacts, attached payload & $B{=}1{,}024$ Franka Panda arms ($n_v{=}8$ with 1 mimic leader driving 2 fingers), lumped payloads \\
\textbf{Operators used} & Constrained step VJP incl.\ $\bar{\vb{\lambda}}$ (Prop.~\ref{prop:saddle}, Sec.~\ref{sec:steps}); Log-Cholesky RNEA param VJP (Sec.~\ref{sec:param-diff}) & Mimic cluster ABA-VJP (Sec.~\ref{sec:mimic}); fused step VJP \& closed-loop BPTT (Sec.~\ref{sec:steps}); functional domain randomization (DR) \\
\textbf{Key evidence} & $0.42\text{ cm}$ reach error; peak shear $0.160$/$0.172 < 0.22$ ($0.0\%$ cone violations); $0.03\%$ mass / $0.23\text{ mm}$ CoM error in $85.4\text{ ms}$ (synthetic data); $7.62\text{ s}$/$8.46\text{ s}$ CPU solves & $103.0\text{ ms/iter}$ ($43.25\text{ s}$ for 420 iters on GPU); $2.19\text{ cm}$ mean stack error; $9.06\text{ mm}$ mean mimic grip error; zero URDF violations \\
\textbf{Modeled physics \& scope} & Prescribed bilateral foot contacts enforce zero foot motion (results verify friction-cone consistency, not unilateral slip simulation) & Payload-aware manipulation with lumped end-effector spatial inertias and scheduled attach/release (not general collision or grasp-contact physics) \\
\bottomrule
\end{tabular}
\end{table}

\subsection{Case Study I: Santa G1 Constrained Optimization \& Payload Identification (CPU)}
\label{sec:app-santa}

\begin{figure}[!t]
  \centering
  \includegraphics[width=0.56\textwidth]{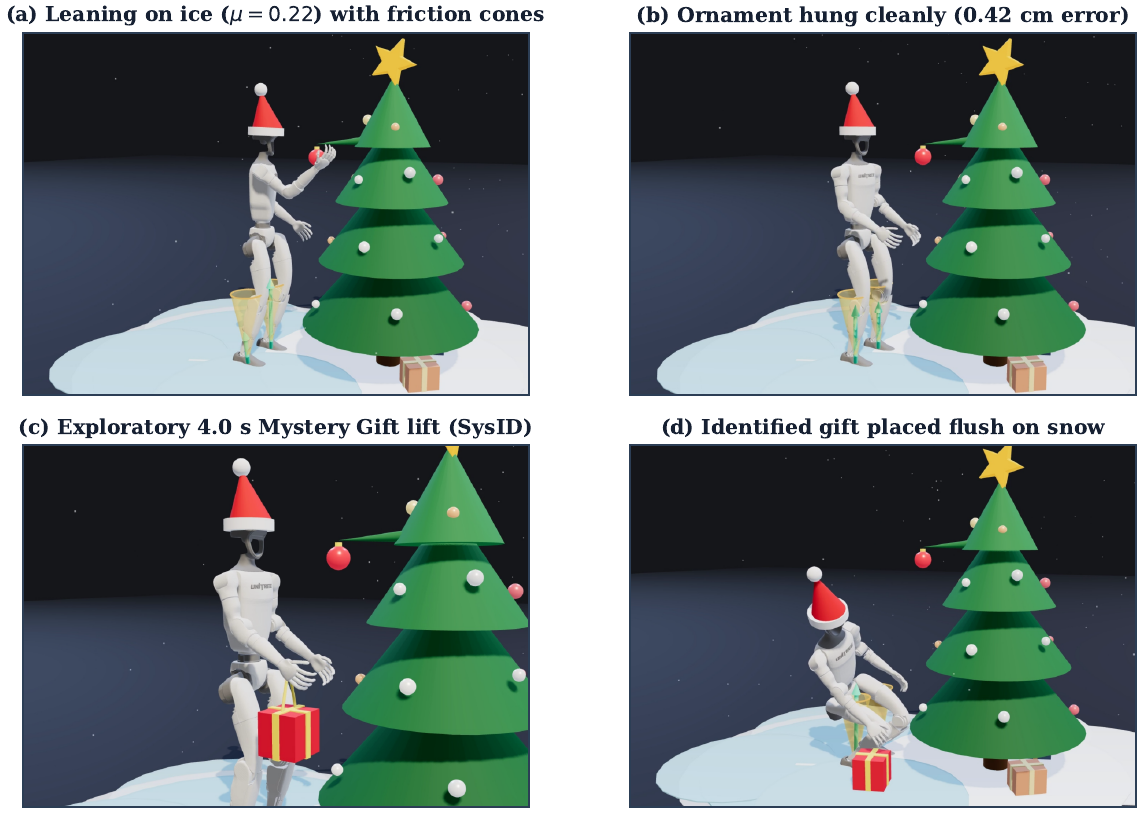}
  \caption{Santa G1 on ice, with friction cones (amber) and contact forces (green): (a)~leaning toward the tree; (b)~after hanging the ornament; (c)~lifting the unknown gift; (d)~placing the identified gift before detaching and standing up.}
  \label{fig:christmas-santa-g1-vis}
\end{figure}

\begin{figure}[!t]
  \centering
  \includegraphics[width=0.74\textwidth]{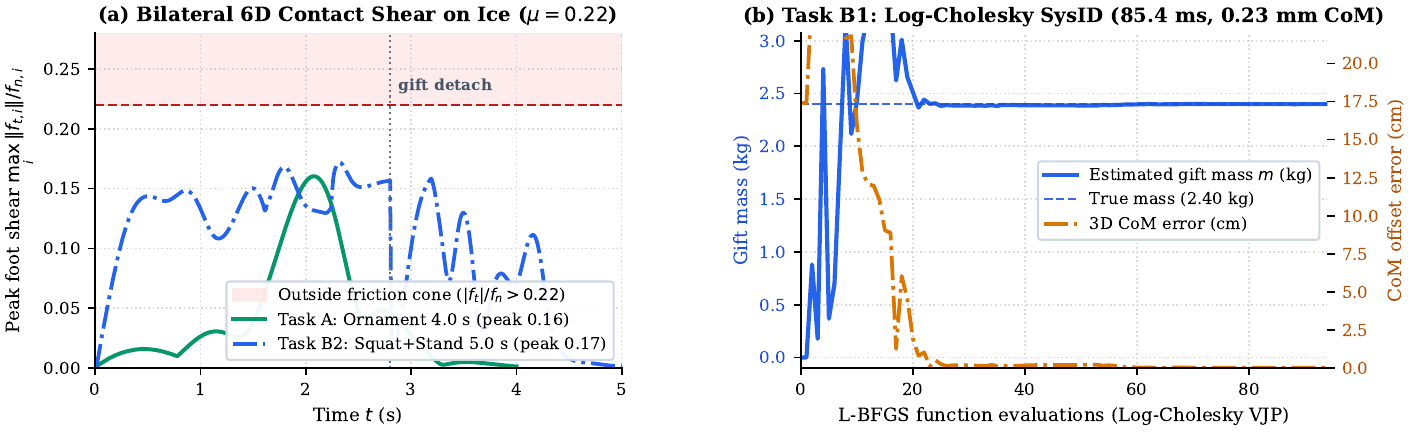}
  \caption{Santa G1 results. (a)~Peak foot shear ratio $\max_i \|f_{t,i}\|/f_{n,i}$ in Tasks~A and~B2, against the ice limit $\mu_{\mathrm{ice}} = 0.22$. (b)~Task~B1: convergence of the payload mass and center-of-mass estimates on synthetic torque data.}
  \label{fig:christmas-santa-g1-plots}
\end{figure}

A floating-base Unitree~G1 ($29$~DoF) stands in prescribed bilateral $2{\times}6\text{D}$ foot contact on an icy surface ($\mu_{\mathrm{ice}} = 0.22$) next to a Christmas tree. All dynamics and derivatives run purely on \textbf{CPU} via \texttt{articulus.jax} (\texttt{jax.jit} + \texttt{jax.lax.scan}) under G1's exact URDF joint and torque limits (Figures~\ref{fig:christmas-santa-g1-vis}--\ref{fig:christmas-santa-g1-plots}):
\begin{itemize}[leftmargin=1.6em,itemsep=2pt,topsep=3pt]
  \item \textbf{Task A: Ornament hanging on ice ($4.0\text{ s}$ horizon, $400$ steps at $100\text{ Hz}$).} G1 optimizes a reach, hang, and return trajectory through \texttt{aj.constrained\_step} (Figure~\ref{fig:christmas-santa-g1-vis}a,b). Rather than hand-tuning large static penalty weights, we enforce bilateral friction-cone ($\|f_{t,i}\| \le 0.78\,\mu_{\mathrm{ice}} f_{n,i}$), normal-load ($f_{n,i} \ge 0.30\,f_{\mathrm{nom}}$), and URDF joint-limit inequalities $g_t(\vb{q}_t, \vb{\lambda}_t) \le \vb{0}$ using a Powell-Hestenes-Rockafellar (PHR) Augmented Lagrangian with per-timestep dual multipliers $\vb{\nu}_t$:
  \begin{equation}
    \mathcal{L}_\rho(\vb{\theta},\vb{\nu}) = J_{\mathrm{task}}(\vb{\theta}) + \frac{1}{T}\sum_{t=0}^{T-1}\frac{1}{2\rho}\Big(\big\|\max(\vb{0},\,\vb{\nu}_t+\rho\,g_t)\big\|_2^2 - \|\vb{\nu}_t\|_2^2\Big), \qquad \vb{\nu}_t \leftarrow \max(\vb{0},\,\vb{\nu}_t+\rho\,g_t),
    \label{eq:app-phr}
  \end{equation}
  differentiating directly through the analytical contact-wrench pullback $\bar{\vb{\lambda}}_t$ (Proposition~\ref{prop:saddle}) and updating $\vb{\nu}_t$ periodically. The full nonlinear single-shooting solve completes in \textbf{$7.62\text{ s}$} on CPU, hanging the ornament within \textbf{$0.42\text{ cm}$} while keeping peak foot shear ratio at $0.160 < 0.22$ (\textbf{$0.0\%$} friction-cone inequality violations, consistent with the sticking-contact assumption; Figure~\ref{fig:christmas-santa-g1-plots}a).
  \item \textbf{Task B1: Mystery Gift identification from synthetic data ($4.0\text{ s}$ lift, $200$ samples).} G1 lifts an unknown $2.40\text{ kg}$ Mystery Gift (Figure~\ref{fig:christmas-santa-g1-vis}c). The measurements are simulated: \textsc{RNEA} on the loaded model along a prescribed multi-sine arm motion gives the joint torques, to which we add zero-mean Gaussian noise with standard deviation $0.03\text{ N\,m}$. Joint states are noise-free, and all other model parameters are exact, so the errors below measure the estimator and its gradients rather than expected accuracy on hardware. The fit is a batch problem over all $200$ samples. SciPy L-BFGS-B over the just-in-time (JIT)-compiled Log-Cholesky pseudo-inertia manifold (Section~\ref{sec:param-diff}, \texttt{aj.rnea} parameter VJP) converges in \textbf{$85.4\text{ ms}$} on CPU (excluding JIT compilation) to $m = 2.399\text{ kg}$ ($0.03\%$ error) and \textbf{$0.23\text{ mm}$} CoM error with a pseudo-inertia that is physically consistent by construction ($\vb{J}_i \succ 0$) (Figure~\ref{fig:christmas-santa-g1-plots}b).
  \item \textbf{Task B2: Squat placement, detach \& stand-up ($5.0\text{ s}$ horizon, $500$ steps).} Continuing from the lift end pose, G1 substitutes the identified inertia into \texttt{aj.constrained\_step} and solves a $280$-step placement plus $220$-step stand-up episode under the same PHR Augmented Lagrangian (with tighter friction margins of $0.68$ and $0.65$ in place of $0.78$) in \textbf{$8.46\text{ s}$} on CPU ($5.61\text{ s}$ placement + $2.85\text{ s}$ stand-up). It performs an upright squat to set the gift flush on the snow, detaches, and stands back up with peak foot shear ratio $0.172 < 0.22$ (\textbf{$0.0\%$} friction-cone violations, Figures~\ref{fig:christmas-santa-g1-vis}d and~\ref{fig:christmas-santa-g1-plots}a). The margins are targets for the optimizer, while violations are counted against the physical limit $\mu_{\mathrm{ice}}$: the placement peak of $0.172$ stays below that limit but exceeds its tightened target of $0.68\,\mu_{\mathrm{ice}} \approx 0.150$.
\end{itemize}
Because bilateral equality constraints hold the feet fixed in the simulation model, these metrics show that the friction-cone and normal-load conditions hold along the entire motion, rather than simulating unilateral slipping. The center of pressure is not constrained explicitly: contact moments enter only through a soft penalty, so the results do not by themselves guarantee that each foot would remain flat under unilateral contact.

\subsection{Case Study II: Elf-Arm Workshop Batched Policy Learning (GPU)}
\label{sec:app-elf}

\begin{figure}[!t]
  \centering
  \includegraphics[width=0.58\textwidth]{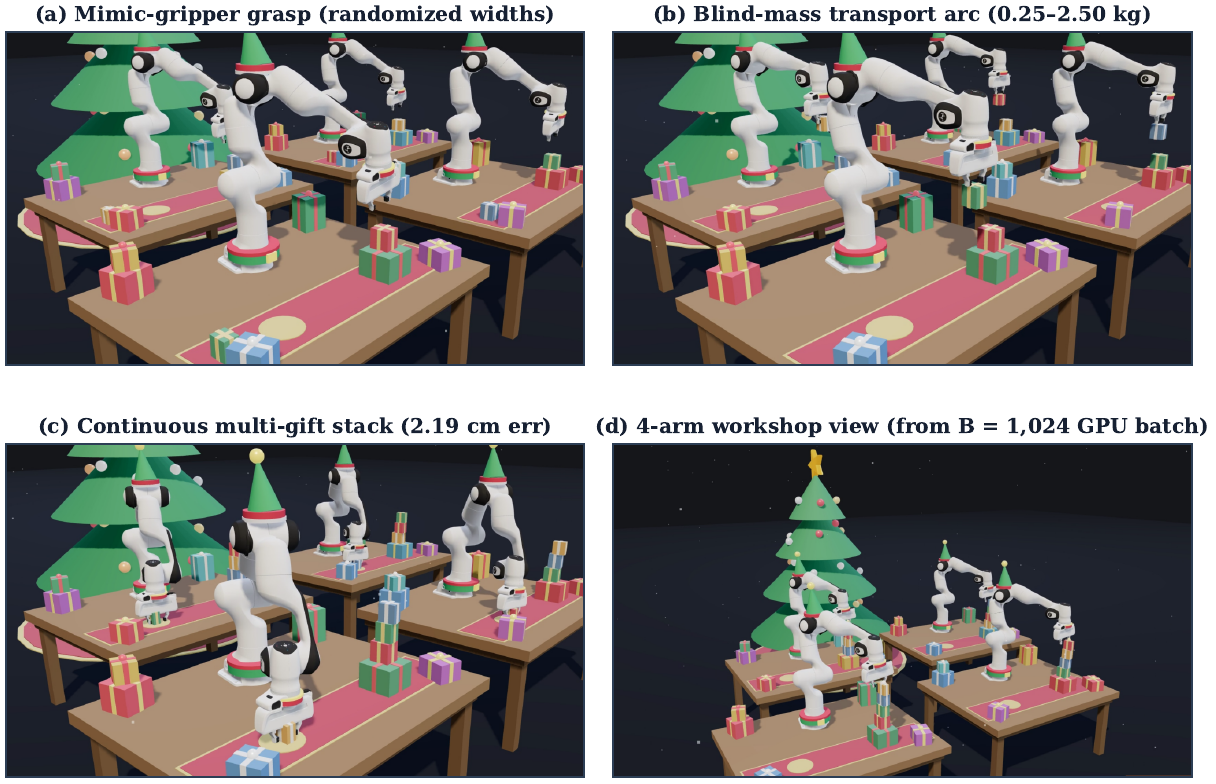}
  \caption{Four of the $1{,}024$ Panda arms: (a)~the mimic fingers closing to the gift width; (b)~carrying a gift of unknown mass; (c)~placing it on the stack; (d)~wide view.}
  \label{fig:christmas-elf-panda-vis}
\end{figure}

A batch of $B = 1{,}024$ Franka Panda arms (\texttt{constrain\_mimic\_joints=True}, $n_q = n_v = 8$: 7 arm joints plus 1 mimic leader driving both symmetric fingers via Section~\ref{sec:mimic}) trains one shared closed-loop 2-layer multilayer perceptron (MLP) via multi-cycle BPTT ($\Delta t = 0.02\text{ s}$, Section~\ref{sec:steps}) under exact URDF joint and torque limits (Figure~\ref{fig:christmas-elf-panda-vis}):
\begin{itemize}[leftmargin=1.6em,itemsep=2pt,topsep=3pt]
  \item \textbf{Payload-aware blind-mass domain randomization:} Each arm is evaluated on stacking $4$ consecutive gifts ($1.5\text{ s}$ / $75$ steps per cycle, $6.0\text{ s}$ total). Every gift is modeled as a lumped end-effector spatial inertia with randomized mass ($0.25$--$2.50\text{ kg}$), CoM offset, width, and height, paired with per-robot randomized joint damping, friction, and armature. A 3-phase \texttt{jax.lax.scan} applies scheduled attachment and release (unloaded grasp $\to$ loaded carry/stack $\to$ unloaded release and return), while gravity compensation uses only the nominal unloaded Panda so the MLP compensates blindly for payload mass (Figure~\ref{fig:christmas-elf-panda-vis}). Note that this models payload-aware manipulation with prescribed attachment transitions rather than general collision or unilateral grasp-contact physics.
  \item \textbf{GPU throughput and accuracy:} Compiling a 2-cycle BPTT update (forward pass, reverse pass, and Adam step) with \texttt{jax.jit} reaches \textbf{$103.0\text{ ms/iter}$} across all $1{,}024$ arms. All $420$ training iterations finish in \textbf{$43.25\text{ s}$} on GPU; evaluated across all four consecutive gifts, the trained policy achieves \textbf{$2.19\text{ cm}$} mean stack error and \textbf{$9.06\text{ mm}$} mean mimic grip error with zero URDF limit violations.
\end{itemize}

% =========================================================================
\section{Articulus Implementation and Interfaces}
\label{sec:systems}
% =========================================================================

\begin{figure}[t]
\centering
\begin{tikzpicture}[
  font=\small,
  box/.style={draw=black!75, rounded corners=3pt, align=center, inner sep=5pt, minimum height=22pt},
  core/.style={box, fill=blue!9, draw=blue!60!black, line width=0.8pt},
  back/.style={box, fill=teal!9, draw=teal!60!black, minimum height=34pt},
  py/.style={box, fill=green!8, draw=green!55!black, minimum height=34pt},
  ml/.style={box, fill=orange!11, draw=orange!70!black, minimum height=44pt},
  arr/.style={-{Stealth[length=5pt]}, semithick, black!75}
]
  \node[core, text width=14.0cm] (math) {%
    \textbf{Articulus Unified C++17 Core (Header-Only, Zero Mandatory Dependencies)}\\[2pt]
    \footnotesize Dense Derivatives (CRBA, RNEA/ABA, \textsc{Minv}) \ \textbullet\ $O(N_b)$ RNEA/ABA JVP/VJP\\
    \footnotesize Constrained/Impulses ($\vb{K}\T\!\leftrightarrow\!\vb{K}$) \ \textbullet\ Mimics ($\vb{G}$) \ \textbullet\ Fused $\SE(3)$ Step%
  };
  \node[back, below=10pt of math.south, text width=4.3cm] (simd) {%
    \textbf{AVX2 SIMD + Threads}\\[1pt]
    \scriptsize 4$\times$f64 / 8$\times$f32 + SLEEF ($B{\in}[4,512]$)%
  };
  \node[back, left=6pt of simd, text width=4.3cm] (cpu) {%
    \textbf{Scalar CPU Backend}\\[1pt]
    \scriptsize Zero batching overhead ($B{=}1$)%
  };
  \node[back, right=6pt of simd, text width=4.3cm] (cuda) {%
    \textbf{Multi-Regime CUDA}\\[1pt]
    \scriptsize Thread/warp/block, no codegen%
  };
  \node[py, below=10pt of simd.south, text width=14.0cm] (nano) {%
    \textbf{Direct \texttt{nanobind} Python Bindings (Lowest-Overhead Python Interface, Zero ML Dependency)}\\[2pt]
    \footnotesize \texttt{articulus} (Scalar CPU) \ \textbullet\ \texttt{articulus.batch} (SIMD) \ \textbullet\ \texttt{articulus.cuda} (Resident GPU)\\
    \footnotesize 0.3--1.2~$\mu$s median on 1-robot G1 CPU/SIMD \ \textbullet\ 0\%--2\% CUDA at $B{=}1{,}024$%
  };
  \node[ml, below=14pt of nano.south west, anchor=north west, text width=6.75cm] (torch) {%
    \textbf{Optional PyTorch (\texttt{articulus.torch})}\\[2pt]
    \scriptsize Reverse VJP + \texttt{forward\_ad} JVP \ \textbullet\ \texttt{SE3}/\texttt{Configuration}\\
    \scriptsize Fused \texttt{step} \ \textbullet\ \texttt{torch.compile} \ \textbullet\ \texttt{cuda\_graph} \ \textbullet\ DR%
  };
  \node[ml, below=14pt of nano.south east, anchor=north east, text width=6.75cm] (jax) {%
    \textbf{Optional JAX (\texttt{articulus.jax}, XLA FFI)}\\[2pt]
    \scriptsize \texttt{jit}/\texttt{vmap}/\texttt{grad}/\texttt{jacfwd}/\texttt{lax.scan} \ \textbullet\ PyTree \texttt{SE3}\\
    \scriptsize Zero-build-dep ABI \ \textbullet\ \texttt{TangentGroup} \ \textbullet\ Cmd buffers%
  };
  \draw[arr] (math.south -| cpu.north) -- (cpu.north);
  \draw[arr] (math.south) -- (simd.north);
  \draw[arr] (math.south -| cuda.north) -- (cuda.north);
  \draw[arr] (cpu.south) -- (nano.north -| cpu.south);
  \draw[arr] (simd.south) -- (nano.north);
  \draw[arr] (cuda.south) -- (nano.north -| cuda.south);
  \draw[arr, dashed] (nano.south -| torch.north) -- (torch.north);
  \draw[arr, dashed] (nano.south -| jax.north) -- (jax.north);
\end{tikzpicture}
\caption{Architecture of Articulus. One C++17 core compiles for scalar CPU, AVX2 SIMD, and CUDA. The direct \texttt{nanobind} bindings expose all three backends without any ML dependency; PyTorch and JAX are optional layers on top.}
\label{fig:overview}
\end{figure}
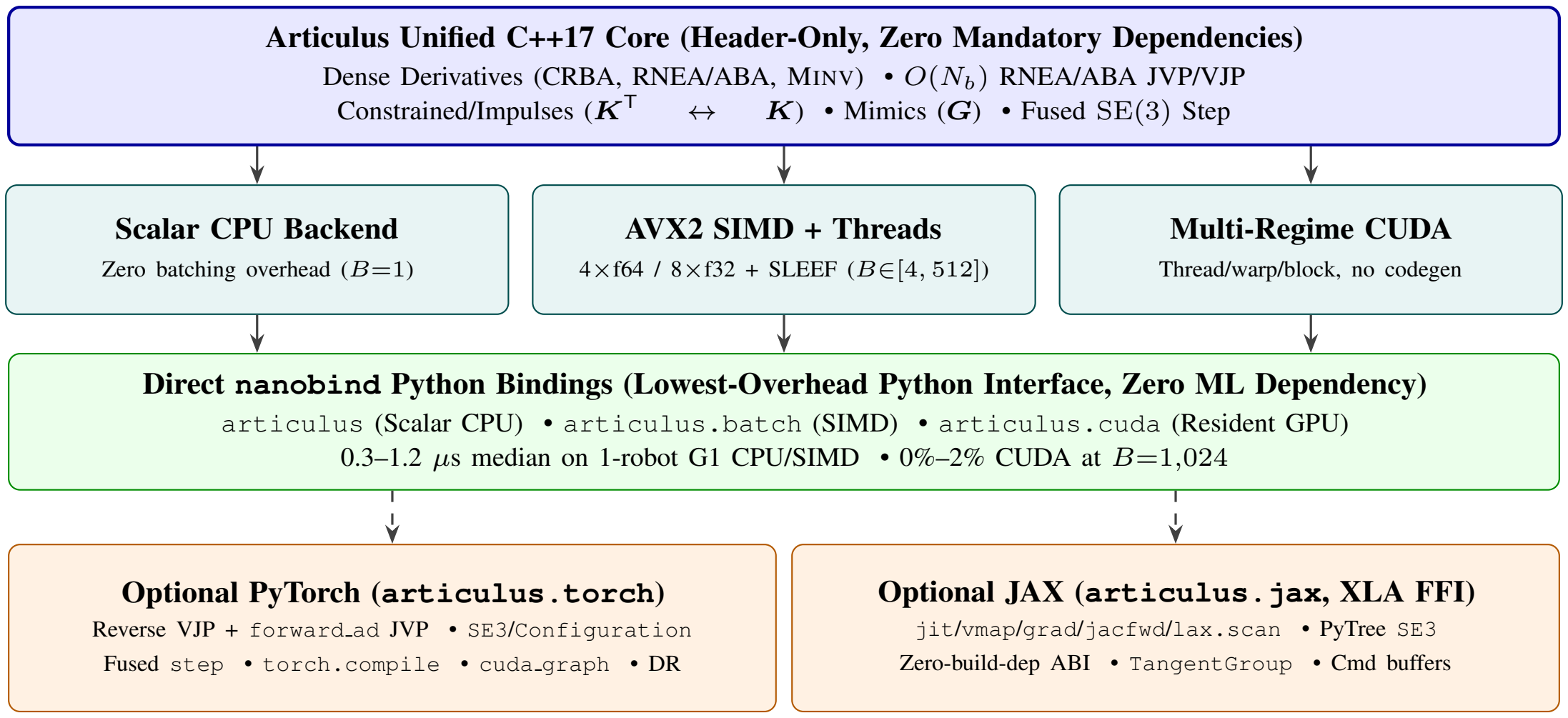

\subsection{Single-Source Core and Execution Backends}
\label{sec:sys-core}

All primal algorithms, dense derivatives, and matrix-free JVPs/VJPs are written once, in a header-only C++17 core with no mandatory dependencies. Compile-time policies for storage (\texttt{Context}) and traversal (\texttt{Exec}) specialize it for three backends (Figure~\ref{fig:overview}):
\begin{itemize}[leftmargin=1.8em,itemsep=1.5pt,topsep=2pt]
  \item \textbf{Scalar CPU ($B=1$):} plain serial traversal without batching overhead, for single-robot control. It is also the numerical reference for the other backends.
  \item \textbf{AVX2 SIMD with a thread pool ($B \in [4, 512]$, or float64 batches):} each vector register holds 4 \texttt{double} or 8 \texttt{float} robots, with vectorized trigonometric functions from SLEEF~\citep{shibata2020}.
  \item \textbf{CUDA (all $B \ge 1$):} one set of precompiled kernels loads any URDF or MuJoCo XML (MJCF) model at runtime, without per-robot code generation. Small batches use several threads per robot, and large batches use one thread per robot; the library chooses automatically.
\end{itemize}

\subsection{Python, PyTorch, and JAX Interfaces}
\label{sec:sys-python}

Python users reach the same core at three levels:
\begin{itemize}[leftmargin=1.8em,itemsep=1.5pt,topsep=2pt]
  \item \textbf{Direct bindings (\texttt{articulus}, \texttt{articulus.batch}, \texttt{articulus.cuda}):} all operators on NumPy arrays or GPU buffers, without an ML framework.
  \item \textbf{PyTorch (\texttt{articulus.torch}):} forward and reverse mode through the usual autograd interface, sharing GPU tensors without copies and supporting \texttt{torch.compile} and CUDA graphs.
  \item \textbf{JAX (\texttt{articulus.jax}):} custom calls that compose with \texttt{jit}, \texttt{vmap}, \texttt{grad}, \texttt{jacfwd}, and \texttt{lax.scan}.
\end{itemize}
Two features matter for the derivatives in this tutorial. First, both ML layers provide \texttt{SE3} and \texttt{Configuration} types that carry floating-base gradients in the $n_v$-dimensional tangent space rather than in the $n_q$ stored coordinates. Second, every JVP can propagate $k$ tangents at once (\texttt{tangent\_group=k}) while sharing one primal sweep and factorization (Table~\ref{tab:tangent-group}); in JAX, \texttt{vmap} of a JVP and \texttt{jacfwd} use this automatically.

\noindent\emph{Companion guides:} Complete context/workspace state machines, SIMD \texttt{PackBlock} transposes, CUDA occupancy heuristics, PyTorch \texttt{torch.library} schemas, and XLA FFI handler lifecycles are documented in \href{https://lar.upatras.gr/articulus/articulus_implementation.pdf}{\emph{Implementation Guide}}~\citep{articulusimpl}, Sections~5~(Workspace architecture), 8~(SIMD), 9~(CUDA), 25~(Analytical derivatives, JVP, and VJP), 27~(Differentiable simulation steps), and~28~(Python, PyTorch, and JAX).

% =========================================================================
\section{Experimental Evaluation}
\label{sec:experiments}
% =========================================================================

We organize the experimental evaluation around four practical questions:
\begin{enumerate}[leftmargin=2em,itemsep=1.5pt,topsep=2pt]
  \item \textbf{Do matrix-free derivatives beat dense Jacobians when only a product is needed?} (Section~\ref{sec:exp-matrix-free}, Figure~\ref{fig:matrix-free})
  \item \textbf{How do compute and memory scale with robot DoF, batch size, tangent count, and horizon?} (Section~\ref{sec:exp-matrix-free}, Tables~\ref{tab:vram}--\ref{tab:tangent-group} and Figure~\ref{fig:forward-horizon})
  \item \textbf{Which backend and Python interface should a practitioner choose?} (Sections~\ref{sec:exp-algorithms} and~\ref{sec:exp-overhead}, Figure~\ref{fig:batch})
  \item \textbf{How does Articulus compare against alternative libraries on matched algorithms, end-to-end problems, and hardware generations?} (Sections~\ref{sec:exp-algorithms}--\ref{sec:exp-hardware}, Figures~\ref{fig:libraries}--\ref{fig:problems} and Table~\ref{tab:hardware})
\end{enumerate}
Every operator and benchmark output is verified in float64 against manifold central finite differences ($\sim\!10^{-11}$ relative), exact adjoint pairing ($<\!10^{-14}$), and Pinocchio parity before timing. All measurements, pinned versions, raw percentiles, and reproduction commands come from the public benchmark suite (\href{https://lar.upatras.gr/articulus/benchmarks/}{\nolinkurl{lar.upatras.gr/articulus/benchmarks}}).

\paragraph{Setup.} We use four robots in fixed, floating, and mimic variants (8--50~DoF): Franka Panda~\citep{haddadin2022}, Unitree Go2, Unitree G1, and PAL TALOS~\citep{stasse2017}. We compare against Pinocchio~4.1~\citep{carpentier2019} (C++ and Python), frax~0.2~\citep{frax} (JAX), Bard~0.4~\citep{bard} (PyTorch), and GRiD~0.7.3~\citep{plancher2022} (per-robot CUDA code generation, C++ and PyTorch, launch configurations autotuned on the benchmark GPU). Unless stated otherwise, timings come from \textbf{Machine~A} (Intel Core Ultra 9 285K, NVIDIA RTX 5070 with 12~GB, GCC~14, CUDA~13.3). Memory experiments run on \textbf{Machine~B} (Intel Core i7-10700K, NVIDIA RTX 3080 with 10~GB), whose smaller GPU exposes out-of-memory limits; an archived Machine~B timing snapshot reproduces the same qualitative picture. Every library loads the same URDFs and evaluates the same states. Each runs on its own fastest documented path, with JIT compilation, tracing, CUDA-graph capture, and workspace allocation untimed. CPU results are in float64 for every library; GPU results are reported in float32 and float64. Cells are medians over separate processes. GPU timings are \emph{compute} (inputs and outputs resident on the device) unless marked end-to-end.

\subsection{Matrix-Free Analytical Differentiation: Compute, Memory, and Forward-Mode Scaling}
\label{sec:exp-matrix-free}
\label{sec:exp-memory}

This section tests the tutorial's main claim: $O(N_b)$ JVP/VJP sweeps that reuse primal factors avoid both the cost of dense Jacobians and the memory of traced AD.

\begin{figure}[!htbp]
\centering
\includegraphics[width=0.78\textwidth]{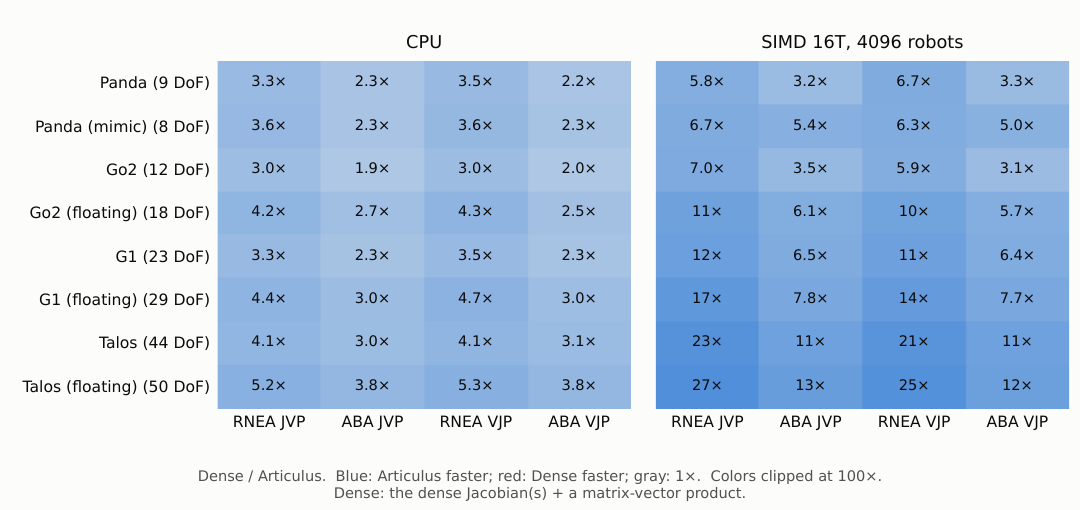}
\caption{Speedup of matrix-free RNEA and ABA JVPs and VJPs over the dense route (dense analytical Jacobian followed by a matrix-vector product), per robot, on one robot (scalar CPU) and on 4{,}096 robots (AVX2 SIMD, 16 threads). Machine~A, float64.}
\label{fig:matrix-free}
\end{figure}

\paragraph{Compute: matrix-free products vs.\ dense Jacobians.}
Matrix-free products are \textbf{\MFCpuRange} faster than forming and multiplying the dense Jacobian on one robot, and \textbf{\MFSimdRange} faster on 4{,}096 robots with 16-thread SIMD (Figure~\ref{fig:matrix-free}). Two effects explain why the gap grows with robot size and batch. First, the sweeps do $O(N_b)$ work and reuse the ABA factors, whereas the dense route assembles and contracts $n_v\times n_v$ matrices. Second, on 29--50~DoF humanoids the three dense matrices take $\sim\!20$--$60$~KB per robot (four times that per AVX2 pack) and spill out of cache across a large batch.

The gap is wider with bilateral contacts, where the VJP reuses the primal contact factorization (Proposition~\ref{prop:saddle}): on GPU float32, the constrained ABA-VJP is \textbf{\MachAConstrSpeedup} faster than the dense route on G1 and \textbf{\MachAConstrTalosSpeedup} faster on TALOS. It is narrower in complete 50-step BPTT rollouts, which also include integration and the loss: at $B=4{,}096$, Articulus is \MachABPTTVsFraxRange{} faster than frax and \MachABPTTVsGRiDRange{} faster than GRiD.

\begin{table}[!t]
\centering
\caption{Peak GPU memory (MB; relative overhead for $B \ge 128$) of 50-step float32 BPTT across all four fixed-base robots and $B \in \{16, 128, 1{,}024, 4{,}096\}$ on Machine~B (10~GB RTX 3080).}
\label{tab:vram}
\footnotesize
\renewcommand{\arraystretch}{0.96}
\begin{tabular}{@{}llrrrr@{}}
\toprule
\textbf{Robot ($n_v$)} & \textbf{Batch $B$} & \textbf{Ours (matrix-free VJP)} & \textbf{Ours (Dense Jacobians)} & \textbf{GRiD (codegen)} & \textbf{frax (JAX AD)} \\
\midrule
\VRAMTableExtendedRows
\bottomrule
\end{tabular}
\\[2pt]
\footnotesize $^*$At $B=4{,}096$ on TALOS, GRiD requests a 14{,}407~MB ($20.7\times$) device workspace and auto-halves to a wave-scheduled 9{,}002~MB arena to fit 10~GB; at $B=16$, frax reflects JAX/XLA's $\sim\!192$~MB baseline pool.
\end{table}

\paragraph{Reverse-mode memory: linear in robot size.}
BPTT on a GPU is often limited by memory rather than compute. The matrix-free VJP stores $O(N_b)$ quantities per robot and step, so its peak memory stays below 700~MB in every case of Table~\ref{tab:vram}. Dense Jacobians store $O(n_v^2)$, and their overhead therefore grows with robot size, from $1.5\times$ on Panda to $6.6\times$ on TALOS at $B{=}4{,}096$. GRiD's dense arenas need up to $21.8\times$ more, and the tape of traced AD (frax) exhausts the 10~GB GPU on 4{,}096 TALOS robots. The advantage does not depend on PyTorch: running the same benchmark inside JAX on Machine~A, \texttt{articulus.jax} uses $6.7\times$--$48.0\times$ less memory than frax and is $2.3\times$--$3.6\times$ faster at $B \ge 1{,}024$. All values are measured allocator peaks, including framework pools, and so differ from the theoretical buffer sizes of Table~\ref{tab:memory-concrete}.

\paragraph{Forward mode: memory independent of the horizon.}
Reverse mode handles arbitrarily many parameters in one pass but must keep, or recompute, the whole trajectory. Forward mode carries $k$ tangents along with the simulation and keeps no tape, so its memory is $O(B k N_b)$ for any horizon $T$ (Section~\ref{sec:steps}). Two PyTorch benchmarks on Machine~B show the trade-off.

\begin{table}[!t]
\centering
\caption{Grouped forward-mode JVP ($k$ tangents per robot, no trajectory tape) vs.\ reverse-mode VJP across rollout horizons $T$ on fixed-base G1 ($n_v{=}23$, $B{=}1{,}024$, PyTorch, float32, Machine~B).}
\label{tab:jvp-vs-vjp}
\footnotesize
\renewcommand{\arraystretch}{0.95}
\setlength{\tabcolsep}{5pt}
\begin{tabular}{@{}rrrrrrr@{}}
\toprule
\textbf{Horizon $T$} & \textbf{Tangents $k$} & \textbf{JVP time (ms)} & \textbf{JVP VRAM (MB)} & \textbf{VJP time (ms)} & \textbf{VJP VRAM (MB)} & \textbf{VJP / JVP VRAM} \\
\midrule
\multirow{3}{*}{20}  & 1 & 4.21  & \textbf{1.3}  & \multirow{3}{*}{8.61}  & \multirow{3}{*}{29.6}  & \textbf{23.6$\times$} \\
                     & 3 & 11.47 & \textbf{4.1}  &                        &                        & \textbf{7.2$\times$} \\
                     & 8 & 15.89 & \textbf{10.4} &                        &                        & \textbf{2.8$\times$} \\
\arrayrulecolor{black!18}\midrule
\multirow{3}{*}{50}  & 1 & 9.10  & \textbf{1.3}  & \multirow{3}{*}{27.08} & \multirow{3}{*}{72.9}  & \textbf{57.9$\times$} \\
                     & 3 & 25.59 & \textbf{4.1}  &                        &                        & \textbf{17.6$\times$} \\
                     & 8 & 35.10 & \textbf{10.4} &                        &                        & \textbf{7.0$\times$} \\
\midrule
\multirow{3}{*}{100} & 1 & 18.81 & \textbf{1.3}  & \multirow{3}{*}{39.30} & \multirow{3}{*}{145.0} & \textbf{115.2$\times$} \\
                     & 3 & 50.79 & \textbf{4.1}  &                        &                        & \textbf{35.1$\times$} \\
                     & 8 & 70.07 & \textbf{10.4} &                        &                        & \textbf{13.9$\times$} \\
\midrule
\multirow{3}{*}{200} & 1 & 35.64 & \textbf{1.3}  & \multirow{3}{*}{86.19} & \multirow{3}{*}{289.1} & \textbf{229.8$\times$} \\
                     & 3 & 100.80 & \textbf{4.1} &                        &                        & \textbf{70.0$\times$} \\
                     & 8 & 138.68 & \textbf{10.4} &                       &                        & \textbf{27.7$\times$} \\
\arrayrulecolor{black}\bottomrule
\end{tabular}
\end{table}

On G1 (Table~\ref{tab:jvp-vs-vjp}), JVP memory is the same at $T{=}20$ and $T{=}200$, while VJP memory grows linearly with $T$. The $k$ tangents of a robot share one primal factorization (Section~\ref{sec:sys-python}), so eight tangents cost only $3.9\times$ as much time as one at $T{=}200$. Reverse mode is still faster once $k$ is more than a few: at $T{=}200$, forward mode wins for $k{=}1$ but not for $k{=}3$ or $8$.

\begin{figure}[!t]
\centering
\includegraphics[width=0.72\textwidth]{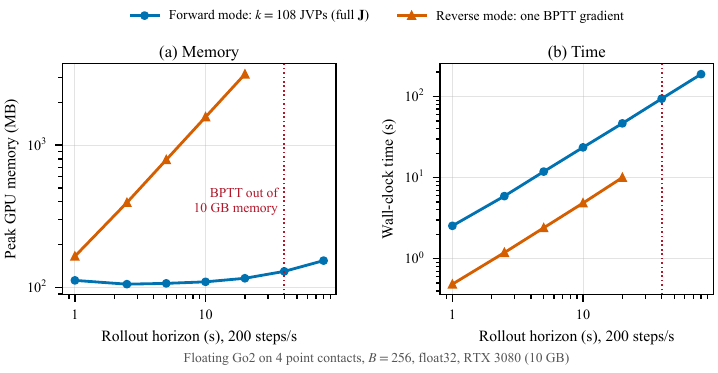}
\caption{Forward mode vs.\ reverse mode over long horizons: (a)~peak GPU memory and (b)~wall-clock time of one full Jacobian of all residuals w.r.t.\ $k{=}108$ controller parameters (forward mode, tangents sharing one factorization per robot, streaming normal equations) and of one BPTT gradient (reverse mode), for a floating Go2 on four point contacts ($B{=}256$, float32, Machine~B).}
\label{fig:forward-horizon}
\end{figure}

The second benchmark computes a Gauss-Newton step for $k{=}108$ controller parameters of a floating Go2 on four point contacts, using the direct contact solver (Figure~\ref{fig:forward-horizon}). Accumulating $\sum_t \vb{J}_t\T\vb{J}_t$ and $\sum_t \vb{J}_t\T\vb{r}_t$ online avoids storing the residual Jacobian. Forward-mode memory then stays within 106--155~MB from 1~s to 80~s of simulation (16{,}000 steps), whereas a single BPTT gradient runs out of memory at 40~s. The full 108-parameter Jacobian takes only $\sim\!5\times$ as long as that one gradient.

\begin{table}[!t]
\centering
\caption{One Go2 constrained simulation step with $k{=}12$ forward-mode tangents per robot (Machine~B, RTX 3080, float32, CUDA graphs): $k$ replicated single-tangent rows vs.\ one shared-factorization \texttt{tangent\_group}.}
\label{tab:tangent-group}
\small
\begin{tabular}{@{}rrrrr@{}}
\toprule
& \multicolumn{2}{c}{Recursive (proximal) solver} & \multicolumn{2}{c}{Direct (Cholesky) solver} \\
\cmidrule(lr){2-3}\cmidrule(lr){4-5}
$B$ & replicated & \textbf{group} & replicated & \textbf{group} \\
\midrule
32 & 0.59~ms & 0.64~ms ($0.93\times$) & 1.22~ms & 1.23~ms ($0.99\times$) \\
128 & 0.60~ms & 0.64~ms ($0.94\times$) & 1.42~ms & 1.28~ms ($1.11\times$) \\
512 & 1.15~ms & 0.91~ms ($\mathbf{1.26\times}$) & 2.69~ms & 1.75~ms ($\mathbf{1.53\times}$) \\
2{,}048 & 4.52~ms & 2.86~ms ($\mathbf{1.58\times}$) & 26.9~ms & 7.48~ms ($\mathbf{3.60\times}$) \\
4{,}096 & 9.24~ms & 5.54~ms ($\mathbf{1.67\times}$) & -- & -- \\
\bottomrule
\end{tabular}
\end{table}

Sharing the factorization pays off once $B\cdot k$ saturates the GPU: \texttt{tangent\_group} is up to $1.67\times$ faster with the recursive contact solver and $3.60\times$ with the direct one, but slightly slower at small batches (Table~\ref{tab:tangent-group}). In practice, use the VJP for scalar losses with many parameters, and grouped JVPs for few parameters or for horizons that do not fit in memory.

\subsection{Individual Algorithms Across Libraries and Batch Sizes}
\label{sec:exp-algorithms}

\begin{figure}[!t]
\centering
\includegraphics[width=0.92\textwidth]{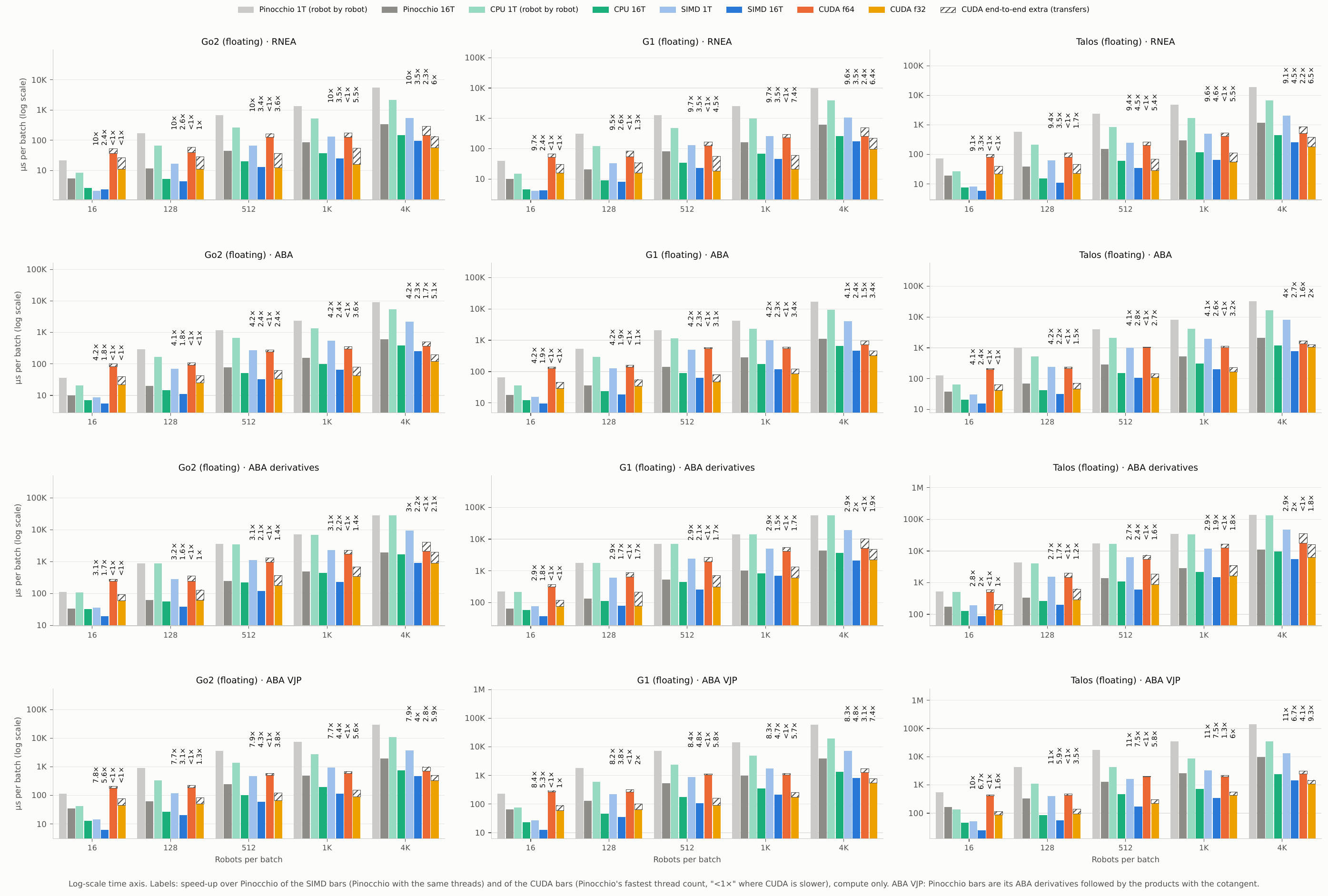}
\caption{Time per complete batch (log scale) of RNEA, ABA, the dense ABA derivatives, and the ABA VJP on floating Go2, G1, and TALOS for 16 to 4{,}096 robots, on every Articulus backend and Pinocchio. Labels give the speedup over Pinocchio of each SIMD bar (Pinocchio on the same thread count) and each CUDA bar (Pinocchio on its fastest thread count); hatched caps on the CUDA bars show what end-to-end transfers add. Pinocchio has no VJP; its ABA-VJP bars are the dense ABA derivatives followed by the products with the cotangent.}
\label{fig:batch}
\end{figure}

\begin{figure}[!t]
\centering
\includegraphics[width=\textwidth]{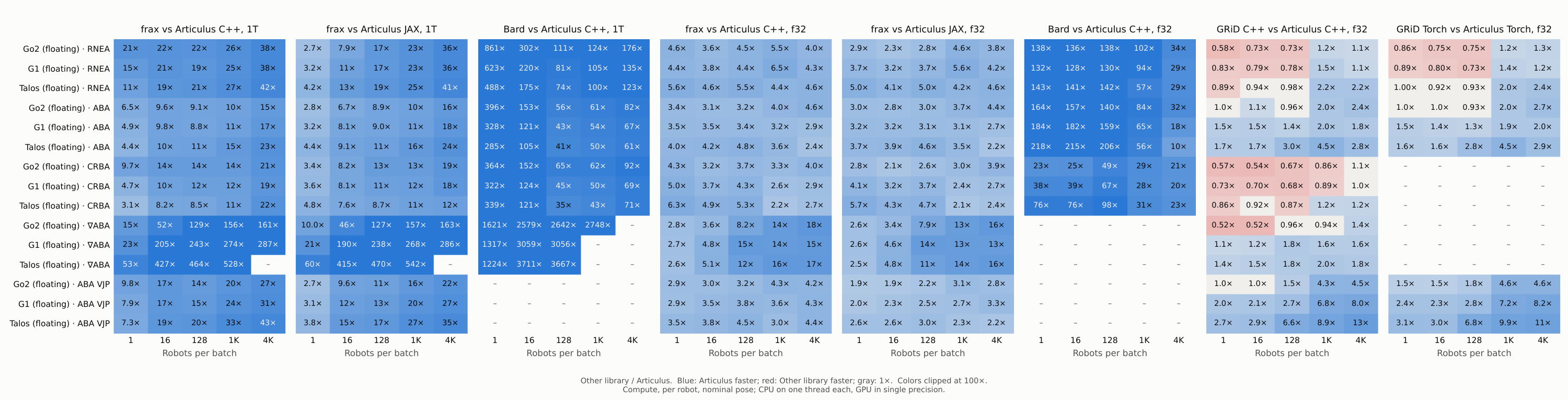}
\caption{frax, Bard, and GRiD time per robot over Articulus (C++, PyTorch, and JIT-compiled JAX) time on RNEA, ABA, CRBA, the dense ABA derivatives, and the ABA VJP, per robot and batch size; CPU on one thread each and GPU in float32, compute only. Values above $1$ mean Articulus is faster.}
\label{fig:libraries}
\end{figure}

Figures~\ref{fig:batch} and~\ref{fig:libraries} compare single operators, without pipeline or interface effects.

\paragraph{CPU, against Pinocchio.}
On one robot and one thread, Articulus is faster on the primal algorithms ($2.33\times$--$2.79\times$ on RNEA, $1.73\times$--$2.13\times$ on ABA, $1.43\times$--$2.20\times$ on CRBA). On dense derivatives the two are close ($1.02\times$--$1.48\times$), and on \textsc{Minv} the result depends on the robot ($0.83\times$--$1.42\times$). At $B=4{,}096$ with up to 16 threads, SIMD packing (Section~\ref{sec:systems}) widens the lead to $3.42\times$--$4.56\times$ on RNEA and about $2\times$--$2.7\times$ on ABA and its dense derivatives (Figure~\ref{fig:batch}). The largest gap is on the ABA-VJP, about an order of magnitude on floating humanoids, because Pinocchio has to form the dense derivatives first.

\paragraph{When the GPU pays off.}
A CUDA launch has a fixed cost, so multi-threaded SIMD wins at small batches: for ABA on floating G1 at $B{=}128$, it takes 146~ns per robot against 266~ns for CUDA float32. Cooperative execution within each robot (Section~\ref{sec:systems}) cuts small-batch GPU latency by $2\times$--$5\times$, and CUDA float32 overtakes SIMD at roughly 200--1{,}024 robots for primal dynamics and VJPs, and earlier for some dense derivatives. Precision matters as much as batch size. On the RTX~5070, float64 is up to $4.7\times$ slower than float32, and 16-thread float64 SIMD stays ahead of CUDA float64 even at 4{,}096 robots on most operators, including RNEA, ABA, and the dense derivatives. Table~\ref{tab:selection-guide} turns these results into a selection rule.

\paragraph{Against frax, Bard, and GRiD.}
Articulus leads Bard in every measured cell, and frax in every CPU cell and all large-batch GPU cells (Figure~\ref{fig:libraries}). GRiD is the closest competitor, since it generates code for each robot. In float32 the two are nearly even on small batches (Articulus leads in 51 of 96 cells at $B{=}1$, median $1.04\times$, and in 52 of 96 at $B{=}128$), and Articulus pulls ahead as the batch grows (80 of 96 at $B{=}4{,}096$, median $2.16\times$). The lead is larger on VJPs, where GRiD builds dense Jacobians: for the ABA-VJP on floating G1 at $B=4{,}096$, Articulus is \MachAGOneABAVJPVsGRiD{} faster than GRiD and \MachAGOneABAVJPVsFrax{} faster than frax.

Setup cost also differs. Articulus and Pinocchio load a URDF or MJCF model at runtime. GRiD needs 54--76~s of compilation per robot, base type, and precision, plus 3--32~min of launch autotuning per robot and GPU; frax needs 1.8--4.2~s per operator whenever the robot, batch size, or precision changes.

\subsection{Whole Problems}
\label{sec:exp-problems}

Single operators leave out integration, controllers, autograd overhead, and memory traffic, so the suite also times six complete workloads: fixed-base PD simulation (\texttt{sim}, 200 steps), the same with randomized masses and inertias (\texttt{sim\_dr}), ten gradient steps through a 50-step rollout (\texttt{bptt}), one trajectory-optimization linearization on forward or inverse dynamics (\texttt{trajopt\_fd}, \texttt{trajopt\_id}), and 20 unrolled damped least-squares inverse kinematics (IK) iterations with gradients (\texttt{ik}). Each library runs on its fastest documented path, including CUDA graphs and \texttt{jax.jit}/\texttt{lax.scan} where supported.

\begin{figure}[!p]
\centering
\includegraphics[width=0.76\textwidth]{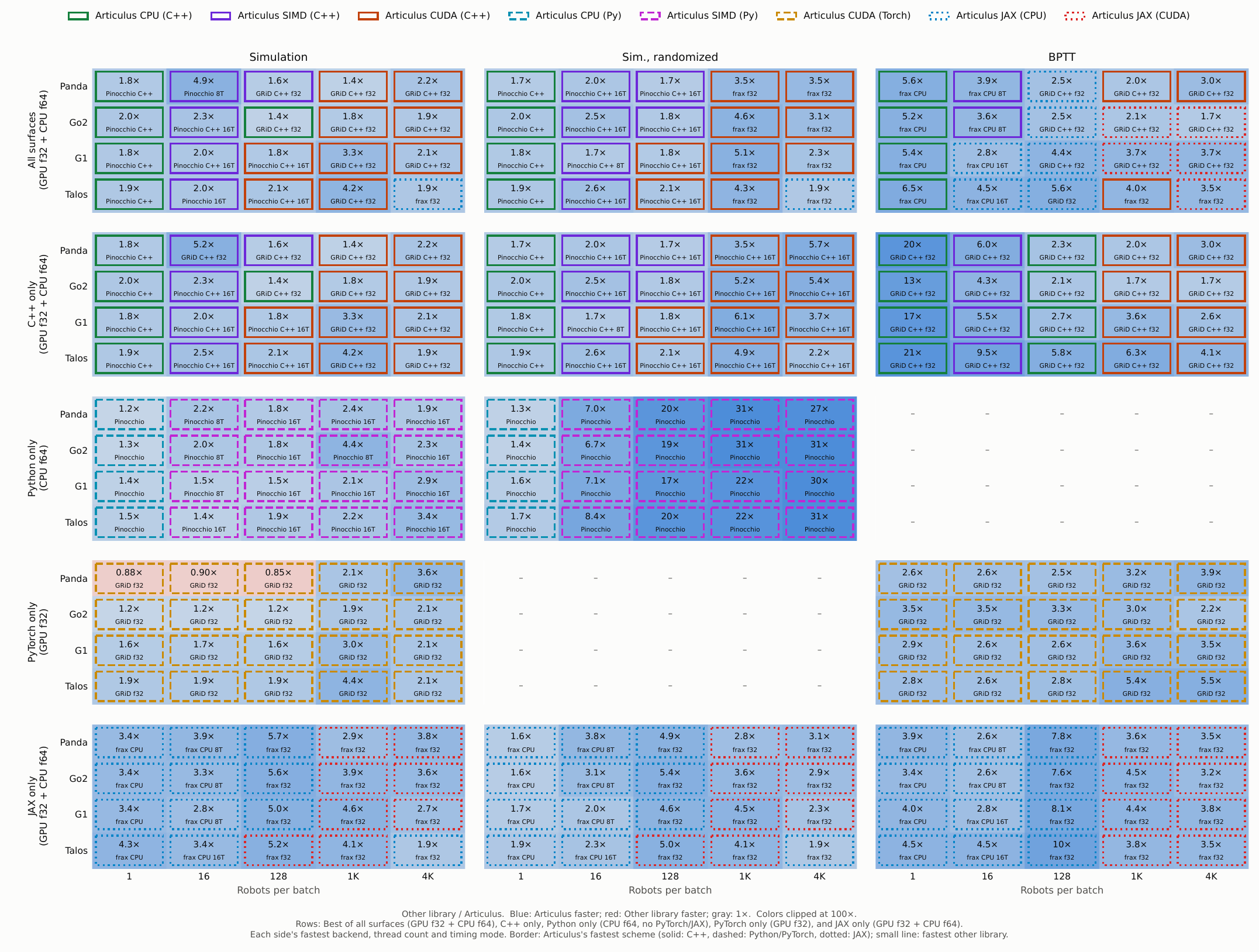}\\[3pt]
\includegraphics[width=0.76\textwidth]{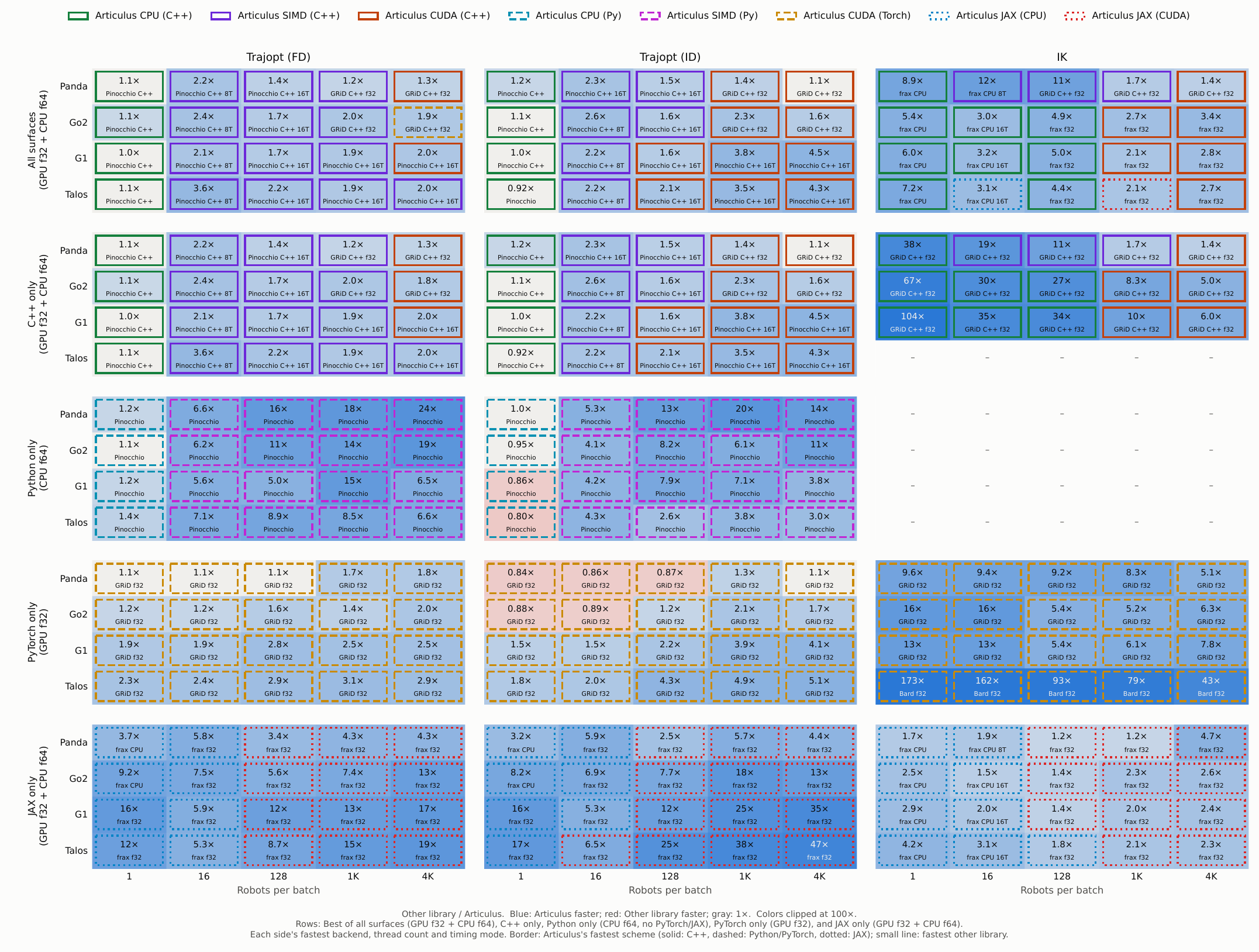}
\caption{Whole problems, best against best: the fastest other library's time over the fastest Articulus scheme's, per problem, robot, and batch size, split into simulation and learning workloads (top: \texttt{sim}, \texttt{sim\_dr}, \texttt{bptt}) and optimization workloads (bottom: \texttt{trajopt\_fd}, \texttt{trajopt\_id}, \texttt{ik}). Within each panel, the five rows show \textbf{Best of all surfaces} (GPU float32 + CPU float64) followed by four per-surface splits: \textbf{C++ only} (GPU float32 + CPU float64), \textbf{Python only} (CPU float64, excluding PyTorch/JAX), \textbf{PyTorch only} (GPU float32), and \textbf{JAX only} (GPU float32 + CPU float64). Cell borders give the Articulus scheme (solid: C++; dashed: Python or PyTorch; dotted: JAX); the small line names the other library. Values above $1$ mean Articulus is faster.}
\label{fig:problems}
\end{figure}

\begin{table}[!t]
\centering
\caption{Summary of Figure~\ref{fig:problems}: cells in which Articulus is more than $5\%$ faster than the best other library, and median speedup. ``Best of all'', ``C++'', and ``JAX'' mix CPU float64 and GPU float32; ``Python'' is CPU float64 and ``PyTorch'' is GPU float32.}
\label{tab:problems-summary}
\small
\begin{tabular}{@{}lrrrr@{}}
\toprule
Interfaces compared & Wins & Ties & Losses & Median speedup \\
\midrule
Best of all & 117/120 & 2 & 1 & $2.16\times$ \\
C++ only & 112/115 & 2 & 1 & $2.17\times$ \\
Python only (no PyTorch/JAX) & 76/80 & 1 & 3 & $5.15\times$ \\
PyTorch only & 92/100 & 0 & 8 & $2.55\times$ \\
JAX only & 120/120 & 0 & 0 & $3.94\times$ \\
\bottomrule
\end{tabular}
\end{table}

Figure~\ref{fig:problems} compares the fastest option of each library, first over all interfaces and then within each one, so that differences in framework dispatch are not mistaken for differences in the algorithms. Table~\ref{tab:problems-summary} counts the results. The only overall loss is to Pinocchio on TALOS \texttt{trajopt\_id} at $B{=}1$ ($0.92\times$), and the three Python losses are also \texttt{trajopt\_id} at $B{=}1$. This workload consists only of dense inverse-dynamics derivatives, so it does not benefit from matrix-free products. The eight PyTorch losses are all to GRiD ($0.84\times$--$0.90\times$), on \texttt{sim} for Panda and \texttt{trajopt\_id} for Panda and Go2 at $B \le 128$.

\paragraph{Contact simulation.}
Pinocchio is the only other library here with rigid contact dynamics, so floating-base contact simulation (\texttt{sim\_contacts}) is not part of Figure~\ref{fig:problems}. On one robot, Articulus C++ is $1.45\times$ faster on Go2 and nearly even on G1 ($1.04\times$) and TALOS ($1.07\times$); unlike Pinocchio, it also runs the same simulation on SIMD, CUDA, and JAX for up to 4{,}096 robots. Its warm-started recursive solver (Section~\ref{sec:constrained}) is $1.4\times$--$2.1\times$ faster than its direct Cholesky solver, and the two agree to $1.1\times 10^{-12}$ in $\vb{q}$ after 200 float64 steps.

\subsection{Python, PyTorch, and JAX Overhead}
\label{sec:exp-overhead}

We measure the median time that each Python interface adds to the native C++ call on floating G1, at $B{=}1$ and $B{=}1{,}024$:
\begin{itemize}[leftmargin=1.8em,itemsep=1.5pt,topsep=2pt]
  \item \textbf{Direct bindings} add at most $2~\mu$s per call, which suits small, latency-critical control loops.
  \item \textbf{PyTorch} has a fixed autograd cost on the CPU, from about $16~\mu$s for a primal call to $73~\mu$s for a VJP. This dominates at $B{=}1$ but falls to $2\%$--$22\%$ for ABA and constrained ABA at $B{=}1{,}024$. On the GPU, CUDA graphs keep primal and JVP overhead within $2\%$--$5\%$ at that batch size.
  \item \textbf{JAX}, once compiled, adds less than $5~\mu$s to a primal call on either device. At $B{=}1{,}024$ on the GPU, derivatives cost more: $13\%$--$22\%$ for \texttt{jax.jvp} and $8\%$--$39\%$ for \texttt{jax.vjp}.
\end{itemize}

\subsection{Consistency Across Hardware}
\label{sec:exp-hardware}

\begin{table}[!htbp]
\centering
\caption{Median speedup of Articulus (time of the other library over Articulus time; $>1$ means Articulus is faster) and number of cells won, on two CPU/GPU generations. Compute only.}
\label{tab:hardware}
\small
\begin{tabular}{@{}lrr@{}}
\toprule
Comparison & i7-10700K + RTX 3080 & Ultra 9 285K + RTX 5070 \\
\midrule
Pinocchio / Articulus CPU ($B{=}1$) & $1.25\times$ (90/95) & $1.42\times$ (89/95) \\
Pinocchio 16T / Articulus SIMD 16T ($B \ge 128$) & $1.80\times$ (446/570) & $1.81\times$ (413/570) \\
GRiD float32 / Articulus CUDA float32 ($B{=}4{,}096$) & $3.84\times$ (89/96) & $2.16\times$ (80/96) \\
GRiD float64 / Articulus CUDA float64 ($B{=}4{,}096$) & $3.46\times$ (91/96) & $4.17\times$ (95/96) \\
Whole problems: Pinocchio 16T / SIMD 16T & $1.88\times$ (124/128) & $1.87\times$ (127/128) \\
Whole problems: frax float32 / CUDA float32 ($B \ge 128$) & $7.26\times$ (143/143)$^*$ & $4.60\times$ (144/144) \\
Whole problems, best vs.\ best ($>5\%$ wins) & 118/120 & 117/120 \\
\bottomrule
\end{tabular}\\[2pt]
\footnotesize $^*$On the 10~GB RTX~3080, frax runs out of memory on 1 cell (TALOS \texttt{bptt} at $B{=}4{,}096$; Sec.~\ref{sec:exp-matrix-free}), leaving 143 comparable cells.
\end{table}

We repeated the suite on the older Machine~B (Table~\ref{tab:hardware}), and the rankings hold. The main change is against GRiD: on the newer GPU the float32 lead shrinks and the float64 lead grows. The RTX~5070 has a much larger L2 cache than the RTX~3080 (48 vs.\ 5~MB) but fewer streaming multiprocessors (SMs, 48 vs.\ 68) and less memory bandwidth. As a result, Articulus gains a median $1.21\times$ in CUDA float32 but loses some speed in float64 ($0.78\times$) and in large-batch ABA ($0.89\times$).

\section{Scope, Practical Guidelines, and Conclusion}
\label{sec:conclusion}
% =========================================================================

\subsection{Current Scope and Limitations}
\label{sec:limitations}

The algorithms and implementation presented in this tutorial are scoped by several deliberate design choices and current boundaries, most of which directly guide Articulus's near-term roadmap:

\paragraph{First-order derivatives.}
Articulus currently provides first-order dense Jacobians, matrix-free JVPs (single- and multi-tangent), and VJPs across states, external/contact wrenches, and model parameters (inertias, placements, gravity, and joint dynamics). Second-order analytical derivatives (both dense Hessian tensors~\citep{singh2024} for full second-order DDP/SQP and matrix-free JVP/VJP Hessian-vector product formulations) are not yet implemented, and are planned as a natural extension of the same local-frame recursions.

\paragraph{Bilateral contacts vs.\ unilateral frictional contact.}
Section~\ref{sec:constrained} models contacts as bilateral equality constraints with Baumgarte stabilization and rigid impact impulses. Whenever the contact constraint retains full row rank, this yields smooth linear saddle-point systems whose exact sensitivities follow Proposition~\ref{prop:saddle} without active-set discontinuities, making them a good match for known contact schedules or policies that penalize friction-cone violations directly in the loss. Finding the contact schedule itself is a separate planning problem~\citep{tsikelis2025ahmp}. General locomotion and manipulation with intermittent make/break contact, non-penetration inequalities, and sticking-sliding transitions require unilateral contact solvers (complementarity or smoothed convex models) together with implicit differentiation through active sets or smoothed optimality conditions; adding unilateral contact support is a primary next step.

\paragraph{Trees and affine mimic couplings vs.\ general closed loops.}
Section~\ref{sec:mimic} eliminates affine kinematic couplings (such as parallel grippers and geared transmissions) directly inside an $O(N_b)$ articulated-body sweep. General nonlinear closed-loop mechanisms (e.g., spatial four-bar linkages or closed-chain parallel manipulators with configuration-dependent transmission ratios) cannot be reduced by a constant coupling matrix $\vb{G}$ and currently require enforcing loop closures through the bilateral constraint solver ($\vb{J}_c\vb{a}+\dot{\vb{J}}_c\vb{v}+\vb{\gamma}=\vb{0}$). First-class support for general closed-loop mechanisms (e.g., via loop-constrained ABA~\citep{sathya2026closedloop}) is planned.

\paragraph{Codegen-free generality vs.\ topology-specific code generation.}
Articulus's CUDA backend intentionally avoids per-robot kernel code generation so that arbitrary models (URDF or MJCF) execute immediately from device buffers with zero compilation latency. Through its multi-regime \texttt{Exec} dispatch (cooperative warp- or block-per-robot kernels in shared memory for small-to-medium batches, and thread-per-robot kernels for large batches, $B \ge 512$), the same generic compiled kernel library exposes intra-robot parallelism on small GPU batches without sacrificing large-batch throughput. Per-robot code-generated engines such as GRiD~\citep{plancher2022} can still unroll and register-allocate fixed topologies slightly more aggressively on single-robot GPU dense derivatives, although at such small batches a CPU backend is usually the faster choice anyway (Section~\ref{sec:exp-algorithms}). We plan to evaluate optional code generation for specific ultra-performance targets if concrete workloads emerge where generic multi-regime kernels leave meaningful headroom.

\paragraph{Python bindings vs.\ ML framework dispatch.}
The direct bindings stay close to C++ latency, whereas PyTorch and JAX add a fixed dispatch cost to every call (Section~\ref{sec:exp-overhead}). Near-C++ throughput inside an ML framework therefore needs large batches, fused step operators (\texttt{step}/\allowbreak\texttt{constrained\_\allowbreak step}), or graph capture (\texttt{torch.\allowbreak compile} or CUDA graphs in PyTorch, \texttt{jax.jit} with \texttt{jax.lax.scan} in JAX).

\subsection{Practical Selection Guide}
\label{sec:selection-guide}

Because we provide both dense analytical derivatives and matrix-free JVPs/VJPs across three hardware backends and three Python layers (\texttt{nanobind}, \texttt{articulus.torch}, and \texttt{articulus.jax}), practitioners should match the operator, backend, and interface to their downstream algorithm and batch size $B$ (Table~\ref{tab:selection-guide}). When a solver explicitly factors full $n_v \times n_v$ per-step linearizations---such as Riccati/iLQR, model predictive control (MPC), or dense SQP---we recommend our dense analytical derivatives. When an optimizer consumes only scalar-objective gradients (first-order adjoint shooting, L-BFGS, BPTT) or directional products (Krylov or Gauss-Newton/Levenberg-Marquardt steps, sensitivity queries), our matrix-free VJPs and JVPs avoid $O(n_v^2)$ Jacobian assembly altogether.

\begin{table}[H]
\centering
\caption{Recommended Articulus operator, backend, and interface by robotics workload.}
\label{tab:selection-guide}
\small
\renewcommand{\arraystretch}{1.15}
\setlength{\tabcolsep}{6.5pt}
\begin{tabular}{@{} >{\raggedright\arraybackslash}p{4.3cm} >{\raggedright\arraybackslash}p{4.1cm} >{\raggedright\arraybackslash}p{2.6cm} >{\raggedright\arraybackslash}p{3.3cm} @{}}
\toprule
\textbf{Workload} & \textbf{Recommended Operator} & \textbf{Backend} & \textbf{Interface} \\
\midrule
\textbf{MPC / iLQR / SQP}\newline{\footnotesize\color{black!70}Single- or multi-start; needs full Jacobians} &
Dense RNEA/ABA derivatives, CRBA, \textsc{Minv} (Sec.~\ref{sec:dense-diff}) &
Scalar CPU ($B{=}1$) or AVX2 SIMD &
C++17 or direct \texttt{nanobind} \\
\arrayrulecolor{black!18}\midrule
\textbf{Adjoint shooting / Krylov opt.}\newline{\footnotesize\color{black!70}Scalar-loss gradient or Gauss-Newton $\vb{J}\T(\vb{J}\vb{u})$} &
Matrix-free RNEA/ABA VJP \& JVP (Secs.~\ref{sec:rnea-diff}--\ref{sec:aba-diff}) &
AVX2 SIMD ($B{\in}[4,512]$) &
C++17 or \texttt{articulus.batch} \\
\midrule
\textbf{Low-dim.\ rollout sensitivity}\newline{\footnotesize\color{black!70}$k \ll n_v$ input perturbations} &
Forward-mode \texttt{step}-JVP (Sec.~\ref{sec:steps}) &
SIMD or CUDA &
\texttt{nanobind}, \texttt{forward\_ad}, or \texttt{jax.jvp} \\
\midrule
\textbf{Long-horizon Gauss-Newton / Levenberg-Marquardt}\newline{\footnotesize\color{black!70}Many residuals, $k \lesssim$ hundreds of params} &
Forward-mode \texttt{constrained\_step} with \texttt{tangent\_group=k} (Sec.~\ref{sec:exp-memory}) &
Generic CUDA; recursive contact solver for small $k$ (we used direct at $k{=}108$) &
\texttt{forward\_ad} + \texttt{cuda\_graph} or \texttt{jax.jacfwd} + \texttt{lax.scan} \\
\midrule
\textbf{Large-batch BPTT / policy learning}\newline{\footnotesize\color{black!70}Differentiable rollouts at scale} &
Fused \texttt{step} / \texttt{constrained\_step} VJP &
Multi-regime CUDA (all $B \ge 1$) &
\texttt{articulus.torch} + \texttt{cuda\_graph} or \texttt{articulus.jax} + \texttt{lax.scan} \\
\arrayrulecolor{black}\bottomrule
\end{tabular}
\end{table}

\subsection{Conclusion and Outlook}
\label{sec:conclusion-final}

This tutorial derived the analytical derivatives of rigid-body dynamics from one idea: differentiate inverse dynamics along the kinematic tree, and obtain everything else from the equilibrium that the dynamics satisfy. Forward dynamics, contacts, impacts, and mimic couplings then need no differentiation through their solvers. Each derivative is an inverse-dynamics derivative plus one linear solve with factors that the primal computation already produced, and simulation steps and model parameters build on the same operators.

Three practical lessons follow:
\begin{enumerate}[leftmargin=1.8em,itemsep=2pt,topsep=2pt]
  \item \textbf{Match the derivative to the algorithm that consumes it.} A solver that uses all $n_v$ columns, such as DDP or SQP, should assemble dense Jacobians: at practical robot sizes, this is faster than $n_v$ separate JVPs. A scalar loss needs only a VJP, and a few parameters need only grouped JVPs, whose memory does not grow with the horizon. This choice comes first, because it changes how the cost scales and not only the constant factor.
  \item \textbf{Differentiate the equilibrium, not the solver.} Lemma~\ref{lem:edge} gives the derivative of one joint transform, and the implicit function theorem does the rest. The primal factors serve both modes: ABA factors for free motion, the sign flip of Proposition~\ref{prop:saddle} for contacts and impacts, and clustered factors for mimic joints. Reverse mode therefore needs no recorded solver iterations and no second factorization. Redundant contacts are the exception that needs care, because the choice of contact forces itself depends on the configuration.
  \item \textbf{Choose the backend from the batch size, and the interface from the application.} The scalar CPU backend suits a single robot in a control loop, SIMD suits moderate batches and float64, and CUDA suits large-batch learning. The direct bindings are the best choice when every microsecond counts, while PyTorch and JAX pay off once their fixed cost is spread over large batches or compiled rollouts.
\end{enumerate}

The two case studies show that these pieces work together. The same operators optimized contact forces and identified a payload for a humanoid on a CPU, and trained a policy through full rollouts of $1{,}024$ arms on a GPU. The memory results make the same point from the other side: a matrix-free VJP fits TALOS rollouts in $697$~MB where traced AD exhausts a 10~GB GPU (Section~\ref{sec:exp-memory}).

\paragraph{Outlook.}
Several extensions follow naturally from the present formulation. \emph{Second-order derivatives}, as dense Hessians or Hessian-vector products, would support full DDP and exact Newton methods, and can reuse the same local-frame recursions. \emph{Unilateral frictional contact} would extend the saddle-point adjoint to problems where contacts open, close, and slide, which is the most important step toward contact-rich locomotion and manipulation. \emph{General closed-loop mechanisms} would replace the constant mimic matrix $\vb{G}$ with a configuration-dependent one. We also plan to study optional code generation where benchmarks justify it, and large-scale first-order policy learning with transfer to real robots.

We hope that the derivations help readers implement and check these derivatives themselves, and that Articulus gives them a tested starting point. Source code, companion guides, runnable examples, and benchmark scripts are available at \href{https://github.com/upatras-lar/articulus}{\nolinkurl{github.com/upatras-lar/articulus}} and \href{https://lar.upatras.gr/articulus/}{\nolinkurl{lar.upatras.gr/articulus}}.

% =========================================================================
\appendix
\section{Compact Formula Reference}
\label{app:formulas}
% =========================================================================

Table~\ref{tab:formula-ref} collects the core primal and analytical-differentiation equations derived across this tutorial in a single quick-reference sheet, using the unified notation of Table~\ref{tab:notation}.

\begin{table}[!htbp]
\centering
\caption{Quick-reference summary of core primal, dense-derivative, and $O(N_b)$ matrix-free JVP/VJP formulas in Articulus.}
\label{tab:formula-ref}
\footnotesize
\renewcommand{\arraystretch}{1.24}
\setlength{\tabcolsep}{4pt}
\begin{tabular}{@{}>{\raggedright\arraybackslash}p{3.4cm}>{\raggedright\arraybackslash}p{10.0cm}l@{}}
\toprule
\textbf{Quantity / operation} & \textbf{Formula} & \textbf{Ref.} \\
\midrule
\multicolumn{3}{@{}l}{\textbf{Geometry, spatial algebra, and primal dynamics}} \\
$\SO(3)$ $\Exp$ \& $\vb{J}_r$ & $\Exp(\vb{\theta})=\vb{I}_3+\frac{\sin\theta}{\theta}[\vb{\theta}]_\times+\frac{1-\cos\theta}{\theta^2}[\vb{\theta}]_\times^2$,\quad $\vb{J}_r(\vb{\theta})=\vb{I}_3-\frac{1-\cos\theta}{\theta^2}[\vb{\theta}]_\times+\frac{\theta-\sin\theta}{\theta^3}[\vb{\theta}]_\times^2$ & Sec.~\ref{sec:tut-lie} \\
Motion / force transport & $\sv{V}_i^{\mathrm{p}}=\Ad{\vb{T}_i}\sv{V}_{\pi(i)}$,\quad $\sv{F}_{\pi(i)}\mathrel{+}=\Ad{\vb{T}_i}\T\sv{F}_i$,\quad $[\sv{V}]_{\times^*}=-[\sv{V}]_\times\T$ & Sec.~\ref{sec:tut-spatial} \\
RNEA (forward / back) & $\sv{V}_i=\Ad{\vb{T}_i}\sv{V}_{\pi(i)}+\sv{S}_i\vb{v}_i$,\quad $\sv{A}_i=\Ad{\vb{T}_i}\sv{A}_{\pi(i)}+\sv{S}_i\vb{a}_i+\sv{V}_i\times\sv{V}_{J,i}$,\quad $\vb{\tau}_i=\sv{S}_i\T\sv{F}_i$ & Sec.~\ref{sec:tut-rnea} \\
Joint-level model & $\vb{\tau}=\vb{M}\vb{a}+\vb{h}$,\quad $\vb{M}=\vb{M}_{\mathrm{rb}}+\vb{A}$,\quad $\vb{h}=\vb{h}_{\mathrm{rb}}+\vb{D}_{\mathrm{damp}}\vb{v}+\vb{\tau}^{\mathrm{fric}}(\vb{v})$,\quad $\tau_k^{\mathrm{fric}}=F_k\frac{v_k}{\sqrt{v_k^2+s_k^2}}$ & Sec.~\ref{sec:tut-rnea} \\
ABA reduction & $\sv{U}_i=\sv{I}_i^A\sv{S}_i$,\quad $\vb{D}_i=\sv{S}_i\T\sv{U}_i+\vb{A}_i$,\quad $\sv{I}_i^r=\sv{I}_i^A-\sv{U}_i\vb{D}_i^{-1}\sv{U}_i\T$ & Sec.~\ref{sec:tut-aba} \\
ABA forward pass & $\sv{A}_i^{\mathrm{lock}}=\Ad{\vb{T}_i}\sv{A}_{\pi(i)}+\sv{C}_i$,\quad $\vb{a}_i=\vb{D}_i^{-1}(\vb{u}_i-\sv{U}_i\T\sv{A}_i^{\mathrm{lock}})$ & Sec.~\ref{sec:tut-aba} \\
\midrule
\multicolumn{3}{@{}l}{\textbf{Dense derivatives, matrix-free JVP/VJP, and factor reuse}} \\
Dense ABA derivs & $\frac{\partial\vb{a}}{\partial\vb{x}}=-\vb{M}^{-1}\frac{\partial\vb{\tau}}{\partial\vb{x}}\big|_{\vb{a}=\vb{a}^*}$ ($\vb{x}\in\{\vb{q},\vb{v}\}$),\quad $\frac{\partial\vb{a}}{\partial\vb{\tau}}=\vb{M}^{-1}$ & Sec.~\ref{sec:dense-diff} \\
Adjoint pairing & $\bar{\vb{y}}\T\delta\vb{y}=\bar{\vb{q}}\T\delta\vb{q}+\bar{\vb{v}}\T\delta\vb{v}+\bar{\vb{u}}\T\delta\vb{u}$ & Sec.~\ref{sec:tut-lie} \\
Motion transport (JVP) & $\delta(\Ad{\vb{T}_i}\sv{V})=\Ad{\vb{T}_i}\delta\sv{V}-\vb{\xi}_i\times(\Ad{\vb{T}_i}\sv{V})$\quad ($\vb{\xi}_i=\sv{S}_i\delta\vb{q}_i$) & Lem.~\ref{lem:edge} \\
Force transport (JVP) & $\delta(\Ad{\vb{T}_i}\T\sv{F})=\Ad{\vb{T}_i}\T(\delta\sv{F}+\vb{\xi}_i\times^*\sv{F})$ & Lem.~\ref{lem:edge} \\
Transport pullback (VJP) & $\bar{\vb{q}}_i\mathrel{+}=-\sv{S}_i\T(\sv{W}\times^*\sv{X})$ & Lem.~\ref{lem:edge} \\
ABA-JVP / ABA-VJP & $\delta\vb{a}=\vb{M}^{-1}(\delta\vb{\tau}-\delta\vb{\tau}_{\mathrm{RNEA}})$;\quad $\bar{\vb{\tau}}=\vb{z}=\vb{M}^{-1}\bar{\vb{a}}$,\quad $(\bar{\vb{q}},\bar{\vb{v}})=-\textsc{RNEA-VJP}(\vb{z})$ & Sec.~\ref{sec:aba-diff} \\
\midrule
\multicolumn{3}{@{}l}{\textbf{Constrained contacts, impulses, mimic joints, and fused $\SE(3)$ steps}} \\
Constrained EOM & $\vb{M}\vb{a}+\vb{h}-\vb{J}_c\T\vb{\lambda}=\vb{\tau}$,\quad $\vb{J}_c\vb{a}+\dot{\vb{J}}_c\vb{v}+\vb{\gamma}=\vb{0}$,\quad $\vb{\Gamma}=\vb{J}_c\vb{M}^{-1}\vb{J}_c\T$ & Sec.~\ref{sec:constrained} \\
Saddle-point JVP & $\vb{K}\begin{bmatrix}\delta\vb{a}\\\delta\vb{\lambda}\end{bmatrix}=\begin{bmatrix}\delta\vb{\tau}-\delta\vb{r}_1\\-\delta\vb{r}_2\end{bmatrix}$,\quad $\vb{K}=\begin{bmatrix}\vb{M}&-\vb{J}_c\T\\\vb{J}_c&\vb{0}\end{bmatrix}$ & Sec.~\ref{sec:constrained} \\
Saddle-point VJP & $\vb{K}\begin{bmatrix}\vb{w}_1\\-\vb{w}_2\end{bmatrix}=\begin{bmatrix}\bar{\vb{a}}\\-\bar{\vb{\lambda}}\end{bmatrix}$,\quad $\bar{\vb{\tau}}=\vb{w}_1$,\quad $(\bar{\vb{q}},\bar{\vb{v}})=-(\partial\vb{r}_1\T\vb{w}_1+\partial\vb{r}_2\T\vb{w}_2)$ & Prop.~\ref{prop:saddle} \\
Impact dynamics & $\vb{M}(\vb{v}^+-\vb{v})=\vb{J}_c\T\vb{\Lambda}$,\quad $\vb{\Gamma}\vb{\Lambda}=-(1+e)\vb{J}_c\vb{v}$ & Sec.~\ref{sec:impulses} \\
Mimic reduction & $\tilde{\vb{q}}=\vb{G}\vb{q}_r+\vb{\beta}$ ($\tilde{\vb{v}}=\vb{G}\vb{v}_r$),\quad $\vb{M}_r=\vb{G}\T\tilde{\vb{M}}\vb{G}$,\quad $\vb{M}_r\vb{a}_r=\vb{\tau}_r-\vb{G}\T\tilde{\vb{h}}$ & Sec.~\ref{sec:mimic} \\
Fused $\SE(3)$ step & $\vb{v}^+=\vb{v}+\Delta t\,\vb{a}^*$,\quad $\vb{q}^+=\vb{q}\oplus\Delta t\,\vb{v}^+$,\quad $\delta\vb{q}^+=\vb{\Phi}_q\delta\vb{q}+\vb{\Phi}_v\delta\vb{v}^+$ & Sec.~\ref{sec:steps} \\
Step-VJP & $\bar{\vb{v}}_{\mathrm{int}}=\bar{\vb{v}}^++\vb{\Phi}_v\T\bar{\vb{q}}^+$,\quad $\bar{\vb{a}}=\Delta t\,\bar{\vb{v}}_{\mathrm{int}}$,\quad $\bar{\vb{q}}=\vb{\Phi}_q\T\bar{\vb{q}}^++\vb{F}_q\T\bar{\vb{a}}+\vb{\Lambda}_q\T\bar{\vb{\lambda}}$,\quad $\bar{\vb{v}}=\bar{\vb{v}}_{\mathrm{int}}+\vb{F}_v\T\bar{\vb{a}}+\vb{\Lambda}_v\T\bar{\vb{\lambda}}$,\quad $\bar{\vb{\tau}}=\vb{F}_\tau\T\bar{\vb{a}}+\vb{\Lambda}_\tau\T\bar{\vb{\lambda}}$ & Sec.~\ref{sec:steps} \\
\midrule
\multicolumn{3}{@{}l}{\textbf{Model, inertial, and placement parameter derivatives}} \\
Effective edge twist & $\tilde{\vb{\xi}}_i = \sv{S}_i\delta\vb{q}_i + \Ad{\vb{T}_{J,i}^{-1}}\delta\vb{\eta}_i$,\quad $\bar{\vb{\eta}}_i \mathrel{+}= \Ad{\vb{T}_{J,i}^{-1}}\T\bar{\vb{\xi}}_i$ & Sec.~\ref{sec:param-diff} \\
Barycentric / Log-Chol.\ & $\sv{F}_i^{\mathrm{body}}=\vb{Y}_i(\sv{V}_i,\sv{A}_i)\vb{\pi}_i$,\quad $\bar{\vb{\pi}}_i=\vb{Y}_i\T\bar{\sv{F}}_i$,\quad $\vb{J}_i=\vb{L}_i(\vb{\theta}_i)\vb{L}_i(\vb{\theta}_i)\T\succ 0$ & Sec.~\ref{sec:param-diff} \\
ABA param pullback & $\bar{\vb{\theta}}_{\mathrm{ABA}}=-\bar{\vb{\theta}}_{\mathrm{RNEA}}(\vb{M}^{-1}\bar{\vb{a}})$;\quad dense $\vb{Y}=\partial\vb{\tau}/\partial\vb{\pi}$ in $O(N_b\bar{d})$ & Sec.~\ref{sec:param-diff} \\
\bottomrule
\end{tabular}
\end{table}

% =========================================================================
\section{Contact Variants and Rank Handling}
\label{app:contacts}
% =========================================================================

\subsection{Adapting to Local, Local-World-Aligned, and 3D Point Contacts}
\label{sec:constrained-frames}

Every equation in Sections~\ref{sec:constrained-problem}--\ref{sec:constrained-redundant} generalizes cleanly to arbitrary combinations of reference frame (\emph{world}, \emph{local-world-aligned} with origin at $f_c$ and world-aligned axes, or \emph{local}) and contact type (6D wrench or 3D point force) through three compact specializations per contact $c$ of dimension $d_c \in \{3, 6\}$:
\begin{enumerate}[leftmargin=2em,itemsep=3pt]
  \item \textbf{Axis selector $\vb{P}_c \in \R^{d_c \times 6}$ (6D wrench vs.\ 3D point contact):} Set $\vb{P}_c = \vb{I}_6$ for a 6D wrench contact and $\vb{P}_c = [\vb{0}_{3\times 3},\,\vb{I}_3]$ for a 3D point contact (selecting only linear velocity and force). Then $\vb{J}_{\mathrm{loc},c} = \vb{P}_c\Ad{\vb{T}_{f_c}}\vb{J}_{b_c}$, the proximal inertia augmentation (Eq.~\eqref{eq:ext-inertia-identity}) becomes $\mu^{-1}\Ad{\vb{T}_{f_c}}\T\vb{P}_c\T\vb{P}_c\Ad{\vb{T}_{f_c}}$, and the local Baumgarte feedback is $\vb{g}_c = \vb{K}_{d,c}\vb{P}_c\sv{V}_{f_c} + \vb{K}_{p,c}\vb{e}_c$. For a 3D point contact, the $\SE(3)$ placement error is replaced by the frame-local translation error $\vb{e}_c := \vb{R}_{f_c}\T(\vb{x}_{f_c}-\vb{x}_{\mathrm{ref}}) \in \R^3$; using $\delta\vb{R}_{f_c} = \vb{R}_{f_c}[\vb{\xi}_{\omega,f}]_\times$ and $\delta\vb{x}_{f_c} = \vb{R}_{f_c}\vb{\xi}_{\nu,f}$ from Section~\ref{sec:constrained-jvp} gives $\delta\vb{e}_c = \vb{\xi}_{\nu,f} - \vb{\xi}_{\omega,f}\times\vb{e}_c$, whose pairing with $\vb{s} := \vb{K}_{p,c}\T\bar{\vb{g}}_c$ contributes $\vb{s}\times\vb{e}_c$ to the angular block and $\vb{s}$ to the linear block of $\bar{\vb{\xi}}_f$.

  \item \textbf{Coordinate map $\vb{Q}_c \in \R^{d_c \times d_c}$ and Baumgarte turn terms:} The invertible map $\vb{Q}_c$ converts frame-local residuals into the requested contact frame ($\vb{Q}_c = \Ad{{}^{W}\vb{T}_{f_c}}$ for 6D world, $\operatorname{blkdiag}(\vb{R}_{f_c},\vb{R}_{f_c})$ for 6D local-world-aligned, $\vb{R}_{f_c}$ for 3D world or local-world-aligned, and $\vb{I}_{d_c}$ for local frames). In Eq.~\eqref{eq:ext-baumgarte-tangent}, differentiating $\vb{\gamma}_c = \vb{Q}_c\vb{g}_c$ replaces the canonical world-frame turn $\vb{\xi}_f\times\vb{g}_c$ with the general local coordinate-turn tangent $\vb{\theta}_c^{\mathrm{loc}} := \vb{Q}_c^{-1}(\delta\vb{Q}_c)\vb{g}_c$. Whenever $\vb{Q}_c$ involves only rotations ($\vb{R}_{f_c}$), $\vb{R}_{f_c}\T\delta\vb{R}_{f_c} = [\vb{\xi}_{\omega,f}]_\times$ yields a pure 3D cross product with $\vb{\xi}_{\omega,f}$ (and pairing $(\bar{\vb{g}}_c)\T(\vb{\xi}_{\omega,f}\times\vb{g}_c) = (\vb{g}_c\times\bar{\vb{g}}_c)\T\vb{\xi}_{\omega,f}$ adds only to the angular block of $\bar{\vb{\xi}}_f$), while for local frames ($\vb{Q}_c = \vb{I}_{d_c}$) $\vb{\theta}_c^{\mathrm{loc}} = \vb{0}$. Table~\ref{tab:contact-frames} collects $\vb{Q}_c$, $\vb{e}_c$, $\delta\vb{e}_c$, $\vb{\theta}_c^{\mathrm{loc}}$, and the resulting Baumgarte additions to the frame pose cotangent $\bar{\vb{\xi}}_f$ across all five combinations.

  \item \textbf{Spatial vs.\ classical acceleration convention:} Because the physical (classical) linear acceleration of contact origin $\vb{x}_{f_c}$ is $\ddot{\vb{x}}_{f_c} = \frac{d}{dt}(\vb{R}_{f_c}\vb{\nu}_{f_c}) = \vb{R}_{f_c}(\dot{\vb{\nu}}_{f_c} + \vb{\omega}_{f_c}\times\vb{\nu}_{f_c})$, it differs from body-local spatial linear acceleration $\dot{\vb{\nu}}_{f_c}$ by the centripetal drift $\vb{\omega}_{f_c}\times\vb{\nu}_{f_c}$. This term arises directly from $\vb{Q}_c^{-1}\dot{\vb{Q}}_c\vb{J}_{\mathrm{loc},c}\vb{v}$ in Eq.~\eqref{eq:ext-contact-bias}:
  \begin{itemize}[leftmargin=1.6em,itemsep=1pt,topsep=2pt]
    \item \emph{3D point contacts:} Keeping a physical point stationary requires enforcing classical acceleration $\ddot{\vb{x}}_{f_c} = \vb{0}$ in all three frames. For world and local-world-aligned frames ($\vb{Q}_c = \vb{R}_{f_c}$), $\vb{Q}_c^{-1}\dot{\vb{Q}}_c\vb{\nu}_{f_c} = \vb{\omega}_{f_c}\times\vb{\nu}_{f_c}$ supplies the centripetal drift automatically; for the local frame ($\vb{Q}_c = \vb{I}_3$, $\dot{\vb{Q}}_c = \vb{0}$), Articulus adds $\vb{\omega}_{f_c}\times\vb{\nu}_{f_c}$ explicitly so the enforced constraint is frame-independent.
    \item \emph{6D wrench contacts:} World ($\vb{Q}_c = \Ad{{}^{W}\vb{T}_{f_c}}$, where $\vb{Q}_c^{-1}\dot{\vb{Q}}_c\sv{V}_{f_c} = \sv{V}_{f_c}\times\sv{V}_{f_c} = \vb{0}$) and local ($\vb{Q}_c = \vb{I}_6$) frames enforce spatial acceleration, whereas local-world-aligned ($\vb{Q}_c = \operatorname{blkdiag}(\vb{R}_{f_c},\vb{R}_{f_c})$) gives $\vb{Q}_c^{-1}\dot{\vb{Q}}_c\sv{V}_{f_c} = [\vb{0}\T,\,(\vb{\omega}_{f_c}\times\vb{\nu}_{f_c})\T]\T$ and thus enforces angular spatial plus linear classical acceleration.
  \end{itemize}
  Whenever the centripetal term $\vb{\omega}_{f_c}\times\vb{\nu}_{f_c}$ is present, JVP adds its product-rule tangent $\delta\vb{\omega}_{f_c}\times\vb{\nu}_{f_c} + \vb{\omega}_{f_c}\times\delta\vb{\nu}_{f_c}$ to the contact-acceleration tangent, and VJP adds the corresponding transpose into $\bar{\sv{V}}_{f_c}$.
\end{enumerate}

\begin{table}[t]
\centering
\caption{Specializing the canonical 6D world-frame contact formulation (Sections~\ref{sec:constrained-problem}--\ref{sec:constrained-redundant}) to local, local-world-aligned, and 3D point contacts. Here $\bar{\vb{g}}_c := \vb{Q}_c\T\vb{w}_{2,c}$ (shorthand for $\bar{\vb{g}}_c^{\mathrm{loc}}$) and $\vb{s} := \vb{K}_{p,c}\T\bar{\vb{g}}_c$; the last column lists the Baumgarte additions to the 6D frame pose cotangent $\bar{\vb{\xi}}_f$ (angular-first).}
\label{tab:contact-frames}
\scriptsize
\setlength{\tabcolsep}{3.0pt}
\renewcommand{\arraystretch}{1.2}
\begin{tabular}{@{}lccccc@{}}
\toprule
Contact Type & $\vb{Q}_c$ & Error $\vb{e}_c$ & Tangent $\delta\vb{e}_c$ & Turn $\vb{\theta}_c^{\mathrm{loc}}$ (JVP) & Pose Cotangent Add (VJP) \\
\midrule
6D world (canonical) & $\Ad{{}^{W}\vb{T}_{f_c}}$ & $\Log(\vb{T}_{\mathrm{ref}}^{-1}{}^{W}\vb{T}_{f_c})$ & $\vb{J}_r^{-1}(\vb{e}_c)\vb{\xi}_f$ & $\vb{\xi}_f\times\vb{g}_c$ & $\vb{J}_r^{-\mathsf{T}}(\vb{e}_c)\vb{s} + \vb{g}_c\times^*\bar{\vb{g}}_c$ \\
6D local-world-aligned & $\operatorname{blkdiag}(\vb{R}_{f_c},\vb{R}_{f_c})$ & $\Log(\vb{T}_{\mathrm{ref}}^{-1}{}^{W}\vb{T}_{f_c})$ & $\vb{J}_r^{-1}(\vb{e}_c)\vb{\xi}_f$ & $\bigl[\begin{smallmatrix}\vb{\xi}_{\omega,f}\times\vb{g}_{\omega,c}\\ \vb{\xi}_{\omega,f}\times\vb{g}_{\nu,c}\end{smallmatrix}\bigr]$ & $\vb{J}_r^{-\mathsf{T}}(\vb{e}_c)\vb{s} + \bigl[\begin{smallmatrix}\vb{g}_{\omega,c}\times\bar{\vb{g}}_{\omega,c} + \vb{g}_{\nu,c}\times\bar{\vb{g}}_{\nu,c}\\ \vb{0}\end{smallmatrix}\bigr]$ \\
6D local & $\vb{I}_6$ & $\Log(\vb{T}_{\mathrm{ref}}^{-1}{}^{W}\vb{T}_{f_c})$ & $\vb{J}_r^{-1}(\vb{e}_c)\vb{\xi}_f$ & $\vb{0}$ & $\vb{J}_r^{-\mathsf{T}}(\vb{e}_c)\vb{s}$ \\
3D point (world / l.-w.-a.) & $\vb{R}_{f_c}$ & $\vb{R}_{f_c}\T(\vb{x}_{f_c}-\vb{x}_{\mathrm{ref}})$ & $\vb{\xi}_{\nu,f} - \vb{\xi}_{\omega,f}\times\vb{e}_c$ & $\vb{\xi}_{\omega,f}\times\vb{g}_c$ & $\bigl[\begin{smallmatrix}\vb{s}\times\vb{e}_c + \vb{g}_c\times\bar{\vb{g}}_c\\ \vb{s}\end{smallmatrix}\bigr]$ \\
3D point (local) & $\vb{I}_3$ & $\vb{R}_{f_c}\T(\vb{x}_{f_c}-\vb{x}_{\mathrm{ref}})$ & $\vb{\xi}_{\nu,f} - \vb{\xi}_{\omega,f}\times\vb{e}_c$ & $\vb{0}$ & $\bigl[\begin{smallmatrix}\vb{s}\times\vb{e}_c\\ \vb{s}\end{smallmatrix}\bigr]$ \\
\bottomrule
\end{tabular}
\end{table}

\subsection{Rank Detection, Matrix-Free Projection, and Warm Starts}
\label{app:rank}

This subsection complements the redundant-contact derivatives of Section~\ref{sec:constrained-redundant}.
\begin{itemize}[leftmargin=1.6em,itemsep=2pt,topsep=2pt]
  \item \emph{Direct vs.\ recursive rank detection:} The direct solver detects rank deficiency via pivoted Cholesky on $\vb{\Gamma}_f$ and forms $\vb{P}_f$ directly. To avoid assembling $\vb{\Gamma}_f$ on well-conditioned full-rank solves, the recursive JVP runs a fast $LDL\T$ sufficient rank check on $\vb{J}_{\mathrm{loc}}\vb{J}_{\mathrm{loc}}\T$, and the recursive VJP pairs that check with a cotangent-norm-scaled relative residual threshold ($\mathrm{tol}\cdot\min(1,\|\vb{Q}^{-1}\bar{\vb{\lambda}}\|_2)$) before triggering Eq.~\eqref{eq:ext-redundant-vjp}.
  \item \emph{Matrix-free null-space projection:} When rank deficiency is detected, the recursive solver computes $(\vb{I}-\vb{P}_f)\vb{r}$ without assembling $\vb{\Gamma}_f$ by iterating $\vb{S}(\vb{r}) = \mu(\vb{\Gamma}_f+\mu\vb{I})^{-1}\vb{r} = (\vb{I}+\mu^{-1}\vb{\Gamma}_f)^{-1}\vb{r}$, the exact same proximal contraction operator as Eq.~\eqref{eq:ext-prox-contract}: repeated sweeps damp $\operatorname{range}(\vb{\Gamma}_f)$ geometrically to zero and converge to $(\vb{I}-\vb{P}_f)\vb{r}$.
  \item \emph{Fixed warm starts:} Under a fixed recursive warm start $\vb{\lambda}_{\mathrm{guess}}$, the solver preserves $(\vb{I}-\vb{P}_f)\vb{Q}\T(\vb{\lambda}^*-\vb{\lambda}_{\mathrm{guess}})=\vb{0}$ identically. Replacing $\vb{\lambda}^*$ with $\Delta\vb{\lambda}:=\vb{\lambda}^*-\vb{\lambda}_{\mathrm{guess}}$ in Eqs.~\eqref{eq:ext-redundant-proj}--\eqref{eq:ext-redundant-vjp} keeps $\vb{J}_{\mathrm{loc}}\vb{u}_\Delta=\vb{Q}\T\Delta\vb{\lambda}$ consistent and differentiates the exact warm-started map.
\end{itemize}

\noindent\emph{Further reading:} \href{https://lar.upatras.gr/articulus/articulus_math.pdf}{\emph{Mathematics and Algorithms}}~\citep{articulusmath}, Sections~19~(Contacts), 20~(Constrained dynamics), 31~(Derivatives of contacts), and~32.4~(Redundant contacts); \href{https://lar.upatras.gr/articulus/articulus_implementation.pdf}{\emph{Implementation Guide}}~\citep{articulusimpl}, Sections~22~(Contacts) and~23~(Constrained dynamics).

% =========================================================================
\section{Planar 3R Model File}
\label{app:urdf}
% =========================================================================

Listing~\ref{lst:urdf} is the complete model used by Listings~\ref{lst:quickstart}--\ref{lst:mimic-check}. The massless \texttt{tip} link only names a frame, which the contact example of Section~\ref{sec:constrained} uses. The arm moves in the $x$--$z$ plane, so $z$ here plays the role of the vertical $y$ axis in Figure~\ref{fig:planar-arm-tree}(b), and the joint axes point along $-y$ so that positive angles raise the links.

\begin{lstlisting}[style=myxml,caption={\texttt{planar\_3r.urdf}: the running example as a URDF model.},label={lst:urdf}]
<?xml version="1.0"?>
<!-- Planar 3R arm: three 1 m, 1 kg rods, I_C = 1/12 kg m^2.
     It moves in the x-z plane, with gravity along -z. -->
<robot name="planar_3r">
  <link name="base"/>
  <link name="link1"><inertial>
    <origin xyz="0.5 0 0"/> <mass value="1"/>
    <inertia ixx="0.08333333333333333" iyy="0.08333333333333333"
             izz="0.08333333333333333" ixy="0" ixz="0" iyz="0"/>
  </inertial></link>
  <link name="link2"><inertial>
    <origin xyz="0.5 0 0"/> <mass value="1"/>
    <inertia ixx="0.08333333333333333" iyy="0.08333333333333333"
             izz="0.08333333333333333" ixy="0" ixz="0" iyz="0"/>
  </inertial></link>
  <link name="link3"><inertial>
    <origin xyz="0.5 0 0"/> <mass value="1"/>
    <inertia ixx="0.08333333333333333" iyy="0.08333333333333333"
             izz="0.08333333333333333" ixy="0" ixz="0" iyz="0"/>
  </inertial></link>
  <link name="tip"/>
  <joint name="joint1" type="continuous">
    <parent link="base"/> <child link="link1"/>
    <origin xyz="0 0 0"/> <axis xyz="0 -1 0"/>
  </joint>
  <joint name="joint2" type="continuous">
    <parent link="link1"/> <child link="link2"/>
    <origin xyz="1 0 0"/> <axis xyz="0 -1 0"/>
  </joint>
  <joint name="joint3" type="continuous">
    <parent link="link2"/> <child link="link3"/>
    <origin xyz="1 0 0"/> <axis xyz="0 -1 0"/>
  </joint>
  <joint name="tip_joint" type="fixed">
    <parent link="link3"/> <child link="tip"/>
    <origin xyz="1 0 0"/>
  </joint>
</robot>
\end{lstlisting}

\begingroup
\normalsize
\setlength{\bibsep}{2.5pt}
\bibliographystyle{plainnat}
\bibliography{references}
\endgroup

\vspace{1.5em}
\vfill
{\centering
  \includegraphics[width=0.14\textwidth]{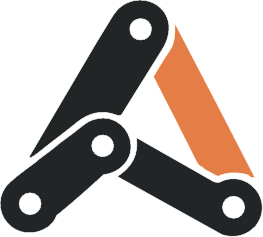}\par
}

\end{document}